\pdfoutput=1
\def\cleanversion{}
\documentclass[10pt,twocolumn,letterpaper]{article}

  \usepackage[pagenumbers]{cvpr} %

\definecolor{markby}{RGB}{110,110,110}
\newcommand{\whose}[1]{\textsuperscript{\textcolor{markby}{\tiny\textsf{\textbf{#1}}}}}
\usepackage{soul}
\soulregister{\cite}{7}
\soulregister{\cref}{7}
\soulregister{\Cref}{7}
\soulregister{\up}{0}
\soulregister{\down}{0}
\soulregister{\etal}{0}
\soulregister{\texttt}{1}
\soulregister{\emph}{1}
\soulregister{\,}{0}
\definecolor{markcut}{RGB}{255,240,120}
\definecolor{markshort}{RGB}{190,235,190}

\definecolor{markrewritten}{RGB}{185,225,255}

\definecolor{markadded}{RGB}{170,235,170}

\definecolor{markremoved}{RGB}{255,180,180}
\definecolor{markremovedline}{RGB}{200,0,0}
\makeatletter
\newsavebox{\SOUL@rmtile}
\sbox{\SOUL@rmtile}{\rlap{\color{markremoved}\vrule width .1pt height 1.75ex depth .75ex}\color{markremovedline}\vrule width .1pt height .58ex depth -.46ex}
\newcommand{\removed}[1]{{\def\SOUL@ulleaders{\xleaders\copy\SOUL@rmtile}\let\SOUL@ulcolor\relax\ul{#1}}}
\makeatother
\definecolor{markpending}{RGB}{225,195,255}

\newcommand{\removeditem}[1]{\item \removed{#1}}
\newcommand{\removedblock}[1]{{\color{markremovedline}#1}}
\definecolor{markaddedline}{RGB}{0,140,0}

\makeatletter
\renewcommand\paragraph{\@startsection{paragraph}{4}{\z@}{.5em}{-1em}{\normalfont\normalsize\bfseries}}
\makeatother

\input{notation}  %
\usepackage{multirow}
\usepackage{tikz}
\usetikzlibrary{arrows.meta,calc}
\usepackage{makecell}
\usepackage{colortbl} %
\newcommand{\ours}{DUO\xspace}
\newcommand{\rthree}{R3CON}  %
\newcommand{\up}{$\uparrow$}
\newcommand{\down}{$\downarrow$}
\definecolor{baseFst}{HTML}{05F2E4}\colorlet{colorFst}{baseFst!40}
\definecolor{baseSnd}{HTML}{01A096}\colorlet{colorSnd}{baseSnd!15}
\definecolor{blockShade}{gray}{0.92}  %
\newcommand{\fs}[1]{\cellcolor{colorFst}\textbf{#1}}
\newcommand{\nd}[1]{\cellcolor{colorSnd}\underline{#1}}
\DeclareRobustCommand{\fstswatch}{\smash{{\setlength{\fboxsep}{0.3pt}\colorbox{colorFst}{\textbf{first}}}}}
\DeclareRobustCommand{\sndswatch}{\smash{{\setlength{\fboxsep}{0.3pt}\colorbox{colorSnd}{\underline{second}}}}}

\newcommand{\bestshort}{Best: \fstswatch, \sndswatch.}
\newcommand{\bestblock}{Best in each block: \fstswatch, \sndswatch.}  %
\newsavebox{\maintablebox}\newsavebox{\thistablebox}
\newcommand{\sametablescale}{1}
\newcommand{\sametablesep}{3}
\AtBeginDocument{%
  \sbox{\maintablebox}{\small\setlength{\tabcolsep}{5.5pt}\begin{tabular}{clccccccccc!{\hspace{4pt}}cccc!{\hspace{4pt}}cc}
  \toprule
  & & & & & \multicolumn{6}{c}{Scene} & \multicolumn{4}{c}{Objects} & \multicolumn{2}{c}{Circle} \\
  \cmidrule(lr){6-11} \cmidrule(lr){12-15} \cmidrule(lr){16-17}
  & Method & Views & Path & $\rho<0.3$\,m & PSNR\up & LPIPS\down & D-L1\down & Acc.\down & Comp.\up & mIoU\up & Mapped\up & PSNR\up & D-L1\down & Top-1\up & PSNR\up & mIoU\up \\
  & & & [m] & [\%] & [dB] & [$\times$100] & [cm] & [cm] & [\%] & [\%] & [\%] & [dB] & [cm] & [\%] & [dB] & [\%] \\
  \midrule
  & \multicolumn{16}{>{\columncolor{blockShade}}l}{\emph{Full systems: the trajectory and the map of each method, its own number of views}} \\
  \multirow{4}{*}{\rotatebox[origin=c]{90}{\scriptsize \makecell{\textbf{Replica}\\\cite{straub2019arxiv}}}} & SGS-SLAM~\cite{li2024eccv} & 2000 & 21.4 & 0.8 & 22.39 & 25.88 & 11.10 & 1.38 & 86.39 & 74.65 & 69.15 & 21.95 & 19.83 & 71.07 & 27.00 & 79.63 \\
   & ActiveSGM~\cite{chen2025neurips} & 785 & 67.9 & 10.8 & \nd{30.65{\scriptsize$\pm$0.19}} & \nd{16.27{\scriptsize$\pm$0.46}} & \nd{1.69{\scriptsize$\pm$0.10}} & \nd{1.23{\scriptsize$\pm$0.01}} & \nd{97.17{\scriptsize$\pm$0.12}} & \nd{84.96{\scriptsize$\pm$0.21}} & \nd{87.46{\scriptsize$\pm$0.45}} & \nd{27.05{\scriptsize$\pm$0.17}} & 5.24{\scriptsize$\pm$0.05} & \nd{83.86{\scriptsize$\pm$0.58}} & \nd{32.16{\scriptsize$\pm$0.32}} & \nd{85.21{\scriptsize$\pm$0.43}} \\
   & ActiveGAMER~\cite{chen2025cvpr} & 749 & 64.7 & 10.3 & 28.50{\scriptsize$\pm$0.30} & 18.19{\scriptsize$\pm$0.52} & 1.97{\scriptsize$\pm$0.11} & 1.32{\scriptsize$\pm$0.01} & 96.03{\scriptsize$\pm$0.06} & -- & 86.77{\scriptsize$\pm$1.38} & 25.80{\scriptsize$\pm$0.08} & \nd{5.21{\scriptsize$\pm$0.70}} & -- & 30.44{\scriptsize$\pm$0.38} & -- \\
   & \ours & 248 & 69.3 & 0.8 & \fs{34.51{\scriptsize$\pm$0.26}} & \fs{7.05{\scriptsize$\pm$0.26}} & \fs{0.67{\scriptsize$\pm$0.06}} & \fs{0.89{\scriptsize$\pm$0.01}} & \fs{98.21{\scriptsize$\pm$0.22}} & \fs{91.68{\scriptsize$\pm$0.07}} & \fs{93.42{\scriptsize$\pm$0.94}} & \fs{31.09{\scriptsize$\pm$0.26}} & \fs{2.49{\scriptsize$\pm$0.39}} & \fs{92.96{\scriptsize$\pm$0.08}} & \fs{33.93{\scriptsize$\pm$0.42}} & \fs{91.20{\scriptsize$\pm$0.27}} \\
  \cmidrule(l){2-17}
  \multirow{3}{*}{\rotatebox[origin=c]{90}{\scriptsize \makecell{\textbf{MP3D}\\\cite{chang20173dv}}}} & ActiveSGM~\cite{chen2025neurips} & 2189 & 205.8 & 30.3 & \nd{23.44{\scriptsize$\pm$0.25}} & 41.75{\scriptsize$\pm$0.63} & 7.62{\scriptsize$\pm$0.53} & \nd{1.96{\scriptsize$\pm$0.05}} & \nd{93.73{\scriptsize$\pm$1.04}} & \nd{65.96{\scriptsize$\pm$0.65}} & 79.99{\scriptsize$\pm$4.76} & \nd{23.16{\scriptsize$\pm$0.11}} & 15.25{\scriptsize$\pm$0.36} & \nd{74.85{\scriptsize$\pm$0.80}} & \nd{25.23{\scriptsize$\pm$0.46}} & \nd{70.79{\scriptsize$\pm$1.48}} \\
   & ActiveGAMER~\cite{chen2025cvpr} & 2278 & 213.9 & 32.2 & 23.01{\scriptsize$\pm$0.37} & \nd{37.70{\scriptsize$\pm$1.48}} & \nd{6.78{\scriptsize$\pm$0.11}} & 1.97{\scriptsize$\pm$0.03} & 92.67{\scriptsize$\pm$0.02} & -- & \nd{80.26{\scriptsize$\pm$1.38}} & 22.92{\scriptsize$\pm$0.28} & \nd{12.59{\scriptsize$\pm$0.25}} & -- & 24.22{\scriptsize$\pm$0.22} & -- \\
   & \ours & 1362 & 339.2 & 5.2 & \fs{27.62{\scriptsize$\pm$0.28}} & \fs{19.20{\scriptsize$\pm$0.62}} & \fs{2.23{\scriptsize$\pm$0.24}} & \fs{1.51{\scriptsize$\pm$0.03}} & \fs{96.80{\scriptsize$\pm$0.42}} & \fs{70.53{\scriptsize$\pm$0.32}} & \fs{91.50{\scriptsize$\pm$1.20}} & \fs{26.35{\scriptsize$\pm$0.24}} & \fs{7.46{\scriptsize$\pm$0.79}} & \fs{78.86{\scriptsize$\pm$0.63}} & \fs{27.88{\scriptsize$\pm$0.58}} & \fs{75.80{\scriptsize$\pm$0.73}} \\
  \midrule
  & \multicolumn{16}{>{\columncolor{blockShade}}l}{\emph{Same map and number of views: the trajectory of each method, our map, read at our stop}} \\
  \multirow{7}{*}{\rotatebox[origin=c]{90}{\scriptsize \makecell{\textbf{Replica}\\\cite{straub2019arxiv}}}} & Random$^\dagger$ & 248 & 59.3 & 0.7 & 27.22{\scriptsize$\pm$2.00} & 15.14{\scriptsize$\pm$3.38} & 11.03{\scriptsize$\pm$5.11} & \nd{0.95{\scriptsize$\pm$0.03}} & 89.86{\scriptsize$\pm$2.26} & 83.97{\scriptsize$\pm$3.20} & 67.44{\scriptsize$\pm$5.23} & 26.28{\scriptsize$\pm$1.49} & 21.52{\scriptsize$\pm$8.07} & 83.40{\scriptsize$\pm$3.26} & 27.65{\scriptsize$\pm$2.75} & 85.68{\scriptsize$\pm$3.59} \\
   & ReplicaSLAM$^\dagger$~\cite{sucar2021iccv} & 257 & 21.4 & 0.8 & 25.93 & 13.79 & 10.61 & 1.03 & 85.80 & 84.10 & 60.95 & 26.03 & 20.55 & 83.59 & 29.97 & 88.95 \\
   & ActiveSGM$^\dagger$~\cite{chen2025neurips} & 248 & 20.5 & 3.0 & 30.27{\scriptsize$\pm$0.42} & 10.12{\scriptsize$\pm$0.37} & 3.40{\scriptsize$\pm$0.31} & 0.96{\scriptsize$\pm$0.02} & 92.78{\scriptsize$\pm$0.25} & 89.51{\scriptsize$\pm$0.27} & 71.83{\scriptsize$\pm$1.42} & 27.92{\scriptsize$\pm$0.13} & 9.96{\scriptsize$\pm$0.54} & 88.45{\scriptsize$\pm$0.17} & 31.77{\scriptsize$\pm$0.12} & 90.64{\scriptsize$\pm$0.36} \\
   & ActiveGAMER$^\dagger$~\cite{chen2025cvpr} & 248 & 20.6 & 2.9 & 30.40{\scriptsize$\pm$0.33} & 10.21{\scriptsize$\pm$0.40} & 3.36{\scriptsize$\pm$0.23} & 0.96{\scriptsize$\pm$0.01} & 93.06{\scriptsize$\pm$0.16} & 89.57{\scriptsize$\pm$0.32} & 72.41{\scriptsize$\pm$2.05} & 28.11{\scriptsize$\pm$0.17} & 9.50{\scriptsize$\pm$0.81} & 88.72{\scriptsize$\pm$0.32} & 32.12{\scriptsize$\pm$0.06} & 90.84{\scriptsize$\pm$0.32} \\
   & MAGICIAN$^\dagger$~\cite{li2026cvpr} & 248 & 104.3 & 16.6 & 34.33{\scriptsize$\pm$0.36} & \fs{6.90{\scriptsize$\pm$0.18}} & 1.48{\scriptsize$\pm$0.17} & \fs{0.89{\scriptsize$\pm$0.01}} & 96.22{\scriptsize$\pm$0.30} & \nd{91.35{\scriptsize$\pm$0.30}} & 85.34{\scriptsize$\pm$2.24} & 30.96{\scriptsize$\pm$0.25} & 4.26{\scriptsize$\pm$0.38} & 91.54{\scriptsize$\pm$0.22} & \fs{34.86{\scriptsize$\pm$0.48}} & \fs{92.12{\scriptsize$\pm$0.25}} \\
   & $\mathbb{R}^3$-RECON$^\dagger$~\cite{jin2026eccv} & 248 & 115.8 & 35.1 & \fs{34.73{\scriptsize$\pm$0.35}} & 7.07{\scriptsize$\pm$0.62} & \nd{0.70{\scriptsize$\pm$0.15}} & \fs{0.89{\scriptsize$\pm$0.01}} & \fs{98.83{\scriptsize$\pm$0.25}} & 90.70{\scriptsize$\pm$0.33} & \fs{96.07{\scriptsize$\pm$0.95}} & \fs{31.54{\scriptsize$\pm$0.19}} & \fs{1.83{\scriptsize$\pm$0.21}} & \nd{91.62{\scriptsize$\pm$0.41}} & \nd{34.36{\scriptsize$\pm$0.29}} & 90.85{\scriptsize$\pm$0.33} \\
   & \ours & 248 & 69.3 & 0.8 & \nd{34.51{\scriptsize$\pm$0.26}} & \nd{7.05{\scriptsize$\pm$0.26}} & \fs{0.67{\scriptsize$\pm$0.06}} & \fs{0.89{\scriptsize$\pm$0.01}} & \nd{98.21{\scriptsize$\pm$0.22}} & \fs{91.68{\scriptsize$\pm$0.07}} & \nd{93.42{\scriptsize$\pm$0.94}} & \nd{31.09{\scriptsize$\pm$0.26}} & \nd{2.49{\scriptsize$\pm$0.39}} & \fs{92.96{\scriptsize$\pm$0.08}} & 33.93{\scriptsize$\pm$0.42} & \nd{91.20{\scriptsize$\pm$0.27}} \\
  \cmidrule(l){2-17}
  \multirow{6}{*}{\rotatebox[origin=c]{90}{\scriptsize \makecell{\textbf{MP3D}\\\cite{chang20173dv}}}} & Random$^\dagger$ & 1362 & 354.7 & 1.4 & 26.26{\scriptsize$\pm$0.98} & 21.14{\scriptsize$\pm$1.98} & 7.32{\scriptsize$\pm$2.64} & 1.64{\scriptsize$\pm$0.05} & 91.96{\scriptsize$\pm$1.58} & 70.72{\scriptsize$\pm$0.88} & 75.92{\scriptsize$\pm$5.80} & 25.13{\scriptsize$\pm$0.72} & 14.09{\scriptsize$\pm$2.71} & 78.14{\scriptsize$\pm$0.76} & 26.85{\scriptsize$\pm$2.09} & 75.30{\scriptsize$\pm$2.03} \\
   & ActiveSGM$^\dagger$~\cite{chen2025neurips} & 1340 & 125.4 & 27.0 & 26.69{\scriptsize$\pm$0.76} & \nd{19.30{\scriptsize$\pm$1.41}} & 4.64{\scriptsize$\pm$1.24} & 1.53{\scriptsize$\pm$0.07} & 95.58{\scriptsize$\pm$1.60} & \fs{72.10{\scriptsize$\pm$0.23}} & 88.15{\scriptsize$\pm$4.54} & 26.21{\scriptsize$\pm$0.60} & 9.88{\scriptsize$\pm$2.99} & \fs{81.33{\scriptsize$\pm$0.21}} & \nd{28.03{\scriptsize$\pm$0.52}} & \fs{77.24{\scriptsize$\pm$0.05}} \\
   & ActiveGAMER$^\dagger$~\cite{chen2025cvpr} & 1347 & 122.5 & 28.1 & 26.37{\scriptsize$\pm$0.59} & 19.75{\scriptsize$\pm$1.12} & 5.15{\scriptsize$\pm$1.11} & 1.54{\scriptsize$\pm$0.06} & 95.14{\scriptsize$\pm$1.09} & \nd{71.91{\scriptsize$\pm$0.38}} & 85.62{\scriptsize$\pm$4.50} & 25.75{\scriptsize$\pm$0.40} & 10.84{\scriptsize$\pm$0.99} & \nd{81.14{\scriptsize$\pm$0.33}} & 27.76{\scriptsize$\pm$0.72} & \nd{76.74{\scriptsize$\pm$0.43}} \\
   & MAGICIAN$^\dagger$~\cite{li2026cvpr} & 1223 & 471.4 & 14.1 & 23.55{\scriptsize$\pm$1.36} & 28.99{\scriptsize$\pm$3.65} & 15.02{\scriptsize$\pm$11.92} & 1.75{\scriptsize$\pm$0.07} & 88.64{\scriptsize$\pm$4.70} & 65.89{\scriptsize$\pm$3.64} & 71.11{\scriptsize$\pm$9.55} & 23.23{\scriptsize$\pm$1.24} & 29.29{\scriptsize$\pm$19.71} & 73.09{\scriptsize$\pm$4.34} & 24.97{\scriptsize$\pm$2.06} & 69.99{\scriptsize$\pm$5.85} \\
   & $\mathbb{R}^3$-RECON$^\dagger$~\cite{jin2026eccv} & 1362 & 618.7 & 31.8 & \fs{28.04{\scriptsize$\pm$0.19}} & 19.42{\scriptsize$\pm$0.51} & \fs{2.12{\scriptsize$\pm$0.07}} & \nd{1.52{\scriptsize$\pm$0.01}} & \fs{98.03{\scriptsize$\pm$0.03}} & 69.43{\scriptsize$\pm$0.57} & \fs{94.35{\scriptsize$\pm$0.27}} & \fs{27.18{\scriptsize$\pm$0.28}} & \fs{5.75{\scriptsize$\pm$0.19}} & 78.63{\scriptsize$\pm$0.78} & \fs{28.36{\scriptsize$\pm$0.19}} & 74.44{\scriptsize$\pm$0.98} \\
   & \ours & 1362 & 339.2 & 5.2 & \nd{27.62{\scriptsize$\pm$0.28}} & \fs{19.20{\scriptsize$\pm$0.62}} & \nd{2.23{\scriptsize$\pm$0.24}} & \fs{1.51{\scriptsize$\pm$0.03}} & \nd{96.80{\scriptsize$\pm$0.42}} & 70.53{\scriptsize$\pm$0.32} & \nd{91.50{\scriptsize$\pm$1.20}} & \nd{26.35{\scriptsize$\pm$0.24}} & \nd{7.46{\scriptsize$\pm$0.79}} & 78.86{\scriptsize$\pm$0.63} & 27.88{\scriptsize$\pm$0.58} & 75.80{\scriptsize$\pm$0.73} \\
  \bottomrule
\end{tabular}
}%
  \xdef\sametablescale{\fpeval{\textwidth/\wd\maintablebox}}}
\newcommand{\sametablesize}[1]{%
  \sbox{\thistablebox}{\small\setlength{\tabcolsep}{0pt}#1}%
  \edef\sametablea{\fpeval{\wd\thistablebox}}%
  \sbox{\thistablebox}{\small\setlength{\tabcolsep}{1pt}#1}%
  \edef\sametablesep{\fpeval{max(0.5, min(6, (\linewidth/\sametablescale - \sametablea)/(\wd\thistablebox - \sametablea)))}}%
  \sbox{\thistablebox}{\small\setlength{\tabcolsep}{\sametablesep pt}#1}%
  \ifdim\fpeval{\sametablescale*\wd\thistablebox}pt>\linewidth
    \resizebox{\linewidth}{!}{\usebox{\thistablebox}}%
  \else
    \scalebox{\sametablescale}{\usebox{\thistablebox}}%
  \fi}
\makeatletter
\newcommand{\deferfloats}{\global\@topnum\z@}
\makeatother
\newif\ifcleancopy
\ifdefined\cleanversion
  \makeatletter
  
  \renewcommand{\removed}[1]{\@bsphack\@esphack}\renewcommand{\whose}[1]{\@bsphack\@esphack}
  \renewcommand{\removeditem}[1]{}\renewcommand{\removedblock}[1]{\@bsphack\@esphack}
  \makeatother
  \cleancopytrue
\fi
\newsavebox{\ownbodybox}\newsavebox{\otherbodybox}
\newcommand{\samebodyheight}[2]{%
  \sbox{\ownbodybox}{\vbox{\hsize=\linewidth #1}}\sbox{\otherbodybox}{\vbox{\hsize=\linewidth #2}}%
  \ifdim\dimexpr\ht\otherbodybox+\dp\otherbodybox\relax>\dimexpr\ht\ownbodybox+\dp\ownbodybox\relax
    \vspace*{\dimexpr\ht\otherbodybox+\dp\otherbodybox-\ht\ownbodybox-\dp\ownbodybox\relax}\fi
  #1}
  \usepackage{placeins} %
  \newcommand{\mref}[1]{\ref{#1}}
  \soulregister{\mref}{7}
\definecolor{cvprblue}{rgb}{0.21,0.49,0.74}
\usepackage[pagebackref,breaklinks,colorlinks,allcolors=cvprblue]{hyperref}

\title{DUO: Detailing Unknown Objects\\via Active Mapping on Online Semantic Gaussian Splatting}
\providecommand{\thetitle}{DUO: Detailing Unknown Objects\\via Active Mapping on Online Semantic Gaussian Splatting}

\author{\hspace*{-\tabcolsep}Valerio Spagnoli\hspace{0.7em}Lorenzo De Rebotti\hspace{0.7em}Emanuele Giacomini\hspace{0.7em}Giorgio Grisetti\hspace{0.7em}Luca Di Giammarino\hspace*{-\tabcolsep}\\
Sapienza University of Rome}

\begin{document}
\twocolumn[{%
\renewcommand\twocolumn[1][]{#1}%
\maketitle
\vspace{-2.2em}
\begin{center}
  \includegraphics[width=\textwidth]{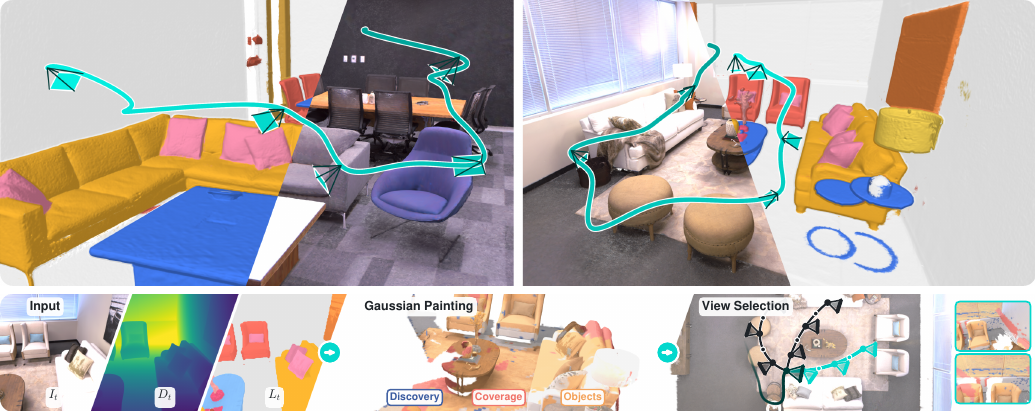}
  \captionof{figure}{\textbf{\ours reconstructs an unknown scene and its objects in a semantic 3DGS map.} Top: final maps in RGB and with the class of each Gaussian, with illustrative camera paths. Bottom: at each pose, the camera observes RGB and depth, and a segmenter predicts the classes from the RGB image. The three update the online map. The planner paints each Gaussian with the value that a new view would add to its surface and renders the painted map from all candidate poses to select the next pose, until every object class is complete.}
  \label{fig:teaser}
\end{center}
\vspace{1.2em}
}]
\begin{abstract}
Active mapping decides how a camera should move to reconstruct an unknown environment with a limited number of views. Existing methods value all the surfaces of the environment in the same way and end the flight regardless of how well the details of the scene and its objects have been observed. A flight can thus end with the environment covered and its objects still coarse or under-reconstructed. We propose \ours, an object-centric active mapping framework that maps the objects in detail without sacrificing the quality of the environment. \ours plans on a semantic 3D Gaussian Splatting map optimized online from the RGB-D frames. The object classes stored in this map guide the choice of the next best view. Unlike the surface coverage gain, which values a surface only until it is first observed, we value what a view still adds to each object, so the camera keeps seeking closer views and new directions until the object is complete. The quality reached on each class also decides when the flight ends. Since existing protocols evaluate unknown environments only as a whole, we also propose an object-level protocol with dedicated test views around each object. On Replica and Matterport3D, \ours reconstructs scenes and objects better than state-of-the-art active semantic mapping systems, with a fraction of their views.  Project page: \href{https://rvp-group.github.io/duo-detailing-unknown-objects/}{\textcolor{baseFst!80!black}{\fontsize{9.5}{11}\selectfont\ttfamily rvp-group/duo-detailing-unknown-objects}}.
\end{abstract}

\section{Introduction}
\label{sec:introduction}

Active mapping decides how a camera should move to reconstruct an unknown environment with a limited number of views~\cite{yamauchi1997cira, guedon2022neurips, guedon2023cvpr}. Recent systems build a 3D Gaussian Splatting (3DGS)~\cite{kerbl2023tog} map with embedded semantics~\cite{li2024eccv, chen2025neurips}. Many uses of such maps, from task-driven exploration~\cite{nagami2026ral} to the reconstruction of target objects~\cite{jin2024iros, li2026cgf, jeong2026icra}, concern the objects more than the environment as a whole, and need them reconstructed in detail.

To select the next best view, existing methods maximize a criterion defined on the whole environment, such as reaching the frontier of the unknown space~\cite{yamauchi1997cira}, the surface coverage gain~\cite{guedon2022neurips, guedon2023cvpr, li2026cvpr, chen2025cvpr}, or the uncertainty of the map~\cite{feng2024cvpr, jiang2024eccv}. ActiveSGM~\cite{chen2025neurips} adds the uncertainty of the semantic labels.

However, these criteria value all the surfaces in view in the same way and have no notion of objects. The large surfaces of the environment thus dominate the gain, and once they are covered, no criterion rewards closer views or new directions on the objects that are still coarse or seen from a single side, as our experiments confirm. The flight also ends regardless of how well the scene and its objects have been observed. We thus address object-centric active mapping, in which the camera maps the objects it discovers in detail without sacrificing the quality of the environment.

Object-centric active mapping poses three challenges. First, the objects are not known in advance. The planner must identify them in the map while the map grows. To decide when an object is complete, the planner must also track the distances and directions from which the camera has observed it. Second, the surface coverage gain of a candidate view depends on occlusions and on the current reconstruction. We must thus estimate it on the map itself, fast enough to evaluate every reachable pose. Third, existing protocols evaluate unknown scenes as a whole. Their scene-level metrics do not reveal the objects still missing details, so each object requires dedicated test views.

To address these challenges, we introduce \ours, an object-centric active mapping framework that plans on a semantic 3DGS map optimized online from the \mbox{RGB-D} frames~\cite{keetha2024cvpr, chen2025cvpr} (\cref{fig:teaser}). The object classes stored in this map guide the choice of the next best view, which maximizes what a new view would still add to each surface and rewards closer views and new directions on the classes that are not yet complete. We render the map with each Gaussian painted with the value of its surface, fast enough to score every reachable pose. The quality reached on each class also decides when the flight ends, and the output of the framework is the semantic 3DGS map of the environment. We further propose an object-level protocol with dedicated test views.

On Replica~\cite{straub2019arxiv} and Matterport3D~\cite{chang20173dv}, {\ours} reconstructs both the environment and its objects better than the state-of-the-art active semantic mapping system~\cite{chen2025neurips}, with a fraction of its views.

\smallskip
\noindent To summarize, our contributions are:
\begin{itemize}
  \item we propose a tightly coupled active mapping framework on an online semantic 3DGS map, in which the semantics lifted online from a 2D segmenter both guide the planner and give the class of each Gaussian in the final map,
  \item we propose a set of signals that track the object classes of the map, reward closer views and new directions on the incomplete ones without sacrificing the quality of the scene, and end the flight once every class is complete, and
  \item we propose an object-level evaluation protocol for active mapping, with dedicated views around each object.
\end{itemize}

\begin{figure*}[t]
  \centering
  \includegraphics[width=\linewidth]{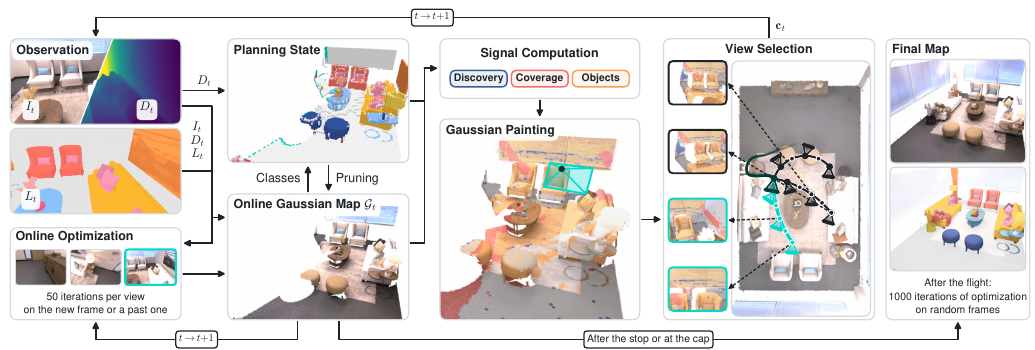}
  \caption{\textbf{Overview.} At each pose, the RGB image $I_t$, the depth $D_t$, and the classes $L_t$ update the online semantic 3DGS map $\cG_t$, and $D_t$ alone updates the planning state. The two are coupled. The voxels of the planning state inherit their classes from the Gaussians (Classes), and the Gaussians in observed free space are pruned (Pruning). The signals of the planning state are painted on the Gaussians and rendered from candidate poses to select the next pose. After the flight, a final refinement optimizes the map.}
  \label{fig:overview}
\end{figure*}

\section{Related Work}
\label{sec:related_work}

\paragraph{View evaluation in active mapping.}
Early approaches drive the sensor to the frontier between free and unknown space~\cite{yamauchi1997cira} or select views that optimize an information or uncertainty objective~\cite{placed2023tro}. Learning-based methods predict the coverage gain of a view from an occupancy volume or a coverage map~\cite{guedon2022neurips, guedon2023cvpr, li2025iclr}, or the localization accuracy of each direction~\cite{giammarino2024eccv}. Others pair a Gaussian map with a voxel map or a graph~\cite{jin2025ral, li2025ral}. \rthree{}~\cite{jin2026eccv} scores views without a radiance field, on the renderability of a voxel map: the directions, appearance, and resolution of the past observations of every voxel. We render similar statistics on the reconstructed Gaussians and restrict closer views to the objects. Methods on radiance fields and 3DGS compute the gain on the reconstruction itself, as the information or uncertainty of a view~\cite{feng2024cvpr, jiang2024eccv, xie2025rss, xue2026cvpr} or, in ActiveGAMER~\cite{chen2025cvpr}, as the pixels a view adds to the silhouette of the map. MAGICIAN~\cite{li2026cvpr} estimates the coverage gain under occlusions with one rendering pass, but its Gaussians are imagined from a predicted occupancy field rather than reconstructed by the camera. Yet all these criteria are defined on the whole scene. In contrast, we render the reconstructed Gaussians, painted with object-aware values. Unlike MAGICIAN and \rthree{}, our map carries semantics, which the planner uses to track the object classes, to keep the value of their surfaces until each class is complete, and to end the flight.

\paragraph{Semantic and object-aware active mapping.}
Object-aware scanning predates learned maps. Liu \etal~\cite{liu2018tog} alternate between selecting an object and scanning it, and Zheng \etal~\cite{zheng2019cgf} select views that improve both the geometry and the segmentation of a voxel map. More recent works reduce the uncertainty of a metric-semantic map~\cite{liu2023icra, zhang2024iros}, sample views on uncertain object instances~\cite{zeng2025ral}, or steer exploration with multimodal language models~\cite{jiang2025iccv, xu2026cvpr}. Closest to ours, ActiveSGM~\cite{chen2025neurips} builds a semantic 3DGS map on SplaTAM~\cite{keetha2024cvpr}, with class scores from a fine-tuned \mbox{OneFormer}~\cite{jain2023cvpr}, and adds the entropy of the rendered labels to the silhouette criterion of ActiveGAMER. Concurrent works extend it to open-vocabulary labels~\cite{chen2026arxiv, shkokov2026aist}. In these planners, however, the labels are only one more uncertainty to reduce. They do not measure how well each object is observed, and evaluate only on the whole scene.

\paragraph{Target-conditioned view selection.}
Another line of work focuses the reconstruction on given targets. STAIR~\cite{jin2024iros} plans views for a target class, OUGS~\cite{li2026cgf} and Jeong \etal~\cite{jeong2026icra} weight the uncertainty or the information gain of 3DGS on a target object, and VISTA~\cite{nagami2026ral} explores toward regions that match an open-vocabulary query. These methods assume a target known in advance, an object, a class, or a query, and often choose among a fixed set of views around a small scene. In contrast, we reconstruct the objects the camera discovers while exploring an unknown scene.

\paragraph{Semantic Gaussian maps.}
Semantic simultaneous localization and mapping (SLAM) systems on 3DGS~\cite{kerbl2023tog, keetha2024cvpr} attach to each Gaussian a semantic color~\cite{li2024eccv}, a feature~\cite{zhu2025iros}, or a hierarchy of classes~\cite{li2025icra}, and other methods distill 2D foundation features~\cite{zhou2024cvpr, qin2024cvpr}, also online~\cite{katragadda2025iccv}, or learn identities from 2D masks~\cite{ye2024eccv}. These maps are built along a given trajectory, often offline, and do not guide a planner.

\paragraph{Evaluation.}
Active mapping methods report completion and accuracy against the ground-truth mesh~\cite{feng2024cvpr, chen2025cvpr}, and ActiveSGM~\cite{chen2025neurips} adds novel-view synthesis and the semantic metrics of SGS-SLAM~\cite{li2024eccv}. Target-conditioned methods measure image quality only inside the mask of their target~\cite{li2026cgf}. To the best of our knowledge, no active mapping protocol evaluates each object on dedicated views.

\section{Method}
\label{sec:method}

Our core idea is to plan on the online semantic 3DGS map itself. The map tells the planner which objects exist, and we score each candidate view by rendering the map, with every Gaussian painted with what the view would still add to its surface (\cref{fig:overview}). The map (\cref{sec:online_semantic_gaussian_map}) and a planning state that records how each surface has been observed (\cref{sec:planning_state}) give each surface a value (\cref{sec:signals}), and the planner renders these values to select the next pose (\cref{sec:view_selection}).

\subsection{Problem Definition}
\label{sec:problem_definition}

Our goal is to reconstruct in detail the objects of an unknown indoor scene, while preserving the quality of the whole map. A free-flying RGB-D camera with known poses explores the scene. At step $t$, the camera at pose $\bc_t$, defined by a position, a yaw, and a pitch, observes an RGB image $I_t$ and a depth image $D_t$. A 2D segmenter assigns to each pixel $x$ a class $L_t(x)$ with a confidence $\kappa_t(x)$. Given the observations at the poses $\cC_t = \{\bc_1, \dots, \bc_t\}$, the camera selects its next pose $\bc_{t+1}$ among those reachable with one action. The camera can step along one of the three axes, turn left or right, or tilt up or down within a bound. Steps are allowed only through observed free space, with a clearance \mbox{$\rho \geq 0.3$\,m}, the distance from the camera to the nearest observed surface. The flight lasts at most $T$ views, and a stopping rule can end it earlier (\cref{sec:signals}). The output is a 3DGS map $\cG$ with a class distribution per Gaussian.

\subsection{Online Semantic Gaussian Map}
\label{sec:online_semantic_gaussian_map}

3DGS~\cite{kerbl2023tog} represents a scene with 3D Gaussians. To render the RGB value and the depth of a pixel $x$, 3DGS composites the Gaussians $i$ along its ray, front to back, with the weights $\omega_i(x) = \alpha_i(x) \prod_{j<i} (1 - \alpha_j(x))$, where $\alpha_i(x)$ is the opacity of $i$ at $x$. Our map $\cG = \{(\bmu_i, \bq_i, \bs_i, \alpha_i, \bff_i, \bl_i, \be_i)\}$ holds anisotropic Gaussians with a mean $\bmu_i$, a rotation $\bq_i$, a per-axis scale $\bs_i$, an opacity $\alpha_i$, a view-independent RGB value $\bff_i$, and up to $K$ candidate classes $\bl_i$ with their evidence $\be_i$.

\paragraph{Gaussian seeding.}
Before mapping a new frame at step $t$, we render the map from its pose $\bc_t$. We seed new Gaussians at the pixels $x$ that the map does not explain yet, where the rendered opacity $\hat\alpha(x)$ is below 0.5, as in SplaTAM~\cite{keetha2024cvpr}, or where the rendered depth $\hat D(x)$ differs from the measured depth $D(x)$ by more than a threshold \mbox{$\tau(x) = \beta D(x)$}. To seed small objects, we reduce $\tau(x)$ to $\beta$ times the 3D extent of the region of the predicted class that contains $x$, but not below a floor $\epsilon$. At depth discontinuities, where the rendered depth mixes two surfaces, we do not reduce the threshold. On a regular grid of these pixels, we place isotropic Gaussians at the back-projection of $x$, with the RGB value and the class of $x$, and as wide as the pixel spacing at that depth.

\begin{figure}[t]
  \centering
  \includegraphics[width=\linewidth]{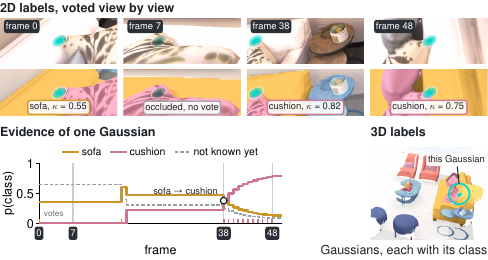}
  \caption{\textbf{Semantic lifting} of one Gaussian. Top: each frame that sees it votes for the class of its pixel. Bottom: the probabilities of \cref{eq:label_probability}, where later frames correct a wrong initial label.}
  \label{fig:semantic_lifting}
\end{figure}

\paragraph{Labels as evidence.}
To label the Gaussians, we accumulate the confidences of the segmenter as the evidence $e_{ik}$ of each candidate class $l_{ik}$ (\cref{fig:semantic_lifting}). ActiveSGM~\cite{chen2025neurips} instead optimizes its class probabilities with a loss on the rendered labels. Online, however, each frame takes part in only a few iterations, so a Gaussian seen in few frames would receive few updates of its label. By accumulating evidence, we count every observation of a Gaussian as soon as it arrives. The probability of a candidate is
\begin{equation}
  p_i(k) = \frac{e_{ik}}{e_0 + \sum_{j=1}^{K} e_{ij}},
  \label{eq:label_probability}
\end{equation}
where $e_0$ is a fixed evidence for a class that is not known yet, so that a Gaussian seen in few frames stays uncertain. The label of the Gaussian is its candidate with the largest evidence. We seed each Gaussian with the class of its pixel as its only candidate, and with the confidence of that pixel as its evidence. In every later frame, we project its mean into the image. The Gaussian is visible if the measured depth at that pixel {$x$} agrees with the depth of its mean. If it is visible and {$x$} is not on a depth discontinuity, we add the confidence {$\kappa_t(x)$} to the evidence of the class {$L_t(x)$}. A new class replaces the candidate with the smallest evidence when {$\kappa_t(x)$} exceeds it. Later frames thus outvote a wrong label from one frame. Unlike training-free methods~\cite{marrie2025iccv, shen2024eccv}, which lift labels after reconstruction, we lift them online, so that the planner can track the object classes.

\deferfloats

\paragraph{Optimization.}
To fit the Gaussians to the RGB-D frames, we minimize the loss of SplaTAM~\cite{keetha2024cvpr}, which adds a depth term to the color loss of 3DGS~\cite{kerbl2023tog}:
\begin{equation}
  \resizebox{0.9\linewidth}{!}{$\cL = \lambda\bigl[(1-\eta)\,\cL_1(\hat I, I) + \eta\,\bigl(1-\mathrm{SSIM}(\hat I, I)\bigr)\bigr] + \cL_1^{\cV}(\hat D, D),$}
\end{equation}
where $\hat I$ and $\hat D$ are the RGB and depth images rendered from the pose of a frame, $\cV$ is the set of pixels with a valid depth, and $\lambda$ and $\eta$ are hyperparameters that control the influence of the color terms and of SSIM. After each new frame, we run a fixed number of iterations of Adam~\cite{kingma2015iclr}. To avoid forgetting the regions out of view, we train each iteration on the newest frame with a fixed probability, and otherwise on a random past frame. We split, clone, and prune the Gaussians as in 3DGS. We do not reset their opacities, however, since objects observed in few frames do not recover from the reset. We clamp the opacities at \mbox{$\alpha_{\max} < 1$}, since a Gaussian whose opacity reaches one receives no gradient and can no longer be pruned (supplementary material). After the flight, we refine the map.

\subsection{Planning State}
\label{sec:planning_state}

To value a view, the planner needs to know which space is free or unknown, and from which distances and directions the camera has observed each surface. Since the Gaussians represent only the observed surfaces, and not how they were observed, we keep this information in a voxel map, the planning state, updated from the depth images alone.

With a voxel size $\delta$, we mark every voxel as free, occupied, or unknown by casting the rays of each depth image. The \emph{frontier voxels} are the occupied voxels next to unknown voxels that touch reachable free space. At these voxels, an observed surface may extend into unobserved space.

For each occupied voxel \mbox{$u$}, we store the smallest depth \mbox{$z_u$} at which the camera has observed it, and the set \mbox{$\cD_u$} of directions it has been observed from. We discretize the directions into \mbox{$N$} cells of equal area on a Fibonacci sphere~\cite{gonzalez2010mg}. Since the camera cannot observe a voxel next to a wall from behind, we also compute the \emph{feasible} directions \mbox{$\cA_u$} of each occupied voxel \mbox{$u$}. These are the directions from which \mbox{$u$} is visible without obstruction, plus those already in \mbox{$\cD_u$}.

To give each Gaussian the values of a voxel (\cref{sec:signals}), and each voxel a label, we assign each Gaussian to the voxel that contains its mean or, if that voxel is not occupied, to the nearest occupied voxel among the 26 that share a face, an edge, or a corner with it. We denote by $\cG_u$ the set of Gaussians assigned to voxel $u$. A Gaussian in free space with no occupied neighbor voxel is a floater, and we prune it. The label of a voxel is the class with the largest probability mass among its Gaussians,
\begin{equation}
  \resizebox{0.9\linewidth}{!}{$l_u = \argmax_l \sum_{i \in \cG_u} \alpha_i \min\Bigl(1, \frac{\delta}{\max(\bs_i)}\Bigr) \sum_{k:\, l_{ik} = l} p_i(k),$}
  \label{eq:voxel_label}
\end{equation}
where $l$ runs over the classes of the segmenter. With these weights, we favor opaque Gaussians, which dominate the renders, and small ones, which lie within their voxel.

\deferfloats
\begin{figure}[t]
  \centering
  \includegraphics[width=\linewidth]{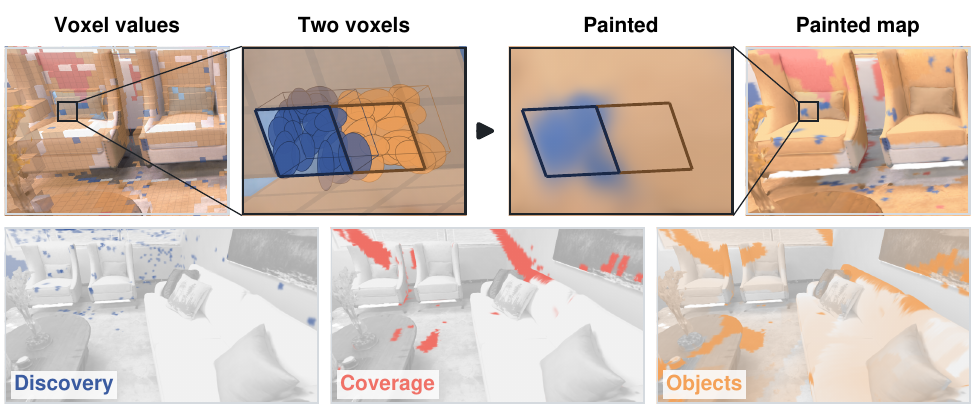}
  \caption{\textbf{Gaussian painting} for a candidate pose. Top, from left: the voxels colored by their strongest signal, two voxels and their Gaussians, the Gaussians painted with the values of their voxel, and the painted map. Bottom: the render of each signal.}
\label{fig:gaussian_painting}
\end{figure}

\newcommand{\floatsViewSelection}{%
\begin{table*}[t]
  \centering
  \caption{\textbf{Effect of the view selection}: the trajectory of each method with our map (\mbox{$^\dagger$}), read at our stop from the same start, or at its last pose if it ends earlier. Mean and standard deviation over three starts. Best: \mbox{\fstswatch}, \mbox{\sndswatch}.}
  \label{tab:effect_of_the_view_selection}
  \small
  \setlength{\tabcolsep}{5.5pt}
  \resizebox{\linewidth}{!}{%
  \begin{tabular}{clccccccccc!{\hspace{4pt}}cccc!{\hspace{4pt}}cc}
  \toprule
  & & & & & \multicolumn{6}{c}{Scene} & \multicolumn{4}{c}{Objects} & \multicolumn{2}{c}{Circle} \\
  \cmidrule(lr){6-11} \cmidrule(lr){12-15} \cmidrule(lr){16-17}
  & Method & Views & Path & $\rho<0.3$\,m & PSNR\up & LPIPS\down & D-L1\down & Acc.\down & Comp.\up & mIoU\up & Mapped\up & PSNR\up & D-L1\down & Top-1\up & PSNR\up & mIoU\up \\
  & & & [m] & [\%] & [dB] & [$\times$100] & [cm] & [cm] & [\%] & [\%] & [\%] & [dB] & [cm] & [\%] & [dB] & [\%] \\
  \midrule
  \multirow{7}{*}{\rotatebox[origin=c]{90}{\scriptsize \makecell{\textbf{Replica}\\\cite{straub2019arxiv}}}} & Random$^\dagger$ & 248 & 59.3 & 0.7 & 27.22{\scriptsize$\pm$2.00} & 15.14{\scriptsize$\pm$3.38} & 11.03{\scriptsize$\pm$5.11} & \nd{0.95{\scriptsize$\pm$0.03}} & 89.86{\scriptsize$\pm$2.26} & 83.97{\scriptsize$\pm$3.20} & 67.44{\scriptsize$\pm$5.23} & 26.28{\scriptsize$\pm$1.49} & 21.52{\scriptsize$\pm$8.07} & 83.40{\scriptsize$\pm$3.26} & 27.65{\scriptsize$\pm$2.75} & 85.68{\scriptsize$\pm$3.59} \\
   & ReplicaSLAM$^\dagger$~\cite{sucar2021iccv} & 257 & 21.4 & 0.8 & 25.93 & 13.79 & 10.61 & 1.03 & 85.80 & 84.10 & 60.95 & 26.03 & 20.55 & 83.59 & 29.97 & 88.95 \\
   & ActiveSGM$^\dagger$~\cite{chen2025neurips} & 248 & 20.5 & 3.0 & 30.27{\scriptsize$\pm$0.42} & 10.12{\scriptsize$\pm$0.37} & 3.40{\scriptsize$\pm$0.31} & 0.96{\scriptsize$\pm$0.02} & 92.78{\scriptsize$\pm$0.25} & 89.51{\scriptsize$\pm$0.27} & 71.83{\scriptsize$\pm$1.42} & 27.92{\scriptsize$\pm$0.13} & 9.96{\scriptsize$\pm$0.54} & 88.45{\scriptsize$\pm$0.17} & 31.77{\scriptsize$\pm$0.12} & 90.64{\scriptsize$\pm$0.36} \\
   & ActiveGAMER$^\dagger$~\cite{chen2025cvpr} & 248 & 20.6 & 2.9 & 30.40{\scriptsize$\pm$0.33} & 10.21{\scriptsize$\pm$0.40} & 3.36{\scriptsize$\pm$0.23} & 0.96{\scriptsize$\pm$0.01} & 93.06{\scriptsize$\pm$0.16} & 89.57{\scriptsize$\pm$0.32} & 72.41{\scriptsize$\pm$2.05} & 28.11{\scriptsize$\pm$0.17} & 9.50{\scriptsize$\pm$0.81} & 88.72{\scriptsize$\pm$0.32} & 32.12{\scriptsize$\pm$0.06} & 90.84{\scriptsize$\pm$0.32} \\
   & MAGICIAN$^\dagger$~\cite{li2026cvpr} & 248 & 104.3 & 16.6 & 34.33{\scriptsize$\pm$0.36} & \fs{6.90{\scriptsize$\pm$0.18}} & 1.48{\scriptsize$\pm$0.17} & \fs{0.89{\scriptsize$\pm$0.01}} & 96.22{\scriptsize$\pm$0.30} & \nd{91.35{\scriptsize$\pm$0.30}} & 85.34{\scriptsize$\pm$2.24} & 30.96{\scriptsize$\pm$0.25} & 4.26{\scriptsize$\pm$0.38} & 91.54{\scriptsize$\pm$0.22} & \fs{34.86{\scriptsize$\pm$0.48}} & \fs{92.12{\scriptsize$\pm$0.25}} \\
   & \rthree{}$^\dagger$~\cite{jin2026eccv} & 248 & 115.8 & 35.1 & \fs{34.73{\scriptsize$\pm$0.35}} & 7.07{\scriptsize$\pm$0.62} & \nd{0.70{\scriptsize$\pm$0.15}} & \fs{0.89{\scriptsize$\pm$0.01}} & \fs{98.83{\scriptsize$\pm$0.25}} & 90.70{\scriptsize$\pm$0.33} & \fs{96.07{\scriptsize$\pm$0.95}} & \fs{31.54{\scriptsize$\pm$0.19}} & \fs{1.83{\scriptsize$\pm$0.21}} & \nd{91.62{\scriptsize$\pm$0.41}} & \nd{34.36{\scriptsize$\pm$0.29}} & 90.85{\scriptsize$\pm$0.33} \\
   & \ours & 248 & 69.3 & 0.8 & \nd{34.51{\scriptsize$\pm$0.26}} & \nd{7.05{\scriptsize$\pm$0.26}} & \fs{0.67{\scriptsize$\pm$0.06}} & \fs{0.89{\scriptsize$\pm$0.01}} & \nd{98.21{\scriptsize$\pm$0.22}} & \fs{91.68{\scriptsize$\pm$0.07}} & \nd{93.42{\scriptsize$\pm$0.94}} & \nd{31.09{\scriptsize$\pm$0.26}} & \nd{2.49{\scriptsize$\pm$0.39}} & \fs{92.96{\scriptsize$\pm$0.08}} & 33.93{\scriptsize$\pm$0.42} & \nd{91.20{\scriptsize$\pm$0.27}} \\
  \midrule
  \multirow{6}{*}{\rotatebox[origin=c]{90}{\scriptsize \makecell{\textbf{MP3D}\\\cite{chang20173dv}}}} & Random$^\dagger$ & 1362 & 354.7 & 1.4 & 26.26{\scriptsize$\pm$0.98} & 21.14{\scriptsize$\pm$1.98} & 7.32{\scriptsize$\pm$2.64} & 1.64{\scriptsize$\pm$0.05} & 91.96{\scriptsize$\pm$1.58} & 70.72{\scriptsize$\pm$0.88} & 75.92{\scriptsize$\pm$5.80} & 25.13{\scriptsize$\pm$0.72} & 14.09{\scriptsize$\pm$2.71} & 78.14{\scriptsize$\pm$0.76} & 26.85{\scriptsize$\pm$2.09} & 75.30{\scriptsize$\pm$2.03} \\
   & ActiveSGM$^\dagger$~\cite{chen2025neurips} & 1340 & 125.4 & 27.0 & 26.69{\scriptsize$\pm$0.76} & \nd{19.30{\scriptsize$\pm$1.41}} & 4.64{\scriptsize$\pm$1.24} & 1.53{\scriptsize$\pm$0.07} & 95.58{\scriptsize$\pm$1.60} & \fs{72.10{\scriptsize$\pm$0.23}} & 88.15{\scriptsize$\pm$4.54} & 26.21{\scriptsize$\pm$0.60} & 9.88{\scriptsize$\pm$2.99} & \fs{81.33{\scriptsize$\pm$0.21}} & \nd{28.03{\scriptsize$\pm$0.52}} & \fs{77.24{\scriptsize$\pm$0.05}} \\
   & ActiveGAMER$^\dagger$~\cite{chen2025cvpr} & 1347 & 122.5 & 28.1 & 26.37{\scriptsize$\pm$0.59} & 19.75{\scriptsize$\pm$1.12} & 5.15{\scriptsize$\pm$1.11} & 1.54{\scriptsize$\pm$0.06} & 95.14{\scriptsize$\pm$1.09} & \nd{71.91{\scriptsize$\pm$0.38}} & 85.62{\scriptsize$\pm$4.50} & 25.75{\scriptsize$\pm$0.40} & 10.84{\scriptsize$\pm$0.99} & \nd{81.14{\scriptsize$\pm$0.33}} & 27.76{\scriptsize$\pm$0.72} & \nd{76.74{\scriptsize$\pm$0.43}} \\
   & MAGICIAN$^\dagger$~\cite{li2026cvpr} & 1223 & 471.4 & 14.1 & 23.55{\scriptsize$\pm$1.36} & 28.99{\scriptsize$\pm$3.65} & 15.02{\scriptsize$\pm$11.92} & 1.75{\scriptsize$\pm$0.07} & 88.64{\scriptsize$\pm$4.70} & 65.89{\scriptsize$\pm$3.64} & 71.11{\scriptsize$\pm$9.55} & 23.23{\scriptsize$\pm$1.24} & 29.29{\scriptsize$\pm$19.71} & 73.09{\scriptsize$\pm$4.34} & 24.97{\scriptsize$\pm$2.06} & 69.99{\scriptsize$\pm$5.85} \\
   & \rthree{}$^\dagger$~\cite{jin2026eccv} & 1362 & 618.7 & 31.8 & \fs{28.04{\scriptsize$\pm$0.19}} & 19.42{\scriptsize$\pm$0.51} & \fs{2.12{\scriptsize$\pm$0.07}} & \nd{1.52{\scriptsize$\pm$0.01}} & \fs{98.03{\scriptsize$\pm$0.03}} & 69.43{\scriptsize$\pm$0.57} & \fs{94.35{\scriptsize$\pm$0.27}} & \fs{27.18{\scriptsize$\pm$0.28}} & \fs{5.75{\scriptsize$\pm$0.19}} & 78.63{\scriptsize$\pm$0.78} & \fs{28.36{\scriptsize$\pm$0.19}} & 74.44{\scriptsize$\pm$0.98} \\
   & \ours & 1362 & 339.2 & 5.2 & \nd{27.62{\scriptsize$\pm$0.28}} & \fs{19.20{\scriptsize$\pm$0.62}} & \nd{2.23{\scriptsize$\pm$0.24}} & \fs{1.51{\scriptsize$\pm$0.03}} & \nd{96.80{\scriptsize$\pm$0.42}} & 70.53{\scriptsize$\pm$0.32} & \nd{91.50{\scriptsize$\pm$1.20}} & \nd{26.35{\scriptsize$\pm$0.24}} & \nd{7.46{\scriptsize$\pm$0.79}} & 78.86{\scriptsize$\pm$0.63} & 27.88{\scriptsize$\pm$0.58} & 75.80{\scriptsize$\pm$0.73} \\
  \bottomrule
\end{tabular}
}
  \vspace{-2mm} %
\end{table*}}

\newcommand{\floatsQualitative}{%
\begin{figure*}[t]
  \centering
  \ifdefined\gridpw\else\newlength{\gridpw}\newlength{\gridph}\fi
\begingroup\offinterlineskip\setlength{\fboxsep}{0pt}\setlength{\fboxrule}{0.3pt}%
\sffamily\fontsize{6}{7.2}\selectfont \color[HTML]{1E2328}%
\setlength{\gridpw}{\dimexpr(\textwidth-0.16in-0.15in)/6-0.6pt\relax}%
\noindent\hspace*{0.16in}\makebox[\dimexpr1\gridpw+0.6pt+0in\relax][c]{\rule[-0.35em]{0pt}{1.4em}\begin{tabular}[b]{@{}c@{}}\strut\\Ground truth\end{tabular}}\hspace*{0.03in}\makebox[\dimexpr1\gridpw+0.6pt+0in\relax][c]{\rule[-0.35em]{0pt}{1.4em}\begin{tabular}[b]{@{}c@{}}\cite{chen2025neurips}\\ActiveSGM\end{tabular}}\hspace*{0.03in}\makebox[\dimexpr1\gridpw+0.6pt+0in\relax][c]{\rule[-0.35em]{0pt}{1.4em}\begin{tabular}[b]{@{}c@{}}\cite{chen2025cvpr}\\ActiveGAMER\end{tabular}}\hspace*{0.03in}\makebox[\dimexpr1\gridpw+0.6pt+0in\relax][c]{\rule[-0.35em]{0pt}{1.4em}\begin{tabular}[b]{@{}c@{}}\cite{li2026cvpr}\\MAGICIAN\smash{$^\dagger$}\end{tabular}}\hspace*{0.03in}\makebox[\dimexpr1\gridpw+0.6pt+0in\relax][c]{\rule[-0.35em]{0pt}{1.4em}\begin{tabular}[b]{@{}c@{}}\cite{jin2026eccv}\\\rthree{}\smash{$^\dagger$}\end{tabular}}\hspace*{0.03in}\makebox[\dimexpr1\gridpw+0.6pt+0in\relax][c]{\rule[-0.35em]{0pt}{1.4em}\begin{tabular}[b]{@{}c@{}}\strut\\DUO\end{tabular}}\par
\vspace{0.03in}
\setlength{\gridph}{\dimexpr\gridpw*680/1200\relax}%
\noindent\makebox[0.16in][c]{\rotatebox{90}{\makebox[\gridph][c]{\fontsize{6}{7.2}\selectfont Normals}}}\hspace*{0in}\fcolorbox[HTML]{B0B5BA}{FFFFFF}{\includegraphics[width=\gridpw,height=\gridph]{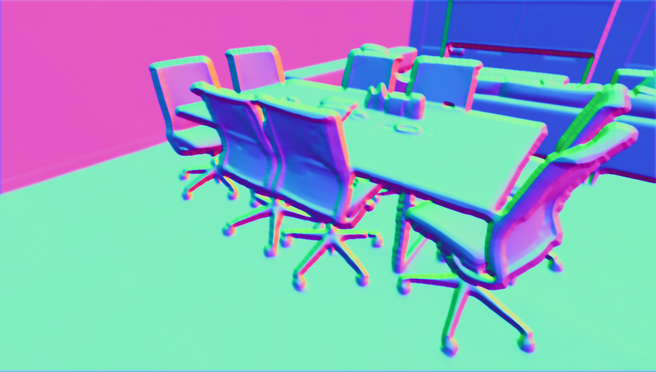}}\hspace*{0.03in}\fcolorbox[HTML]{B0B5BA}{FFFFFF}{\includegraphics[width=\gridpw,height=\gridph]{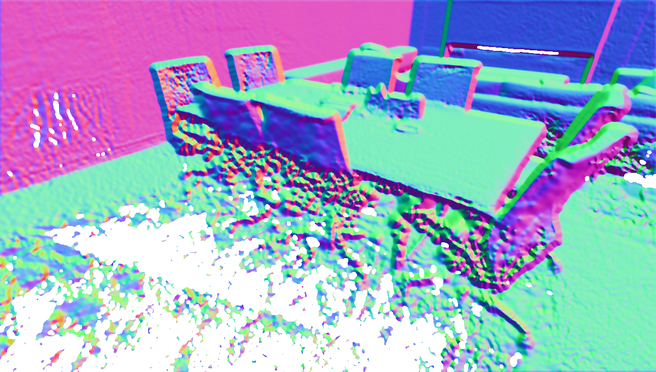}}\hspace*{0.03in}\fcolorbox[HTML]{B0B5BA}{FFFFFF}{\includegraphics[width=\gridpw,height=\gridph]{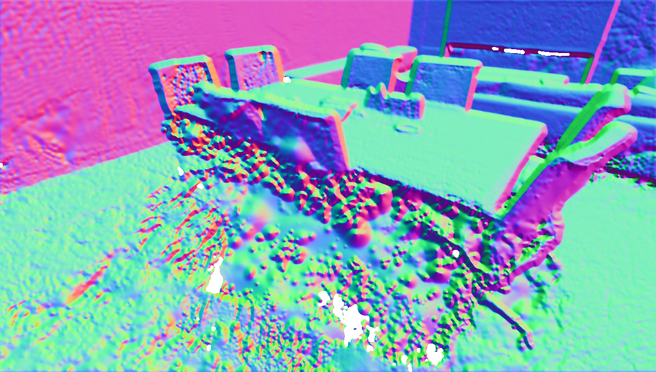}}\hspace*{0.03in}\fcolorbox[HTML]{B0B5BA}{FFFFFF}{\includegraphics[width=\gridpw,height=\gridph]{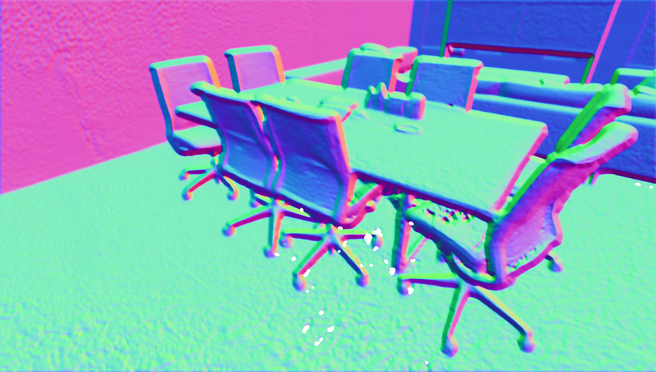}}\hspace*{0.03in}\fcolorbox[HTML]{B0B5BA}{FFFFFF}{\includegraphics[width=\gridpw,height=\gridph]{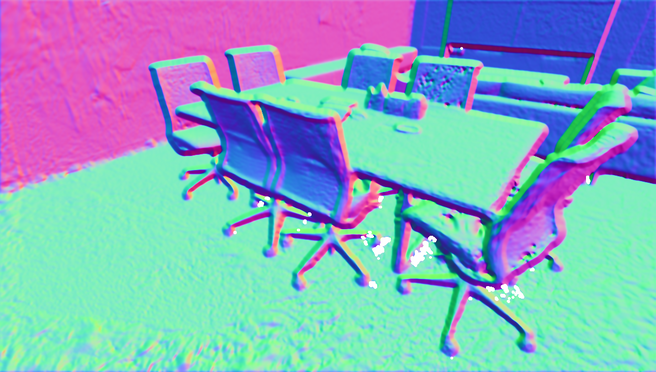}}\hspace*{0.03in}\fcolorbox[HTML]{B0B5BA}{FFFFFF}{\includegraphics[width=\gridpw,height=\gridph]{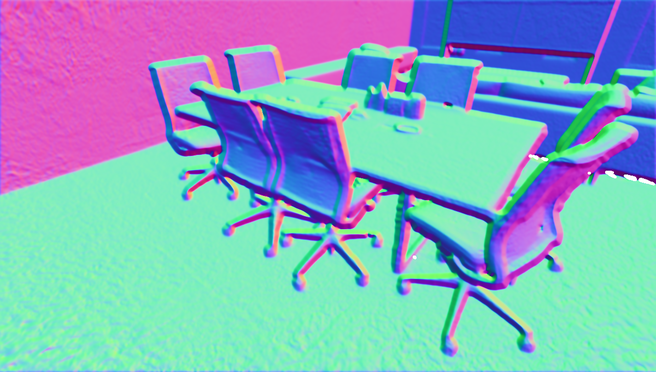}}\par
\vspace{0.03in}
\setlength{\gridph}{\dimexpr\gridpw*1431/2300\relax}%
\noindent\makebox[0.16in][c]{\rotatebox{90}{\makebox[\gridph][c]{\fontsize{6}{7.2}\selectfont RGB}}}\hspace*{0in}\includegraphics[width=\dimexpr\gridpw+0.6pt\relax]{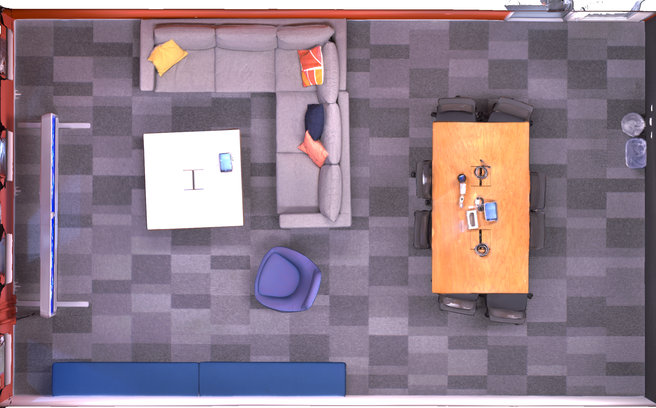}\hspace*{0.03in}\includegraphics[width=\dimexpr\gridpw+0.6pt\relax]{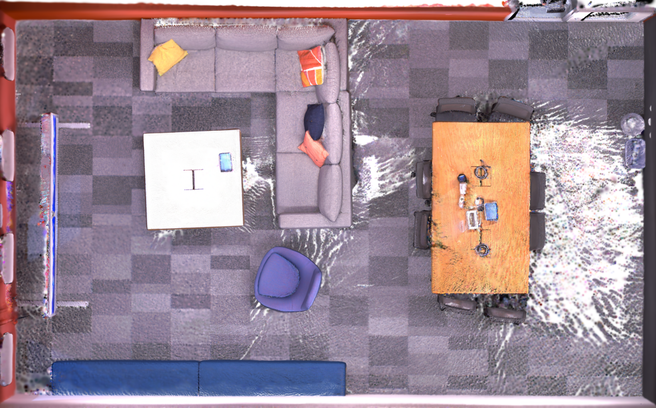}\hspace*{0.03in}\includegraphics[width=\dimexpr\gridpw+0.6pt\relax]{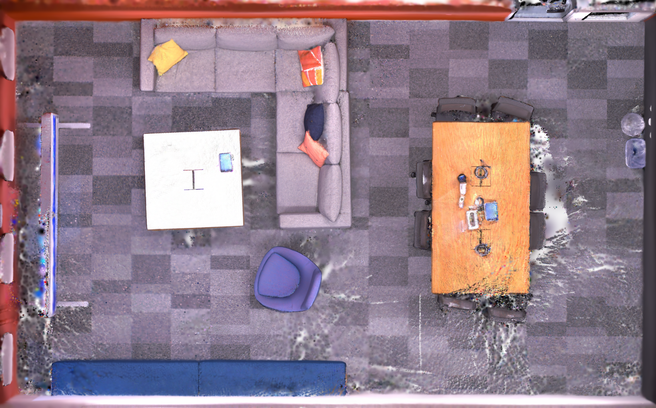}\hspace*{0.03in}\includegraphics[width=\dimexpr\gridpw+0.6pt\relax]{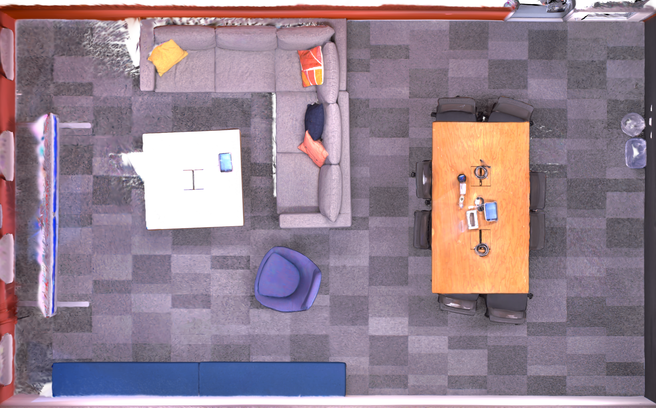}\hspace*{0.03in}\includegraphics[width=\dimexpr\gridpw+0.6pt\relax]{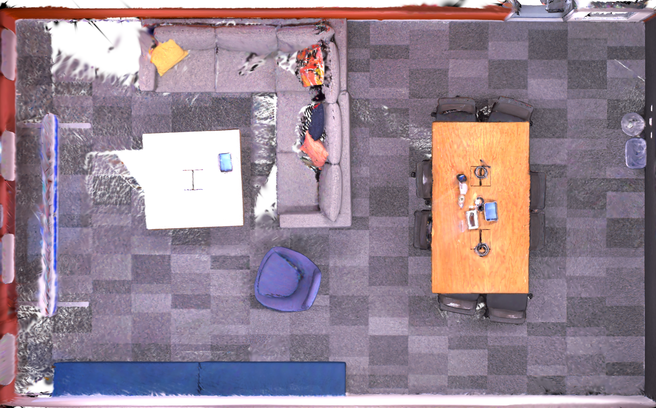}\hspace*{0.03in}\includegraphics[width=\dimexpr\gridpw+0.6pt\relax]{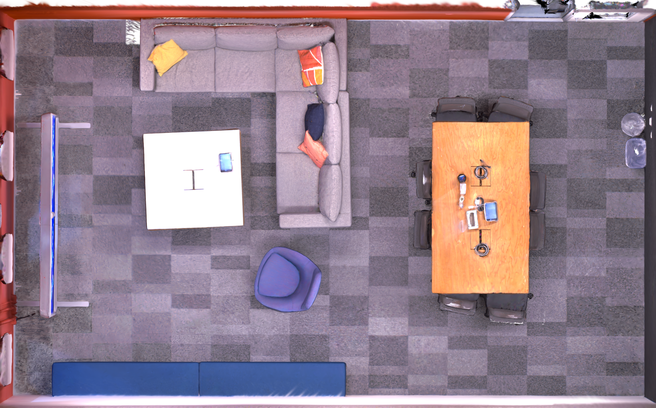}\par
\vspace{0.03in}
\setlength{\gridph}{\dimexpr\gridpw*1431/2300\relax}%
\noindent\makebox[0.16in][c]{\rotatebox{90}{\makebox[\gridph][c]{\fontsize{6}{7.2}\selectfont Semantics}}}\hspace*{0in}\includegraphics[width=\dimexpr\gridpw+0.6pt\relax]{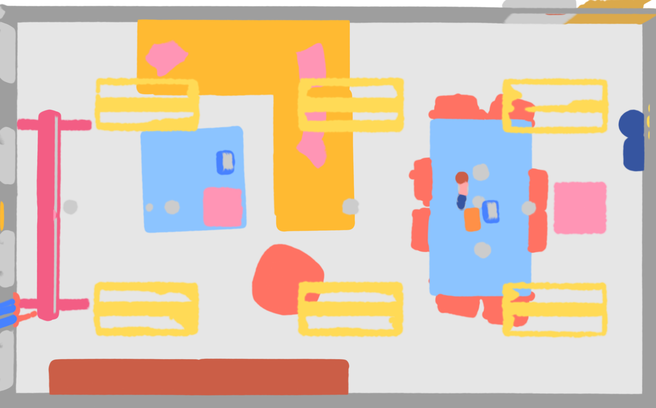}\hspace*{0.03in}\includegraphics[width=\dimexpr\gridpw+0.6pt\relax]{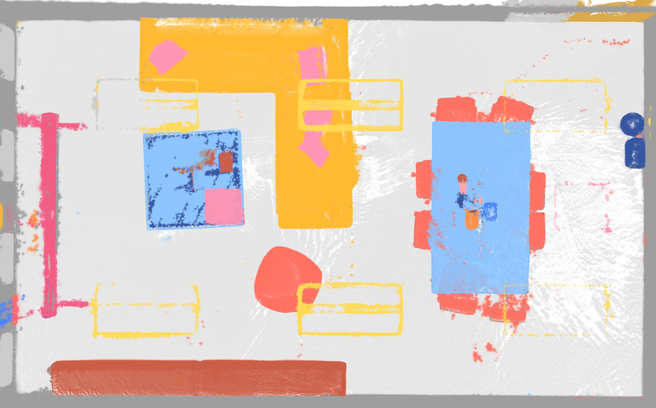}\hspace*{0.03in}\includegraphics[width=\dimexpr\gridpw+0.6pt\relax]{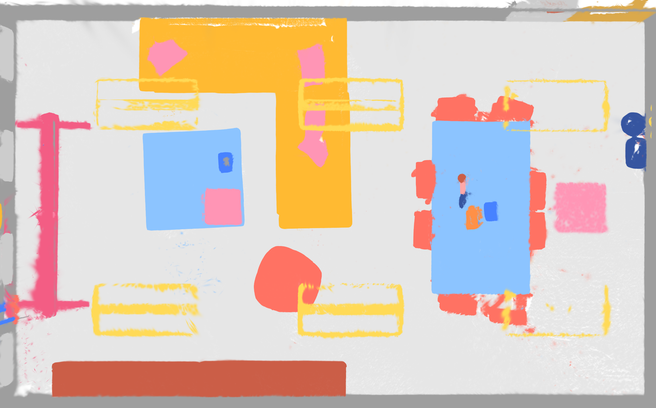}\llap{\raisebox{\dimexpr\gridph-\height\relax}{{\setlength{\fboxsep}{0.8pt}\colorbox{white}{$\dagger$}}}}\hspace*{0.03in}\includegraphics[width=\dimexpr\gridpw+0.6pt\relax]{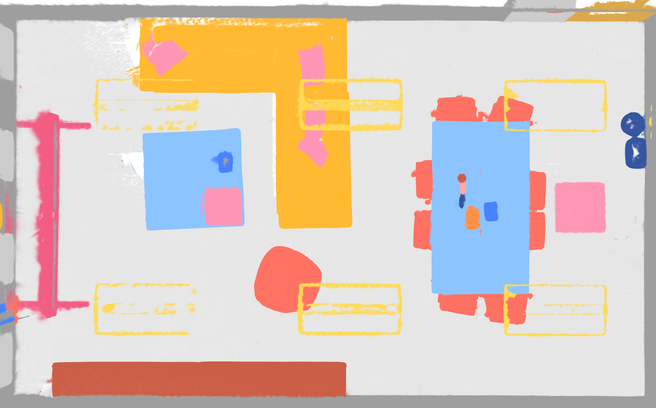}\hspace*{0.03in}\includegraphics[width=\dimexpr\gridpw+0.6pt\relax]{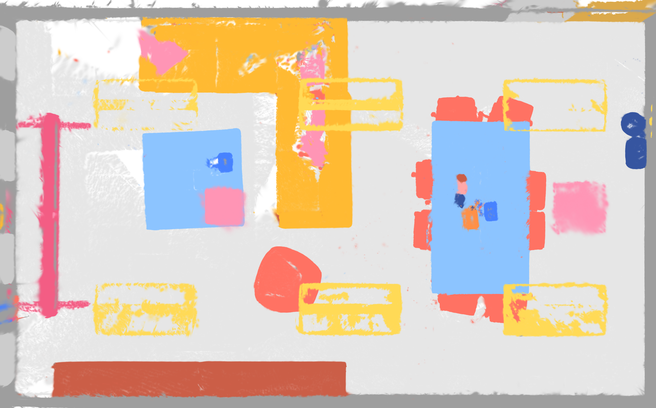}\hspace*{0.03in}\includegraphics[width=\dimexpr\gridpw+0.6pt\relax]{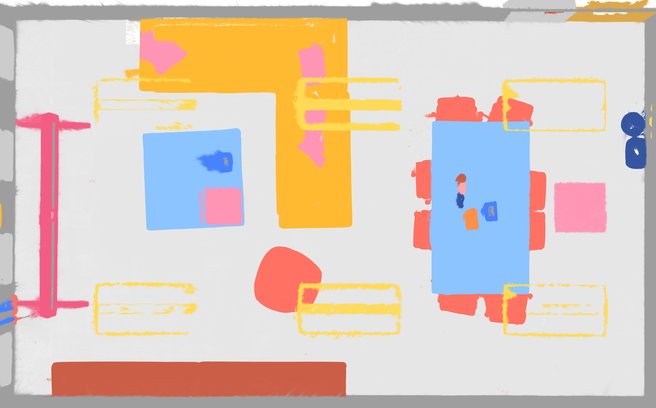}\par
\endgroup

  \caption{\textbf{Qualitative comparison} on Replica~\cite{straub2019arxiv} (\texttt{office\_3}), in the final maps: the normals in an object view of the chairs, and the RGB and the semantics of the whole room from above. ActiveSGM and ActiveGAMER: their own maps. $^\dagger$: our map along the trajectory of the method, also for the semantics of ActiveGAMER, which has none.}
  \label{fig:qualitative_comparison}
\end{figure*}}

\subsection{Signals}
\label{sec:signals}

A view is worth taking if it explores beyond the frontier voxels, observes surfaces from new directions, or the object classes closer and from new directions. We turn each need into a signal \mbox{$\sigma$}, which gives each occupied voxel \mbox{$u$} a value \mbox{$v_\sigma(u, \bc)$} for observing \mbox{$u$} from a candidate pose \mbox{$\bc$}.

\paragraph{Gain of a view.}
To compute the gain of a candidate pose \mbox{$\bc$}, we render a set of Gaussians whose channels encode the value of observing them~\cite{li2026cvpr}, and sum the rendered image over its pixels. We paint each Gaussian \mbox{$i$} with the value \mbox{$v_i(\bc) = v_\sigma(u_i, \bc)$} of its voxel \mbox{$u_i$} (\cref{fig:gaussian_painting}). We composite these values along the ray of each pixel $x$ with the weights $\omega_i(x)$ of \cref{sec:online_semantic_gaussian_map}, so occluded surfaces do not contribute to the gain:
\begin{equation}
  G(\bc) = \sum_{x} \sum_{i} \omega_i(x)\, v_i(\bc).
  \label{eq:gain_of_a_view}
\end{equation}
The gain $G_\sigma(\bc)$ of a signal is \cref{eq:gain_of_a_view} on its values. Visible voxels contribute in proportion to their area in the image. MAGICIAN~\cite{li2026cvpr} values a surface only until it is first observed. Instead, we value what a view would still add to each surface. These values depend on the resolution and the directions at which the surface has been observed, and on whether its object class is complete. The surfaces of an object class thus keep their value until the class is complete.

\paragraph{Discovery.}
Unseen surfaces are not in the map, so we place their value on the frontier voxels that border them. A frontier voxel {\mbox{$u$}} visible from the current pose is worth {\mbox{$v_{\mathrm{d}}(u, \bc) = 1 / (1 + d_u / 2)$}} to a candidate {\mbox{$\bc$}} on its open side, the half-space that faces its unknown neighbors, and 0 to the others, where {$d_u$} is its distance from the current pose in meters. A hidden frontier voxel adds {\mbox{$1 / (1 + g / 2)$}} to the surface visible from the current pose in the direction of the free path toward a pose that would see its open side, where {$g$} is the length of this path.

\paragraph{Coverage.}
Each occupied voxel should be observed from $M^\star_u = \min(M^\star, \abs{\cA_u})$ directions, where $M^\star$ is a hyperparameter. A view is worth $v_{\mathrm{c}}(u, \bc) = 1$ if it sees $u$ from a direction not in $\cD_u$ while $\abs{\cD_u} < M^\star_u$, and 0 otherwise. With coverage, we do not reward closer views, since the objects signal reserves them for the open object classes.

\paragraph{Objects.}
The planner tracks the object classes stored in the online Gaussian map. With OneFormer~\cite{jain2023cvpr}, a class groups all its instances.
A single signal, on the voxels of the \emph{open} object classes, those not yet complete, rewards closer views and new directions. Each halving of the distance doubles the linear resolution of a voxel in the image, so we measure the resolution deficit in halvings. The deficit of a voxel whose closest view is at depth $z$ is the fraction of halvings missing to a target distance $d^\star$, with $d_{\max}$ the depth range:
\begin{equation}
  r(z) = \mathrm{clip}\Bigl(\frac{\log_2(z / d^\star)}{\log_2(d_{\max} / d^\star)},\ 0,\ 1\Bigr).
\end{equation}
The value of a view is the part of the deficit that it removes, plus a coverage term:
\begin{equation}
  v_{\mathrm{o}}(u, \bc) = \gamma \bigl[r(z_u) - r(z'_u)\bigr] + (1-\gamma)\, n_u(\bc),
\end{equation}
where $z'_u$ is the smaller of $z_u$ and the depth of $u$ from the candidate, $n_u(\bc)$ is the coverage value {$v_{\mathrm{c}}$} with \mbox{$M^\star_{\mathrm{o}} > M^\star$} directions, and $\gamma$ is a hyperparameter that controls the influence of the two terms. Approaching from 4 to 2\,m is thus rewarded as much as from 2 to 1\,m. A view farther than $z_u$ adds no resolution, and a closer view adds none beyond {$d^\star$}. The coverage term spreads close views over several sides.
We open an object class when it covers enough voxels and is neither undefined nor part of the room structure (wall, floor, and ceiling). We close it when its residual, the mean over its voxels of \mbox{$\gamma\, r(z_u)$} plus \mbox{$(1-\gamma)$} times the fraction of their directions still missing, falls below a threshold, and reopen it above a higher one. The flight ends after \mbox{$N_s$} consecutive views without an open object class, or after \mbox{$T$} views.

\begin{table*}[t]
  \centering
  \caption{\textbf{Comparison with state-of-the-art methods} on Replica~\cite{straub2019arxiv} and Matterport3D~\cite{chang20173dv} (MP3D), each method with its own map and views. \mbox{$\rho<0.3$\,m}: the share of the views whose clearance \mbox{$\rho$} (\mbox{\cref{sec:problem_definition}}), measured on the ground-truth mesh, is below 0.3\,m. Circle: scene PSNR and mIoU on the test views of ActiveSGM. Mean and standard deviation over three starts. Best: \mbox{\fstswatch}, \mbox{\sndswatch}.}
  \label{tab:comparison_with_state_of_the_art_methods}
  \small
  \setlength{\tabcolsep}{5.5pt}
  \resizebox{\linewidth}{!}{%
  \begin{tabular}{clccccccccc!{\hspace{4pt}}cccc!{\hspace{4pt}}cc}
  \toprule
  & & & & & \multicolumn{6}{c}{Scene} & \multicolumn{4}{c}{Objects} & \multicolumn{2}{c}{Circle} \\
  \cmidrule(lr){6-11} \cmidrule(lr){12-15} \cmidrule(lr){16-17}
  & Method & Views & Path & $\rho<0.3$\,m & PSNR\up & LPIPS\down & D-L1\down & Acc.\down & Comp.\up & mIoU\up & Mapped\up & PSNR\up & D-L1\down & Top-1\up & PSNR\up & mIoU\up \\
  & & & [m] & [\%] & [dB] & [$\times$100] & [cm] & [cm] & [\%] & [\%] & [\%] & [dB] & [cm] & [\%] & [dB] & [\%] \\
  \midrule
  \multirow{4}{*}{\rotatebox[origin=c]{90}{\scriptsize \makecell{\textbf{Replica}\\\cite{straub2019arxiv}}}} & SGS-SLAM~\cite{li2024eccv} & 2000 & 21.4 & 0.8 & 22.39 & 25.88 & 11.10 & 1.38 & 86.39 & 74.65 & 69.15 & 21.95 & 19.83 & 71.07 & 27.00 & 79.63 \\
   & ActiveSGM~\cite{chen2025neurips} & 785 & 67.9 & 10.8 & \nd{30.65{\scriptsize$\pm$0.19}} & \nd{16.27{\scriptsize$\pm$0.46}} & \nd{1.69{\scriptsize$\pm$0.10}} & \nd{1.23{\scriptsize$\pm$0.01}} & \nd{97.17{\scriptsize$\pm$0.12}} & \nd{84.96{\scriptsize$\pm$0.21}} & \nd{87.46{\scriptsize$\pm$0.45}} & \nd{27.05{\scriptsize$\pm$0.17}} & 5.24{\scriptsize$\pm$0.05} & \nd{83.86{\scriptsize$\pm$0.58}} & \nd{32.16{\scriptsize$\pm$0.32}} & \nd{85.21{\scriptsize$\pm$0.43}} \\
   & ActiveGAMER~\cite{chen2025cvpr} & 749 & 64.7 & 10.3 & 28.50{\scriptsize$\pm$0.30} & 18.19{\scriptsize$\pm$0.52} & 1.97{\scriptsize$\pm$0.11} & 1.32{\scriptsize$\pm$0.01} & 96.03{\scriptsize$\pm$0.06} & -- & 86.77{\scriptsize$\pm$1.38} & 25.80{\scriptsize$\pm$0.08} & \nd{5.21{\scriptsize$\pm$0.70}} & -- & 30.44{\scriptsize$\pm$0.38} & -- \\
   & \ours & 248 & 69.3 & 0.8 & \fs{34.51{\scriptsize$\pm$0.26}} & \fs{7.05{\scriptsize$\pm$0.26}} & \fs{0.67{\scriptsize$\pm$0.06}} & \fs{0.89{\scriptsize$\pm$0.01}} & \fs{98.21{\scriptsize$\pm$0.22}} & \fs{91.68{\scriptsize$\pm$0.07}} & \fs{93.42{\scriptsize$\pm$0.94}} & \fs{31.09{\scriptsize$\pm$0.26}} & \fs{2.49{\scriptsize$\pm$0.39}} & \fs{92.96{\scriptsize$\pm$0.08}} & \fs{33.93{\scriptsize$\pm$0.42}} & \fs{91.20{\scriptsize$\pm$0.27}} \\
  \midrule
  \multirow{3}{*}{\rotatebox[origin=c]{90}{\scriptsize \makecell{\textbf{MP3D}\\\cite{chang20173dv}}}} & ActiveSGM~\cite{chen2025neurips} & 2189 & 205.8 & 30.3 & \nd{23.44{\scriptsize$\pm$0.25}} & 41.75{\scriptsize$\pm$0.63} & 7.62{\scriptsize$\pm$0.53} & \nd{1.96{\scriptsize$\pm$0.05}} & \nd{93.73{\scriptsize$\pm$1.04}} & \nd{65.96{\scriptsize$\pm$0.65}} & 79.99{\scriptsize$\pm$4.76} & \nd{23.16{\scriptsize$\pm$0.11}} & 15.25{\scriptsize$\pm$0.36} & \nd{74.85{\scriptsize$\pm$0.80}} & \nd{25.23{\scriptsize$\pm$0.46}} & \nd{70.79{\scriptsize$\pm$1.48}} \\
   & ActiveGAMER~\cite{chen2025cvpr} & 2278 & 213.9 & 32.2 & 23.01{\scriptsize$\pm$0.37} & \nd{37.70{\scriptsize$\pm$1.48}} & \nd{6.78{\scriptsize$\pm$0.11}} & 1.97{\scriptsize$\pm$0.03} & 92.67{\scriptsize$\pm$0.02} & -- & \nd{80.26{\scriptsize$\pm$1.38}} & 22.92{\scriptsize$\pm$0.28} & \nd{12.59{\scriptsize$\pm$0.25}} & -- & 24.22{\scriptsize$\pm$0.22} & -- \\
   & \ours & 1362 & 339.2 & 5.2 & \fs{27.62{\scriptsize$\pm$0.28}} & \fs{19.20{\scriptsize$\pm$0.62}} & \fs{2.23{\scriptsize$\pm$0.24}} & \fs{1.51{\scriptsize$\pm$0.03}} & \fs{96.80{\scriptsize$\pm$0.42}} & \fs{70.53{\scriptsize$\pm$0.32}} & \fs{91.50{\scriptsize$\pm$1.20}} & \fs{26.35{\scriptsize$\pm$0.24}} & \fs{7.46{\scriptsize$\pm$0.79}} & \fs{78.86{\scriptsize$\pm$0.63}} & \fs{27.88{\scriptsize$\pm$0.58}} & \fs{75.80{\scriptsize$\pm$0.73}} \\
  \bottomrule
\end{tabular}
}
\end{table*}

\subsection{View Selection}
\label{sec:view_selection}

To select the next pose, we combine the gains of all the signals into one score per candidate pose. We render the values of all the signals in one pass, with one channel per signal. Since the gains of the signals have different scales, we divide each gain by its maximum over the candidate poses \mbox{$\cC'$} of the step, and sum the results:
\begin{equation}
  \mathrm{score}(\bc) = \sum_\sigma \frac{G_\sigma(\bc)}{\max_{\bc' \in \cC'} G_\sigma(\bc')}.
\end{equation}
Rasterizing Gaussians is fast, so we can score every reachable pose, and sequences of them, at every step. As in \mbox{MAGICIAN}~\mbox{\cite{li2026cvpr}}, we extend the \mbox{$N_b$} best sequences of candidate poses up to a depth of \mbox{$N_d$} (supplementary material). So that later candidate poses do not collect the same gain twice, each sequence keeps its own copy of the voxel map, which each of its candidate poses updates with the voxels it would observe. The camera moves to the first pose of the best sequence, and we plan again after the new frame.

\newcommand{\floatsCurves}{%
\begin{figure}[t]
  \centering
  \includegraphics[width=\linewidth]{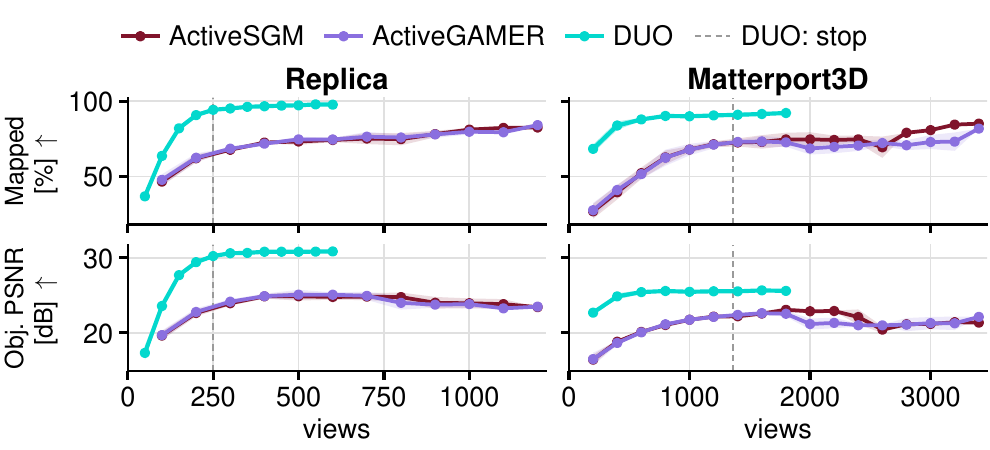}
  \caption{\textbf{Quality as the views grow}: objects mapped and their PSNR in the online maps, before the final refinement. Mean over the flights still running, standard deviation over three starts. Dashed: our mean stop, after which our flights continue to the cap.}
  \label{fig:quality_as_the_views_grow}
\end{figure}}
\newcommand{\floatsAblation}{%
\begin{table}[t]
  \centering
  \caption{\textbf{Ablation study}. Our system without one signal at a time. Mean and standard deviation over three starts. \bestshort}
  \label{tab:ablation_study}
  \footnotesize
  \setlength{\tabcolsep}{1.32pt} %
  \resizebox{\linewidth}{!}{%
  \begin{tabular}{clccccccc}
  \toprule
  & Variant & Views & Mapped\up & Obj.\ D-L1\down & Small D-L1\down & Obj.\ PSNR\up & Scene D-L1\down & Scene PSNR\up \\
  & & & [\%] & [cm] & [cm] & [dB] & [cm] & [dB] \\
  \midrule
  \multirow{4}{*}{\rotatebox[origin=c]{90}{\makecell{\textbf{Replica}\\\cite{straub2019arxiv}}}} & \ours (full) & 248 & \nd{93.42{\scriptsize$\pm$0.94}} & \nd{2.49{\scriptsize$\pm$0.39}} & \nd{3.88{\scriptsize$\pm$0.85}} & \fs{31.09{\scriptsize$\pm$0.26}} & \fs{0.67{\scriptsize$\pm$0.06}} & \fs{34.51{\scriptsize$\pm$0.26}} \\
   & w/o objects & 248 & \fs{93.58{\scriptsize$\pm$0.39}} & \fs{2.22{\scriptsize$\pm$0.23}} & \fs{2.69{\scriptsize$\pm$0.90}} & \nd{30.91{\scriptsize$\pm$0.08}} & \nd{0.78{\scriptsize$\pm$0.03}} & \nd{34.14{\scriptsize$\pm$0.06}} \\
   & w/o coverage & 263 & 91.87{\scriptsize$\pm$1.88} & 3.30{\scriptsize$\pm$0.68} & 5.15{\scriptsize$\pm$0.89} & 30.67{\scriptsize$\pm$0.17} & 1.22{\scriptsize$\pm$0.44} & 33.84{\scriptsize$\pm$0.21} \\
   & w/o discovery & 280 & 93.38{\scriptsize$\pm$1.10} & 2.60{\scriptsize$\pm$0.43} & 3.98{\scriptsize$\pm$1.71} & 30.30{\scriptsize$\pm$0.06} & 0.86{\scriptsize$\pm$0.03} & 33.34{\scriptsize$\pm$0.16} \\
  \midrule
  \multirow{4}{*}{\rotatebox[origin=c]{90}{\makecell{\textbf{MP3D}\\\cite{chang20173dv}}}} & \ours (full) & 1362 & \fs{91.50{\scriptsize$\pm$1.20}} & \fs{7.46{\scriptsize$\pm$0.79}} & 8.21{\scriptsize$\pm$3.49} & \fs{26.35{\scriptsize$\pm$0.24}} & \fs{2.23{\scriptsize$\pm$0.24}} & \fs{27.62{\scriptsize$\pm$0.28}} \\
   & w/o objects & 1362 & 87.98{\scriptsize$\pm$2.58} & 10.17{\scriptsize$\pm$3.23} & \nd{7.97{\scriptsize$\pm$3.93}} & 25.65{\scriptsize$\pm$0.53} & 3.66{\scriptsize$\pm$1.25} & 26.73{\scriptsize$\pm$0.47} \\
   & w/o coverage & 1155 & \nd{90.99{\scriptsize$\pm$2.34}} & \nd{7.95{\scriptsize$\pm$1.21}} & \fs{5.85{\scriptsize$\pm$2.58}} & \nd{26.29{\scriptsize$\pm$0.23}} & 3.07{\scriptsize$\pm$0.99} & \nd{27.28{\scriptsize$\pm$0.38}} \\
   & w/o discovery & 931 & 90.57{\scriptsize$\pm$2.24} & 8.54{\scriptsize$\pm$1.58} & 10.64{\scriptsize$\pm$6.15} & 25.77{\scriptsize$\pm$0.16} & \nd{3.06{\scriptsize$\pm$0.40}} & 26.71{\scriptsize$\pm$0.62} \\
  \bottomrule
\end{tabular}
}
\end{table}}
\newcommand{\floatsContext}{%
\begin{figure}[t]
  \centering
  \includegraphics[width=\linewidth]{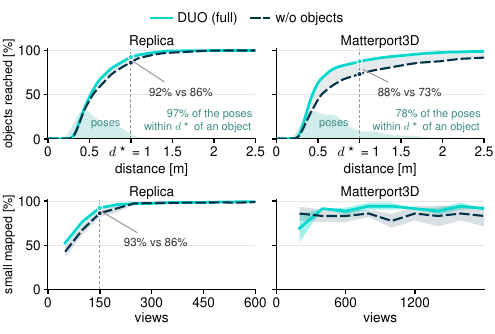}
  \caption{\textbf{Distance to the objects} with and without the objects signal. Top: the fraction of objects with a view within each distance (lines), marked at $d^\star$. Shaded: our poses by distance (not to scale). Bottom: the small objects mapped as the views grow.}
  \label{fig:distance_to_the_objects}
\end{figure}}
\section{Experimental Evaluation}
\label{sec:experimental_evaluation}

{\interlinepenalty=10000 We compare our reconstruction with state-of-the-art methods (\cref{sec:comparison_with_state_of_the_art_methods}), isolate the view selection along other trajectories (\cref{sec:effect_of_the_view_selection}), evaluate each signal and the stopping rule (\cref{sec:ablation_study}), and report the runtime and memory (\cref{sec:runtime}).\par}

\subsection{Experimental Setup}
\label{sec:experimental_setup}

\textbf{Datasets.} Following ActiveSGM~\cite{chen2025neurips}, we use eight Replica scenes~\cite{straub2019arxiv} and five Matterport3D houses~\cite{chang20173dv}. Habitat~\cite{savva2019iccv} renders $1200\times680$ RGB-D frames with a $90^\circ$ horizontal field of view at known poses. Every method uses this camera except MAGICIAN (supplementary material). The methods with semantics use the same OneFormer~\cite{jain2023cvpr} model as ActiveSGM, so that they all receive identical per-frame class labels.

\textbf{Protocol.} Our flight ends when no object class has been open for $N_s = 50$ views, or at a cap of $T = 600$ views on Replica and $T = 1800$ on Matterport3D. We evaluate the final maps, ours trained for 50 iterations per view and refined for 1000 on all frames, and the full systems after their own refinement. When we build our map along another trajectory, we evaluate it where our flight from the same start stops, so that only the views differ. A trajectory that ends earlier is evaluated at its last pose. ActiveSGM and ActiveGAMER use their own stopping rules. All active methods share three starts per scene: the start of ActiveSGM and two poses far from it. SGS-SLAM and ReplicaSLAM{$^\dagger$} have one trajectory per scene, so they have no standard deviation.

\deferfloats\floatsCurves
\begin{figure*}[t]
  \centering
  \ifdefined\gridpw\else\newlength{\gridpw}\newlength{\gridph}\fi
\begingroup\offinterlineskip\setlength{\fboxsep}{0pt}\setlength{\fboxrule}{0.3pt}%
\sffamily\fontsize{6}{7.2}\selectfont \color[HTML]{1E2328}%
\setlength{\gridpw}{\dimexpr(\textwidth-0.16in-0.15in)/6-0.6pt\relax}%
\noindent\hspace*{0.16in}\makebox[\dimexpr1\gridpw+0.6pt+0in\relax][c]{\rule[-0.35em]{0pt}{1.4em}\begin{tabular}[b]{@{}c@{}}\strut\\Ground truth\end{tabular}}\hspace*{0.03in}\makebox[\dimexpr1\gridpw+0.6pt+0in\relax][c]{\rule[-0.35em]{0pt}{1.4em}\begin{tabular}[b]{@{}c@{}}\cite{chen2025neurips}\\ActiveSGM\end{tabular}}\hspace*{0.03in}\makebox[\dimexpr1\gridpw+0.6pt+0in\relax][c]{\rule[-0.35em]{0pt}{1.4em}\begin{tabular}[b]{@{}c@{}}\cite{chen2025cvpr}\\ActiveGAMER\end{tabular}}\hspace*{0.03in}\makebox[\dimexpr1\gridpw+0.6pt+0in\relax][c]{\rule[-0.35em]{0pt}{1.4em}\begin{tabular}[b]{@{}c@{}}\cite{li2026cvpr}\\MAGICIAN\smash{$^\dagger$}\end{tabular}}\hspace*{0.03in}\makebox[\dimexpr1\gridpw+0.6pt+0in\relax][c]{\rule[-0.35em]{0pt}{1.4em}\begin{tabular}[b]{@{}c@{}}\cite{jin2026eccv}\\\rthree{}\smash{$^\dagger$}\end{tabular}}\hspace*{0.03in}\makebox[\dimexpr1\gridpw+0.6pt+0in\relax][c]{\rule[-0.35em]{0pt}{1.4em}\begin{tabular}[b]{@{}c@{}}\strut\\DUO\end{tabular}}\par
\vspace{0.03in}
\setlength{\gridph}{\dimexpr\gridpw*680/1200\relax}%
\noindent\makebox[0.16in][c]{\rotatebox{90}{\makebox[\gridph][c]{\fontsize{6}{7.2}\selectfont Normals}}}\hspace*{0in}\fcolorbox[HTML]{B0B5BA}{FFFFFF}{\includegraphics[width=\gridpw,height=\gridph]{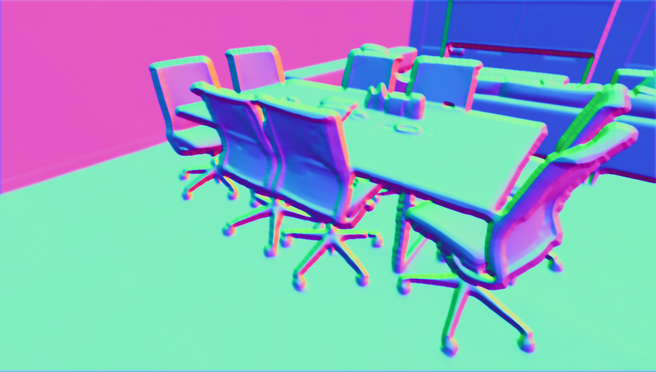}}\hspace*{0.03in}\fcolorbox[HTML]{B0B5BA}{FFFFFF}{\includegraphics[width=\gridpw,height=\gridph]{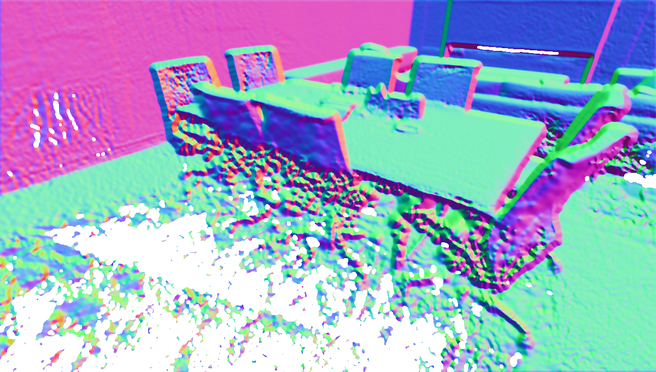}}\hspace*{0.03in}\fcolorbox[HTML]{B0B5BA}{FFFFFF}{\includegraphics[width=\gridpw,height=\gridph]{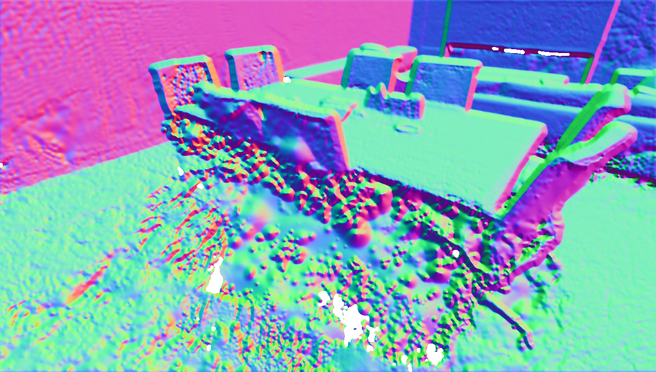}}\hspace*{0.03in}\fcolorbox[HTML]{B0B5BA}{FFFFFF}{\includegraphics[width=\gridpw,height=\gridph]{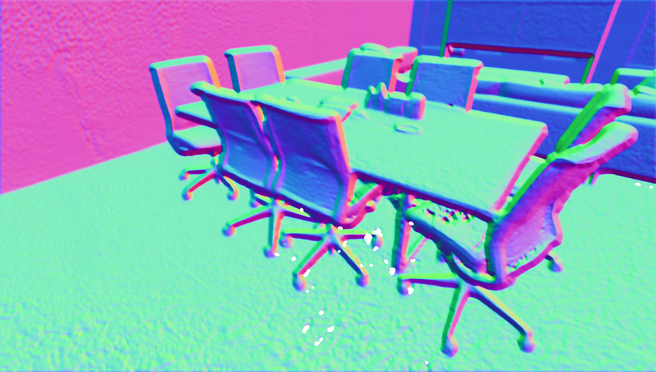}}\hspace*{0.03in}\fcolorbox[HTML]{B0B5BA}{FFFFFF}{\includegraphics[width=\gridpw,height=\gridph]{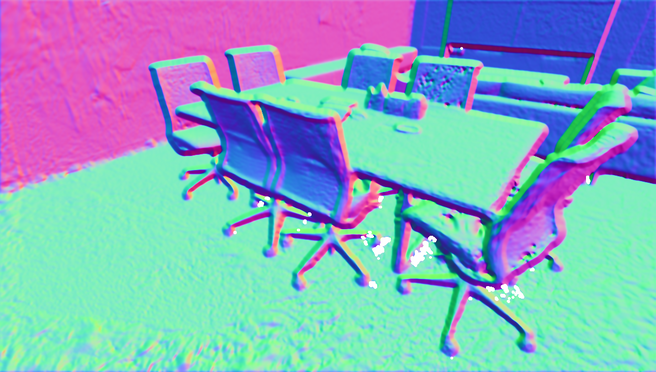}}\hspace*{0.03in}\fcolorbox[HTML]{B0B5BA}{FFFFFF}{\includegraphics[width=\gridpw,height=\gridph]{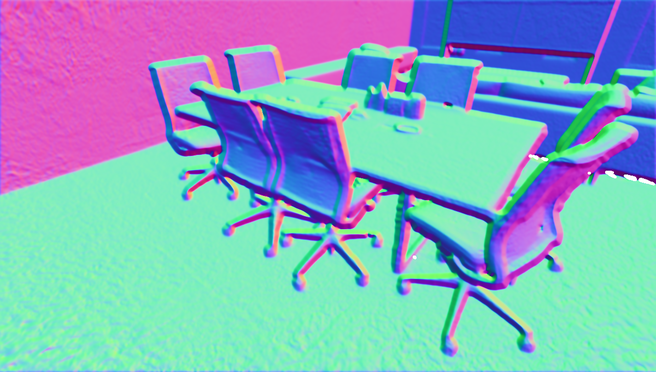}}\par
\vspace{0.03in}
\setlength{\gridph}{\dimexpr\gridpw*1431/2300\relax}%
\noindent\makebox[0.16in][c]{\rotatebox{90}{\makebox[\gridph][c]{\fontsize{6}{7.2}\selectfont RGB}}}\hspace*{0in}\includegraphics[width=\dimexpr\gridpw+0.6pt\relax]{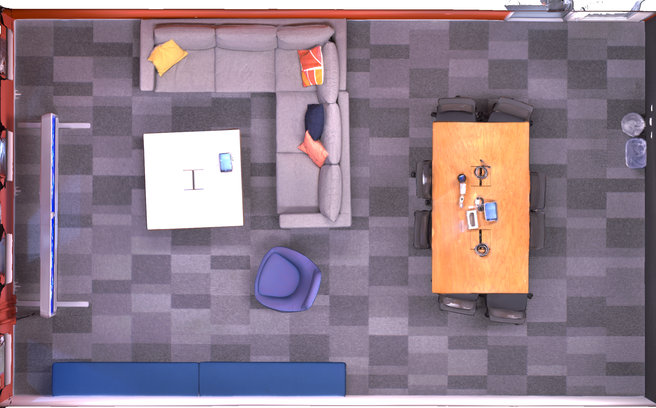}\hspace*{0.03in}\includegraphics[width=\dimexpr\gridpw+0.6pt\relax]{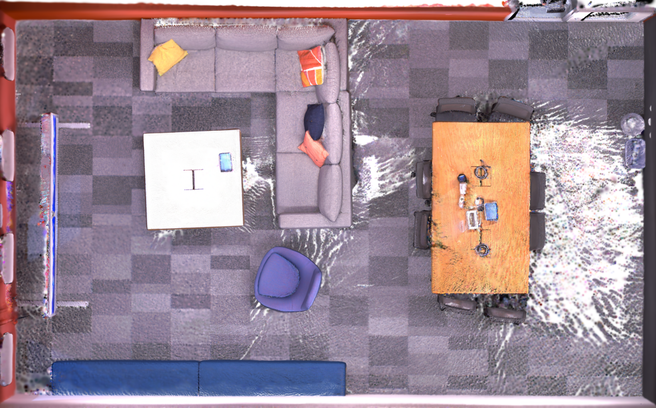}\hspace*{0.03in}\includegraphics[width=\dimexpr\gridpw+0.6pt\relax]{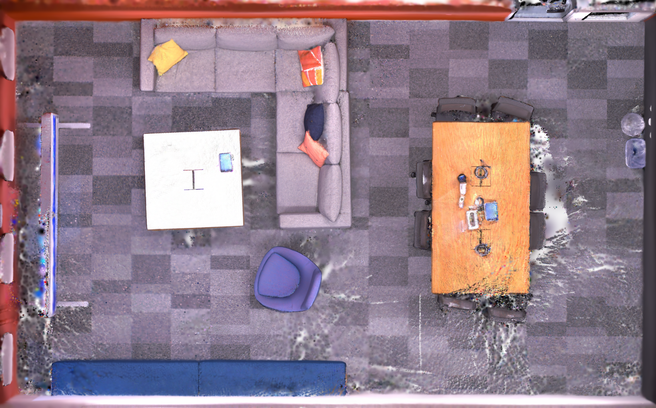}\hspace*{0.03in}\includegraphics[width=\dimexpr\gridpw+0.6pt\relax]{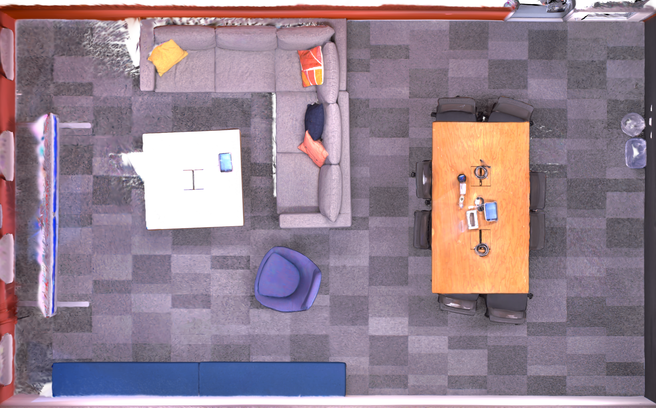}\hspace*{0.03in}\includegraphics[width=\dimexpr\gridpw+0.6pt\relax]{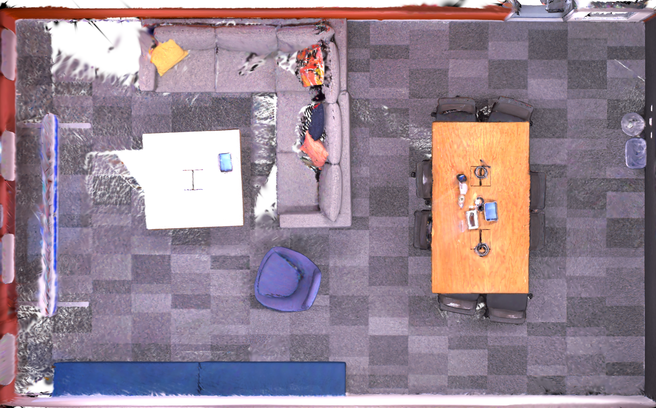}\hspace*{0.03in}\includegraphics[width=\dimexpr\gridpw+0.6pt\relax]{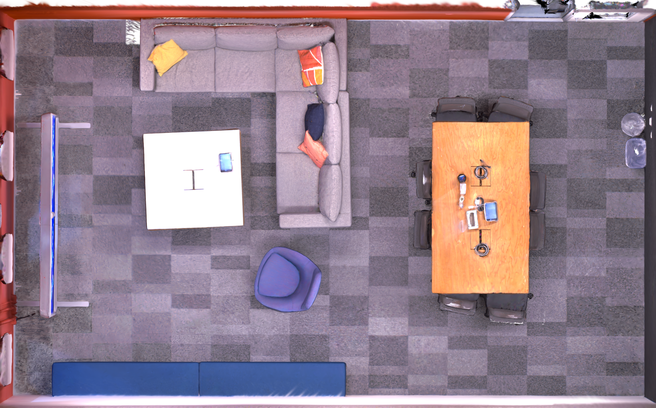}\par
\vspace{0.03in}
\setlength{\gridph}{\dimexpr\gridpw*1431/2300\relax}%
\noindent\makebox[0.16in][c]{\rotatebox{90}{\makebox[\gridph][c]{\fontsize{6}{7.2}\selectfont Semantics}}}\hspace*{0in}\includegraphics[width=\dimexpr\gridpw+0.6pt\relax]{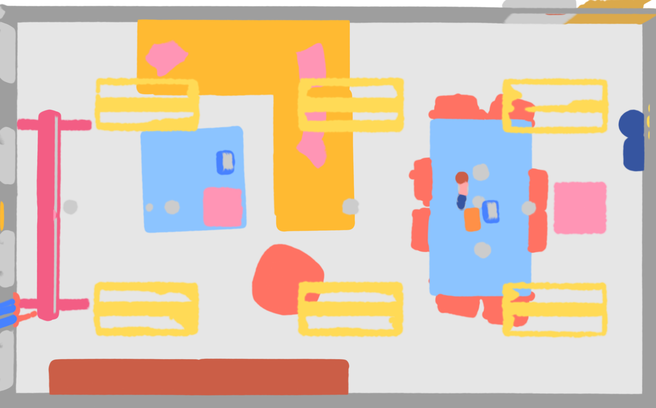}\hspace*{0.03in}\includegraphics[width=\dimexpr\gridpw+0.6pt\relax]{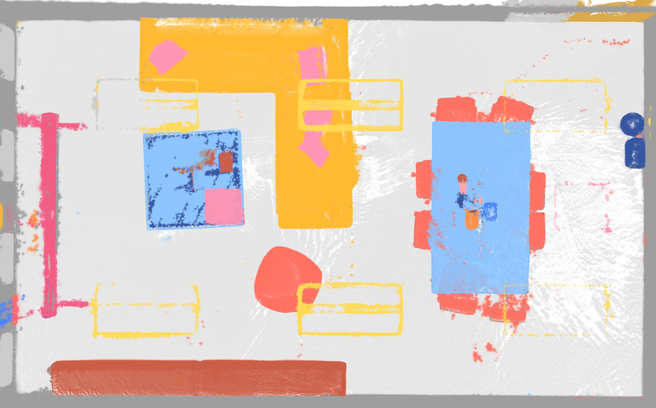}\hspace*{0.03in}\includegraphics[width=\dimexpr\gridpw+0.6pt\relax]{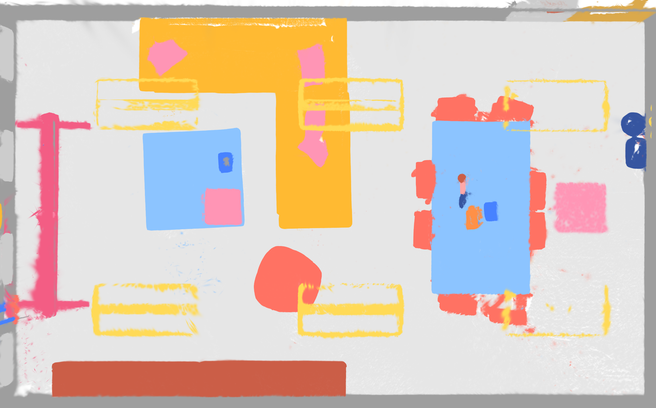}\llap{\raisebox{\dimexpr\gridph-\height\relax}{{\setlength{\fboxsep}{0.8pt}\colorbox{white}{$\dagger$}}}}\hspace*{0.03in}\includegraphics[width=\dimexpr\gridpw+0.6pt\relax]{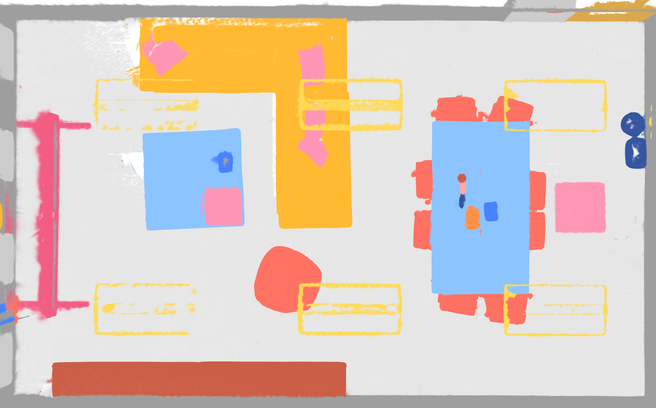}\hspace*{0.03in}\includegraphics[width=\dimexpr\gridpw+0.6pt\relax]{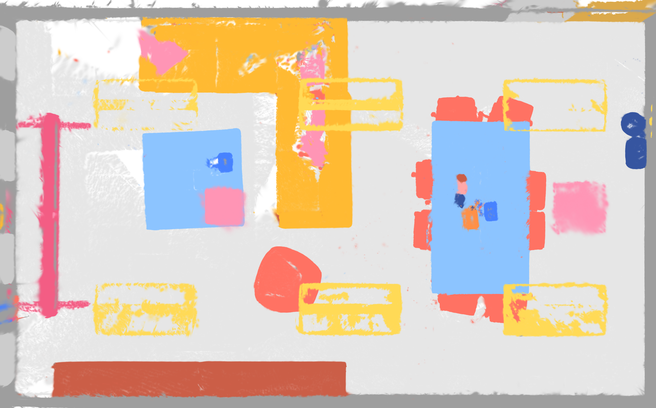}\hspace*{0.03in}\includegraphics[width=\dimexpr\gridpw+0.6pt\relax]{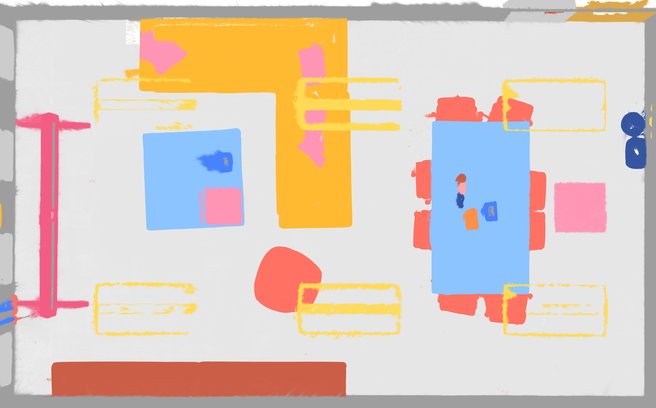}\par
\endgroup

  \caption{\textbf{Qualitative comparison} on Replica~\cite{straub2019arxiv} (\texttt{office\_3}), in the final maps: the normals in an object view of the chairs, and the RGB and the semantics of the whole room from above. ActiveSGM and ActiveGAMER: their own maps. $^\dagger$: our map along the trajectory of the method, also for the semantics of ActiveGAMER, which has none.}
  \label{fig:qualitative_comparison}
\end{figure*}
\begin{table*}[t]
  \centering
  \caption{\textbf{Effect of the view selection}: the trajectory of each method with our map (\mbox{$^\dagger$}), read at our stop from the same start, or at its last pose if it ends earlier. Mean and standard deviation over three starts. Best: \mbox{\fstswatch}, \mbox{\sndswatch}.}
  \label{tab:effect_of_the_view_selection}
  \small
  \setlength{\tabcolsep}{5.5pt}
  \resizebox{\linewidth}{!}{%
  \begin{tabular}{clccccccccc!{\hspace{4pt}}cccc!{\hspace{4pt}}cc}
  \toprule
  & & & & & \multicolumn{6}{c}{Scene} & \multicolumn{4}{c}{Objects} & \multicolumn{2}{c}{Circle} \\
  \cmidrule(lr){6-11} \cmidrule(lr){12-15} \cmidrule(lr){16-17}
  & Method & Views & Path & $\rho<0.3$\,m & PSNR\up & LPIPS\down & D-L1\down & Acc.\down & Comp.\up & mIoU\up & Mapped\up & PSNR\up & D-L1\down & Top-1\up & PSNR\up & mIoU\up \\
  & & & [m] & [\%] & [dB] & [$\times$100] & [cm] & [cm] & [\%] & [\%] & [\%] & [dB] & [cm] & [\%] & [dB] & [\%] \\
  \midrule
  \multirow{7}{*}{\rotatebox[origin=c]{90}{\scriptsize \makecell{\textbf{Replica}\\\cite{straub2019arxiv}}}} & Random$^\dagger$ & 248 & 59.3 & 0.7 & 27.22{\scriptsize$\pm$2.00} & 15.14{\scriptsize$\pm$3.38} & 11.03{\scriptsize$\pm$5.11} & \nd{0.95{\scriptsize$\pm$0.03}} & 89.86{\scriptsize$\pm$2.26} & 83.97{\scriptsize$\pm$3.20} & 67.44{\scriptsize$\pm$5.23} & 26.28{\scriptsize$\pm$1.49} & 21.52{\scriptsize$\pm$8.07} & 83.40{\scriptsize$\pm$3.26} & 27.65{\scriptsize$\pm$2.75} & 85.68{\scriptsize$\pm$3.59} \\
   & ReplicaSLAM$^\dagger$~\cite{sucar2021iccv} & 257 & 21.4 & 0.8 & 25.93 & 13.79 & 10.61 & 1.03 & 85.80 & 84.10 & 60.95 & 26.03 & 20.55 & 83.59 & 29.97 & 88.95 \\
   & ActiveSGM$^\dagger$~\cite{chen2025neurips} & 248 & 20.5 & 3.0 & 30.27{\scriptsize$\pm$0.42} & 10.12{\scriptsize$\pm$0.37} & 3.40{\scriptsize$\pm$0.31} & 0.96{\scriptsize$\pm$0.02} & 92.78{\scriptsize$\pm$0.25} & 89.51{\scriptsize$\pm$0.27} & 71.83{\scriptsize$\pm$1.42} & 27.92{\scriptsize$\pm$0.13} & 9.96{\scriptsize$\pm$0.54} & 88.45{\scriptsize$\pm$0.17} & 31.77{\scriptsize$\pm$0.12} & 90.64{\scriptsize$\pm$0.36} \\
   & ActiveGAMER$^\dagger$~\cite{chen2025cvpr} & 248 & 20.6 & 2.9 & 30.40{\scriptsize$\pm$0.33} & 10.21{\scriptsize$\pm$0.40} & 3.36{\scriptsize$\pm$0.23} & 0.96{\scriptsize$\pm$0.01} & 93.06{\scriptsize$\pm$0.16} & 89.57{\scriptsize$\pm$0.32} & 72.41{\scriptsize$\pm$2.05} & 28.11{\scriptsize$\pm$0.17} & 9.50{\scriptsize$\pm$0.81} & 88.72{\scriptsize$\pm$0.32} & 32.12{\scriptsize$\pm$0.06} & 90.84{\scriptsize$\pm$0.32} \\
   & MAGICIAN$^\dagger$~\cite{li2026cvpr} & 248 & 104.3 & 16.6 & 34.33{\scriptsize$\pm$0.36} & \fs{6.90{\scriptsize$\pm$0.18}} & 1.48{\scriptsize$\pm$0.17} & \fs{0.89{\scriptsize$\pm$0.01}} & 96.22{\scriptsize$\pm$0.30} & \nd{91.35{\scriptsize$\pm$0.30}} & 85.34{\scriptsize$\pm$2.24} & 30.96{\scriptsize$\pm$0.25} & 4.26{\scriptsize$\pm$0.38} & 91.54{\scriptsize$\pm$0.22} & \fs{34.86{\scriptsize$\pm$0.48}} & \fs{92.12{\scriptsize$\pm$0.25}} \\
   & \rthree{}$^\dagger$~\cite{jin2026eccv} & 248 & 115.8 & 35.1 & \fs{34.73{\scriptsize$\pm$0.35}} & 7.07{\scriptsize$\pm$0.62} & \nd{0.70{\scriptsize$\pm$0.15}} & \fs{0.89{\scriptsize$\pm$0.01}} & \fs{98.83{\scriptsize$\pm$0.25}} & 90.70{\scriptsize$\pm$0.33} & \fs{96.07{\scriptsize$\pm$0.95}} & \fs{31.54{\scriptsize$\pm$0.19}} & \fs{1.83{\scriptsize$\pm$0.21}} & \nd{91.62{\scriptsize$\pm$0.41}} & \nd{34.36{\scriptsize$\pm$0.29}} & 90.85{\scriptsize$\pm$0.33} \\
   & \ours & 248 & 69.3 & 0.8 & \nd{34.51{\scriptsize$\pm$0.26}} & \nd{7.05{\scriptsize$\pm$0.26}} & \fs{0.67{\scriptsize$\pm$0.06}} & \fs{0.89{\scriptsize$\pm$0.01}} & \nd{98.21{\scriptsize$\pm$0.22}} & \fs{91.68{\scriptsize$\pm$0.07}} & \nd{93.42{\scriptsize$\pm$0.94}} & \nd{31.09{\scriptsize$\pm$0.26}} & \nd{2.49{\scriptsize$\pm$0.39}} & \fs{92.96{\scriptsize$\pm$0.08}} & 33.93{\scriptsize$\pm$0.42} & \nd{91.20{\scriptsize$\pm$0.27}} \\
  \midrule
  \multirow{6}{*}{\rotatebox[origin=c]{90}{\scriptsize \makecell{\textbf{MP3D}\\\cite{chang20173dv}}}} & Random$^\dagger$ & 1362 & 354.7 & 1.4 & 26.26{\scriptsize$\pm$0.98} & 21.14{\scriptsize$\pm$1.98} & 7.32{\scriptsize$\pm$2.64} & 1.64{\scriptsize$\pm$0.05} & 91.96{\scriptsize$\pm$1.58} & 70.72{\scriptsize$\pm$0.88} & 75.92{\scriptsize$\pm$5.80} & 25.13{\scriptsize$\pm$0.72} & 14.09{\scriptsize$\pm$2.71} & 78.14{\scriptsize$\pm$0.76} & 26.85{\scriptsize$\pm$2.09} & 75.30{\scriptsize$\pm$2.03} \\
   & ActiveSGM$^\dagger$~\cite{chen2025neurips} & 1340 & 125.4 & 27.0 & 26.69{\scriptsize$\pm$0.76} & \nd{19.30{\scriptsize$\pm$1.41}} & 4.64{\scriptsize$\pm$1.24} & 1.53{\scriptsize$\pm$0.07} & 95.58{\scriptsize$\pm$1.60} & \fs{72.10{\scriptsize$\pm$0.23}} & 88.15{\scriptsize$\pm$4.54} & 26.21{\scriptsize$\pm$0.60} & 9.88{\scriptsize$\pm$2.99} & \fs{81.33{\scriptsize$\pm$0.21}} & \nd{28.03{\scriptsize$\pm$0.52}} & \fs{77.24{\scriptsize$\pm$0.05}} \\
   & ActiveGAMER$^\dagger$~\cite{chen2025cvpr} & 1347 & 122.5 & 28.1 & 26.37{\scriptsize$\pm$0.59} & 19.75{\scriptsize$\pm$1.12} & 5.15{\scriptsize$\pm$1.11} & 1.54{\scriptsize$\pm$0.06} & 95.14{\scriptsize$\pm$1.09} & \nd{71.91{\scriptsize$\pm$0.38}} & 85.62{\scriptsize$\pm$4.50} & 25.75{\scriptsize$\pm$0.40} & 10.84{\scriptsize$\pm$0.99} & \nd{81.14{\scriptsize$\pm$0.33}} & 27.76{\scriptsize$\pm$0.72} & \nd{76.74{\scriptsize$\pm$0.43}} \\
   & MAGICIAN$^\dagger$~\cite{li2026cvpr} & 1223 & 471.4 & 14.1 & 23.55{\scriptsize$\pm$1.36} & 28.99{\scriptsize$\pm$3.65} & 15.02{\scriptsize$\pm$11.92} & 1.75{\scriptsize$\pm$0.07} & 88.64{\scriptsize$\pm$4.70} & 65.89{\scriptsize$\pm$3.64} & 71.11{\scriptsize$\pm$9.55} & 23.23{\scriptsize$\pm$1.24} & 29.29{\scriptsize$\pm$19.71} & 73.09{\scriptsize$\pm$4.34} & 24.97{\scriptsize$\pm$2.06} & 69.99{\scriptsize$\pm$5.85} \\
   & \rthree{}$^\dagger$~\cite{jin2026eccv} & 1362 & 618.7 & 31.8 & \fs{28.04{\scriptsize$\pm$0.19}} & 19.42{\scriptsize$\pm$0.51} & \fs{2.12{\scriptsize$\pm$0.07}} & \nd{1.52{\scriptsize$\pm$0.01}} & \fs{98.03{\scriptsize$\pm$0.03}} & 69.43{\scriptsize$\pm$0.57} & \fs{94.35{\scriptsize$\pm$0.27}} & \fs{27.18{\scriptsize$\pm$0.28}} & \fs{5.75{\scriptsize$\pm$0.19}} & 78.63{\scriptsize$\pm$0.78} & \fs{28.36{\scriptsize$\pm$0.19}} & 74.44{\scriptsize$\pm$0.98} \\
   & \ours & 1362 & 339.2 & 5.2 & \nd{27.62{\scriptsize$\pm$0.28}} & \fs{19.20{\scriptsize$\pm$0.62}} & \nd{2.23{\scriptsize$\pm$0.24}} & \fs{1.51{\scriptsize$\pm$0.03}} & \nd{96.80{\scriptsize$\pm$0.42}} & 70.53{\scriptsize$\pm$0.32} & \nd{91.50{\scriptsize$\pm$1.20}} & \nd{26.35{\scriptsize$\pm$0.24}} & \nd{7.46{\scriptsize$\pm$0.79}} & 78.86{\scriptsize$\pm$0.63} & 27.88{\scriptsize$\pm$0.58} & 75.80{\scriptsize$\pm$0.73} \\
  \bottomrule
\end{tabular}
}
  \vspace{-2mm} %
\end{table*}

\textbf{Test views.} We evaluate all maps on the test views of ActiveSGM (Circle), 36 per scene on a circle near the center of the room, and on our object-level protocol, built from the ground truth (supplementary material): up to three views per object, in which the object fills half of the image, and 100 random views. \Cref{tab:comparison_with_state_of_the_art_methods} reports the image metrics of the scene on the random views, and the scene PSNR and mIoU on Circle, which favors trajectories near the center of the room (supplementary material).

\textbf{Metrics.} For the scene, we follow ActiveSGM and report PSNR\up{}, LPIPS\down{} (\mbox{$\times$100}), the depth L1\down{} (D-L1) on pixels with a valid ground-truth depth, the accuracy\down{} (Acc.), the mean distance from the Gaussian centers to the mesh, and the completion ratio\up{} (Comp.), the share of the mesh within 5\,cm of a Gaussian center. Following SGS-SLAM~\cite{li2024eccv}, we also report the mIoU\up{} of the classes. For each object, we compute the same metrics and add top-1\up{}, the fraction of its pixels rendered with the correct class. An object is \emph{mapped}\up{} when its Comp. reaches 90\%. We average object metrics per scene, then over the scenes. An object is small when its largest bounding-box side is below 0.3\,m. The path is the distance flown.

\textbf{Baselines.} We run the released code of ActiveSGM~\cite{chen2025neurips}, the state-of-the-art method for active semantic mapping, and of ActiveGAMER~\cite{chen2025cvpr}, which plans on a SplaTAM map without semantics. SGS-SLAM~\cite{li2024eccv} is a passive semantic SLAM system, which we run with known poses and \mbox{OneFormer} classes on the 2000 frames of ReplicaSLAM, the recorded Replica trajectory of iMAP~\cite{sucar2021iccv}. We also run the released code of MAGICIAN~\cite{li2026cvpr}, which scores views by rendering Gaussians as we do, and of \rthree{}~\cite{jin2026eccv}, which scores them on a voxel map of past observations. We build our map along the trajectories of these planners ($^\dagger$ in \mbox{\cref{tab:effect_of_the_view_selection}}), along ReplicaSLAM, subsampled evenly, and along a random walk over the reachable poses (Random{$^\dagger$}).

\textbf{Implementation details.} We render the Gaussians with gsplat~\cite{ye2025jmlr}. Parameters and baseline details are in the supplementary material. Timed runs use one NVIDIA RTX 4090 (24\,GB of VRAM) and an AMD Ryzen 9 7950X.

\subsection{\texorpdfstring{Comparison with State-of-the-Art Methods}{Comparison with State-of-the-Art Methods}}
\label{sec:comparison_with_state_of_the_art_methods}

Our system outperforms ActiveSGM~\cite{chen2025neurips} and ActiveGAMER~\cite{chen2025cvpr} on every metric (\cref{tab:comparison_with_state_of_the_art_methods}), and stops after about a third of the views of ActiveSGM on Replica, with a similar path, and 60\% on Matterport3D, with a longer path. \mbox{ActiveSGM} reduces the uncertainty of the whole scene, but ignores how well each object is observed. Part of this gap comes from our map, which we separate from the view selection in \mbox{\cref{sec:effect_of_the_view_selection}}. Our flight, which pursues the objects, maps more of them than ActiveSGM at any number of views and reaches a higher object PSNR on both datasets (\cref{fig:quality_as_the_views_grow}). In the maps of ActiveSGM and ActiveGAMER, the chairs break up into scattered Gaussians (\cref{fig:qualitative_comparison}).

\subsection{Effect of the View Selection}
\label{sec:effect_of_the_view_selection}

We keep our map and change only the poses. On Replica, with a similar number of views, our planner maps far more objects than Random$^\dagger$ and ReplicaSLAM$^\dagger$~\cite{sucar2021iccv} and reaches a scene depth error over 10 times lower (\mbox{\cref{tab:effect_of_the_view_selection}}). On \mbox{Matterport3D}, it also maps far more objects than Random{$^\dagger$}, with a scene depth error over three times lower.

On Replica, MAGICIAN$^\dagger$~\cite{li2026cvpr} reaches a scene PSNR close to ours, yet maps far fewer objects with a much higher object depth error, a gap that the scene PSNR hides. On Matterport3D, it is below ours on every metric. It ends before our stop in 3 of the 15 runs, but the other 12 show the same gap (supplementary material).

ActiveSGM and ActiveGAMER differ from ours in both the map and the planner, so we also build our map along their trajectories. Along the full trajectory of ActiveSGM from start 0 on Replica, with nearly four times our views, our map raises its scene PSNR from 30.5 to 35.0\,dB, against 34.6\,dB for our flight (supplementary material).

\deferfloats\floatsContext %

With the number of views of our flight, our planner outperforms ActiveSGM{$^\dagger$} and ActiveGAMER{$^\dagger$}, which use our map but follow their own trajectories (\mbox{\cref{tab:effect_of_the_view_selection}}). Our flight reaches a higher scene PSNR and a lower depth error than either on both datasets, and on Replica it maps far more objects. On Matterport3D, they are below ours on every metric of our test views except mIoU and top-1.

\deferfloats%
\begin{table}[t]
  \centering
  \caption{\textbf{Ablation study}. Our system without one signal at a time. Mean and standard deviation over three starts. \bestshort}
  \label{tab:ablation_study}
  \footnotesize
  \setlength{\tabcolsep}{1.32pt} %
  \resizebox{\linewidth}{!}{%
  \begin{tabular}{clccccccc}
  \toprule
  & Variant & Views & Mapped\up & Obj.\ D-L1\down & Small D-L1\down & Obj.\ PSNR\up & Scene D-L1\down & Scene PSNR\up \\
  & & & [\%] & [cm] & [cm] & [dB] & [cm] & [dB] \\
  \midrule
  \multirow{4}{*}{\rotatebox[origin=c]{90}{\makecell{\textbf{Replica}\\\cite{straub2019arxiv}}}} & \ours (full) & 248 & \nd{93.42{\scriptsize$\pm$0.94}} & \nd{2.49{\scriptsize$\pm$0.39}} & \nd{3.88{\scriptsize$\pm$0.85}} & \fs{31.09{\scriptsize$\pm$0.26}} & \fs{0.67{\scriptsize$\pm$0.06}} & \fs{34.51{\scriptsize$\pm$0.26}} \\
   & w/o objects & 248 & \fs{93.58{\scriptsize$\pm$0.39}} & \fs{2.22{\scriptsize$\pm$0.23}} & \fs{2.69{\scriptsize$\pm$0.90}} & \nd{30.91{\scriptsize$\pm$0.08}} & \nd{0.78{\scriptsize$\pm$0.03}} & \nd{34.14{\scriptsize$\pm$0.06}} \\
   & w/o coverage & 263 & 91.87{\scriptsize$\pm$1.88} & 3.30{\scriptsize$\pm$0.68} & 5.15{\scriptsize$\pm$0.89} & 30.67{\scriptsize$\pm$0.17} & 1.22{\scriptsize$\pm$0.44} & 33.84{\scriptsize$\pm$0.21} \\
   & w/o discovery & 280 & 93.38{\scriptsize$\pm$1.10} & 2.60{\scriptsize$\pm$0.43} & 3.98{\scriptsize$\pm$1.71} & 30.30{\scriptsize$\pm$0.06} & 0.86{\scriptsize$\pm$0.03} & 33.34{\scriptsize$\pm$0.16} \\
  \midrule
  \multirow{4}{*}{\rotatebox[origin=c]{90}{\makecell{\textbf{MP3D}\\\cite{chang20173dv}}}} & \ours (full) & 1362 & \fs{91.50{\scriptsize$\pm$1.20}} & \fs{7.46{\scriptsize$\pm$0.79}} & 8.21{\scriptsize$\pm$3.49} & \fs{26.35{\scriptsize$\pm$0.24}} & \fs{2.23{\scriptsize$\pm$0.24}} & \fs{27.62{\scriptsize$\pm$0.28}} \\
   & w/o objects & 1362 & 87.98{\scriptsize$\pm$2.58} & 10.17{\scriptsize$\pm$3.23} & \nd{7.97{\scriptsize$\pm$3.93}} & 25.65{\scriptsize$\pm$0.53} & 3.66{\scriptsize$\pm$1.25} & 26.73{\scriptsize$\pm$0.47} \\
   & w/o coverage & 1155 & \nd{90.99{\scriptsize$\pm$2.34}} & \nd{7.95{\scriptsize$\pm$1.21}} & \fs{5.85{\scriptsize$\pm$2.58}} & \nd{26.29{\scriptsize$\pm$0.23}} & 3.07{\scriptsize$\pm$0.99} & \nd{27.28{\scriptsize$\pm$0.38}} \\
   & w/o discovery & 931 & 90.57{\scriptsize$\pm$2.24} & 8.54{\scriptsize$\pm$1.58} & 10.64{\scriptsize$\pm$6.15} & 25.77{\scriptsize$\pm$0.16} & \nd{3.06{\scriptsize$\pm$0.40}} & 26.71{\scriptsize$\pm$0.62} \\
  \bottomrule
\end{tabular}
}
\end{table}

\rthree{}{$^\dagger$}~\cite{jin2026eccv} is the only method that does not follow the motion protocol shared by all the others. Instead of one action per step, a translation or a rotation, it flies to the best view in the scene, however far (supplementary material), so with the same number of views its path is about twice ours (\mbox{\cref{tab:effect_of_the_view_selection}}). It also asks every surface for closer views and new directions, as our objects signal does on the objects only. More than 30\% of its views on Replica and Matterport3D violate our clearance, against 0.8\% and 5.2\% of ours, and 1.4\% and 1.8\% lie outside the free space reachable from the start, against none of ours (supplementary material). Since it has no stopping rule, we give it our number of views. With our map, it reconstructs the scene only slightly better than our flight despite these motions, and the objects better on both datasets. Each halving of the distance doubles the linear resolution of a surface in the image (\cref{sec:signals}), so its close views arguably explain part of this lead. Ours is better on the semantics, with half the path.

\subsection{Ablation Study}
\label{sec:ablation_study}

Removing any of the three signals worsens the scene metrics on both datasets, and the objects signal matters most for the objects in large scenes (\cref{tab:ablation_study}). Without the objects signal, the stopping rule has no object classes to track, so we disable it and evaluate each flight where the full system stops. The other variants keep the stopping rule and thus stop at a different number of views.

\textbf{Objects.} As shown at the top of \mbox{\cref{fig:distance_to_the_objects}}, the objects signal brings the camera within {$d^\star$} of more objects on both datasets, including those off its exploration path. With it, 88\% of the objects of Matterport3D receive a view within {$d^\star$}, against 73\% without it. In the Matterport3D houses, it thus improves the scene metrics and most of the object metrics. Replica rooms are small and cluttered, so exploration alone eventually brings the camera near almost every object. There, the objects signal mainly changes when the objects are reached. As shown at the bottom of \mbox{\cref{fig:distance_to_the_objects}}, it maps the small objects earlier in the flight. By our stop, the variant without it is within the standard deviation of ours on the object metrics, except for a lower depth error on small objects, but has worse scene metrics.

\textbf{Coverage.} Without the coverage signal, new viewing directions are rewarded only on the open object classes. The scene depth error grows on both datasets, and on Replica the object metrics worsen. On Matterport3D, the variant without coverage stops earlier, with slightly worse object metrics, except for a lower depth error on small objects.

\textbf{Discovery.} Without the discovery signal, unexplored space is reached only through the open object classes and the surfaces to cover. On both datasets, the scene PSNR decreases and the scene depth error increases. On Matterport3D, the flight stops earlier, once the object classes observed so far are closed, and all the object metrics worsen.

\textbf{Stopping rule.} On Replica, the stopping rule shortens the flight from 600 to about 250 views, at the cost of 1.1\,dB of scene PSNR and 4 points of mapped objects (supplementary material). On Matterport3D, in two of the five houses every flight reaches the cap with object classes still open, so there the cap, not the rule, ends the flight.

\subsection{Runtime}
\label{sec:runtime}

Although our time per view exceeds that of ActiveSGM and ActiveGAMER, our whole run on Replica, refinement included, is the shortest of the timed methods, as we stop after a third of their views. It takes 10\,min on \texttt{room\_0} against 84\,min for ActiveSGM, with about half of its peak VRAM (supplementary material). In larger Matterport3D houses, our run can be longer than those of ActiveSGM and \mbox{ActiveGAMER}, as our time per view grows with the map.

\section{Conclusion}
\label{sec:conclusion}

We introduced \ours, an object-centric active mapping framework that scores candidate views by rendering its online semantic 3DGS map, painted with what a view would add to each surface, and ends the flight when no object class is open. We also proposed an object-level evaluation protocol. On Replica and Matterport3D, \ours reconstructs scenes and objects better than state-of-the-art active semantic mapping systems, with a fraction of their views. Our planner pursues only the objects it has observed. For a fair comparison, we use the closed-vocabulary segmenter of \mbox{ActiveSGM}. Future work could extend our framework to open-vocabulary segmenters. We also assume known poses and noise-free depth.

\par\penalty-10000

\section*{Acknowledgments}
This work was partially supported by the Italian Space Agency (ASI) under the framework of the PEGASUS Agreement/Contract No.~2025-5-I.0.\par

{
    \small
    \bibliographystyle{ieeenat_fullname}
    \bibliography{main}
}

  \makeatletter
  \setlength{\@fptop}{0pt}\setlength{\@fpsep}{12pt}\setlength{\@fpbot}{0pt plus 1fil}
  \setlength{\@dblfptop}{0pt}\setlength{\@dblfpsep}{12pt}\setlength{\@dblfpbot}{0pt plus 1fil}
  \makeatother
  \clearpage
  \appendix
  \maketitlesupplementary

This supplementary material details the method (\cref{sec:suppl_method}), the evaluation (\cref{sec:suppl_eval}), and the baselines (\cref{sec:suppl_baselines}), and reports additional results and ablations (\cref{sec:suppl_results}).

\section{Method Details}
\label{sec:suppl_method}

\subsection{Parameters}
\label{sec:suppl_params}

\cref{tab:suppl_params} lists the parameters of our system, the same in all the experiments.

\deferfloats
\begin{table}[t]
  \centering
  \caption{\textbf{Parameters} of our system.}
  \label{tab:suppl_params}
  \sametablesize{%
  \begin{tabular}{lll}
    \toprule
    Part & Parameter & Value \\
    \midrule
    Map & seeding: rendered opacity below & 0.5 \\
    & seeding threshold $\beta$, $\epsilon$ & 0.1, 1\,cm \\
    & back-projection grid, initial opacity & 2 pixels, 0.5 \\
    & candidate classes $K$, prior $e_0$ & 4, 1 \\
    & label evidence: depth within & 5\% \\
    & iterations per frame, on the newest frame & 50, with probability 1/2 \\
    & loss weights $\lambda$, $\eta$ & 0.5, 0.2 \\
    & opacity cap $\alpha_{\max}$ & 0.9999 \\
    & refinement iterations & $10^3$ \\
    \midrule
    Planning state & voxel size $\delta$, depth range $d_{\max}$ & 5\,cm, 6\,m \\
    & clearance & 0.3\,m \\
    & directions $N$, feasible distances & 24, 0.4 to 3\,m \\
    \midrule
    Signals & directions $M^\star$: coverage, objects & 2, 4 \\
    & distance $d^\star$, $\gamma$ & 1\,m, 0.5 \\
    & objects: open classes of at least & 20 voxels \\
    & objects: close below, reopen above & 0.2, 0.3 \\
    \midrule
    Planner & step, yaw and pitch step & 0.5\,m, $30^\circ$ \\
    & pitch range & $\pm 60^\circ$ \\
    & sequences $N_b$, depth $N_d$ & 5, 5 \\
    \midrule
    Stop & views without an open object class $N_s$ & 50 \\
    & cap $T$: Replica, Matterport3D & 600, 1800 \\
    \bottomrule
  \end{tabular}}
\end{table}

\subsection{Multi-Step Planner}
\label{sec:suppl_search}

At each step, we compute every signal on all the Gaussians, from the planning state after the last frame, and normalize it by its maximum over the Gaussians. The search starts from the current pose. At each depth, we extend every kept sequence with all the reachable neighbors of its last pose. A neighbor is reachable if the segment to it lies in voxels observed free and the neighbor keeps the clearance from occupied and unknown voxels.

We render the candidate poses of each depth, each with the values of its own sequence, and normalize their gains over these poses (Sec.~\mref{sec:view_selection} of the paper). The score of a sequence is the sum of the scores of its poses, and we keep the {$N_b$} sequences with the highest score. Each sequence keeps its own copy of the depths and directions stored in the voxels and of the frontier voxels. Each of its candidate poses updates this copy with the voxels it would observe, so that a sequence collects the gain of a surface only once. After {$N_d$} depths, the camera moves to the first pose of the best sequence, and the search restarts from the new frame. The executed pose never repeats a view already taken from the current position. If the best sequence starts with such a pose, the camera follows the best one that does not.

\subsection{Opacity Reset and Clamp}
\label{sec:suppl_opacity}

\textbf{Reset.} 3DGS~\cite{kerbl2023tog} resets all opacities to 0.01 every 3000 iterations, so that the Gaussians that do not contribute to any view fade and are pruned. In the reconstruction of a whole scene, each surface appears in many training views and quickly recovers its opacity. In our map, a small object or a part of an object often appears in a few frames out of hundreds. With frames sampled uniformly, it receives few iterations between a reset and the next pruning, and its Gaussians are pruned before they recover.

We measure this effect on the refinement, which samples the frames of the flight uniformly, as 3DGS does. Starting from the online map after $T = 600$ views, we run the refinement with and without the reset on the eight Replica scenes from start 0 (\cref{tab:suppl_reset}). With the reset, fewer objects are mapped, and small objects lose most of their Gaussians. Larger objects lose the parts observed in few frames. The reset also lowers the scene PSNR and the mIoU.

\begin{table}[t]
  \centering
  \caption{\textbf{Opacity reset:} the online map after \mbox{$T = 600$} views, and after a refinement of {$10^4$} iterations with and without the reset of 3DGS, on our test views. Mean over the eight Replica scenes, start 0. Mapped in \%. \bestshort}
  \label{tab:suppl_reset}
  \sametablesize{%
  \begin{tabular}{lcccccc}
  \toprule
  & \multicolumn{2}{c}{Scene} & \multicolumn{2}{c}{Objects} & \multicolumn{2}{c}{Small} \\
  \cmidrule(lr){2-3} \cmidrule(lr){4-5} \cmidrule(lr){6-7}
  & PSNR\up & mIoU\up & Mapped\up & PSNR\up & Mapped\up & PSNR\up \\
  \midrule
  Online & 34.61 & \nd{92.24} & \nd{98.24} & 30.95 & \fs{100.00} & \nd{29.60} \\
  Refined, reset & \nd{35.05} & 88.72 & 84.00 & \nd{31.39} & \nd{85.12} & 28.70 \\
  Refined (ours) & \fs{35.99} & \fs{92.48} & \fs{98.54} & \fs{32.47} & \fs{100.00} & \fs{31.32} \\
  \bottomrule
\end{tabular}
}
\end{table}

\begin{figure}[t]
  \centering
  \includegraphics[width=\linewidth]{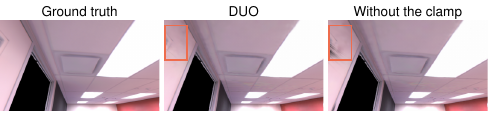}
  \caption{\textbf{Floaters without the opacity clamp,} in a test view of \texttt{office\_2}: the refined map of our flight from start 0 and its replay without the clamp. Frozen Gaussians remain along the window frame (box).}
  \label{fig:suppl_clamp}
\end{figure}

\textbf{Clamp.} Without a reset, nothing prevents an opacity from reaching one. Once the sigmoid of its logit rounds to one, its gradient vanishes. The Gaussian is frozen and can no longer fade or be pruned. A Gaussian that is wrong when it freezes remains in the map as a floater and occludes the surfaces behind it in the renders of the planner. We replay the \mbox{$T = 600$} views of each flight of the full system with \mbox{$\alpha_{\max} = 1$}, refine, and evaluate as for the full system, on the eight Replica scenes from start 0 (\cref{tab:suppl_clamp}). Since the trajectory is fixed, this isolates the map from the planner. Most of the frozen Gaussians lie on the true surfaces, so the mean metrics barely change. In a few views, however, they remain as floaters, as along the window frame of \texttt{office\_2} (\cref{fig:suppl_clamp}).

\begin{table}[t]
  \centering
  \caption{\textbf{Opacity clamp:} the online and refined ({$10^4$} iterations) maps of the \mbox{$T = 600$} views of our flights, without and with the clamp, on our test views. Mean over the eight Replica scenes, start 0. Frozen: Gaussians with an opacity of exactly one. Best in bold.}
  \label{tab:suppl_clamp}
  \sametablesize{\begin{tabular}{lccccc}
  \toprule
  & & \multicolumn{2}{c}{Scene} & \multicolumn{2}{c}{Objects} \\
  \cmidrule(lr){3-4} \cmidrule(lr){5-6}
  & Frozen\,[\%]\down & D-L1\,[cm]\down & mIoU\up & Mapped\,[\%]\up & PSNR\up \\
  \midrule
  Online, no clamp & 2.46 & 0.51 & 92.20 & 98.24 & 30.92 \\
  Online (ours) & \textbf{0.00} & \textbf{0.50} & \textbf{92.24} & 98.24 & \textbf{30.95} \\
  \midrule
  Refined, no clamp & 5.25 & 0.43 & 92.46 & 98.24 & 32.49 \\
  Refined (ours) & \textbf{0.00} & 0.43 & \textbf{92.47} & \textbf{98.54} & \textbf{32.51} \\
  \bottomrule
\end{tabular}
}
\end{table}

\subsection{Optimization Iterations}
\label{sec:suppl_refine}

\begin{figure*}[t]
  \centering
  \includegraphics[width=\textwidth]{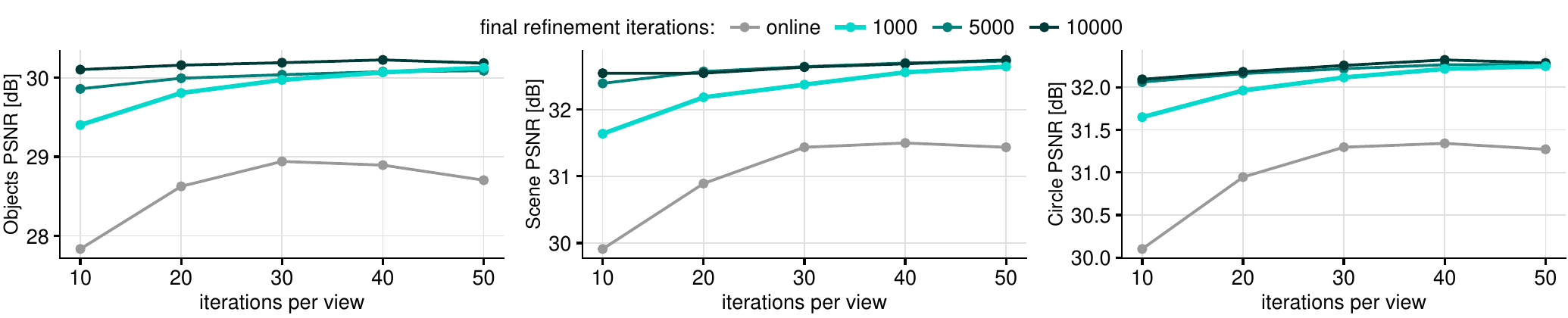}
  \caption{\textbf{Online and refinement iterations} on \texttt{room\_0}, start 0: the first 250 views of our flight, replayed with each number of iterations per view. From left: the PSNR of the objects and of the scene on our test views, and on Circle, the test views of ActiveSGM. One curve per number of refinement iterations.}
  \label{fig:suppl_iterations}
\end{figure*}

\textbf{Online.} We train our map for 50 iterations after each view. \cref{fig:suppl_iterations} compares 10 to 50 iterations on \texttt{room\_0} from start 0, on the same views. We replay the first 250 views of our flight with each number of iterations, and refine the map for 0 to {$10^4$} iterations. The refinement can make up for few online iterations only with many more refinement iterations. With 10 online iterations, the refinement needs {$10^4$} iterations to reach the quality of 50 online iterations and 1000 refinement iterations.

\textbf{Final refinement.} We refine every map built with our system for 1000 iterations after the flight. As shown in \cref{fig:suppl_iterations}, with 50 online iterations, {$10^4$} refinement iterations add little over 1000. Across all the flights, they change the scene PSNR of every method that uses our map by at most 0.22\,dB.

\section{Evaluation Details}
\label{sec:suppl_eval}

\subsection{Starts}
\label{sec:suppl_starts}

All active methods start from three poses per scene, numbered from 0. Start 0 is the first pose of ActiveSGM. We sample the other two inside the room, each as far as possible on the floor plan from the starts already chosen. Each active method thus has 24 runs on Replica and 15 on Matterport3D.

\subsection{Test Views}
\label{sec:suppl_views}

\begin{figure*}[p]
  \centering
  \includegraphics[width=\textwidth]{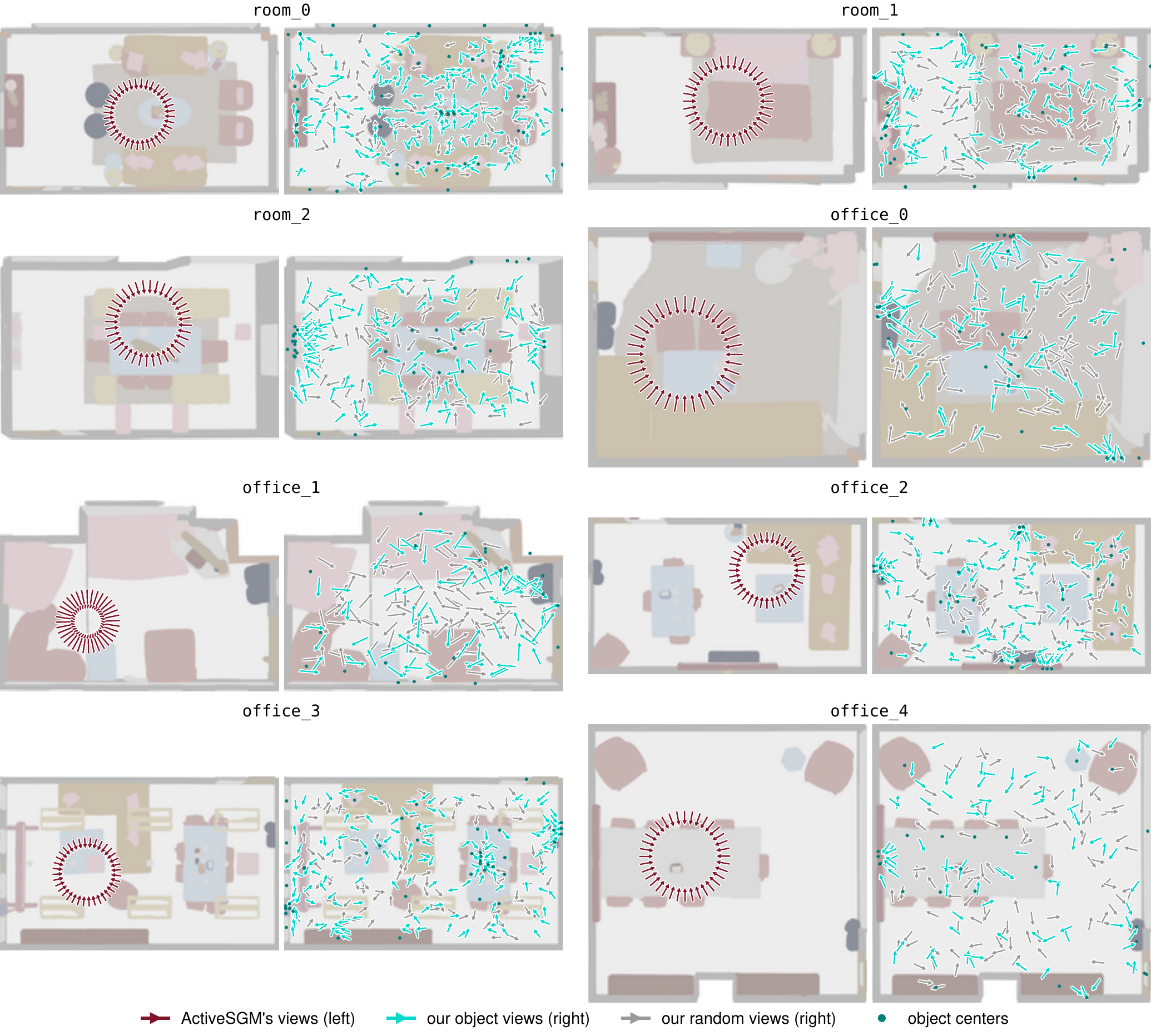}
  \caption{\textbf{The two test sets on Replica, from above,} without the ceiling. Left of each scene: Circle, the 36 test views of ActiveSGM. Right: our test views, up to three per object (teal), aimed at the object center (dot, for the objects below 2\,m), and 100 random views (gray). Each arrow starts at a camera and points along its viewing direction on the floor plan, without the pitch, with a fixed length of 0.3\,m.}
  \label{fig:suppl_test_views_replica}
\end{figure*}

\begin{figure*}[p]
  \centering
  \includegraphics[width=\textwidth]{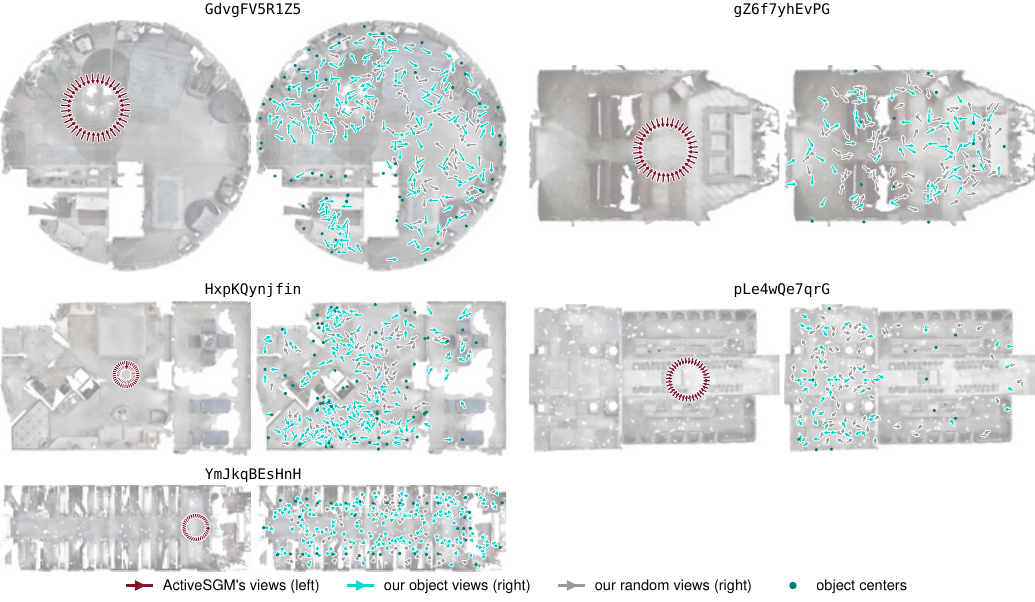}
  \caption{\textbf{The two test sets on Matterport3D, from above,} with the mesh up to 2\,m above the floor. Left of each scene: Circle, the 36 test views of ActiveSGM. Right: our test views, up to three per object (teal), aimed at the object center (dot, for the objects below 2\,m), and 100 random views (gray). Each arrow starts at a camera and points along its viewing direction on the floor plan, without the pitch, with a fixed length of 0.3\,m.}
  \label{fig:suppl_test_views_mp3d}
\end{figure*}

We evaluate every map on two test sets, the test views of ActiveSGM (Circle) and our test views. \cref{fig:suppl_test_views_replica,fig:suppl_test_views_mp3d} show both from above in every scene.

\textbf{Circle.} We render the 36 cameras evaluated by ActiveSGM. Its cameras lie on a circle near the center of the room, close to the recorded trajectory of ReplicaSLAM. In \texttt{room\_2}, the circle crosses a wall, and four cameras lie inside it. We replace this circle with the nearest one whose cameras are all inside the room and at least 0.3\,m from the mesh. All methods are evaluated on this corrected circle.

\textbf{Our test views} are built from the ground truth only and are the same for all methods. Each object receives up to three views at the distance at which it fills half of the image. Each view is at least 0.2\,m from the mesh, shows at least 60\% of the object, with at most 30\% of it occluded, and the views of an object are spread around it. In addition, 100 random views cover the scene. Our object views surround each object at close range and the random views spread over the whole room. \cref{tab:suppl_views} reports the counts per scene. A few objects have no valid view. These are fragments of the annotation with almost no area, flat objects on walls, and, on Matterport3D, large furniture in narrow spaces, which no camera at 0.2\,m from the mesh sees without occlusion. These objects count in the 3D metrics (mapped, accuracy, and completion), but not in the metrics on images and classes, which need a view.

\begin{table}[t]
  \centering
  \caption{\textbf{Our test views} per scene: the number of objects, of objects in at least one view, and of views, the 100 random ones included.}
  \label{tab:suppl_views}
  \sametablesize{%
  \begin{tabular}{lccc|lccc}
    \toprule
    Replica~\cite{straub2019arxiv} & Objects & In a view & Views & Matterport3D~\cite{chang20173dv} & Objects & In a view & Views \\
    \midrule
    \texttt{room\_0} & 74 & 72 & 314 & \texttt{GdvgFV5R1Z5} & 63 & 62 & 284 \\
    \texttt{room\_1} & 45 & 43 & 229 & \texttt{gZ6f7yhEvPG} & 21 & 21 & 163 \\
    \texttt{room\_2} & 52 & 51 & 252 & \texttt{HxpKQynjfin} & 77 & 63 & 276 \\
    \texttt{office\_0} & 35 & 35 & 202 & \texttt{pLe4wQe7qrG} & 21 & 20 & 157 \\
    \texttt{office\_1} & 29 & 27 & 181 & \texttt{YmJkqBEsHnH} & 85 & 75 & 313 \\
    \texttt{office\_2} & 43 & 42 & 226 & & & & \\
    \texttt{office\_3} & 63 & 57 & 265 & & & & \\
    \texttt{office\_4} & 31 & 30 & 190 & & & & \\
    \midrule
    Total & 372 & 357 & 1859 & Total & 267 & 241 & 1193 \\
    \bottomrule
  \end{tabular}}
\end{table}

\subsection{Metrics}
\label{sec:suppl_metrics}

\textbf{Scene.} We compute PSNR, MS-SSIM, and LPIPS on the whole image, and D-L1 on the pixels with a valid ground-truth depth. As in ActiveSGM~\cite{chen2025neurips}, accuracy is the mean distance from the Gaussian centers to the mesh, and completion the share of the mesh within 5\,cm of a Gaussian center.

\textbf{Objects.} The object metrics do not use the instances of the map, so that maps with classes only are evaluated in the same way. For images, we render the whole map and compute PSNR and D-L1 on the visible ground-truth mask of the object, and MS-SSIM and LPIPS on its bounding box, in the views that show at least 100 of its pixels with at most 10\% of them hidden by the mesh. Completion compares the mesh of the object with all the Gaussians. Accuracy uses the Gaussians whose nearest ground-truth surface within 5\,cm belongs to the object, so it does not penalize the parts that a method leaves unmapped. Top-1 is the fraction of the pixels of the object rendered with its class. The size of an object is the largest side of its bounding box: small below 0.3\,m, medium up to 1\,m, and large above.

\textbf{Semantics.} The mIoU of the tables follows ActiveSGM and SGS-SLAM~\cite{li2024eccv}. In each test view, the rendered class is selected only among the classes present in the ground truth of that view, and the IoU is averaged over these classes and then over the views. The per-scene tables also report $\mathrm{mIoU}_\mathrm{all}$, where the class is selected among all the classes and the IoU is averaged over the classes present in the prediction or in the ground truth. This metric is stricter, since it gives the method no knowledge of the classes in the view. For our map, we normalize the evidence of the candidate classes of each Gaussian to sum to one, without the {$e_0$} of Eq.~\mref{eq:label_probability} of the paper, so that we render our map and that of ActiveSGM alike.

\section{Baselines}
\label{sec:suppl_baselines}

\subsection{ActiveSGM}
\label{sec:suppl_activesgm}

We run the released code of ActiveSGM. \cref{tab:suppl_activesgm} compares our rerun from its own start with the results of its paper. The rerun explores for as many steps as in its paper. On Replica, its released configuration follows the exploration with 200 refinement steps that revisit earlier poses, which we do not count as views. When we build our map along its trajectory, we cut the trajectory at our stop. Its exploration ends before our stop in two runs on Matterport3D, hence the fewer views of ActiveSGM{$^\dagger$} there.

\begin{table}[t]
  \centering
  \caption{\textbf{ActiveSGM in its paper and in our rerun,} from its own start and on its test views. On Matterport3D, its paper reports an average IoU, next to which we report our {$\mathrm{mIoU}_\mathrm{all}$}. D-L1 and Acc. in cm, Comp. in \%.}
  \label{tab:suppl_activesgm}
  \sametablesize{%
  \begin{tabular}{lccccccc}
    \toprule
    & PSNR\up & MS-SSIM\up & LPIPS\down & D-L1\down & Acc.\down & Comp.\up & mIoU\up \\
    \midrule
    \multicolumn{8}{l}{\emph{Replica~\cite{straub2019arxiv}, 8 scenes}} \\
    Paper~\cite{chen2025neurips} & 30.61 & 0.96 & 0.14 & 1.36 & 1.19 & 96.68 & 84.89 \\
    Rerun & 31.73 & 0.97 & 0.11 & 1.12 & 1.23 & 97.01 & 84.90 \\
    \midrule
    \multicolumn{8}{l}{\emph{Matterport3D~\cite{chang20173dv}, 5 houses}} \\
    Paper~\cite{chen2025neurips} & 26.15 & 0.92 & 0.26 & 3.76 & 1.56 & 97.35 & 55.77 \\
    Rerun & 25.88 & 0.92 & 0.27 & 3.27 & 1.90 & 95.04 & 59.73 \\
    \bottomrule
  \end{tabular}}
\end{table}

\subsection{ActiveGAMER}
\label{sec:suppl_activegamer}

ActiveGAMER~\cite{chen2025cvpr}, by the authors of ActiveSGM, plans on the same SplaTAM map, without semantics. We run its released code with our three starts and our camera. We evaluate its map as that of ActiveSGM, without class scores, so it has no mIoU and top-1. As for ActiveSGM, its views end with its exploration, which ends before our stop in one run on Matterport3D.

\subsection{MAGICIAN}
\label{sec:suppl_magician}

The code of MAGICIAN does not include the Replica scenes, and its Matterport3D scenes are rescaled versions of the houses, two of them stretched along one axis, with pose grids defined by hand for each house. We thus run its official code and weights on our meshes, so that its trajectories can be replayed in our frame without distorting the viewing directions. It renders $1200\times680$ frames with its own $60^\circ$ vertical field of view, about $91^\circ$ horizontally.

On Matterport3D, it finds no candidate view before our stop in 3 of the 15 runs. Along the other 12, which have exactly our views, our map reaches a scene PSNR of 24.64\,dB and maps 77.7\% of the objects, against 27.43\,dB and 91.7\% along our flight.

\subsection{ReplicaSLAM}
\label{sec:suppl_passive}

ReplicaSLAM is the recorded trajectory of the Replica sequences of iMAP~\cite{sucar2021iccv}. Our map receives as many of its views as our flight from start 0, spread evenly over the whole trajectory. Our flight from start 0 has slightly more views than the mean over our three starts, so this comparison does not favor us.

\subsection{\texorpdfstring{\rthree{}}{R3CON}}
\label{sec:suppl_r3recon}

\rthree{}~\cite{jin2026eccv} plans without a radiance field. We run its released code with our starts, our camera, and our budget. While every other planner moves one step at a time and captures a view at each step, \rthree{} selects its next view anywhere in the scene, however far, and flies to it around obstacles.

\FloatBarrier
\section{Additional Results}
\label{sec:suppl_results}

The tables below use the runs of Tabs.~\mref{tab:comparison_with_state_of_the_art_methods} and~\mref{tab:effect_of_the_view_selection} of the paper, in two blocks. The first block contains the full systems, each with its own map and number of views. In the second block ({$^\dagger$}), we build our map along each trajectory and evaluate it at the view where our flight from the same start stops, so that only the views differ. We rank each block separately. Values are the mean and standard deviation over the three starts, except for ReplicaSLAM and SGS-SLAM, which have one trajectory per scene. D-L1 and Acc. are in cm, Comp. and Mapped in \%.

\subsection{\texorpdfstring{Our Map along the Full Trajectory of ActiveSGM}{Our Map along the Full Trajectory of ActiveSGM}}
\label{sec:suppl_activesgm_full}

In Tab.~\mref{tab:effect_of_the_view_selection} of the paper, we evaluate ActiveSGM{$^\dagger$} at our stop. Here we instead build our map along the full trajectory of ActiveSGM, refinement included, from start 0 on Replica (\cref{tab:suppl_asg_full}). From the same views, our map reconstructs the scene and the objects better than that of ActiveSGM. Our flight reaches a similar quality with about a quarter of the views and maps more objects.

\begin{table}[t]
  \centering
  \caption{\textbf{Our map along the full trajectory of ActiveSGM} on Replica, start 0, mean over the eight scenes. ActiveSGM: its own map, with the views of its exploration. ActiveSGM{$^\dagger$}: our map along all its poses, the revisits of its refinement included. \mbox{\ours}: our flight at its stop.}
  \label{tab:suppl_asg_full}
  \sametablesize{%
  \begin{tabular}{lcccccccc}
  \toprule
  & & \multicolumn{4}{c}{Scene} & \multicolumn{3}{c}{Objects} \\
  \cmidrule(lr){3-6} \cmidrule(lr){7-9}
  Method & Views & PSNR\up & LPIPS\down & D-L1\down & mIoU\up & Mapped\up & PSNR\up & D-L1\down \\
  &  & [dB] & [$\times$100] & [cm] & [\%] & [\%] & [dB] & [cm] \\
  \midrule
  ActiveSGM~\cite{chen2025neurips} & 778 & 30.48 & 16.55 & 1.79 & 84.98 & 86.83 & 27.27 & 5.20 \\
  ActiveSGM$^\dagger$, whole flight & 977 & \fs{35.04} & \fs{5.99} & \fs{0.69} & \fs{92.38} & 90.78 & \fs{31.59} & \fs{2.48} \\
  \ours & 257 & 34.58 & 6.77 & 0.72 & 91.65 & \fs{93.11} & 31.00 & 2.94 \\
  \bottomrule
\end{tabular}
}
\end{table}

\subsection{Quality as the Views Grow}
\label{sec:suppl_curves}

\begin{figure}[t]
  \centering
  \includegraphics[width=\linewidth]{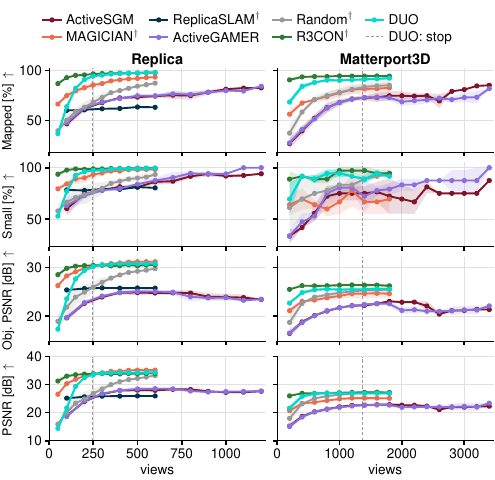}
  \caption{\textbf{Quality as the views grow} for every method, in the online maps. From top: objects mapped, small objects mapped, object PSNR, and scene PSNR. Mean and standard deviation over three starts. {$^\dagger$}: our map along the trajectory of the method. Dashed: our mean stop.}
  \label{fig:suppl_curves}
\end{figure}

\cref{fig:suppl_curves} reports the quality of the online maps of every method, before the final refinement, as the number of views grows. Each curve averages the flights still running and ends with the longest one. The view selection matters most with few views, and Random{$^\dagger$} approaches our scene PSNR only near the cap. Since even a few of the views of ReplicaSLAM{$^\dagger$} cover most of the room, its curve stays almost flat. MAGICIAN{$^\dagger$} starts higher because its grid cells are farther apart than our steps, so it initially travels about twice as far. \rthree{}$^\dagger$ starts higher for the same reason, since it flies to each view anywhere in the scene. Since \rthree{} has no stopping rule, we fly it to the cap, like our flights. ActiveSGM and ActiveGAMER are read from their own checkpoints, every 100 views, and their flights end with their own exploration, so their curves average only the flights still running.

\subsection{\texorpdfstring{\rthree{}}{R3CON}}
\label{sec:suppl_r3recon_results}

\cref{tab:suppl_r3recon} compares our map along the trajectory of \rthree{} with our flight, at the same number of views and at the same distance flown. At the same number of views, its trajectory is better on most scene metrics and on the objects, and ours on the semantics, but its path is about 1.7 times ours on both datasets. To compare the two planners at the same motion, we also cut its trajectory at the view where it has flown as far as our flight at our stop, and we refine and evaluate the map as in the paper. It reaches this distance with about half of our views. On Replica, our flight then has a higher scene PSNR, a lower scene depth error, and a higher mIoU and top-1. The objects are close. Both map 93.4\% of them with a similar PSNR, and \rthree{} has a slightly lower object depth error.

\begin{table}[t]
  \centering
  \caption{\textbf{Comparison with {\rthree{}}{$^\dagger$},} our map along its trajectory, at our number of views and at our distance flown, where we cut its trajectory. Path in m. Mean and standard deviation over three starts. Best of each pair: \fstswatch.}
  \label{tab:suppl_r3recon}
  \sametablesize{\begin{tabular}{lccccccccc}
  \toprule
  & Views & Path\down & PSNR\up & D-L1\down & mIoU\up & Mapped\up & Obj.\ PSNR\up & Obj.\ D-L1\down & Top-1\up \\
  &  & [m] & [dB] & [cm] & [\%] & [\%] & [dB] & [cm] & [\%] \\
  \midrule
  \multicolumn{10}{l}{\emph{Replica~\cite{straub2019arxiv}, same number of views}} \\
  \rthree{}$^\dagger$~\cite{jin2026eccv} & 248 & 115.8 & \fs{34.73{\scriptsize$\pm$0.35}} & 0.70{\scriptsize$\pm$0.15} & 90.70{\scriptsize$\pm$0.33} & \fs{96.07{\scriptsize$\pm$0.95}} & \fs{31.54{\scriptsize$\pm$0.19}} & \fs{1.83{\scriptsize$\pm$0.21}} & 91.62{\scriptsize$\pm$0.41} \\
  \ours & 248 & 69.3 & 34.51{\scriptsize$\pm$0.26} & \fs{0.67{\scriptsize$\pm$0.06}} & \fs{91.68{\scriptsize$\pm$0.07}} & 93.42{\scriptsize$\pm$0.94} & 31.09{\scriptsize$\pm$0.26} & 2.49{\scriptsize$\pm$0.39} & \fs{92.96{\scriptsize$\pm$0.08}} \\
  \multicolumn{10}{l}{\emph{Replica~\cite{straub2019arxiv}, same distance flown}} \\
  \rthree{}$^\dagger$~\cite{jin2026eccv} & 130 & 69.1 & 33.98{\scriptsize$\pm$0.29} & 0.88{\scriptsize$\pm$0.15} & 90.95{\scriptsize$\pm$0.14} & 93.37{\scriptsize$\pm$1.13} & 30.95{\scriptsize$\pm$0.16} & \fs{2.37{\scriptsize$\pm$0.07}} & 91.66{\scriptsize$\pm$0.35} \\
  \ours & 248 & 69.3 & \fs{34.51{\scriptsize$\pm$0.26}} & \fs{0.67{\scriptsize$\pm$0.06}} & \fs{91.68{\scriptsize$\pm$0.07}} & \fs{93.42{\scriptsize$\pm$0.94}} & \fs{31.09{\scriptsize$\pm$0.26}} & 2.49{\scriptsize$\pm$0.39} & \fs{92.96{\scriptsize$\pm$0.08}} \\
  \midrule
  \multicolumn{10}{l}{\emph{Matterport3D~\cite{chang20173dv}, same number of views}} \\
  \rthree{}$^\dagger$~\cite{jin2026eccv} & 1362 & 618.7 & \fs{28.04{\scriptsize$\pm$0.19}} & \fs{2.12{\scriptsize$\pm$0.07}} & 69.43{\scriptsize$\pm$0.57} & \fs{94.35{\scriptsize$\pm$0.27}} & \fs{27.18{\scriptsize$\pm$0.28}} & \fs{5.75{\scriptsize$\pm$0.19}} & 78.63{\scriptsize$\pm$0.78} \\
  \ours & 1362 & 339.2 & 27.62{\scriptsize$\pm$0.28} & 2.23{\scriptsize$\pm$0.24} & \fs{70.53{\scriptsize$\pm$0.32}} & 91.50{\scriptsize$\pm$1.20} & 26.35{\scriptsize$\pm$0.24} & 7.46{\scriptsize$\pm$0.79} & \fs{78.86{\scriptsize$\pm$0.63}} \\
  \multicolumn{10}{l}{\emph{Matterport3D~\cite{chang20173dv}, same distance flown}} \\
  \rthree{}$^\dagger$~\cite{jin2026eccv} & 687 & 339.0 & 27.49{\scriptsize$\pm$0.32} & 2.47{\scriptsize$\pm$0.27} & 69.72{\scriptsize$\pm$1.03} & \fs{93.26{\scriptsize$\pm$0.24}} & \fs{26.78{\scriptsize$\pm$0.35}} & \fs{6.10{\scriptsize$\pm$0.38}} & \fs{79.01{\scriptsize$\pm$0.98}} \\
  \ours & 1362 & 339.2 & \fs{27.62{\scriptsize$\pm$0.28}} & \fs{2.23{\scriptsize$\pm$0.24}} & \fs{70.53{\scriptsize$\pm$0.32}} & 91.50{\scriptsize$\pm$1.20} & 26.35{\scriptsize$\pm$0.24} & 7.46{\scriptsize$\pm$0.79} & 78.86{\scriptsize$\pm$0.63} \\
  \bottomrule
\end{tabular}
}
\end{table}

\subsection{Views in Free Space}
\label{sec:suppl_views_free}

\cref{tab:suppl_views_free} measures where the views of each trajectory lie on the ground-truth mesh, in the same way for every method. We voxelize the mesh at 5\,cm, thicken it by one voxel, and flood the free space from the start of the flight. A view lies outside if the flood does not reach it, beyond the walls or inside an object. On Matterport3D, whose meshes are open, the flood can leak out of the house, so these shares can only underestimate the views outside. Since our planner measures the clearance between the centers of 5\,cm voxels, our few views with \mbox{$\rho<0.3$\,m} lie within two voxels of it, and none is closer than 0.21\,m.

\begin{table}[t]
  \centering
  \caption{\textbf{Views in free space:} the share of the views of each trajectory, read at our stop, outside the free space reachable from the start, and closer than 0.3\,m to the ground-truth mesh (\mbox{$\rho<0.3$\,m}). Mean over the scenes and the three starts.}
  \label{tab:suppl_views_free}
  \sametablesize{\begin{tabular}{lcccc}
  \toprule
  & \multicolumn{2}{c}{Replica~\cite{straub2019arxiv}} & \multicolumn{2}{c}{MP3D~\cite{chang20173dv}} \\
  \cmidrule(lr){2-3} \cmidrule(lr){4-5}
  Trajectory & Outside\down & $\rho<0.3$\,m & Outside\down & $\rho<0.3$\,m \\
  & [\%] & [\%] & [\%] & [\%] \\
  \midrule
  Random$^\dagger$ & 0.0 & 0.7 & 0.0 & 1.4 \\
  ReplicaSLAM$^\dagger$~\cite{sucar2021iccv} & 0.0 & 0.8 & -- & -- \\
  ActiveSGM$^\dagger$~\cite{chen2025neurips} & 0.1 & 3.0 & 3.9 & 27.0 \\
  ActiveGAMER$^\dagger$~\cite{chen2025cvpr} & 0.1 & 2.9 & 3.8 & 28.1 \\
  MAGICIAN$^\dagger$~\cite{li2026cvpr} & 2.6 & 16.6 & 0.9 & 14.1 \\
  \rthree{}$^\dagger$~\cite{jin2026eccv} & 1.4 & 35.1 & 1.8 & 31.8 \\
  \ours & 0.0 & 0.8 & 0.0 & 5.2 \\
  \bottomrule
\end{tabular}
}
\end{table}

\subsection{The Signals over the Flight}
\label{sec:suppl_signals}

\begin{figure}[t]
  \centering
  \includegraphics[width=\linewidth]{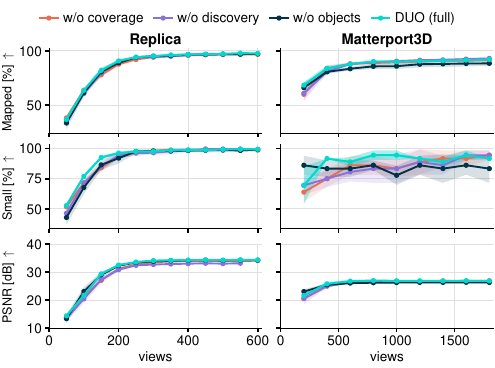}
  \caption{\textbf{The signals over the flight:} our system without one signal at a time, in the online maps. From top: objects mapped, small objects mapped, and scene PSNR. Mean and standard deviation over three starts.}
  \label{fig:suppl_ablation}
\end{figure}

\cref{fig:suppl_ablation} shows the effect of each signal over the flight, on the online maps of the ablation study (Tab.~\mref{tab:ablation_study} of the paper). With the objects signal, our planner maps the small objects earlier on Replica, where the variant without it catches up after about 250 views, and maps more of them on Matterport3D from 400 views on. With the coverage signal, it maps more objects on Replica in the first 200 views and keeps a higher scene PSNR over the whole flight. Without the discovery signal, the scene quality is lower on both datasets. The flight is longer on Replica, while on Matterport3D it stops earlier, once the object classes observed so far are closed.

The stopping rule trades some quality for a much shorter flight. On Replica, our flights end after 248 views on average instead of 600. The scene PSNR decreases from 35.61 to 34.51\,dB, and the mapped objects from 97.8\% to 93.4\%.

\subsection{Runtime}
\label{sec:suppl_runtime}

As shown in \cref{tab:suppl_runtime}, our whole run is the shortest of the timed methods on both scenes, since it stops after fewer views. We run each method alone on the machine. For ActiveSGM and ActiveGAMER, we count the views until the end of their exploration. Their remaining steps refine the map from earlier poses and take most of their total time, 51 of 84\,min for ActiveSGM on \texttt{room\_0}, and 24 of 28 and 104 of 113\,min for ActiveGAMER. After each view, the released code of MAGICIAN computes the coverage of the ground-truth surface for its own evaluation. Its planner does not use this coverage, so we disable it in the timed runs. The trajectory stays the same.

\begin{table}[t]
  \centering
  \caption{\textbf{Runtime and memory} of one flight. s/view: time per view in seconds, during the flight. Total: the whole run, refinement included. VRAM: peak, simulator included.}
  \label{tab:suppl_runtime}
  \sametablesize{%
  \begin{tabular}{lcccccccc}
    \toprule
    & \multicolumn{4}{c}{Replica~\cite{straub2019arxiv} (\texttt{room\_0})} & \multicolumn{4}{c}{MP3D~\cite{chang20173dv} (\texttt{gZ6f7yhEvPG})} \\
    \cmidrule(lr){2-5} \cmidrule(lr){6-9}
    Method & Views & s/view & Total & VRAM & Views & s/view & Total & VRAM \\
    \midrule
    ActiveSGM~\cite{chen2025neurips} & 1126 & 1.63 & 84\,min & 22.60\,GB & 1738 & 1.72 & 53\,min & 23.44\,GB \\
    ActiveGAMER~\cite{chen2025cvpr} & 1013 & 0.20 & 28\,min & 15.83\,GB & 1714 & 0.28 & 113\,min & 10.81\,GB \\
    MAGICIAN~\cite{li2026cvpr} & 600 & 7.46 & 75\,min & 12.28\,GB & 1800 & 7.59 & 228\,min & 23.42\,GB \\
    \ours & 285 & 1.84 & 10\,min & 11.36\,GB & 322 & 2.15 & 13\,min & 9.09\,GB \\
    \bottomrule
  \end{tabular}}
\end{table}

\subsection{Results by Object Size and by Scene}
\label{sec:suppl_perscene}

The remaining tables report the results of Tabs.~\mref{tab:comparison_with_state_of_the_art_methods} and~\mref{tab:effect_of_the_view_selection} of the paper in more detail. \cref{tab:suppl_sizes} splits the object metrics by the size of the objects. \cref{tab:suppl_replica_scene,tab:suppl_replica_scene_2} report the scene metrics of each scene of Replica, and \cref{tab:suppl_replica_objects,tab:suppl_replica_objects_2} the object metrics. \cref{tab:suppl_mp3d_scene,tab:suppl_mp3d_objects} report the scene and the object metrics of each house of Matterport3D.

\subsection{Qualitative Results}
\label{sec:suppl_qualitative}

\begin{figure*}[p]
  \centering
  \ifdefined\gridpw\else\newlength{\gridpw}\newlength{\gridph}\fi
\begingroup\offinterlineskip\setlength{\fboxsep}{0pt}\setlength{\fboxrule}{0.3pt}%
\sffamily\fontsize{6}{7.2}\selectfont \color[HTML]{1E2328}%
\setlength{\gridpw}{\dimexpr(\textwidth-0.16in-0.15in)/7-0.6pt\relax}%
\noindent\hspace*{0.16in}\makebox[\dimexpr1\gridpw+0.6pt+0in\relax][c]{\rule[-0.35em]{0pt}{1.4em}\begin{tabular}[b]{@{}c@{}}\strut\\Ground truth\end{tabular}}\hspace*{0.025in}\makebox[\dimexpr1\gridpw+0.6pt+0in\relax][c]{\rule[-0.35em]{0pt}{1.4em}\begin{tabular}[b]{@{}c@{}}\cite{li2024eccv}\\SGS-SLAM\end{tabular}}\hspace*{0.025in}\makebox[\dimexpr1\gridpw+0.6pt+0in\relax][c]{\rule[-0.35em]{0pt}{1.4em}\begin{tabular}[b]{@{}c@{}}\cite{chen2025neurips}\\ActiveSGM\end{tabular}}\hspace*{0.025in}\makebox[\dimexpr1\gridpw+0.6pt+0in\relax][c]{\rule[-0.35em]{0pt}{1.4em}\begin{tabular}[b]{@{}c@{}}\cite{chen2025cvpr}\\ActiveGAMER\end{tabular}}\hspace*{0.025in}\makebox[\dimexpr1\gridpw+0.6pt+0in\relax][c]{\rule[-0.35em]{0pt}{1.4em}\begin{tabular}[b]{@{}c@{}}\cite{li2026cvpr}\\MAGICIAN\smash{$^\dagger$}\end{tabular}}\hspace*{0.025in}\makebox[\dimexpr1\gridpw+0.6pt+0in\relax][c]{\rule[-0.35em]{0pt}{1.4em}\begin{tabular}[b]{@{}c@{}}\cite{jin2026eccv}\\\rthree{}\smash{$^\dagger$}\end{tabular}}\hspace*{0.025in}\makebox[\dimexpr1\gridpw+0.6pt+0in\relax][c]{\rule[-0.35em]{0pt}{1.4em}\begin{tabular}[b]{@{}c@{}}\strut\\DUO\end{tabular}}\par
\vspace{0.025in}
\noindent\hspace*{0.16in}\makebox[\dimexpr\textwidth-0.16in\relax][l]{\rule[-0.35em]{0pt}{1.4em}\texttt{room\_0}, window (view 139)}\par
\setlength{\gridph}{\dimexpr\gridpw*680/1200\relax}%
\noindent\makebox[0.16in][c]{\rotatebox{90}{\makebox[\gridph][c]{\fontsize{4.5}{5.4}\selectfont RGB}}}\hspace*{0in}\fcolorbox[HTML]{B0B5BA}{FFFFFF}{\includegraphics[width=\gridpw,height=\gridph]{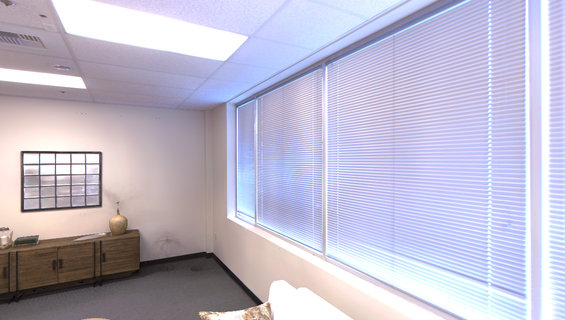}}\hspace*{0.025in}\fcolorbox[HTML]{B0B5BA}{FFFFFF}{\includegraphics[width=\gridpw,height=\gridph]{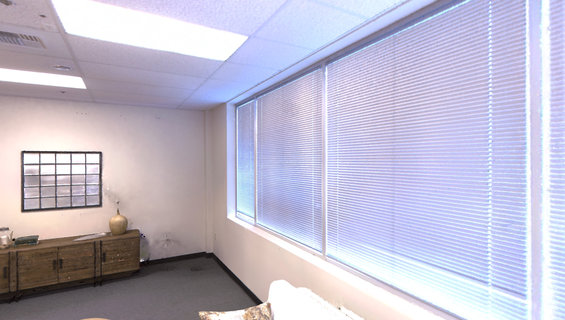}}\hspace*{0.025in}\fcolorbox[HTML]{B0B5BA}{FFFFFF}{\includegraphics[width=\gridpw,height=\gridph]{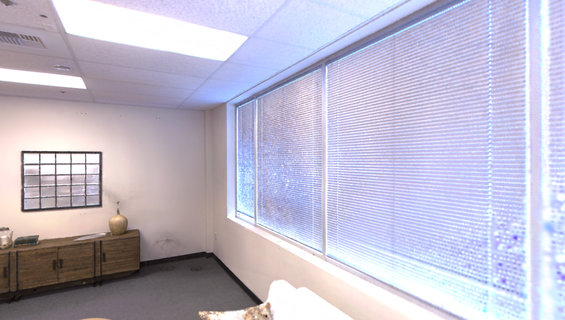}}\hspace*{0.025in}\fcolorbox[HTML]{B0B5BA}{FFFFFF}{\includegraphics[width=\gridpw,height=\gridph]{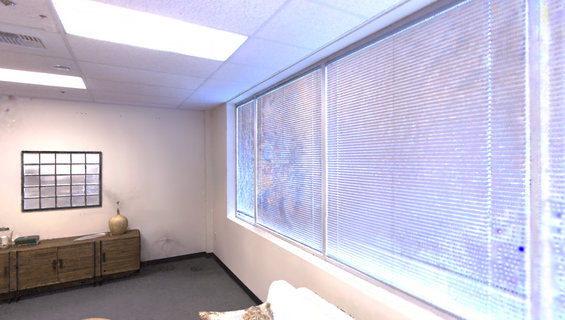}}\hspace*{0.025in}\fcolorbox[HTML]{B0B5BA}{FFFFFF}{\includegraphics[width=\gridpw,height=\gridph]{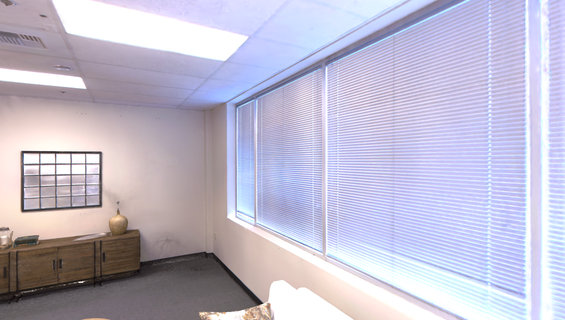}}\hspace*{0.025in}\fcolorbox[HTML]{B0B5BA}{FFFFFF}{\includegraphics[width=\gridpw,height=\gridph]{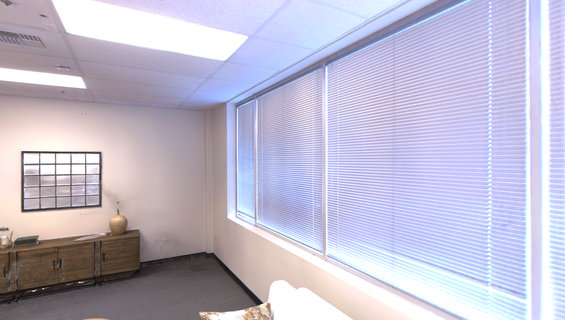}}\hspace*{0.025in}\fcolorbox[HTML]{B0B5BA}{FFFFFF}{\includegraphics[width=\gridpw,height=\gridph]{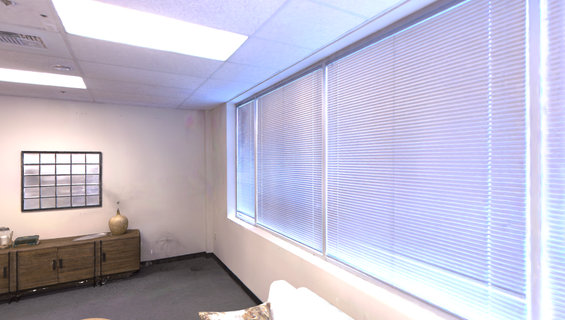}}\par
\vspace{0.025in}
\setlength{\gridph}{\dimexpr\gridpw*680/1200\relax}%
\noindent\makebox[0.16in][c]{\rotatebox{90}{\makebox[\gridph][c]{\fontsize{4.5}{5.4}\selectfont Normals}}}\hspace*{0in}\fcolorbox[HTML]{B0B5BA}{FFFFFF}{\includegraphics[width=\gridpw,height=\gridph]{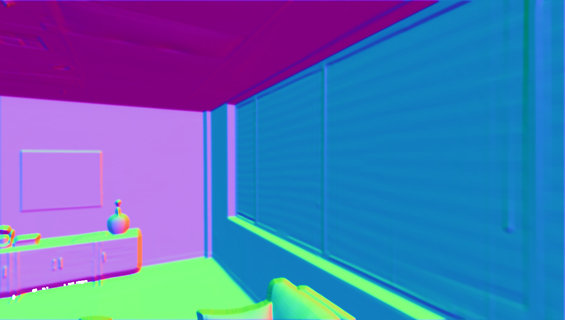}}\hspace*{0.025in}\fcolorbox[HTML]{B0B5BA}{FFFFFF}{\includegraphics[width=\gridpw,height=\gridph]{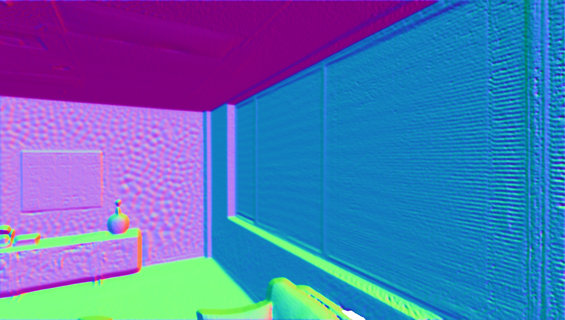}}\hspace*{0.025in}\fcolorbox[HTML]{B0B5BA}{FFFFFF}{\includegraphics[width=\gridpw,height=\gridph]{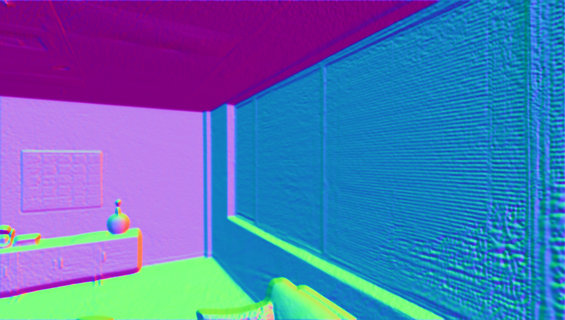}}\hspace*{0.025in}\fcolorbox[HTML]{B0B5BA}{FFFFFF}{\includegraphics[width=\gridpw,height=\gridph]{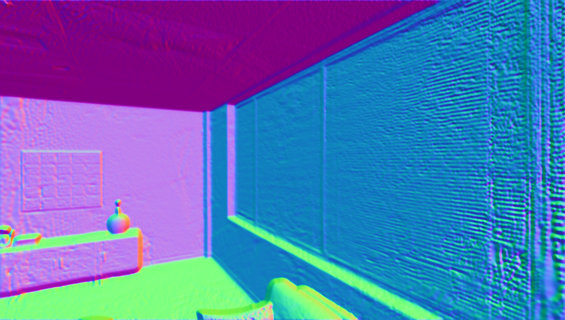}}\hspace*{0.025in}\fcolorbox[HTML]{B0B5BA}{FFFFFF}{\includegraphics[width=\gridpw,height=\gridph]{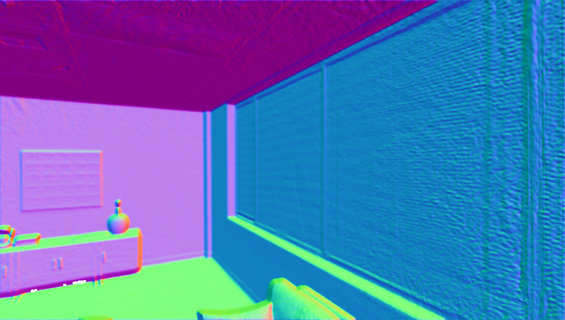}}\hspace*{0.025in}\fcolorbox[HTML]{B0B5BA}{FFFFFF}{\includegraphics[width=\gridpw,height=\gridph]{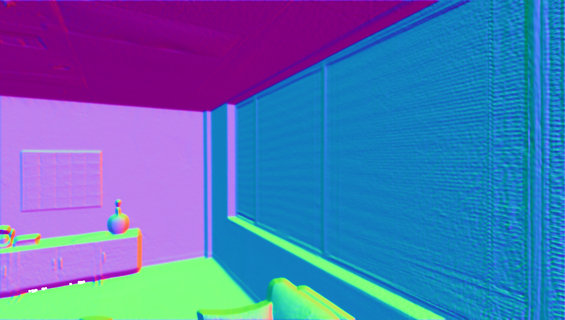}}\hspace*{0.025in}\fcolorbox[HTML]{B0B5BA}{FFFFFF}{\includegraphics[width=\gridpw,height=\gridph]{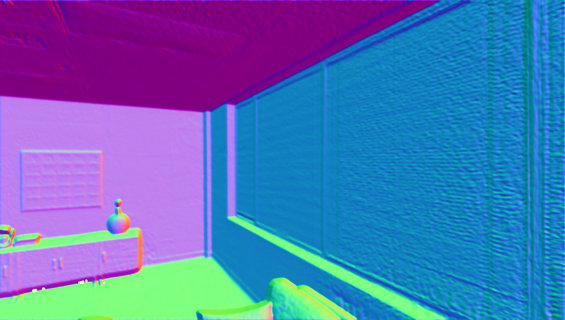}}\par
\vspace{0.025in}
\setlength{\gridph}{\dimexpr\gridpw*680/1200\relax}%
\noindent\makebox[0.16in][c]{\rotatebox{90}{\makebox[\gridph][c]{\fontsize{4.5}{5.4}\selectfont Semantics}}}\hspace*{0in}\fcolorbox[HTML]{B0B5BA}{FFFFFF}{\includegraphics[width=\gridpw,height=\gridph]{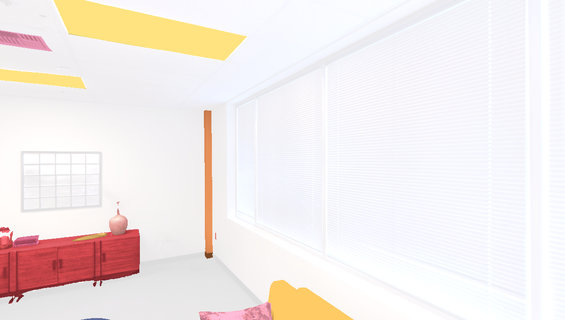}}\hspace*{0.025in}\fcolorbox[HTML]{B0B5BA}{FFFFFF}{\includegraphics[width=\gridpw,height=\gridph]{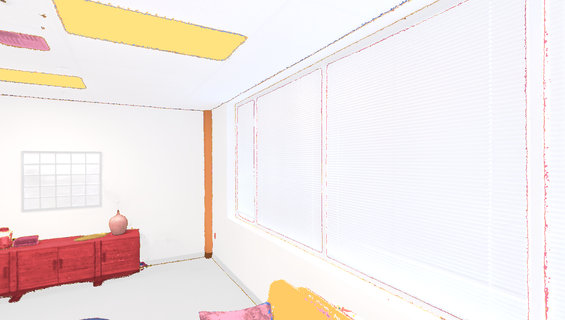}}\hspace*{0.025in}\fcolorbox[HTML]{B0B5BA}{FFFFFF}{\includegraphics[width=\gridpw,height=\gridph]{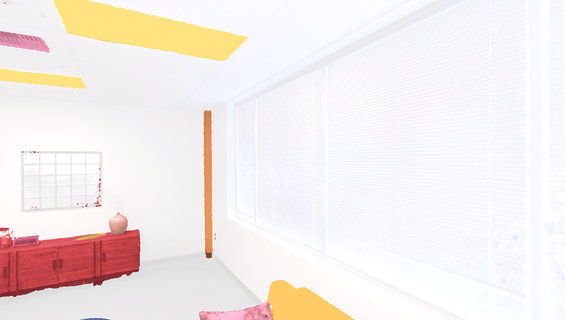}}\hspace*{0.025in}\fcolorbox[HTML]{B0B5BA}{FFFFFF}{\includegraphics[width=\gridpw,height=\gridph]{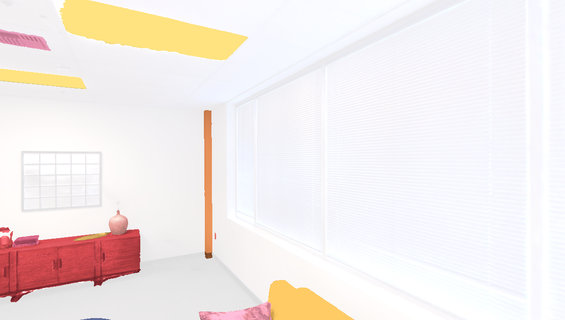}}\llap{\raisebox{\dimexpr\gridph-\height\relax}{{\setlength{\fboxsep}{0.8pt}\colorbox{white}{$\dagger$}}}}\hspace*{0.025in}\fcolorbox[HTML]{B0B5BA}{FFFFFF}{\includegraphics[width=\gridpw,height=\gridph]{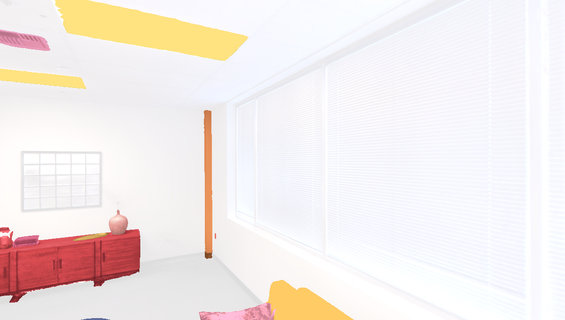}}\hspace*{0.025in}\fcolorbox[HTML]{B0B5BA}{FFFFFF}{\includegraphics[width=\gridpw,height=\gridph]{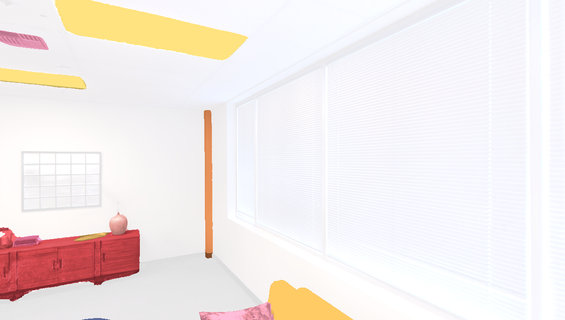}}\hspace*{0.025in}\fcolorbox[HTML]{B0B5BA}{FFFFFF}{\includegraphics[width=\gridpw,height=\gridph]{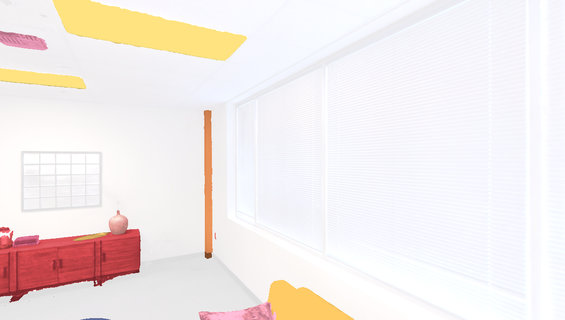}}\par
\vspace{0.12in}
\noindent\hspace*{0.16in}\makebox[\dimexpr\textwidth-0.16in\relax][l]{\rule[-0.35em]{0pt}{1.4em}\texttt{room\_1}, wall-plug (view 38)}\par
\setlength{\gridph}{\dimexpr\gridpw*680/1200\relax}%
\noindent\makebox[0.16in][c]{\rotatebox{90}{\makebox[\gridph][c]{\fontsize{4.5}{5.4}\selectfont RGB}}}\hspace*{0in}\fcolorbox[HTML]{B0B5BA}{FFFFFF}{\includegraphics[width=\gridpw,height=\gridph]{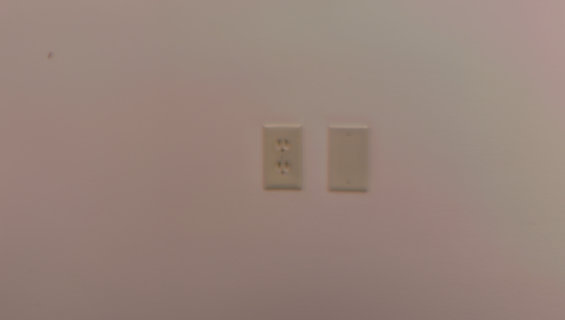}}\hspace*{0.025in}\fcolorbox[HTML]{B0B5BA}{FFFFFF}{\includegraphics[width=\gridpw,height=\gridph]{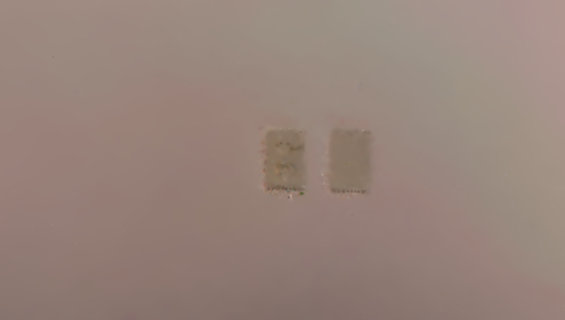}}\hspace*{0.025in}\fcolorbox[HTML]{B0B5BA}{FFFFFF}{\includegraphics[width=\gridpw,height=\gridph]{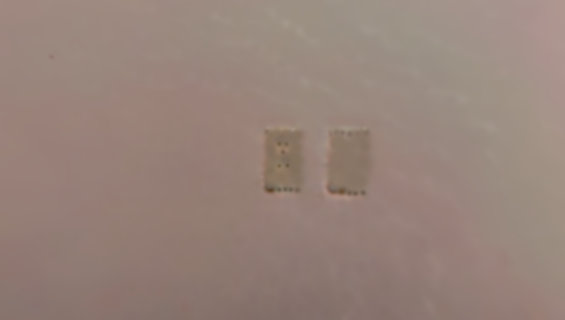}}\hspace*{0.025in}\fcolorbox[HTML]{B0B5BA}{FFFFFF}{\includegraphics[width=\gridpw,height=\gridph]{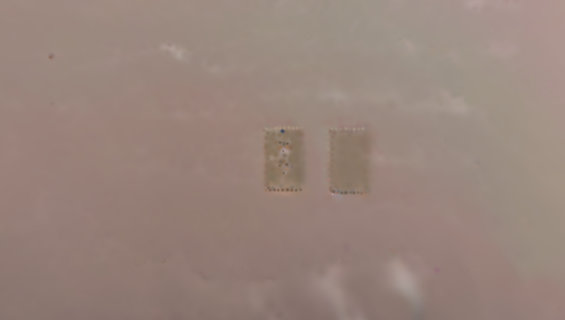}}\hspace*{0.025in}\fcolorbox[HTML]{B0B5BA}{FFFFFF}{\includegraphics[width=\gridpw,height=\gridph]{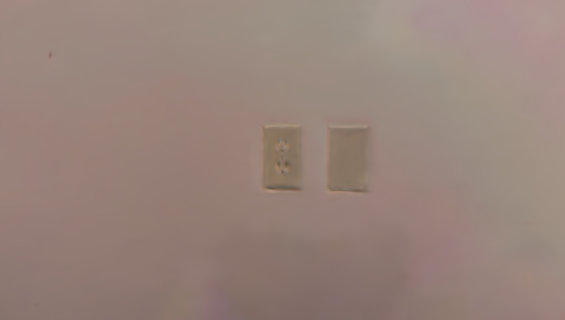}}\hspace*{0.025in}\fcolorbox[HTML]{B0B5BA}{FFFFFF}{\includegraphics[width=\gridpw,height=\gridph]{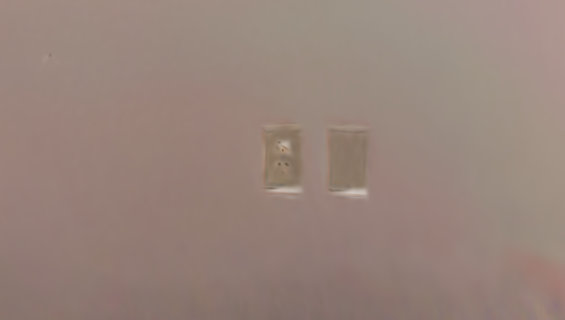}}\hspace*{0.025in}\fcolorbox[HTML]{B0B5BA}{FFFFFF}{\includegraphics[width=\gridpw,height=\gridph]{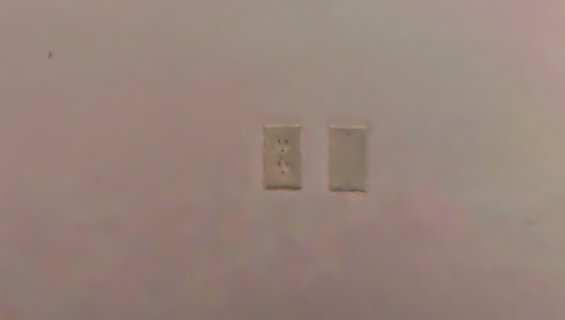}}\par
\vspace{0.025in}
\setlength{\gridph}{\dimexpr\gridpw*680/1200\relax}%
\noindent\makebox[0.16in][c]{\rotatebox{90}{\makebox[\gridph][c]{\fontsize{4.5}{5.4}\selectfont Normals}}}\hspace*{0in}\fcolorbox[HTML]{B0B5BA}{FFFFFF}{\includegraphics[width=\gridpw,height=\gridph]{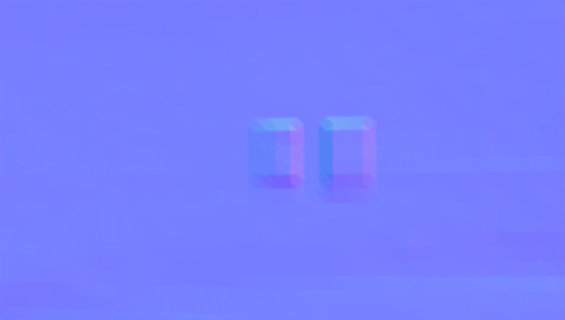}}\hspace*{0.025in}\fcolorbox[HTML]{B0B5BA}{FFFFFF}{\includegraphics[width=\gridpw,height=\gridph]{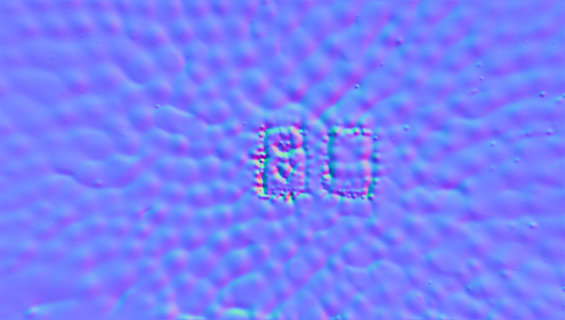}}\hspace*{0.025in}\fcolorbox[HTML]{B0B5BA}{FFFFFF}{\includegraphics[width=\gridpw,height=\gridph]{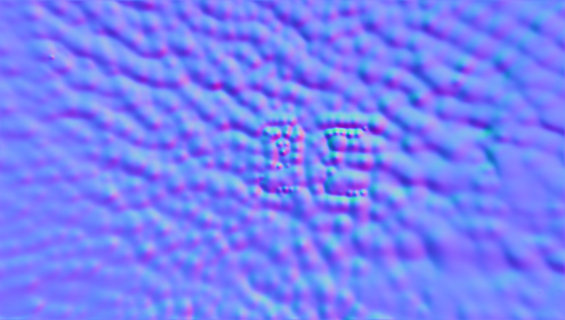}}\hspace*{0.025in}\fcolorbox[HTML]{B0B5BA}{FFFFFF}{\includegraphics[width=\gridpw,height=\gridph]{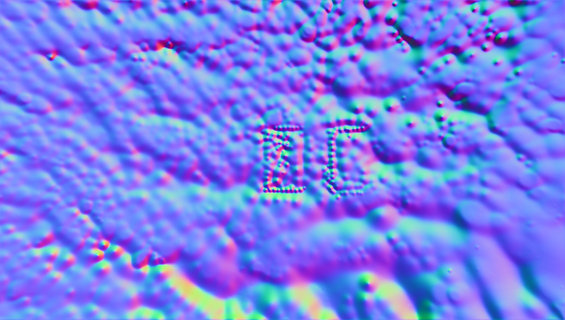}}\hspace*{0.025in}\fcolorbox[HTML]{B0B5BA}{FFFFFF}{\includegraphics[width=\gridpw,height=\gridph]{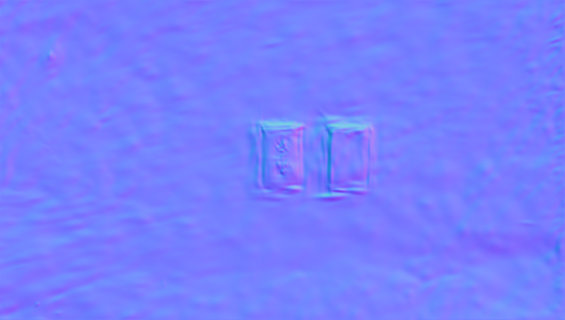}}\hspace*{0.025in}\fcolorbox[HTML]{B0B5BA}{FFFFFF}{\includegraphics[width=\gridpw,height=\gridph]{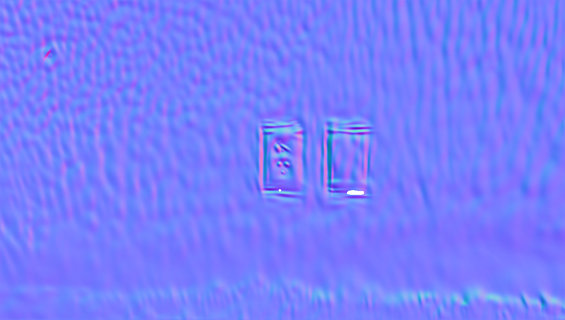}}\hspace*{0.025in}\fcolorbox[HTML]{B0B5BA}{FFFFFF}{\includegraphics[width=\gridpw,height=\gridph]{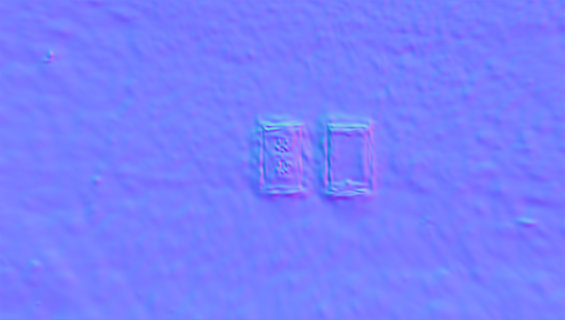}}\par
\vspace{0.025in}
\setlength{\gridph}{\dimexpr\gridpw*680/1200\relax}%
\noindent\makebox[0.16in][c]{\rotatebox{90}{\makebox[\gridph][c]{\fontsize{4.5}{5.4}\selectfont Semantics}}}\hspace*{0in}\fcolorbox[HTML]{B0B5BA}{FFFFFF}{\includegraphics[width=\gridpw,height=\gridph]{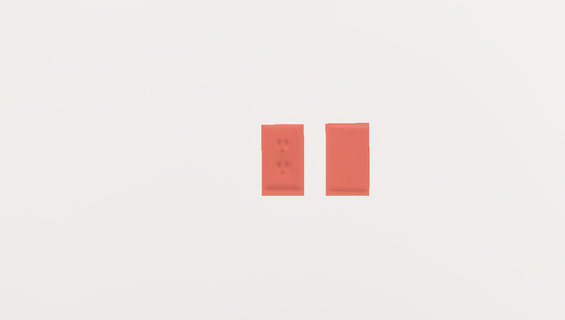}}\hspace*{0.025in}\fcolorbox[HTML]{B0B5BA}{FFFFFF}{\includegraphics[width=\gridpw,height=\gridph]{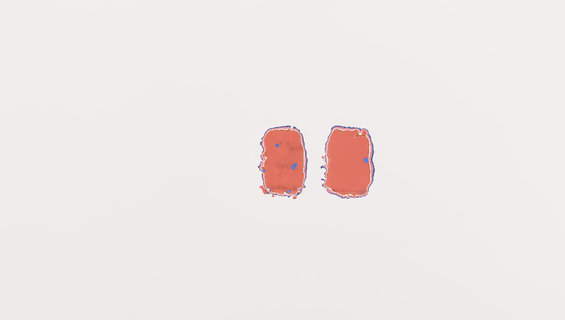}}\hspace*{0.025in}\fcolorbox[HTML]{B0B5BA}{FFFFFF}{\includegraphics[width=\gridpw,height=\gridph]{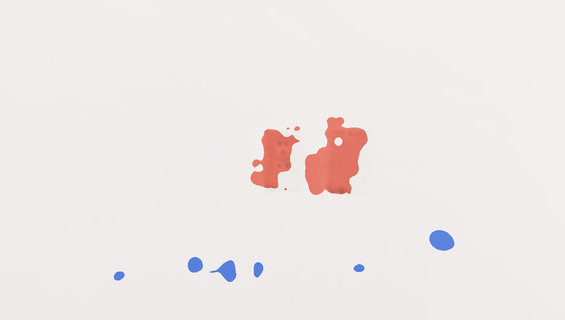}}\hspace*{0.025in}\fcolorbox[HTML]{B0B5BA}{FFFFFF}{\includegraphics[width=\gridpw,height=\gridph]{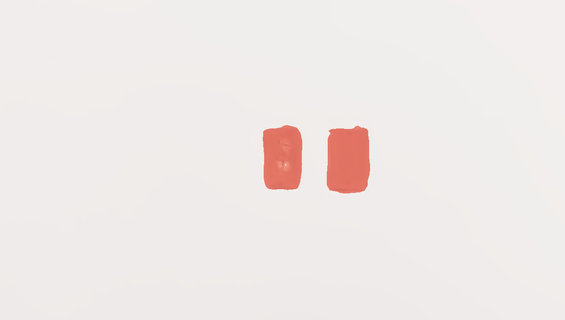}}\llap{\raisebox{\dimexpr\gridph-\height\relax}{{\setlength{\fboxsep}{0.8pt}\colorbox{white}{$\dagger$}}}}\hspace*{0.025in}\fcolorbox[HTML]{B0B5BA}{FFFFFF}{\includegraphics[width=\gridpw,height=\gridph]{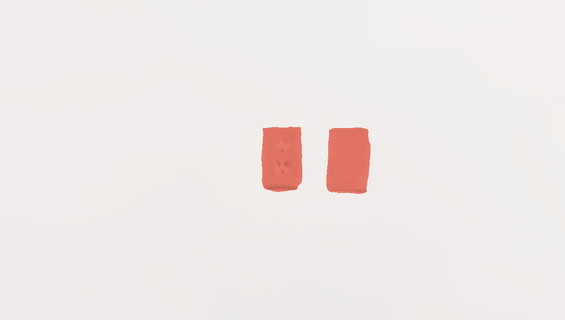}}\hspace*{0.025in}\fcolorbox[HTML]{B0B5BA}{FFFFFF}{\includegraphics[width=\gridpw,height=\gridph]{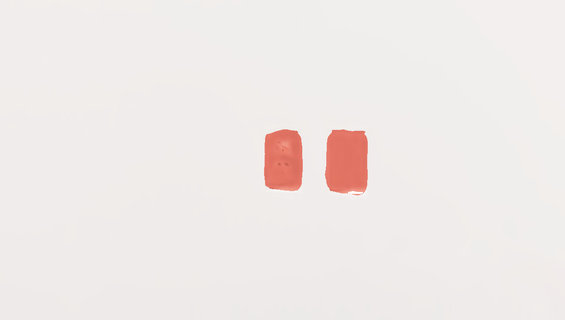}}\hspace*{0.025in}\fcolorbox[HTML]{B0B5BA}{FFFFFF}{\includegraphics[width=\gridpw,height=\gridph]{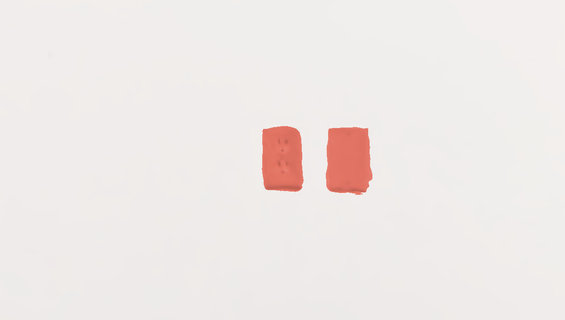}}\par
\vspace{0.12in}
\noindent\hspace*{0.16in}\makebox[\dimexpr\textwidth-0.16in\relax][l]{\rule[-0.35em]{0pt}{1.4em}\texttt{room\_2}, vase (view 67)}\par
\setlength{\gridph}{\dimexpr\gridpw*680/1200\relax}%
\noindent\makebox[0.16in][c]{\rotatebox{90}{\makebox[\gridph][c]{\fontsize{4.5}{5.4}\selectfont RGB}}}\hspace*{0in}\fcolorbox[HTML]{B0B5BA}{FFFFFF}{\includegraphics[width=\gridpw,height=\gridph]{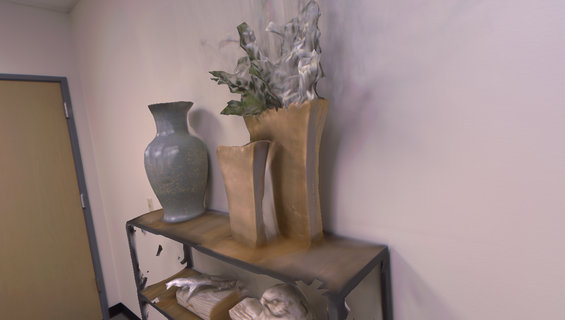}}\hspace*{0.025in}\fcolorbox[HTML]{B0B5BA}{FFFFFF}{\includegraphics[width=\gridpw,height=\gridph]{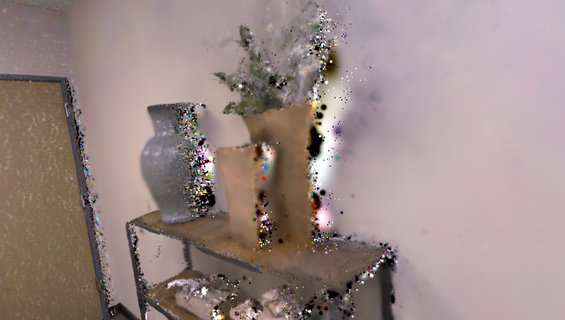}}\hspace*{0.025in}\fcolorbox[HTML]{B0B5BA}{FFFFFF}{\includegraphics[width=\gridpw,height=\gridph]{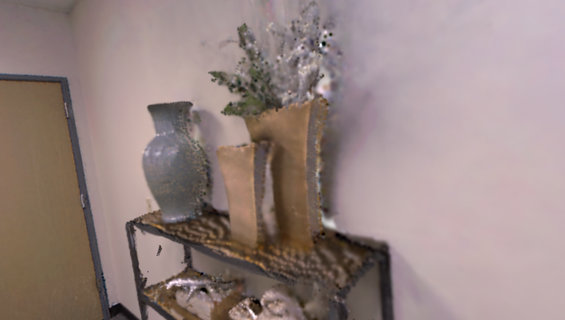}}\hspace*{0.025in}\fcolorbox[HTML]{B0B5BA}{FFFFFF}{\includegraphics[width=\gridpw,height=\gridph]{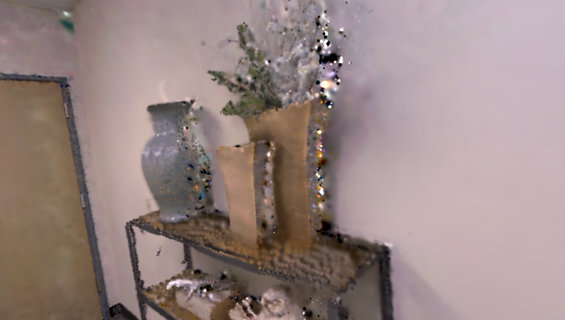}}\hspace*{0.025in}\fcolorbox[HTML]{B0B5BA}{FFFFFF}{\includegraphics[width=\gridpw,height=\gridph]{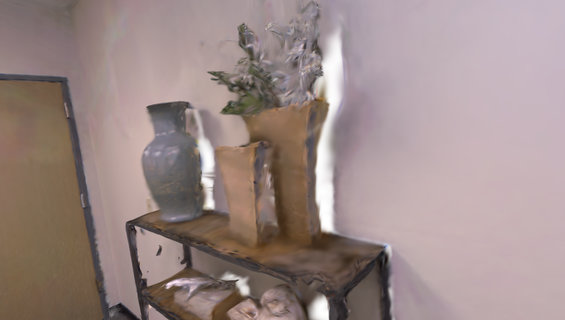}}\hspace*{0.025in}\fcolorbox[HTML]{B0B5BA}{FFFFFF}{\includegraphics[width=\gridpw,height=\gridph]{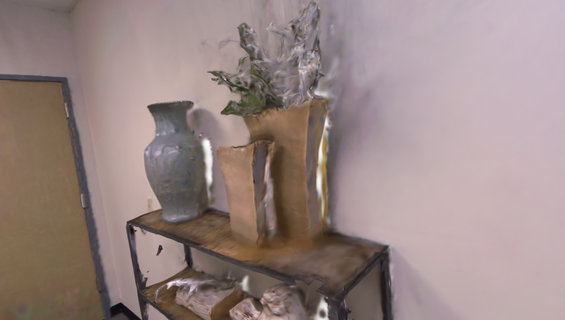}}\hspace*{0.025in}\fcolorbox[HTML]{B0B5BA}{FFFFFF}{\includegraphics[width=\gridpw,height=\gridph]{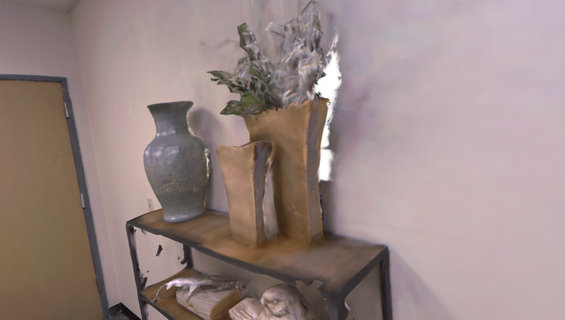}}\par
\vspace{0.025in}
\setlength{\gridph}{\dimexpr\gridpw*680/1200\relax}%
\noindent\makebox[0.16in][c]{\rotatebox{90}{\makebox[\gridph][c]{\fontsize{4.5}{5.4}\selectfont Normals}}}\hspace*{0in}\fcolorbox[HTML]{B0B5BA}{FFFFFF}{\includegraphics[width=\gridpw,height=\gridph]{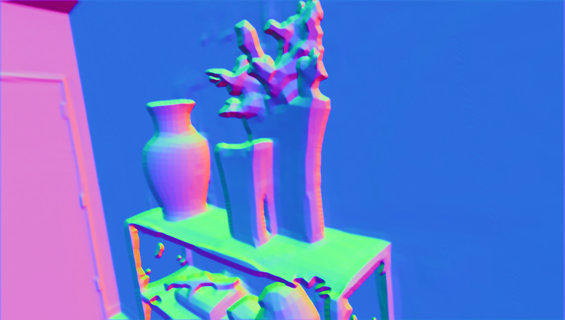}}\hspace*{0.025in}\fcolorbox[HTML]{B0B5BA}{FFFFFF}{\includegraphics[width=\gridpw,height=\gridph]{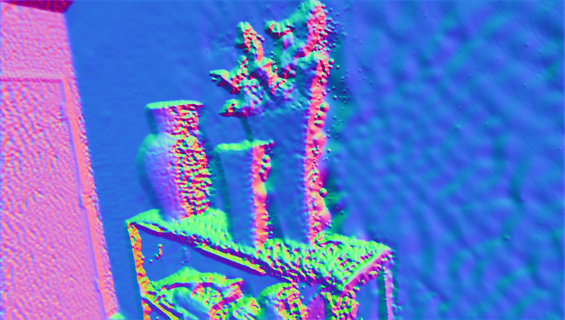}}\hspace*{0.025in}\fcolorbox[HTML]{B0B5BA}{FFFFFF}{\includegraphics[width=\gridpw,height=\gridph]{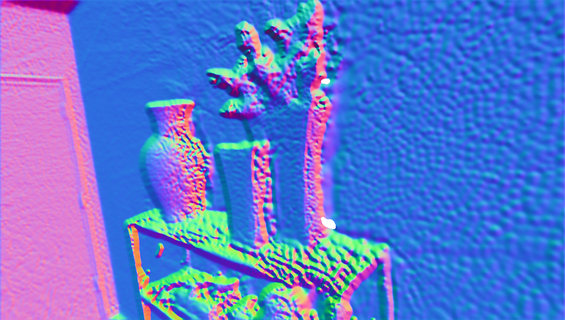}}\hspace*{0.025in}\fcolorbox[HTML]{B0B5BA}{FFFFFF}{\includegraphics[width=\gridpw,height=\gridph]{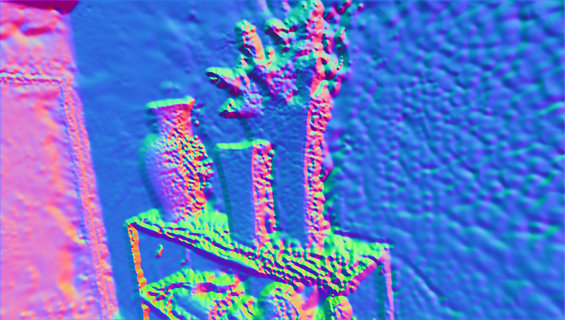}}\hspace*{0.025in}\fcolorbox[HTML]{B0B5BA}{FFFFFF}{\includegraphics[width=\gridpw,height=\gridph]{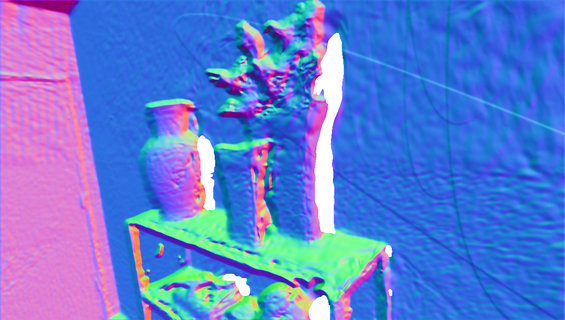}}\hspace*{0.025in}\fcolorbox[HTML]{B0B5BA}{FFFFFF}{\includegraphics[width=\gridpw,height=\gridph]{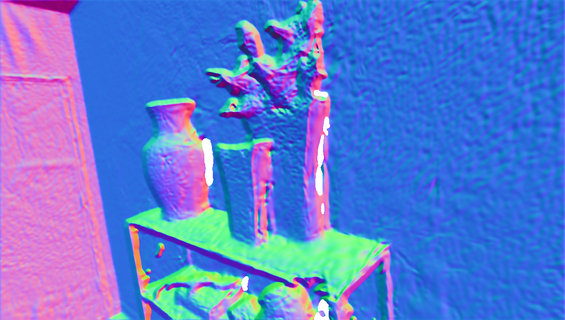}}\hspace*{0.025in}\fcolorbox[HTML]{B0B5BA}{FFFFFF}{\includegraphics[width=\gridpw,height=\gridph]{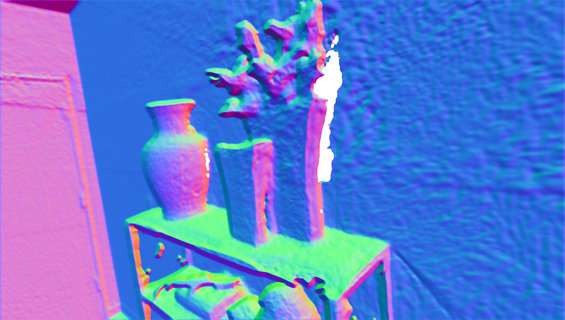}}\par
\vspace{0.025in}
\setlength{\gridph}{\dimexpr\gridpw*680/1200\relax}%
\noindent\makebox[0.16in][c]{\rotatebox{90}{\makebox[\gridph][c]{\fontsize{4.5}{5.4}\selectfont Semantics}}}\hspace*{0in}\fcolorbox[HTML]{B0B5BA}{FFFFFF}{\includegraphics[width=\gridpw,height=\gridph]{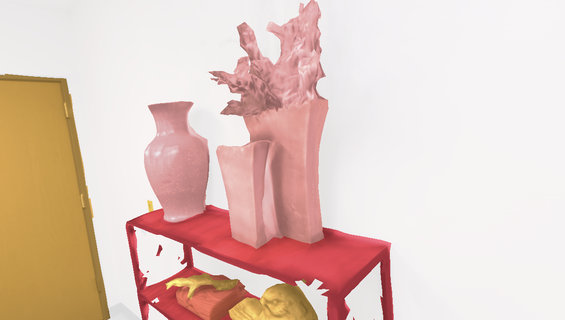}}\hspace*{0.025in}\fcolorbox[HTML]{B0B5BA}{FFFFFF}{\includegraphics[width=\gridpw,height=\gridph]{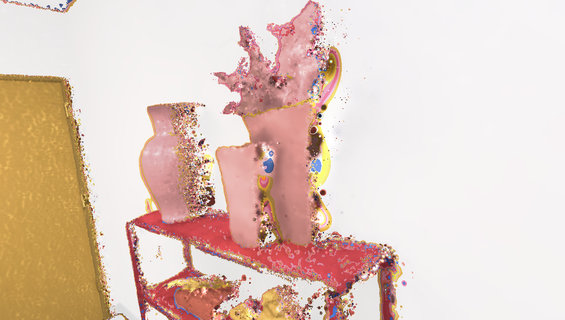}}\hspace*{0.025in}\fcolorbox[HTML]{B0B5BA}{FFFFFF}{\includegraphics[width=\gridpw,height=\gridph]{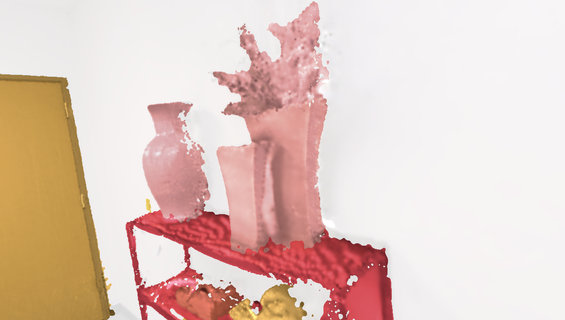}}\hspace*{0.025in}\fcolorbox[HTML]{B0B5BA}{FFFFFF}{\includegraphics[width=\gridpw,height=\gridph]{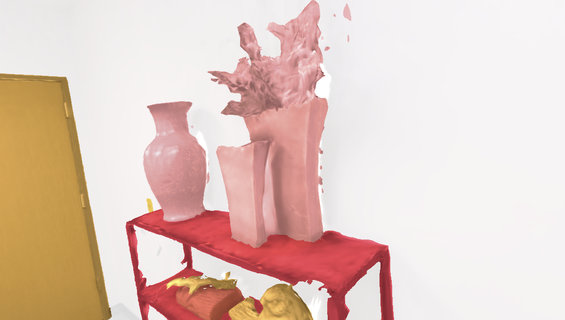}}\llap{\raisebox{\dimexpr\gridph-\height\relax}{{\setlength{\fboxsep}{0.8pt}\colorbox{white}{$\dagger$}}}}\hspace*{0.025in}\fcolorbox[HTML]{B0B5BA}{FFFFFF}{\includegraphics[width=\gridpw,height=\gridph]{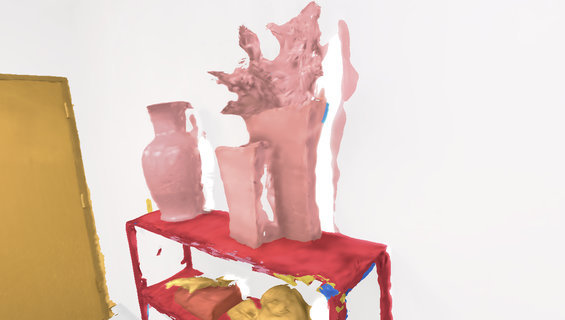}}\hspace*{0.025in}\fcolorbox[HTML]{B0B5BA}{FFFFFF}{\includegraphics[width=\gridpw,height=\gridph]{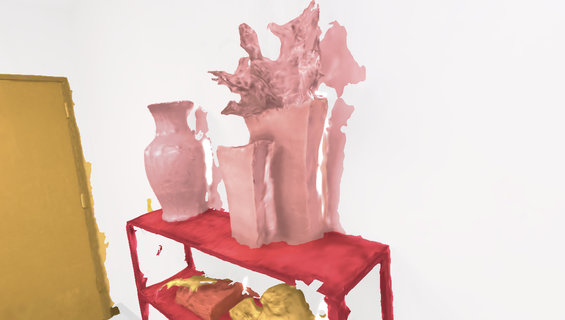}}\hspace*{0.025in}\fcolorbox[HTML]{B0B5BA}{FFFFFF}{\includegraphics[width=\gridpw,height=\gridph]{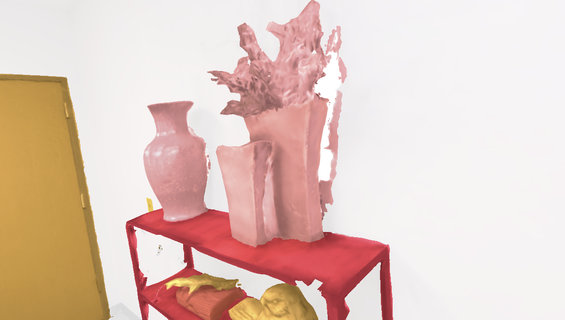}}\par
\endgroup

  \caption{\textbf{Object views on Replica} (\texttt{room\_0}, \texttt{room\_1}, and \texttt{room\_2}), in RGB, normals, and semantics. White: no surface rendered. {$^\dagger$}: our map along the trajectory of the method, also for the semantics of ActiveGAMER, which has none.}
  \label{fig:suppl_qualitative_replica_0}
\end{figure*}

\begin{figure*}[p]
  \centering
  \ifdefined\gridpw\else\newlength{\gridpw}\newlength{\gridph}\fi
\begingroup\offinterlineskip\setlength{\fboxsep}{0pt}\setlength{\fboxrule}{0.3pt}%
\sffamily\fontsize{6}{7.2}\selectfont \color[HTML]{1E2328}%
\setlength{\gridpw}{\dimexpr(\textwidth-0.16in-0.15in)/7-0.6pt\relax}%
\noindent\hspace*{0.16in}\makebox[\dimexpr1\gridpw+0.6pt+0in\relax][c]{\rule[-0.35em]{0pt}{1.4em}\begin{tabular}[b]{@{}c@{}}\strut\\Ground truth\end{tabular}}\hspace*{0.025in}\makebox[\dimexpr1\gridpw+0.6pt+0in\relax][c]{\rule[-0.35em]{0pt}{1.4em}\begin{tabular}[b]{@{}c@{}}\cite{li2024eccv}\\SGS-SLAM\end{tabular}}\hspace*{0.025in}\makebox[\dimexpr1\gridpw+0.6pt+0in\relax][c]{\rule[-0.35em]{0pt}{1.4em}\begin{tabular}[b]{@{}c@{}}\cite{chen2025neurips}\\ActiveSGM\end{tabular}}\hspace*{0.025in}\makebox[\dimexpr1\gridpw+0.6pt+0in\relax][c]{\rule[-0.35em]{0pt}{1.4em}\begin{tabular}[b]{@{}c@{}}\cite{chen2025cvpr}\\ActiveGAMER\end{tabular}}\hspace*{0.025in}\makebox[\dimexpr1\gridpw+0.6pt+0in\relax][c]{\rule[-0.35em]{0pt}{1.4em}\begin{tabular}[b]{@{}c@{}}\cite{li2026cvpr}\\MAGICIAN\smash{$^\dagger$}\end{tabular}}\hspace*{0.025in}\makebox[\dimexpr1\gridpw+0.6pt+0in\relax][c]{\rule[-0.35em]{0pt}{1.4em}\begin{tabular}[b]{@{}c@{}}\cite{jin2026eccv}\\\rthree{}\smash{$^\dagger$}\end{tabular}}\hspace*{0.025in}\makebox[\dimexpr1\gridpw+0.6pt+0in\relax][c]{\rule[-0.35em]{0pt}{1.4em}\begin{tabular}[b]{@{}c@{}}\strut\\DUO\end{tabular}}\par
\vspace{0.025in}
\noindent\hspace*{0.16in}\makebox[\dimexpr\textwidth-0.16in\relax][l]{\rule[-0.35em]{0pt}{1.4em}\texttt{office\_0}, clock (view 87)}\par
\setlength{\gridph}{\dimexpr\gridpw*680/1200\relax}%
\noindent\makebox[0.16in][c]{\rotatebox{90}{\makebox[\gridph][c]{\fontsize{4.5}{5.4}\selectfont RGB}}}\hspace*{0in}\fcolorbox[HTML]{B0B5BA}{FFFFFF}{\includegraphics[width=\gridpw,height=\gridph]{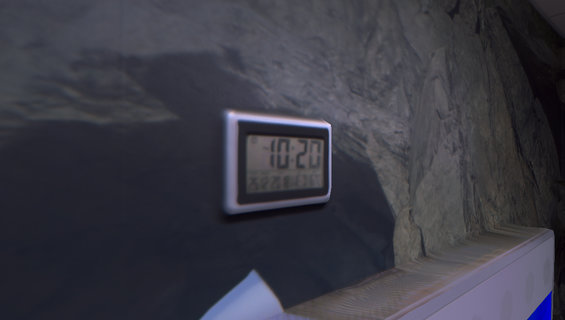}}\hspace*{0.025in}\fcolorbox[HTML]{B0B5BA}{FFFFFF}{\includegraphics[width=\gridpw,height=\gridph]{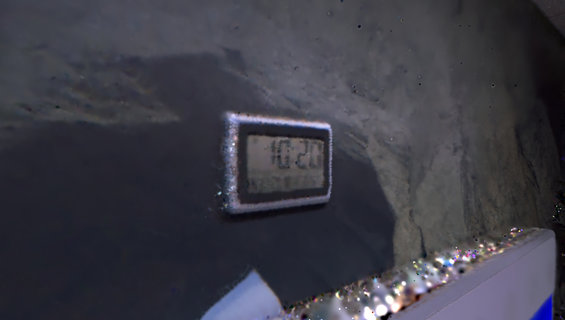}}\hspace*{0.025in}\fcolorbox[HTML]{B0B5BA}{FFFFFF}{\includegraphics[width=\gridpw,height=\gridph]{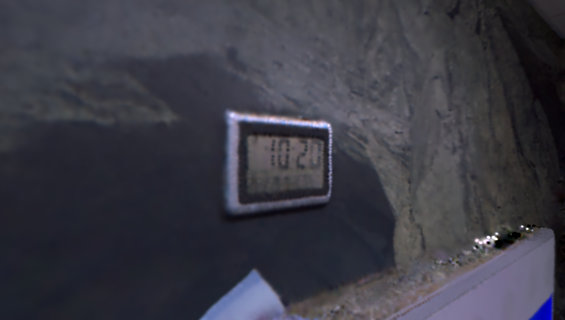}}\hspace*{0.025in}\fcolorbox[HTML]{B0B5BA}{FFFFFF}{\includegraphics[width=\gridpw,height=\gridph]{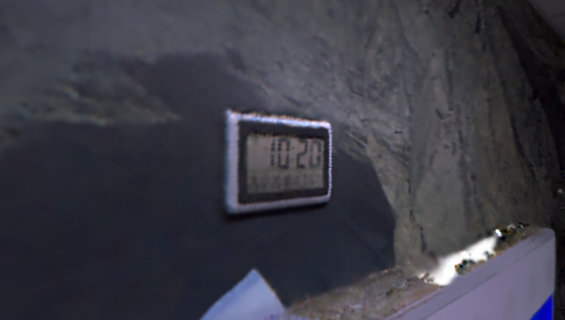}}\hspace*{0.025in}\fcolorbox[HTML]{B0B5BA}{FFFFFF}{\includegraphics[width=\gridpw,height=\gridph]{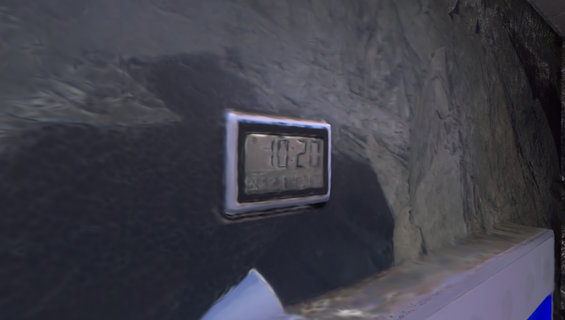}}\hspace*{0.025in}\fcolorbox[HTML]{B0B5BA}{FFFFFF}{\includegraphics[width=\gridpw,height=\gridph]{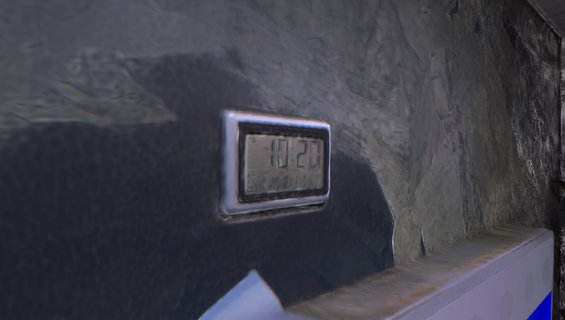}}\hspace*{0.025in}\fcolorbox[HTML]{B0B5BA}{FFFFFF}{\includegraphics[width=\gridpw,height=\gridph]{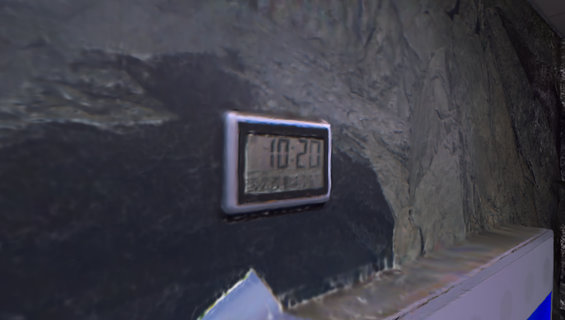}}\par
\vspace{0.025in}
\setlength{\gridph}{\dimexpr\gridpw*680/1200\relax}%
\noindent\makebox[0.16in][c]{\rotatebox{90}{\makebox[\gridph][c]{\fontsize{4.5}{5.4}\selectfont Normals}}}\hspace*{0in}\fcolorbox[HTML]{B0B5BA}{FFFFFF}{\includegraphics[width=\gridpw,height=\gridph]{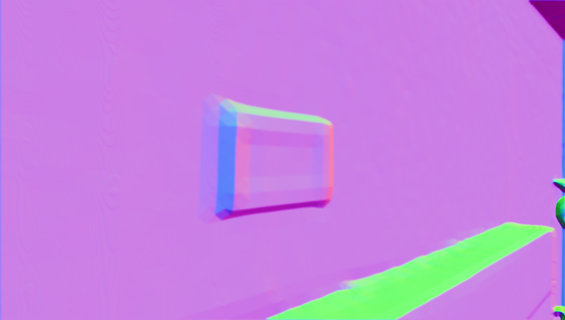}}\hspace*{0.025in}\fcolorbox[HTML]{B0B5BA}{FFFFFF}{\includegraphics[width=\gridpw,height=\gridph]{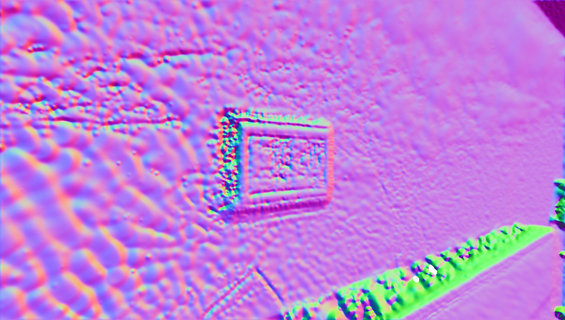}}\hspace*{0.025in}\fcolorbox[HTML]{B0B5BA}{FFFFFF}{\includegraphics[width=\gridpw,height=\gridph]{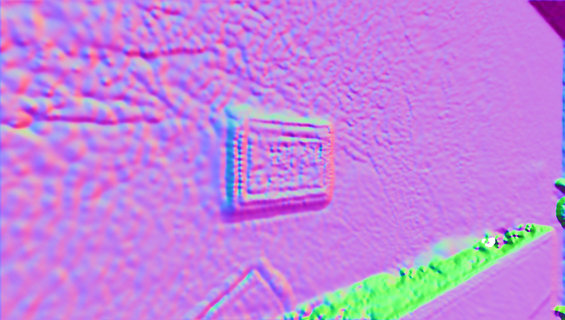}}\hspace*{0.025in}\fcolorbox[HTML]{B0B5BA}{FFFFFF}{\includegraphics[width=\gridpw,height=\gridph]{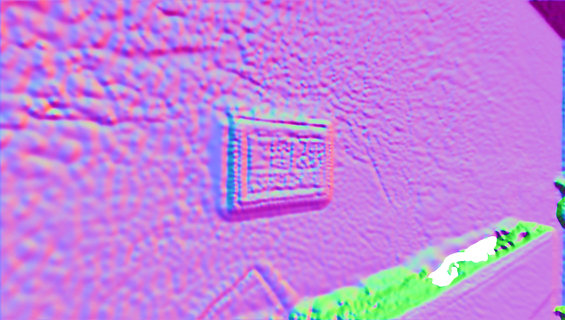}}\hspace*{0.025in}\fcolorbox[HTML]{B0B5BA}{FFFFFF}{\includegraphics[width=\gridpw,height=\gridph]{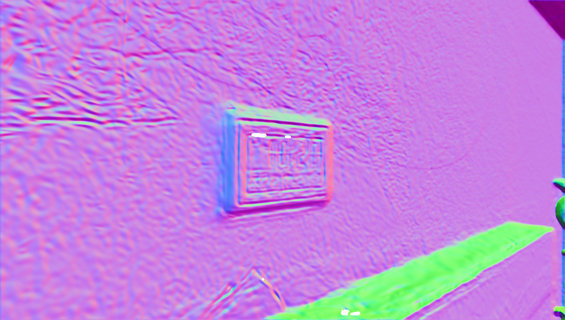}}\hspace*{0.025in}\fcolorbox[HTML]{B0B5BA}{FFFFFF}{\includegraphics[width=\gridpw,height=\gridph]{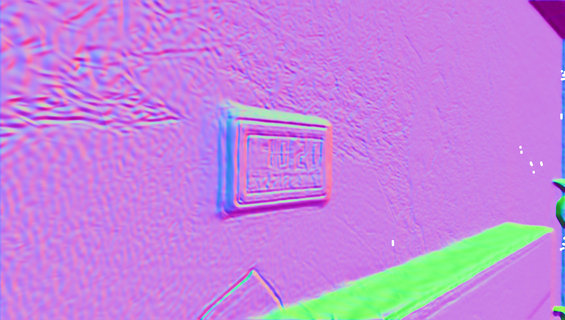}}\hspace*{0.025in}\fcolorbox[HTML]{B0B5BA}{FFFFFF}{\includegraphics[width=\gridpw,height=\gridph]{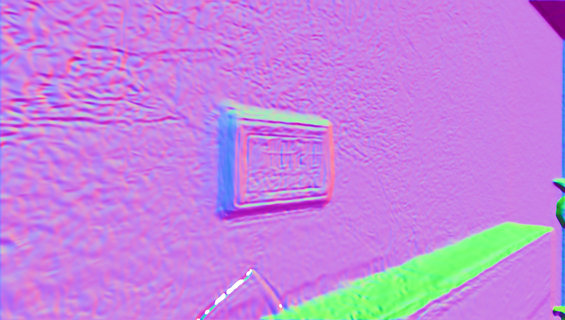}}\par
\vspace{0.025in}
\setlength{\gridph}{\dimexpr\gridpw*680/1200\relax}%
\noindent\makebox[0.16in][c]{\rotatebox{90}{\makebox[\gridph][c]{\fontsize{4.5}{5.4}\selectfont Semantics}}}\hspace*{0in}\fcolorbox[HTML]{B0B5BA}{FFFFFF}{\includegraphics[width=\gridpw,height=\gridph]{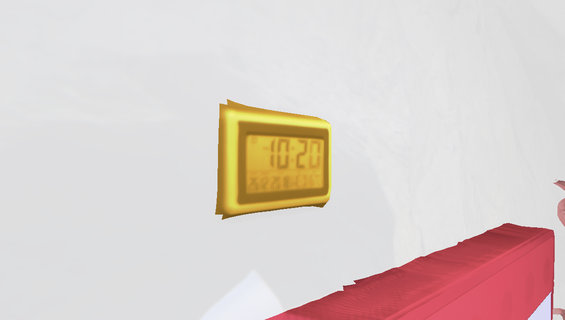}}\hspace*{0.025in}\fcolorbox[HTML]{B0B5BA}{FFFFFF}{\includegraphics[width=\gridpw,height=\gridph]{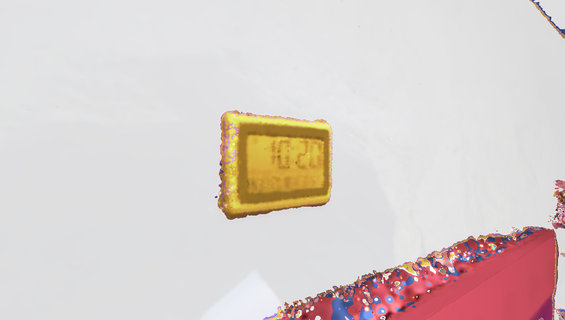}}\hspace*{0.025in}\fcolorbox[HTML]{B0B5BA}{FFFFFF}{\includegraphics[width=\gridpw,height=\gridph]{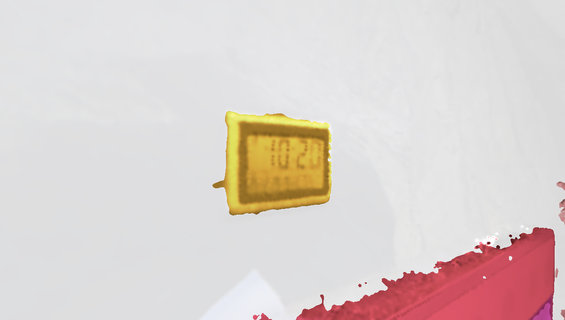}}\hspace*{0.025in}\fcolorbox[HTML]{B0B5BA}{FFFFFF}{\includegraphics[width=\gridpw,height=\gridph]{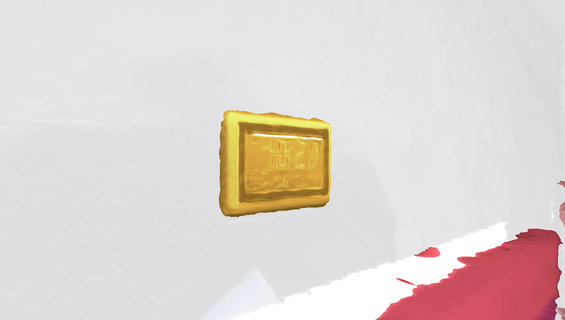}}\llap{\raisebox{\dimexpr\gridph-\height\relax}{{\setlength{\fboxsep}{0.8pt}\colorbox{white}{$\dagger$}}}}\hspace*{0.025in}\fcolorbox[HTML]{B0B5BA}{FFFFFF}{\includegraphics[width=\gridpw,height=\gridph]{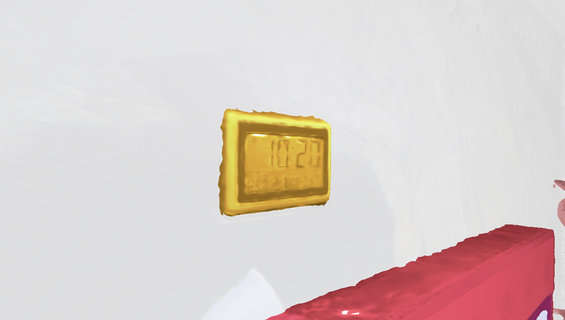}}\hspace*{0.025in}\fcolorbox[HTML]{B0B5BA}{FFFFFF}{\includegraphics[width=\gridpw,height=\gridph]{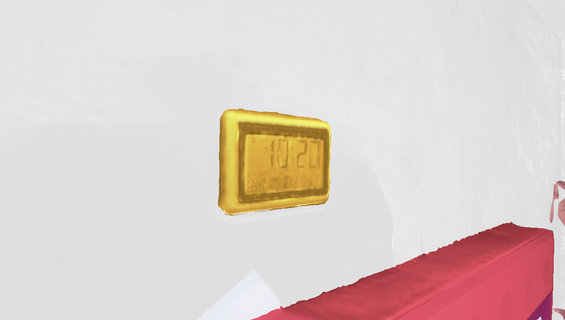}}\hspace*{0.025in}\fcolorbox[HTML]{B0B5BA}{FFFFFF}{\includegraphics[width=\gridpw,height=\gridph]{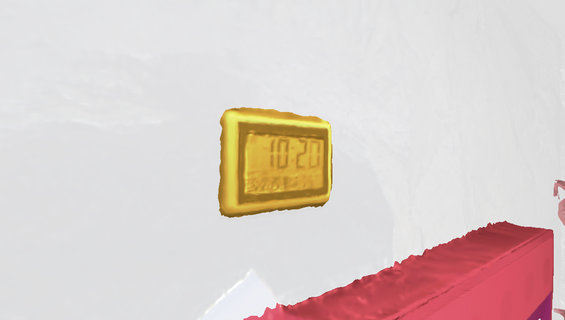}}\par
\vspace{0.12in}
\noindent\hspace*{0.16in}\makebox[\dimexpr\textwidth-0.16in\relax][l]{\rule[-0.35em]{0pt}{1.4em}\texttt{office\_1}, blanket (view 50)}\par
\setlength{\gridph}{\dimexpr\gridpw*680/1200\relax}%
\noindent\makebox[0.16in][c]{\rotatebox{90}{\makebox[\gridph][c]{\fontsize{4.5}{5.4}\selectfont RGB}}}\hspace*{0in}\fcolorbox[HTML]{B0B5BA}{FFFFFF}{\includegraphics[width=\gridpw,height=\gridph]{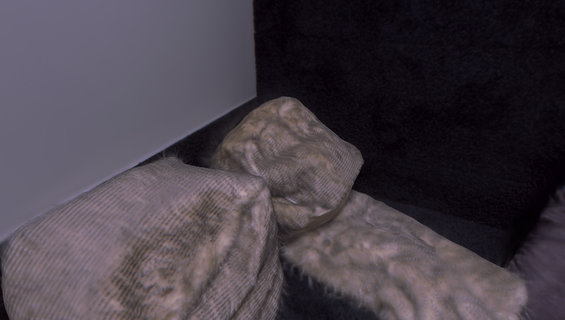}}\hspace*{0.025in}\fcolorbox[HTML]{B0B5BA}{FFFFFF}{\includegraphics[width=\gridpw,height=\gridph]{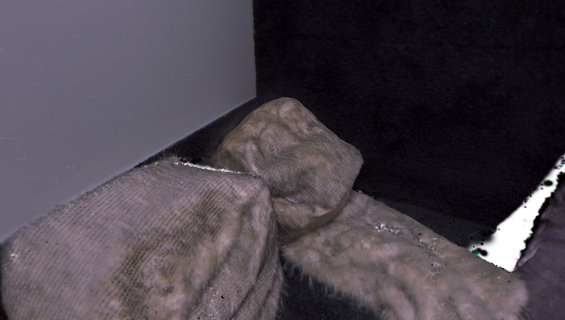}}\hspace*{0.025in}\fcolorbox[HTML]{B0B5BA}{FFFFFF}{\includegraphics[width=\gridpw,height=\gridph]{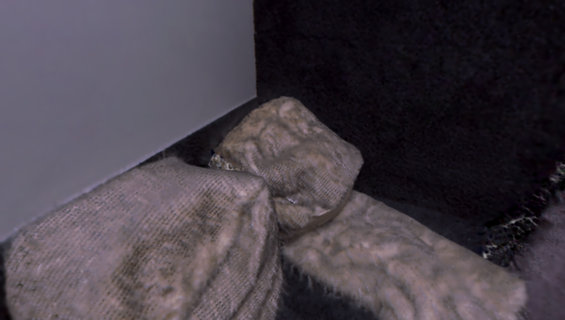}}\hspace*{0.025in}\fcolorbox[HTML]{B0B5BA}{FFFFFF}{\includegraphics[width=\gridpw,height=\gridph]{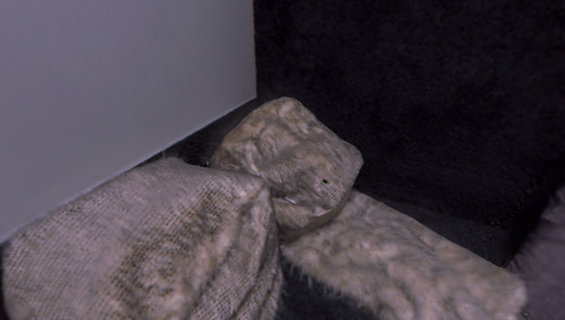}}\hspace*{0.025in}\fcolorbox[HTML]{B0B5BA}{FFFFFF}{\includegraphics[width=\gridpw,height=\gridph]{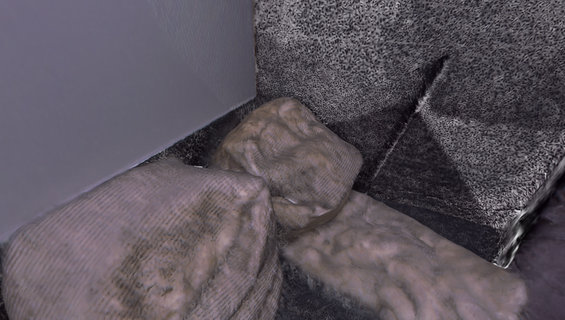}}\hspace*{0.025in}\fcolorbox[HTML]{B0B5BA}{FFFFFF}{\includegraphics[width=\gridpw,height=\gridph]{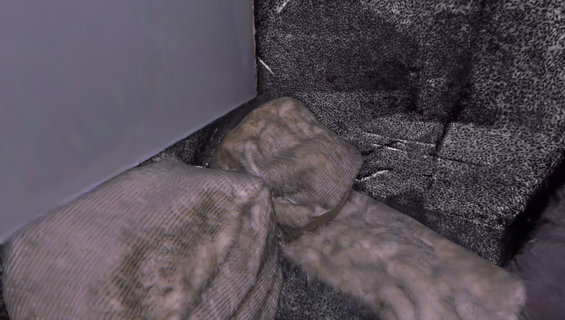}}\hspace*{0.025in}\fcolorbox[HTML]{B0B5BA}{FFFFFF}{\includegraphics[width=\gridpw,height=\gridph]{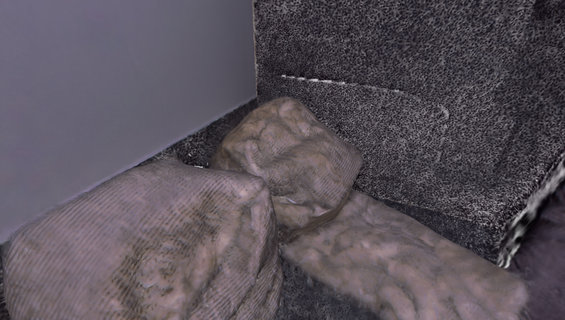}}\par
\vspace{0.025in}
\setlength{\gridph}{\dimexpr\gridpw*680/1200\relax}%
\noindent\makebox[0.16in][c]{\rotatebox{90}{\makebox[\gridph][c]{\fontsize{4.5}{5.4}\selectfont Normals}}}\hspace*{0in}\fcolorbox[HTML]{B0B5BA}{FFFFFF}{\includegraphics[width=\gridpw,height=\gridph]{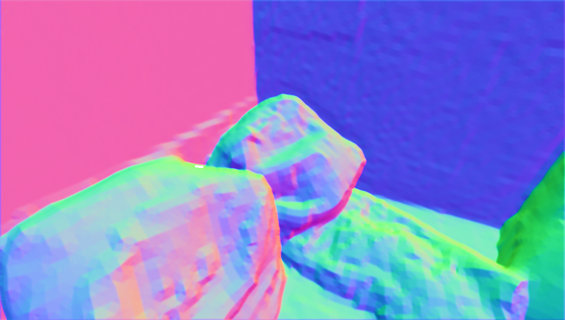}}\hspace*{0.025in}\fcolorbox[HTML]{B0B5BA}{FFFFFF}{\includegraphics[width=\gridpw,height=\gridph]{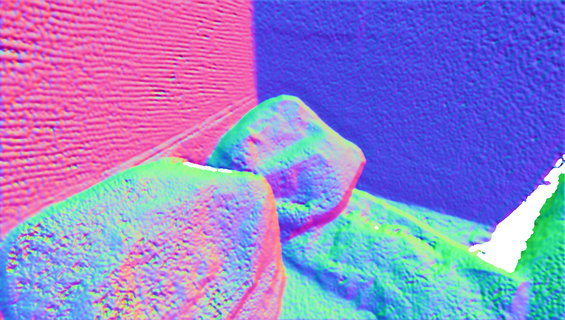}}\hspace*{0.025in}\fcolorbox[HTML]{B0B5BA}{FFFFFF}{\includegraphics[width=\gridpw,height=\gridph]{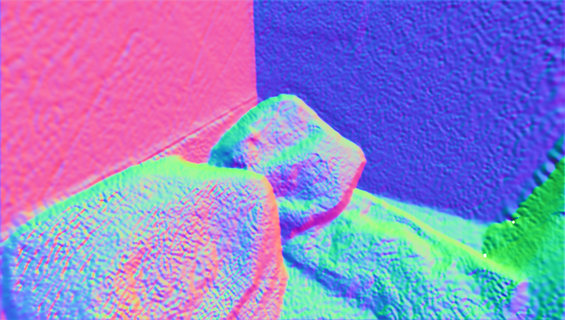}}\hspace*{0.025in}\fcolorbox[HTML]{B0B5BA}{FFFFFF}{\includegraphics[width=\gridpw,height=\gridph]{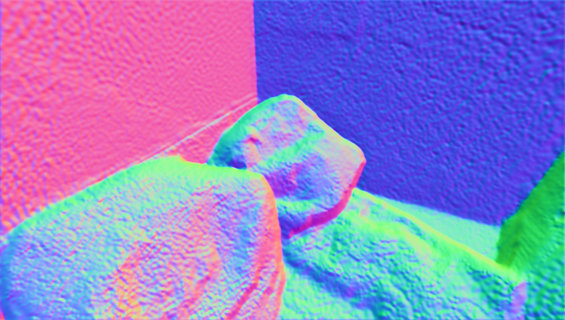}}\hspace*{0.025in}\fcolorbox[HTML]{B0B5BA}{FFFFFF}{\includegraphics[width=\gridpw,height=\gridph]{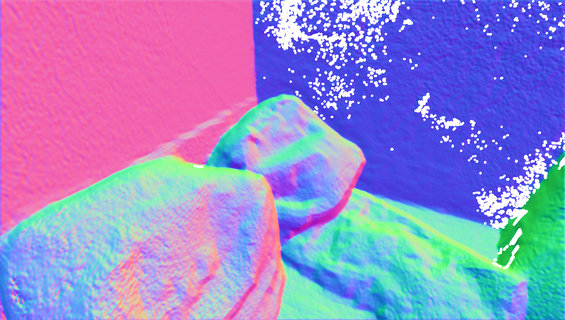}}\hspace*{0.025in}\fcolorbox[HTML]{B0B5BA}{FFFFFF}{\includegraphics[width=\gridpw,height=\gridph]{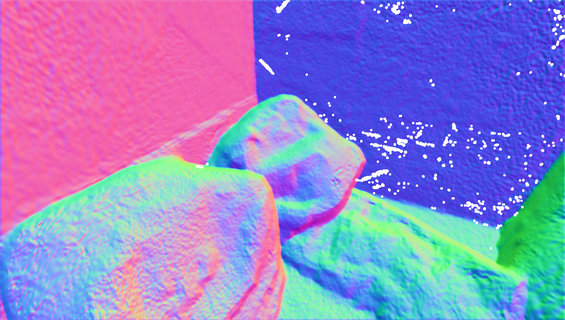}}\hspace*{0.025in}\fcolorbox[HTML]{B0B5BA}{FFFFFF}{\includegraphics[width=\gridpw,height=\gridph]{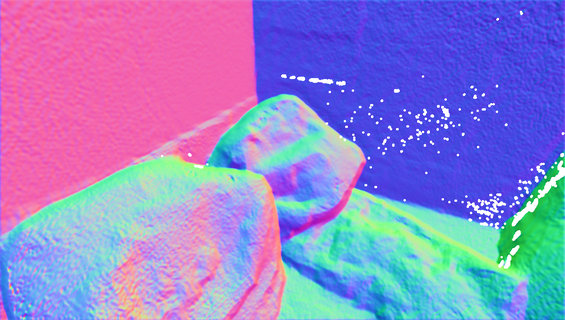}}\par
\vspace{0.025in}
\setlength{\gridph}{\dimexpr\gridpw*680/1200\relax}%
\noindent\makebox[0.16in][c]{\rotatebox{90}{\makebox[\gridph][c]{\fontsize{4.5}{5.4}\selectfont Semantics}}}\hspace*{0in}\fcolorbox[HTML]{B0B5BA}{FFFFFF}{\includegraphics[width=\gridpw,height=\gridph]{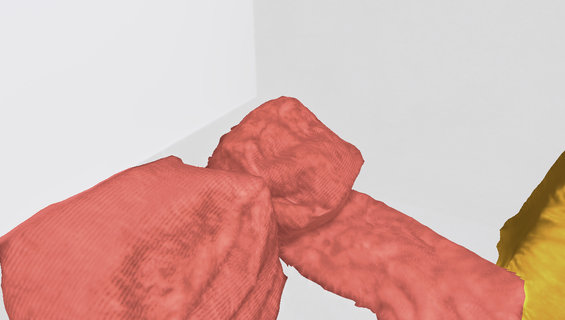}}\hspace*{0.025in}\fcolorbox[HTML]{B0B5BA}{FFFFFF}{\includegraphics[width=\gridpw,height=\gridph]{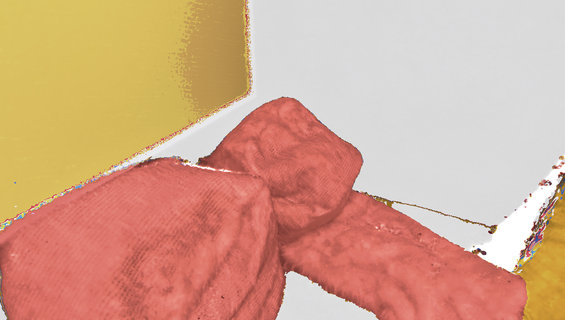}}\hspace*{0.025in}\fcolorbox[HTML]{B0B5BA}{FFFFFF}{\includegraphics[width=\gridpw,height=\gridph]{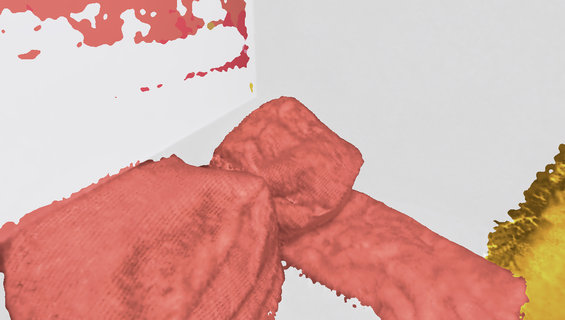}}\hspace*{0.025in}\fcolorbox[HTML]{B0B5BA}{FFFFFF}{\includegraphics[width=\gridpw,height=\gridph]{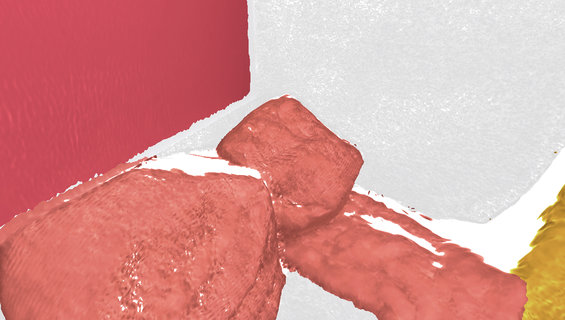}}\llap{\raisebox{\dimexpr\gridph-\height\relax}{{\setlength{\fboxsep}{0.8pt}\colorbox{white}{$\dagger$}}}}\hspace*{0.025in}\fcolorbox[HTML]{B0B5BA}{FFFFFF}{\includegraphics[width=\gridpw,height=\gridph]{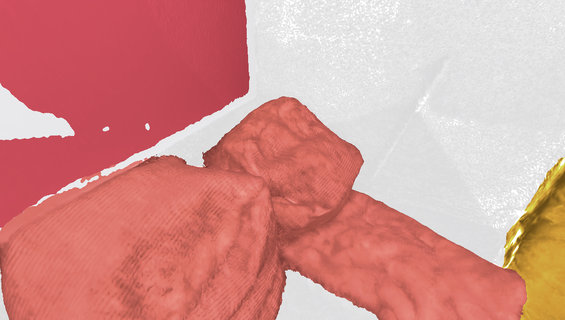}}\hspace*{0.025in}\fcolorbox[HTML]{B0B5BA}{FFFFFF}{\includegraphics[width=\gridpw,height=\gridph]{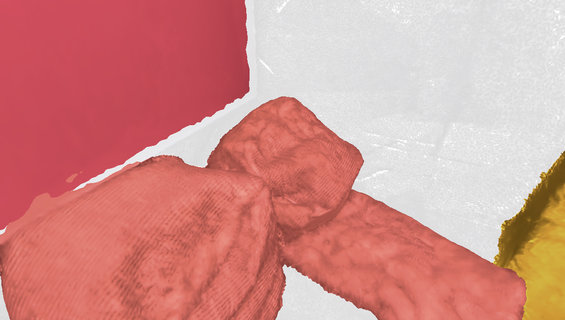}}\hspace*{0.025in}\fcolorbox[HTML]{B0B5BA}{FFFFFF}{\includegraphics[width=\gridpw,height=\gridph]{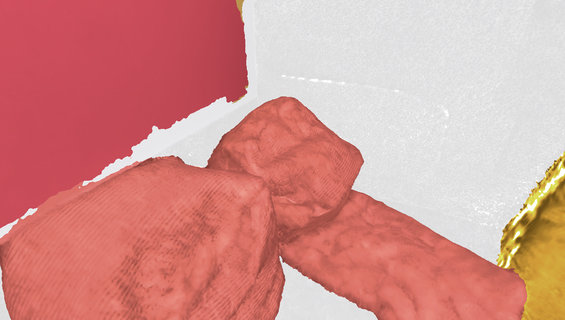}}\par
\vspace{0.12in}
\noindent\hspace*{0.16in}\makebox[\dimexpr\textwidth-0.16in\relax][l]{\rule[-0.35em]{0pt}{1.4em}\texttt{office\_2}, chair (view 124)}\par
\setlength{\gridph}{\dimexpr\gridpw*680/1200\relax}%
\noindent\makebox[0.16in][c]{\rotatebox{90}{\makebox[\gridph][c]{\fontsize{4.5}{5.4}\selectfont RGB}}}\hspace*{0in}\fcolorbox[HTML]{B0B5BA}{FFFFFF}{\includegraphics[width=\gridpw,height=\gridph]{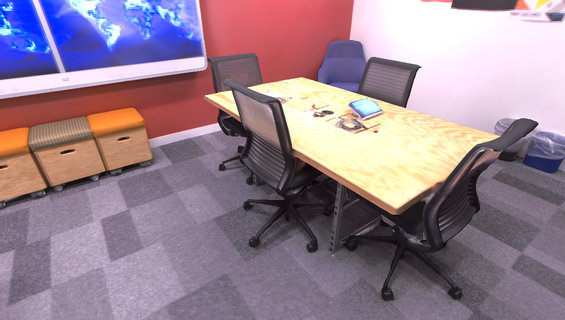}}\hspace*{0.025in}\fcolorbox[HTML]{B0B5BA}{FFFFFF}{\includegraphics[width=\gridpw,height=\gridph]{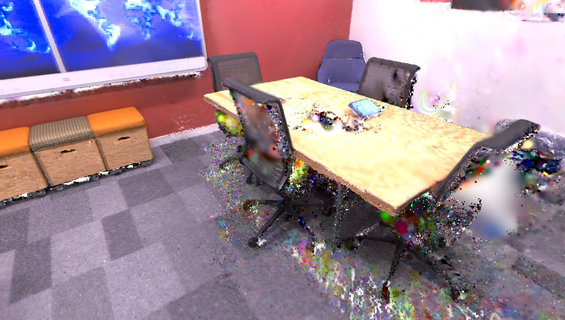}}\hspace*{0.025in}\fcolorbox[HTML]{B0B5BA}{FFFFFF}{\includegraphics[width=\gridpw,height=\gridph]{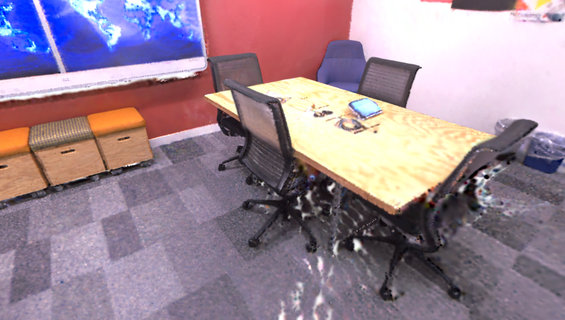}}\hspace*{0.025in}\fcolorbox[HTML]{B0B5BA}{FFFFFF}{\includegraphics[width=\gridpw,height=\gridph]{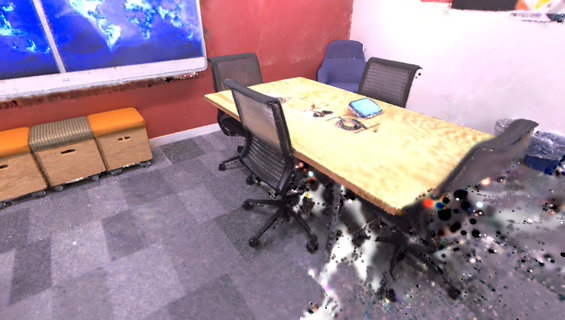}}\hspace*{0.025in}\fcolorbox[HTML]{B0B5BA}{FFFFFF}{\includegraphics[width=\gridpw,height=\gridph]{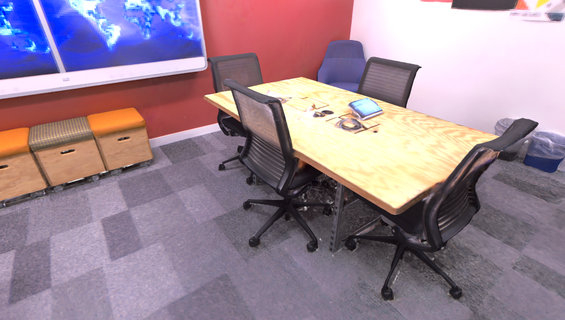}}\hspace*{0.025in}\fcolorbox[HTML]{B0B5BA}{FFFFFF}{\includegraphics[width=\gridpw,height=\gridph]{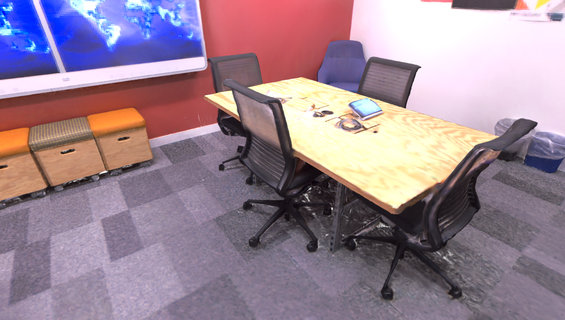}}\hspace*{0.025in}\fcolorbox[HTML]{B0B5BA}{FFFFFF}{\includegraphics[width=\gridpw,height=\gridph]{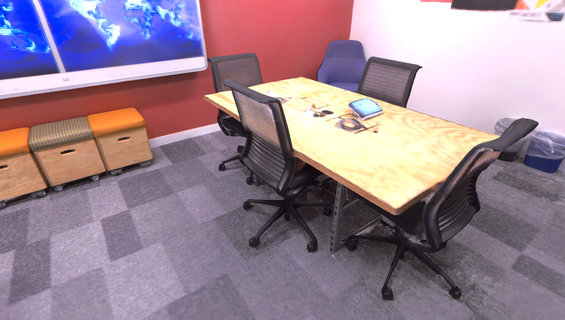}}\par
\vspace{0.025in}
\setlength{\gridph}{\dimexpr\gridpw*680/1200\relax}%
\noindent\makebox[0.16in][c]{\rotatebox{90}{\makebox[\gridph][c]{\fontsize{4.5}{5.4}\selectfont Normals}}}\hspace*{0in}\fcolorbox[HTML]{B0B5BA}{FFFFFF}{\includegraphics[width=\gridpw,height=\gridph]{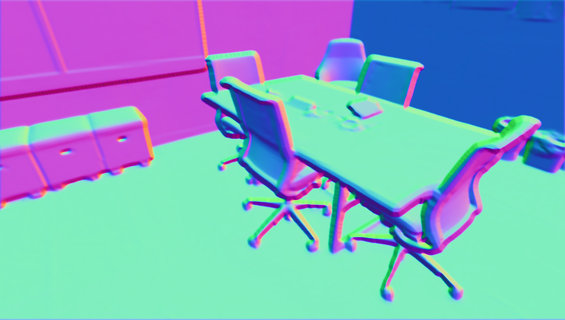}}\hspace*{0.025in}\fcolorbox[HTML]{B0B5BA}{FFFFFF}{\includegraphics[width=\gridpw,height=\gridph]{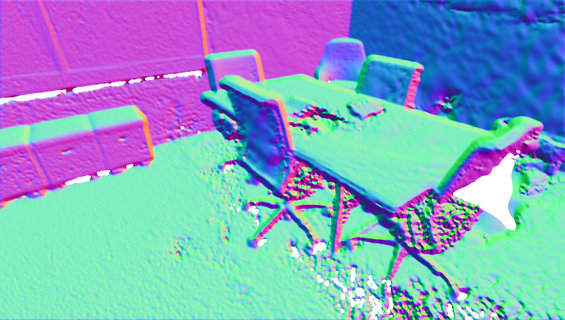}}\hspace*{0.025in}\fcolorbox[HTML]{B0B5BA}{FFFFFF}{\includegraphics[width=\gridpw,height=\gridph]{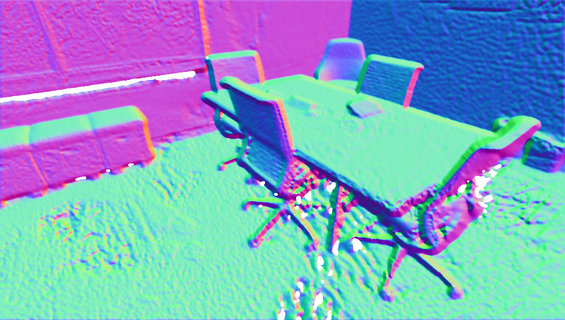}}\hspace*{0.025in}\fcolorbox[HTML]{B0B5BA}{FFFFFF}{\includegraphics[width=\gridpw,height=\gridph]{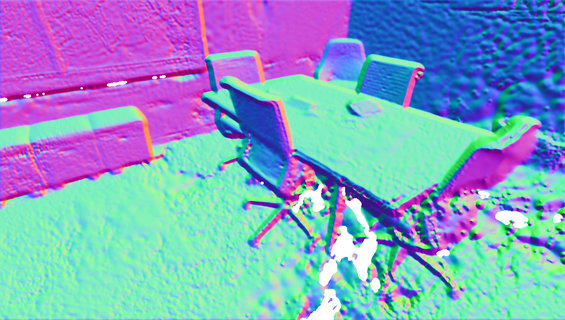}}\hspace*{0.025in}\fcolorbox[HTML]{B0B5BA}{FFFFFF}{\includegraphics[width=\gridpw,height=\gridph]{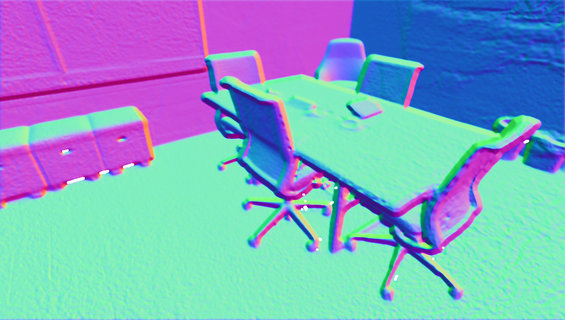}}\hspace*{0.025in}\fcolorbox[HTML]{B0B5BA}{FFFFFF}{\includegraphics[width=\gridpw,height=\gridph]{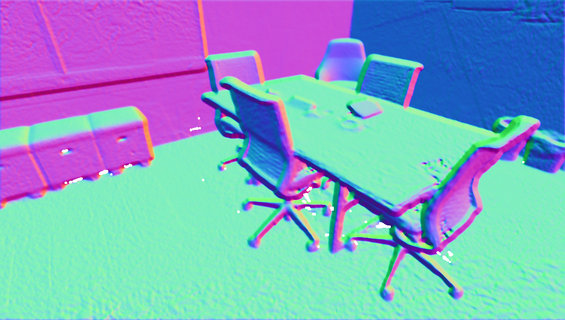}}\hspace*{0.025in}\fcolorbox[HTML]{B0B5BA}{FFFFFF}{\includegraphics[width=\gridpw,height=\gridph]{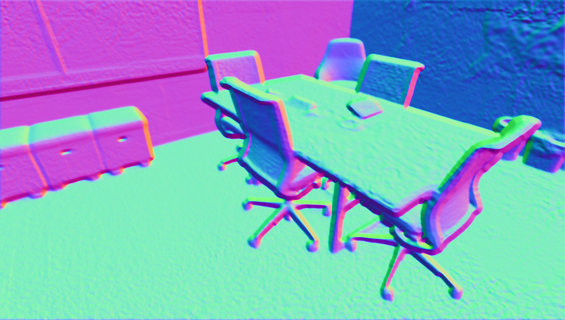}}\par
\vspace{0.025in}
\setlength{\gridph}{\dimexpr\gridpw*680/1200\relax}%
\noindent\makebox[0.16in][c]{\rotatebox{90}{\makebox[\gridph][c]{\fontsize{4.5}{5.4}\selectfont Semantics}}}\hspace*{0in}\fcolorbox[HTML]{B0B5BA}{FFFFFF}{\includegraphics[width=\gridpw,height=\gridph]{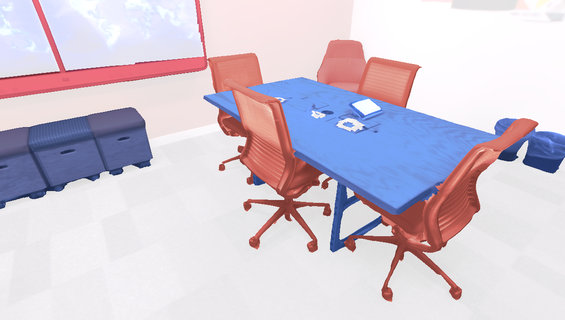}}\hspace*{0.025in}\fcolorbox[HTML]{B0B5BA}{FFFFFF}{\includegraphics[width=\gridpw,height=\gridph]{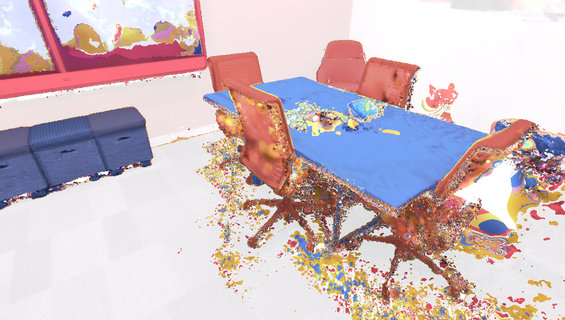}}\hspace*{0.025in}\fcolorbox[HTML]{B0B5BA}{FFFFFF}{\includegraphics[width=\gridpw,height=\gridph]{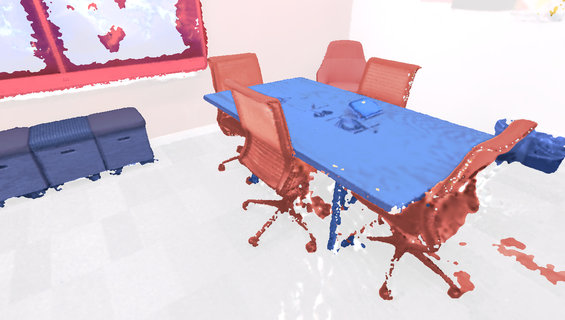}}\hspace*{0.025in}\fcolorbox[HTML]{B0B5BA}{FFFFFF}{\includegraphics[width=\gridpw,height=\gridph]{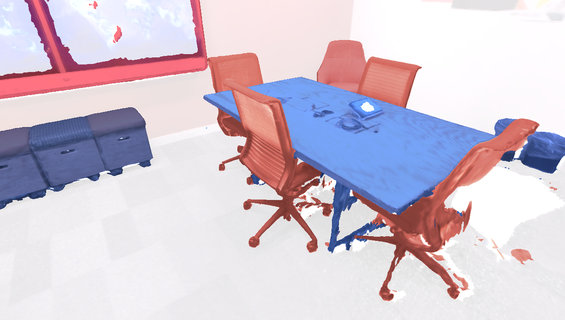}}\llap{\raisebox{\dimexpr\gridph-\height\relax}{{\setlength{\fboxsep}{0.8pt}\colorbox{white}{$\dagger$}}}}\hspace*{0.025in}\fcolorbox[HTML]{B0B5BA}{FFFFFF}{\includegraphics[width=\gridpw,height=\gridph]{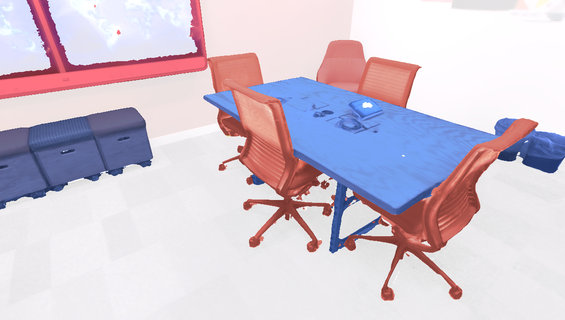}}\hspace*{0.025in}\fcolorbox[HTML]{B0B5BA}{FFFFFF}{\includegraphics[width=\gridpw,height=\gridph]{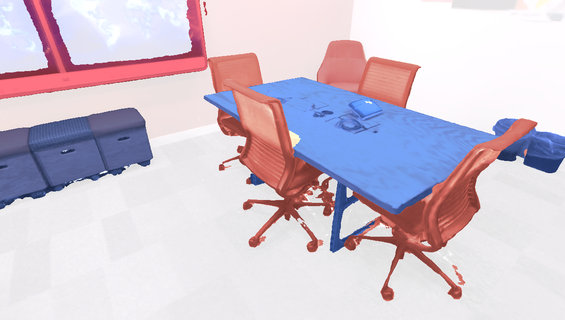}}\hspace*{0.025in}\fcolorbox[HTML]{B0B5BA}{FFFFFF}{\includegraphics[width=\gridpw,height=\gridph]{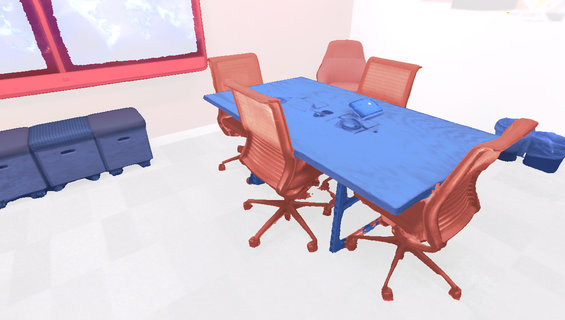}}\par
\endgroup

  \caption{\textbf{Object views on Replica} (\texttt{office\_0}, \texttt{office\_1}, and \texttt{office\_2}), in RGB, normals, and semantics. White: no surface rendered. {$^\dagger$}: our map along the trajectory of the method, also for the semantics of ActiveGAMER, which has none.}
  \label{fig:suppl_qualitative_replica_1}
\end{figure*}

\begin{figure*}[p]
  \centering
  \ifdefined\gridpw\else\newlength{\gridpw}\newlength{\gridph}\fi
\begingroup\offinterlineskip\setlength{\fboxsep}{0pt}\setlength{\fboxrule}{0.3pt}%
\sffamily\fontsize{6}{7.2}\selectfont \color[HTML]{1E2328}%
\setlength{\gridpw}{\dimexpr(\textwidth-0.16in-0.15in)/7-0.6pt\relax}%
\noindent\hspace*{0.16in}\makebox[\dimexpr1\gridpw+0.6pt+0in\relax][c]{\rule[-0.35em]{0pt}{1.4em}\begin{tabular}[b]{@{}c@{}}\strut\\Ground truth\end{tabular}}\hspace*{0.025in}\makebox[\dimexpr1\gridpw+0.6pt+0in\relax][c]{\rule[-0.35em]{0pt}{1.4em}\begin{tabular}[b]{@{}c@{}}\cite{li2024eccv}\\SGS-SLAM\end{tabular}}\hspace*{0.025in}\makebox[\dimexpr1\gridpw+0.6pt+0in\relax][c]{\rule[-0.35em]{0pt}{1.4em}\begin{tabular}[b]{@{}c@{}}\cite{chen2025neurips}\\ActiveSGM\end{tabular}}\hspace*{0.025in}\makebox[\dimexpr1\gridpw+0.6pt+0in\relax][c]{\rule[-0.35em]{0pt}{1.4em}\begin{tabular}[b]{@{}c@{}}\cite{chen2025cvpr}\\ActiveGAMER\end{tabular}}\hspace*{0.025in}\makebox[\dimexpr1\gridpw+0.6pt+0in\relax][c]{\rule[-0.35em]{0pt}{1.4em}\begin{tabular}[b]{@{}c@{}}\cite{li2026cvpr}\\MAGICIAN\smash{$^\dagger$}\end{tabular}}\hspace*{0.025in}\makebox[\dimexpr1\gridpw+0.6pt+0in\relax][c]{\rule[-0.35em]{0pt}{1.4em}\begin{tabular}[b]{@{}c@{}}\cite{jin2026eccv}\\\rthree{}\smash{$^\dagger$}\end{tabular}}\hspace*{0.025in}\makebox[\dimexpr1\gridpw+0.6pt+0in\relax][c]{\rule[-0.35em]{0pt}{1.4em}\begin{tabular}[b]{@{}c@{}}\strut\\DUO\end{tabular}}\par
\vspace{0.025in}
\noindent\hspace*{0.16in}\makebox[\dimexpr\textwidth-0.16in\relax][l]{\rule[-0.35em]{0pt}{1.4em}\texttt{office\_3}, tablet (view 36)}\par
\setlength{\gridph}{\dimexpr\gridpw*680/1200\relax}%
\noindent\makebox[0.16in][c]{\rotatebox{90}{\makebox[\gridph][c]{\fontsize{4.5}{5.4}\selectfont RGB}}}\hspace*{0in}\fcolorbox[HTML]{B0B5BA}{FFFFFF}{\includegraphics[width=\gridpw,height=\gridph]{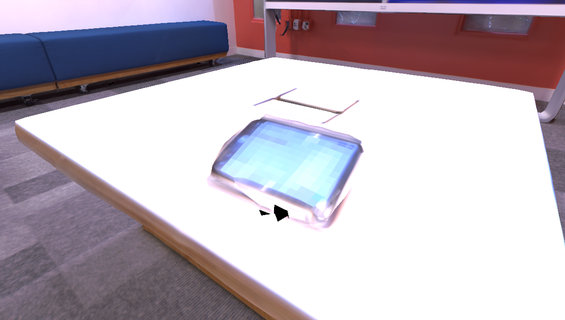}}\hspace*{0.025in}\fcolorbox[HTML]{B0B5BA}{FFFFFF}{\includegraphics[width=\gridpw,height=\gridph]{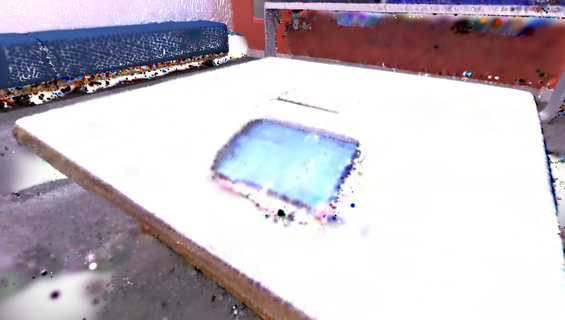}}\hspace*{0.025in}\fcolorbox[HTML]{B0B5BA}{FFFFFF}{\includegraphics[width=\gridpw,height=\gridph]{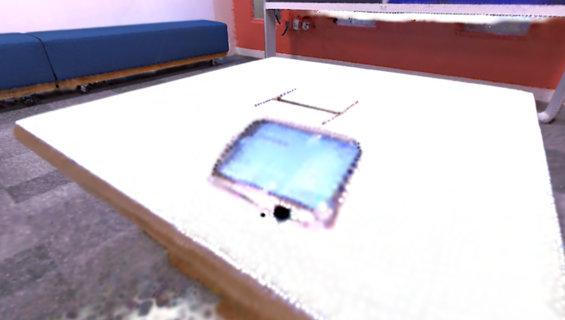}}\hspace*{0.025in}\fcolorbox[HTML]{B0B5BA}{FFFFFF}{\includegraphics[width=\gridpw,height=\gridph]{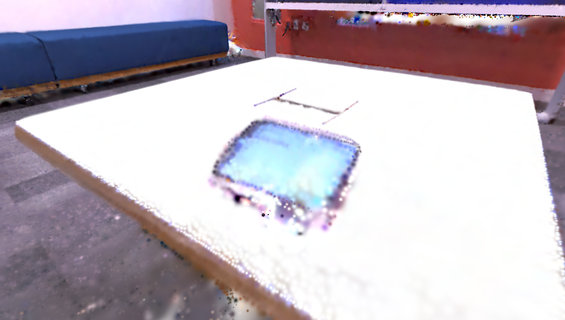}}\hspace*{0.025in}\fcolorbox[HTML]{B0B5BA}{FFFFFF}{\includegraphics[width=\gridpw,height=\gridph]{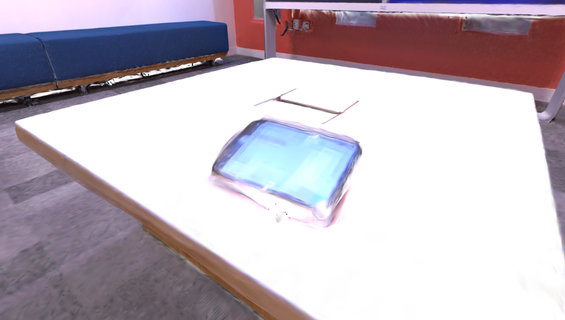}}\hspace*{0.025in}\fcolorbox[HTML]{B0B5BA}{FFFFFF}{\includegraphics[width=\gridpw,height=\gridph]{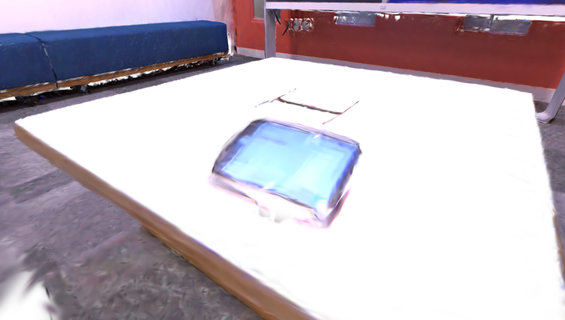}}\hspace*{0.025in}\fcolorbox[HTML]{B0B5BA}{FFFFFF}{\includegraphics[width=\gridpw,height=\gridph]{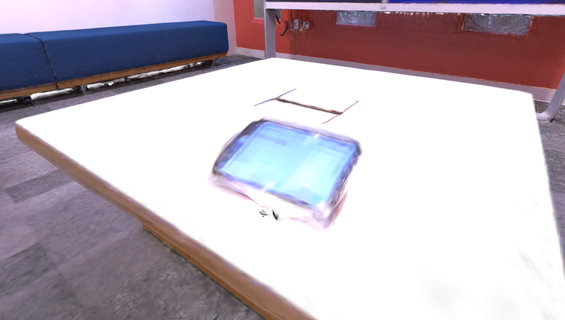}}\par
\vspace{0.025in}
\setlength{\gridph}{\dimexpr\gridpw*680/1200\relax}%
\noindent\makebox[0.16in][c]{\rotatebox{90}{\makebox[\gridph][c]{\fontsize{4.5}{5.4}\selectfont Normals}}}\hspace*{0in}\fcolorbox[HTML]{B0B5BA}{FFFFFF}{\includegraphics[width=\gridpw,height=\gridph]{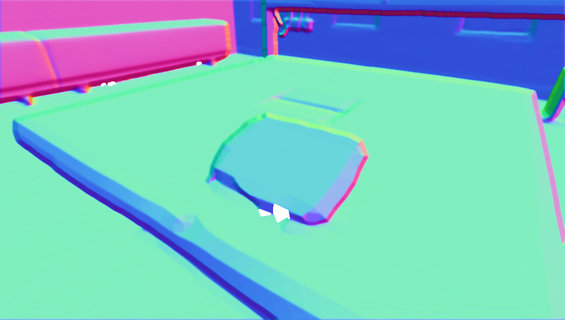}}\hspace*{0.025in}\fcolorbox[HTML]{B0B5BA}{FFFFFF}{\includegraphics[width=\gridpw,height=\gridph]{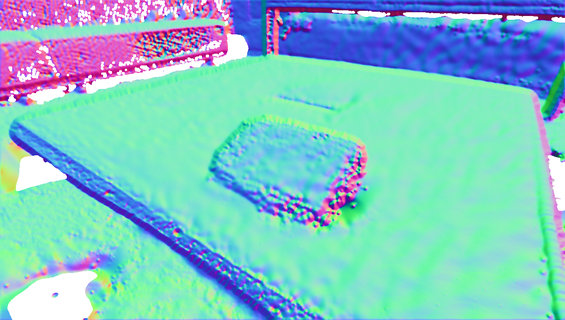}}\hspace*{0.025in}\fcolorbox[HTML]{B0B5BA}{FFFFFF}{\includegraphics[width=\gridpw,height=\gridph]{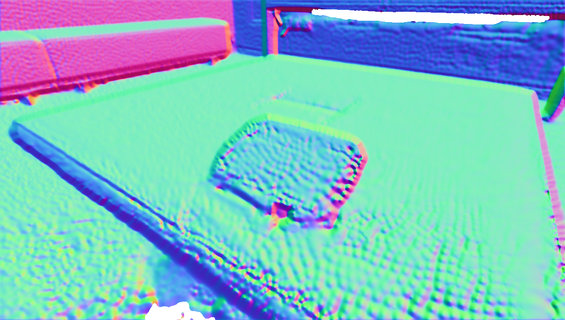}}\hspace*{0.025in}\fcolorbox[HTML]{B0B5BA}{FFFFFF}{\includegraphics[width=\gridpw,height=\gridph]{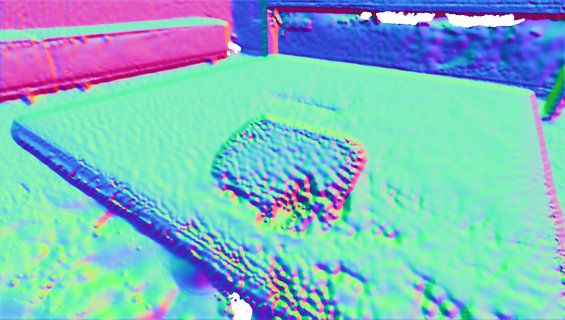}}\hspace*{0.025in}\fcolorbox[HTML]{B0B5BA}{FFFFFF}{\includegraphics[width=\gridpw,height=\gridph]{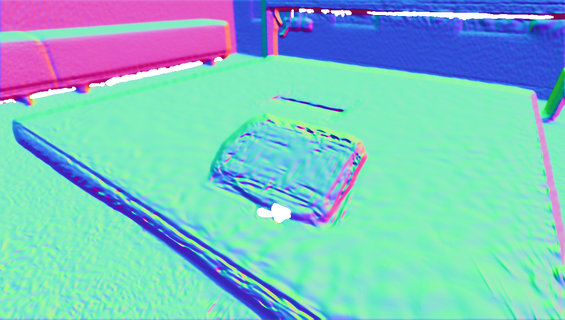}}\hspace*{0.025in}\fcolorbox[HTML]{B0B5BA}{FFFFFF}{\includegraphics[width=\gridpw,height=\gridph]{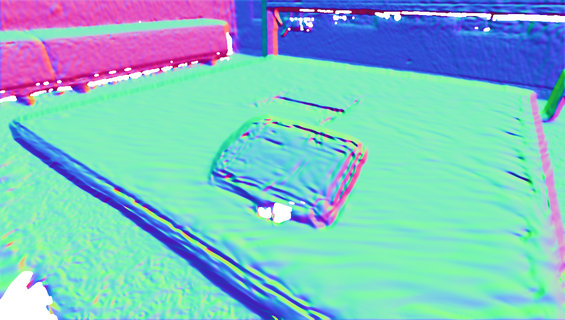}}\hspace*{0.025in}\fcolorbox[HTML]{B0B5BA}{FFFFFF}{\includegraphics[width=\gridpw,height=\gridph]{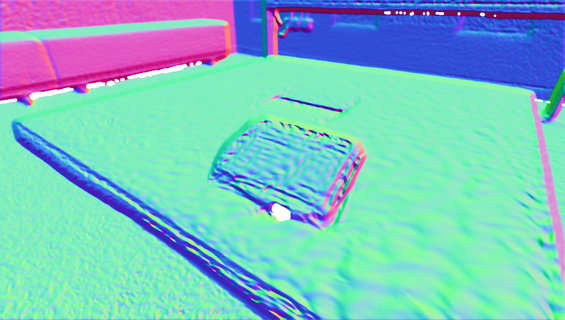}}\par
\vspace{0.025in}
\setlength{\gridph}{\dimexpr\gridpw*680/1200\relax}%
\noindent\makebox[0.16in][c]{\rotatebox{90}{\makebox[\gridph][c]{\fontsize{4.5}{5.4}\selectfont Semantics}}}\hspace*{0in}\fcolorbox[HTML]{B0B5BA}{FFFFFF}{\includegraphics[width=\gridpw,height=\gridph]{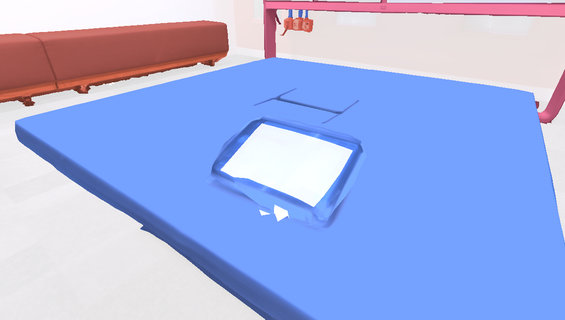}}\hspace*{0.025in}\fcolorbox[HTML]{B0B5BA}{FFFFFF}{\includegraphics[width=\gridpw,height=\gridph]{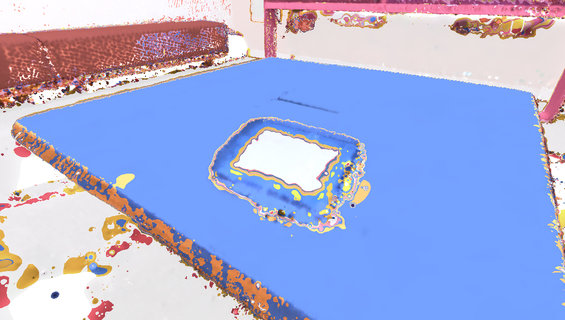}}\hspace*{0.025in}\fcolorbox[HTML]{B0B5BA}{FFFFFF}{\includegraphics[width=\gridpw,height=\gridph]{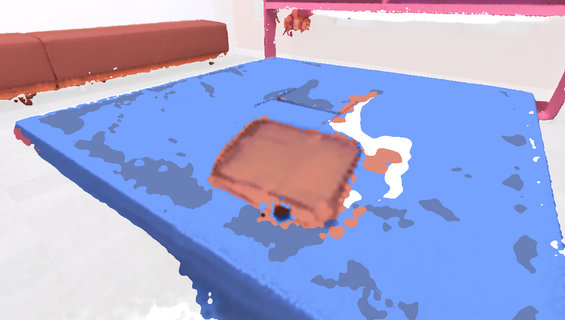}}\hspace*{0.025in}\fcolorbox[HTML]{B0B5BA}{FFFFFF}{\includegraphics[width=\gridpw,height=\gridph]{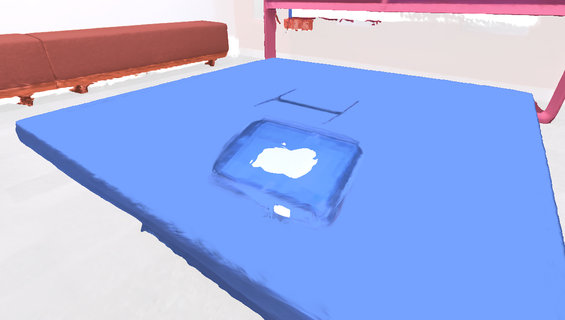}}\llap{\raisebox{\dimexpr\gridph-\height\relax}{{\setlength{\fboxsep}{0.8pt}\colorbox{white}{$\dagger$}}}}\hspace*{0.025in}\fcolorbox[HTML]{B0B5BA}{FFFFFF}{\includegraphics[width=\gridpw,height=\gridph]{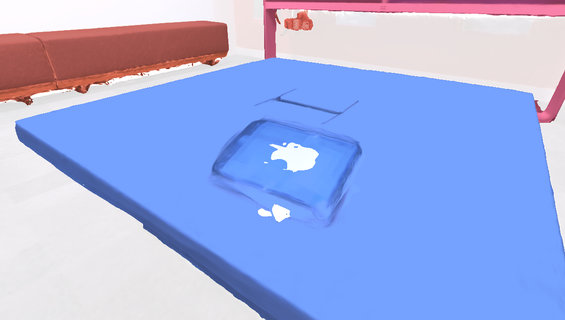}}\hspace*{0.025in}\fcolorbox[HTML]{B0B5BA}{FFFFFF}{\includegraphics[width=\gridpw,height=\gridph]{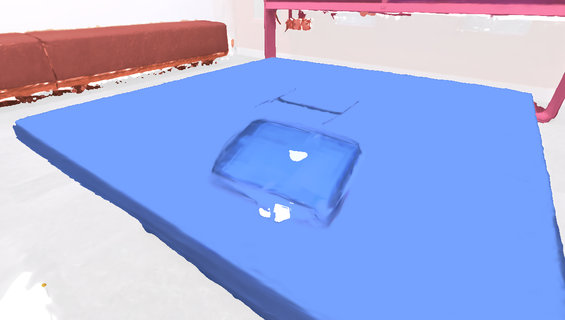}}\hspace*{0.025in}\fcolorbox[HTML]{B0B5BA}{FFFFFF}{\includegraphics[width=\gridpw,height=\gridph]{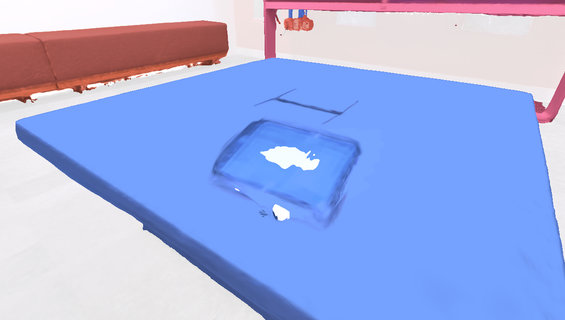}}\par
\vspace{0.12in}
\noindent\hspace*{0.16in}\makebox[\dimexpr\textwidth-0.16in\relax][l]{\rule[-0.35em]{0pt}{1.4em}\texttt{office\_4}, lamp (view 77)}\par
\setlength{\gridph}{\dimexpr\gridpw*680/1200\relax}%
\noindent\makebox[0.16in][c]{\rotatebox{90}{\makebox[\gridph][c]{\fontsize{4.5}{5.4}\selectfont RGB}}}\hspace*{0in}\fcolorbox[HTML]{B0B5BA}{FFFFFF}{\includegraphics[width=\gridpw,height=\gridph]{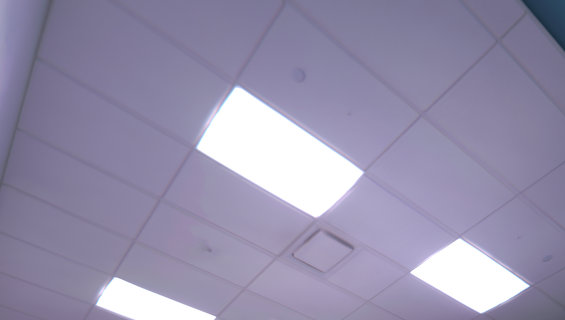}}\hspace*{0.025in}\fcolorbox[HTML]{B0B5BA}{FFFFFF}{\includegraphics[width=\gridpw,height=\gridph]{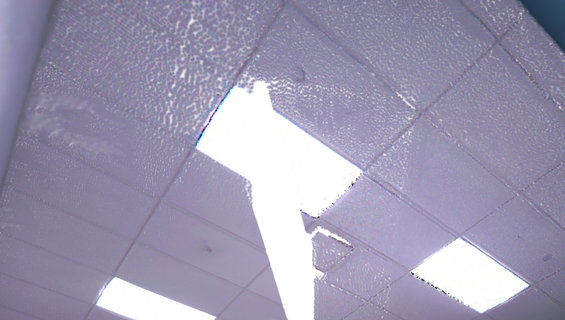}}\hspace*{0.025in}\fcolorbox[HTML]{B0B5BA}{FFFFFF}{\includegraphics[width=\gridpw,height=\gridph]{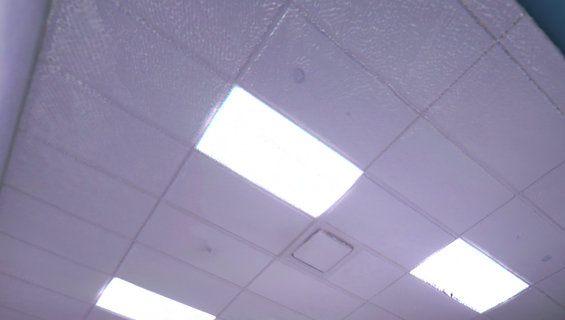}}\hspace*{0.025in}\fcolorbox[HTML]{B0B5BA}{FFFFFF}{\includegraphics[width=\gridpw,height=\gridph]{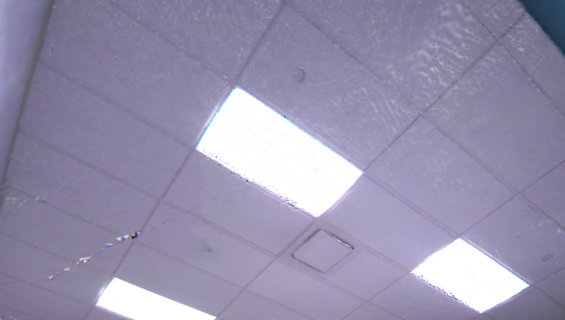}}\hspace*{0.025in}\fcolorbox[HTML]{B0B5BA}{FFFFFF}{\includegraphics[width=\gridpw,height=\gridph]{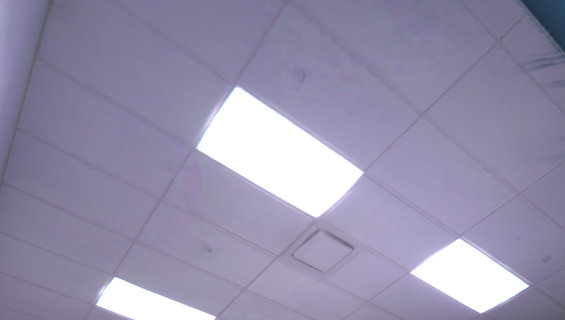}}\hspace*{0.025in}\fcolorbox[HTML]{B0B5BA}{FFFFFF}{\includegraphics[width=\gridpw,height=\gridph]{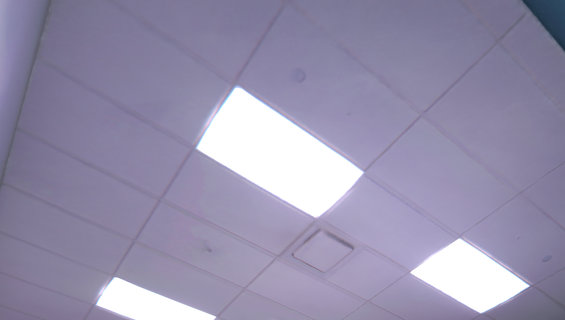}}\hspace*{0.025in}\fcolorbox[HTML]{B0B5BA}{FFFFFF}{\includegraphics[width=\gridpw,height=\gridph]{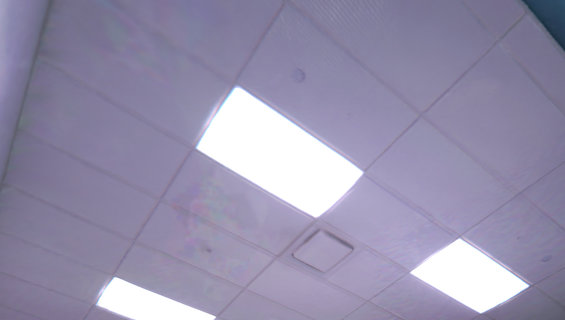}}\par
\vspace{0.025in}
\setlength{\gridph}{\dimexpr\gridpw*680/1200\relax}%
\noindent\makebox[0.16in][c]{\rotatebox{90}{\makebox[\gridph][c]{\fontsize{4.5}{5.4}\selectfont Normals}}}\hspace*{0in}\fcolorbox[HTML]{B0B5BA}{FFFFFF}{\includegraphics[width=\gridpw,height=\gridph]{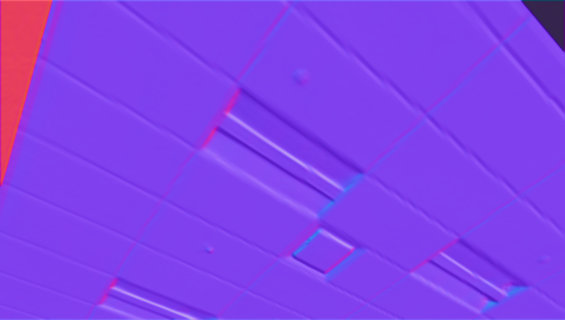}}\hspace*{0.025in}\fcolorbox[HTML]{B0B5BA}{FFFFFF}{\includegraphics[width=\gridpw,height=\gridph]{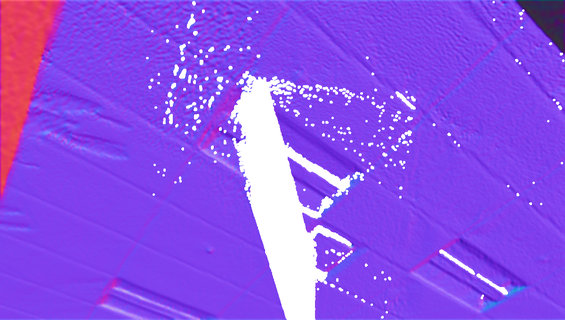}}\hspace*{0.025in}\fcolorbox[HTML]{B0B5BA}{FFFFFF}{\includegraphics[width=\gridpw,height=\gridph]{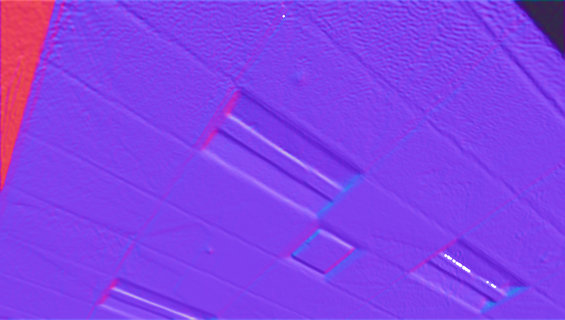}}\hspace*{0.025in}\fcolorbox[HTML]{B0B5BA}{FFFFFF}{\includegraphics[width=\gridpw,height=\gridph]{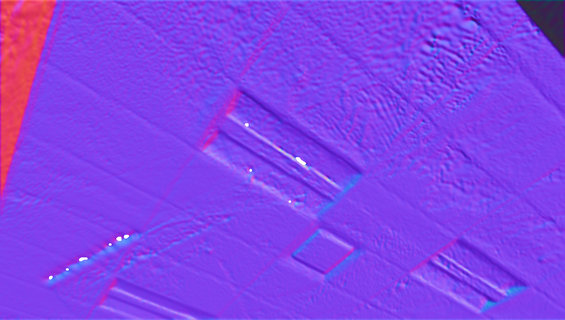}}\hspace*{0.025in}\fcolorbox[HTML]{B0B5BA}{FFFFFF}{\includegraphics[width=\gridpw,height=\gridph]{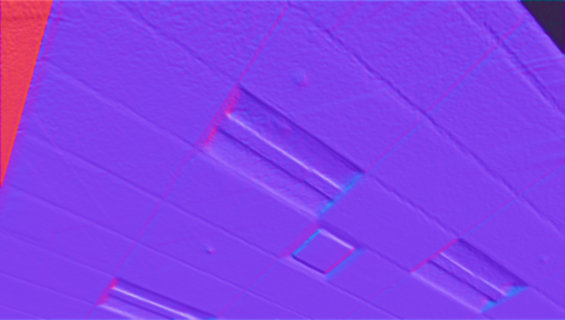}}\hspace*{0.025in}\fcolorbox[HTML]{B0B5BA}{FFFFFF}{\includegraphics[width=\gridpw,height=\gridph]{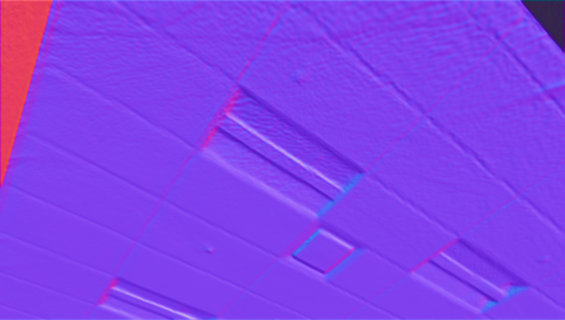}}\hspace*{0.025in}\fcolorbox[HTML]{B0B5BA}{FFFFFF}{\includegraphics[width=\gridpw,height=\gridph]{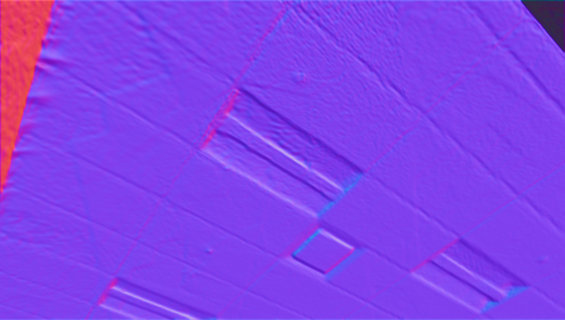}}\par
\vspace{0.025in}
\setlength{\gridph}{\dimexpr\gridpw*680/1200\relax}%
\noindent\makebox[0.16in][c]{\rotatebox{90}{\makebox[\gridph][c]{\fontsize{4.5}{5.4}\selectfont Semantics}}}\hspace*{0in}\fcolorbox[HTML]{B0B5BA}{FFFFFF}{\includegraphics[width=\gridpw,height=\gridph]{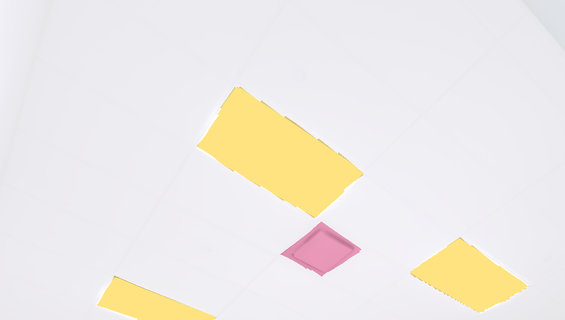}}\hspace*{0.025in}\fcolorbox[HTML]{B0B5BA}{FFFFFF}{\includegraphics[width=\gridpw,height=\gridph]{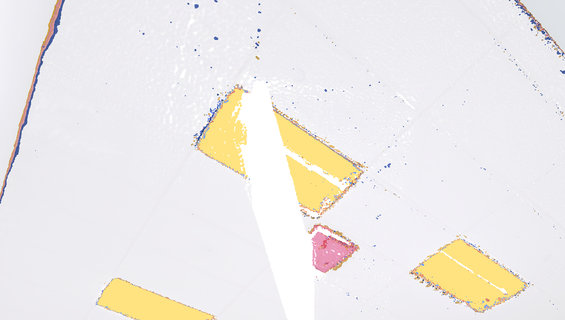}}\hspace*{0.025in}\fcolorbox[HTML]{B0B5BA}{FFFFFF}{\includegraphics[width=\gridpw,height=\gridph]{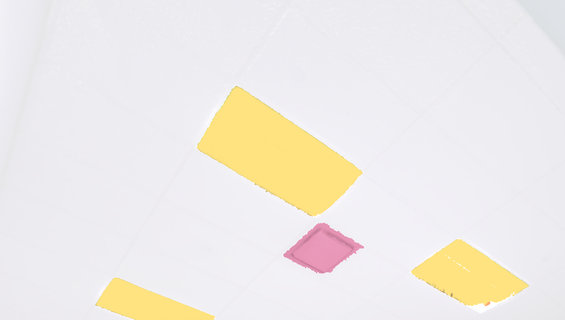}}\hspace*{0.025in}\fcolorbox[HTML]{B0B5BA}{FFFFFF}{\includegraphics[width=\gridpw,height=\gridph]{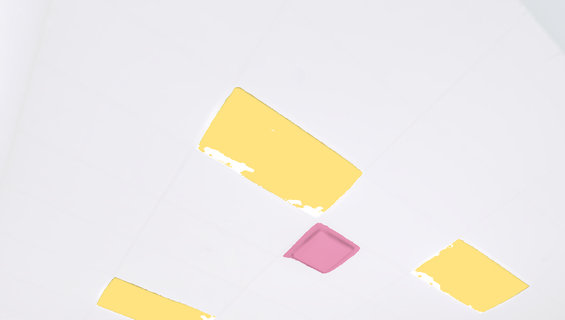}}\llap{\raisebox{\dimexpr\gridph-\height\relax}{{\setlength{\fboxsep}{0.8pt}\colorbox{white}{$\dagger$}}}}\hspace*{0.025in}\fcolorbox[HTML]{B0B5BA}{FFFFFF}{\includegraphics[width=\gridpw,height=\gridph]{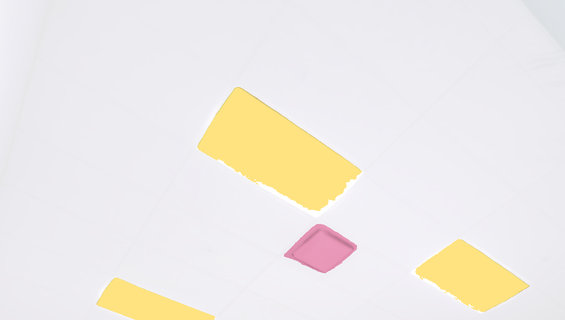}}\hspace*{0.025in}\fcolorbox[HTML]{B0B5BA}{FFFFFF}{\includegraphics[width=\gridpw,height=\gridph]{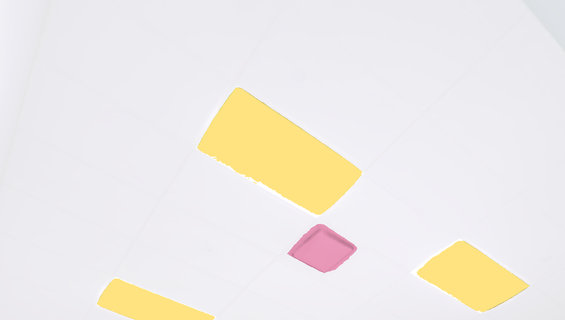}}\hspace*{0.025in}\fcolorbox[HTML]{B0B5BA}{FFFFFF}{\includegraphics[width=\gridpw,height=\gridph]{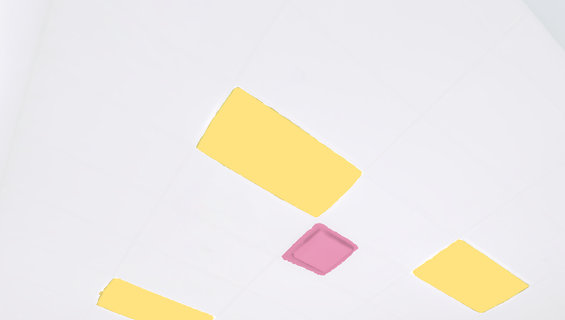}}\par
\endgroup

  \caption{\textbf{Object views on Replica} (\texttt{office\_3} and \texttt{office\_4}), in RGB, normals, and semantics. White: no surface rendered. {$^\dagger$}: our map along the trajectory of the method, also for the semantics of ActiveGAMER, which has none.}
  \label{fig:suppl_qualitative_replica_2}
\end{figure*}

\begin{figure*}[p]
  \centering
  \ifdefined\gridpw\else\newlength{\gridpw}\newlength{\gridph}\fi
\begingroup\offinterlineskip\setlength{\fboxsep}{0pt}\setlength{\fboxrule}{0.3pt}%
\sffamily\fontsize{6}{7.2}\selectfont \color[HTML]{1E2328}%
\setlength{\gridpw}{\dimexpr(\textwidth-0.16in-0.125in)/6-0.6pt\relax}%
\noindent\hspace*{0.16in}\makebox[\dimexpr1\gridpw+0.6pt+0in\relax][c]{\rule[-0.35em]{0pt}{1.4em}\begin{tabular}[b]{@{}c@{}}\strut\\Ground truth\end{tabular}}\hspace*{0.025in}\makebox[\dimexpr1\gridpw+0.6pt+0in\relax][c]{\rule[-0.35em]{0pt}{1.4em}\begin{tabular}[b]{@{}c@{}}\cite{chen2025neurips}\\ActiveSGM\end{tabular}}\hspace*{0.025in}\makebox[\dimexpr1\gridpw+0.6pt+0in\relax][c]{\rule[-0.35em]{0pt}{1.4em}\begin{tabular}[b]{@{}c@{}}\cite{chen2025cvpr}\\ActiveGAMER\end{tabular}}\hspace*{0.025in}\makebox[\dimexpr1\gridpw+0.6pt+0in\relax][c]{\rule[-0.35em]{0pt}{1.4em}\begin{tabular}[b]{@{}c@{}}\cite{li2026cvpr}\\MAGICIAN\smash{$^\dagger$}\end{tabular}}\hspace*{0.025in}\makebox[\dimexpr1\gridpw+0.6pt+0in\relax][c]{\rule[-0.35em]{0pt}{1.4em}\begin{tabular}[b]{@{}c@{}}\cite{jin2026eccv}\\\rthree{}\smash{$^\dagger$}\end{tabular}}\hspace*{0.025in}\makebox[\dimexpr1\gridpw+0.6pt+0in\relax][c]{\rule[-0.35em]{0pt}{1.4em}\begin{tabular}[b]{@{}c@{}}\strut\\DUO\end{tabular}}\par
\vspace{0.025in}
\noindent\hspace*{0.16in}\makebox[\dimexpr\textwidth-0.16in\relax][l]{\rule[-0.35em]{0pt}{1.4em}\texttt{GdvgFV5R1Z5}, curtain (view 123)}\par
\setlength{\gridph}{\dimexpr\gridpw*680/1200\relax}%
\noindent\makebox[0.16in][c]{\rotatebox{90}{\makebox[\gridph][c]{\fontsize{4.5}{5.4}\selectfont RGB}}}\hspace*{0in}\fcolorbox[HTML]{B0B5BA}{FFFFFF}{\includegraphics[width=\gridpw,height=\gridph]{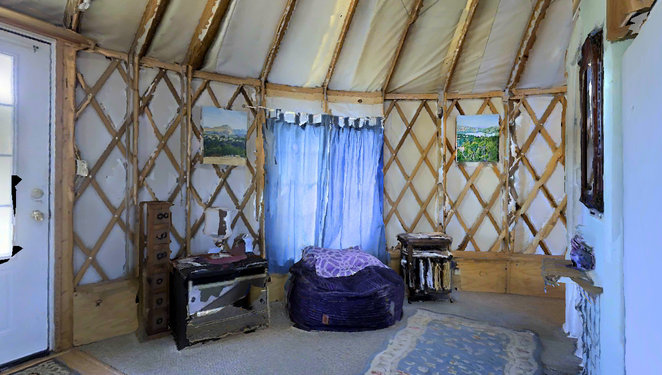}}\hspace*{0.025in}\fcolorbox[HTML]{B0B5BA}{FFFFFF}{\includegraphics[width=\gridpw,height=\gridph]{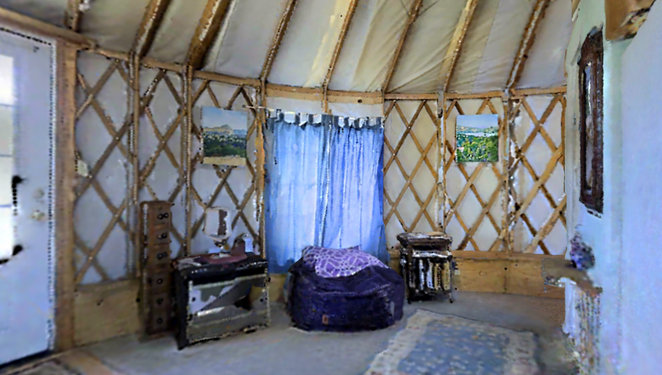}}\hspace*{0.025in}\fcolorbox[HTML]{B0B5BA}{FFFFFF}{\includegraphics[width=\gridpw,height=\gridph]{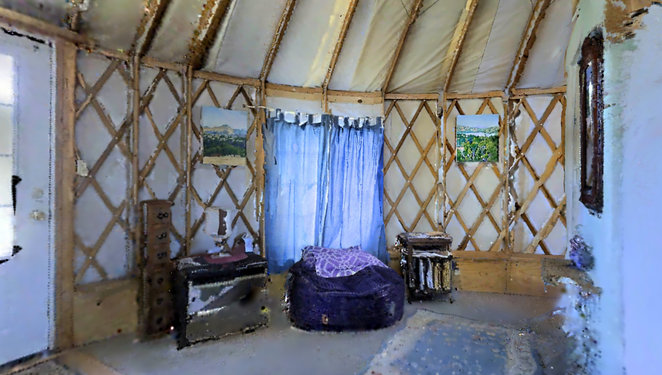}}\hspace*{0.025in}\fcolorbox[HTML]{B0B5BA}{FFFFFF}{\includegraphics[width=\gridpw,height=\gridph]{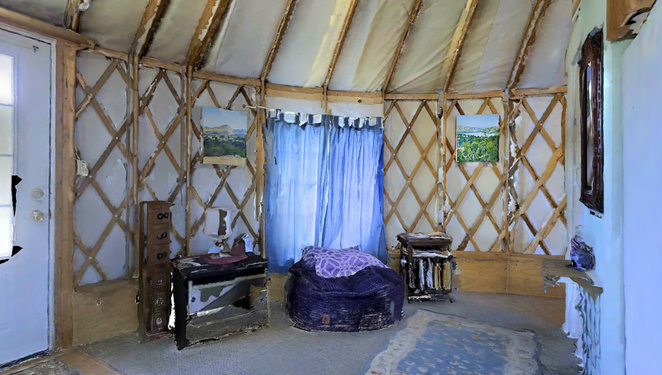}}\hspace*{0.025in}\fcolorbox[HTML]{B0B5BA}{FFFFFF}{\includegraphics[width=\gridpw,height=\gridph]{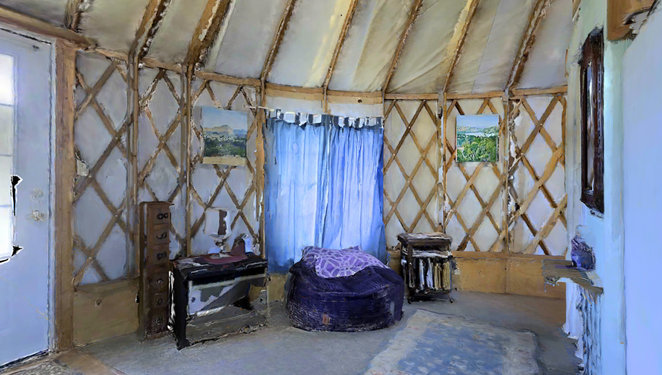}}\hspace*{0.025in}\fcolorbox[HTML]{B0B5BA}{FFFFFF}{\includegraphics[width=\gridpw,height=\gridph]{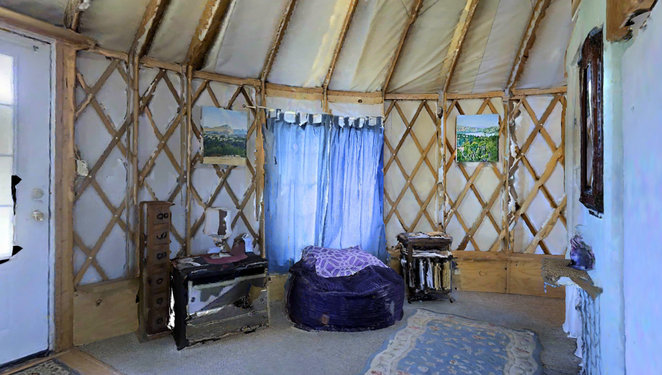}}\par
\vspace{0.025in}
\setlength{\gridph}{\dimexpr\gridpw*680/1200\relax}%
\noindent\makebox[0.16in][c]{\rotatebox{90}{\makebox[\gridph][c]{\fontsize{4.5}{5.4}\selectfont Normals}}}\hspace*{0in}\fcolorbox[HTML]{B0B5BA}{FFFFFF}{\includegraphics[width=\gridpw,height=\gridph]{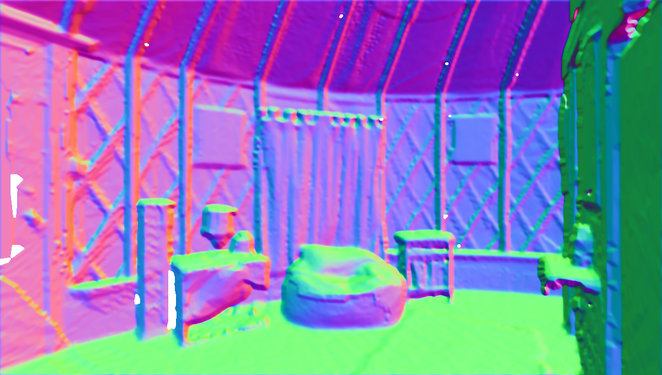}}\hspace*{0.025in}\fcolorbox[HTML]{B0B5BA}{FFFFFF}{\includegraphics[width=\gridpw,height=\gridph]{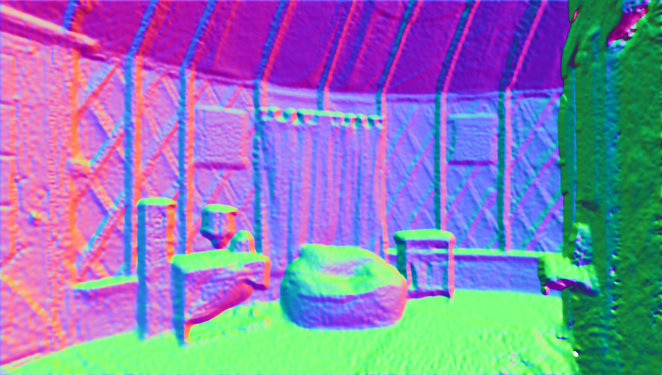}}\hspace*{0.025in}\fcolorbox[HTML]{B0B5BA}{FFFFFF}{\includegraphics[width=\gridpw,height=\gridph]{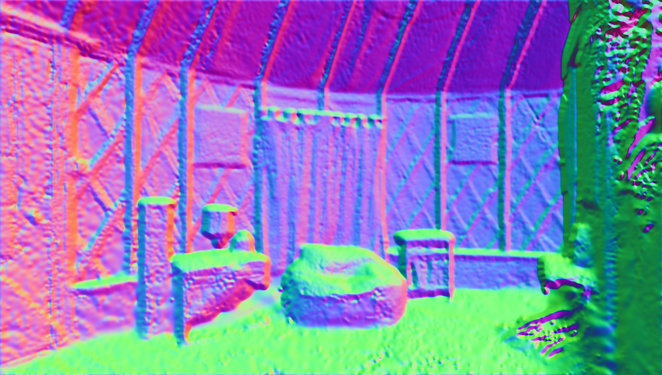}}\hspace*{0.025in}\fcolorbox[HTML]{B0B5BA}{FFFFFF}{\includegraphics[width=\gridpw,height=\gridph]{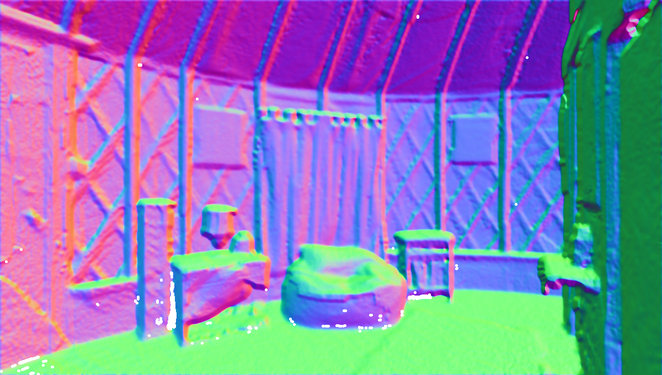}}\hspace*{0.025in}\fcolorbox[HTML]{B0B5BA}{FFFFFF}{\includegraphics[width=\gridpw,height=\gridph]{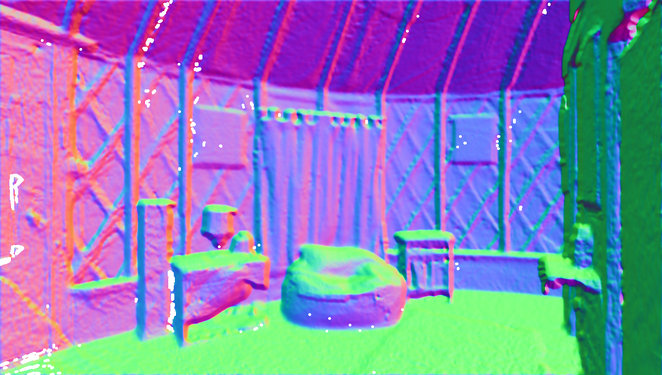}}\hspace*{0.025in}\fcolorbox[HTML]{B0B5BA}{FFFFFF}{\includegraphics[width=\gridpw,height=\gridph]{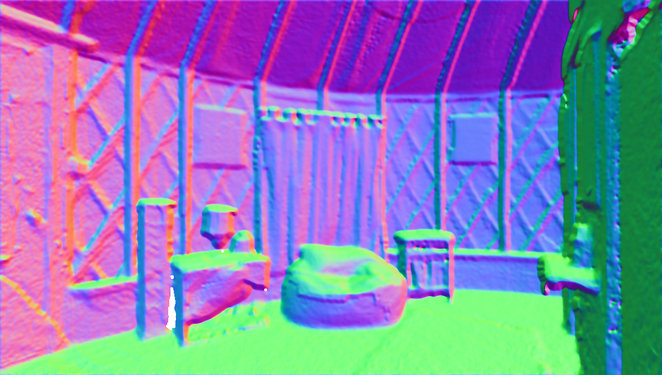}}\par
\vspace{0.025in}
\setlength{\gridph}{\dimexpr\gridpw*680/1200\relax}%
\noindent\makebox[0.16in][c]{\rotatebox{90}{\makebox[\gridph][c]{\fontsize{4.5}{5.4}\selectfont Semantics}}}\hspace*{0in}\fcolorbox[HTML]{B0B5BA}{FFFFFF}{\includegraphics[width=\gridpw,height=\gridph]{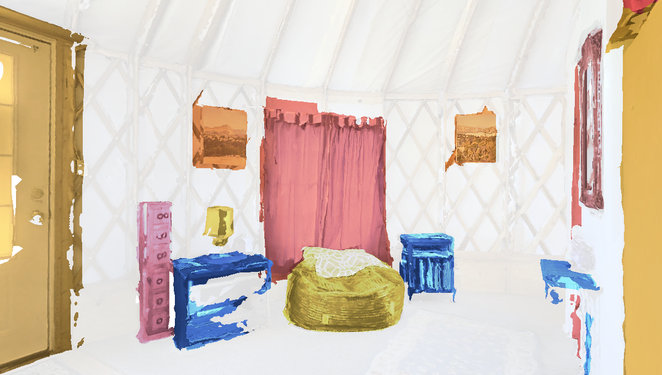}}\hspace*{0.025in}\fcolorbox[HTML]{B0B5BA}{FFFFFF}{\includegraphics[width=\gridpw,height=\gridph]{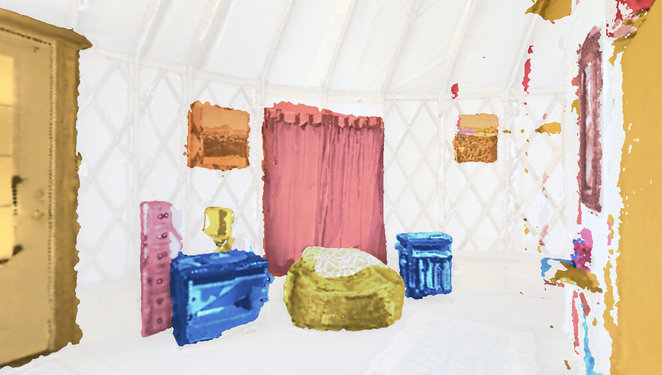}}\hspace*{0.025in}\fcolorbox[HTML]{B0B5BA}{FFFFFF}{\includegraphics[width=\gridpw,height=\gridph]{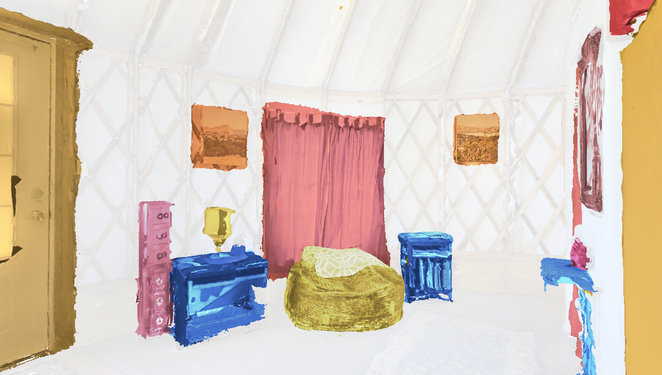}}\llap{\raisebox{\dimexpr\gridph-\height\relax}{{\setlength{\fboxsep}{0.8pt}\colorbox{white}{$\dagger$}}}}\hspace*{0.025in}\fcolorbox[HTML]{B0B5BA}{FFFFFF}{\includegraphics[width=\gridpw,height=\gridph]{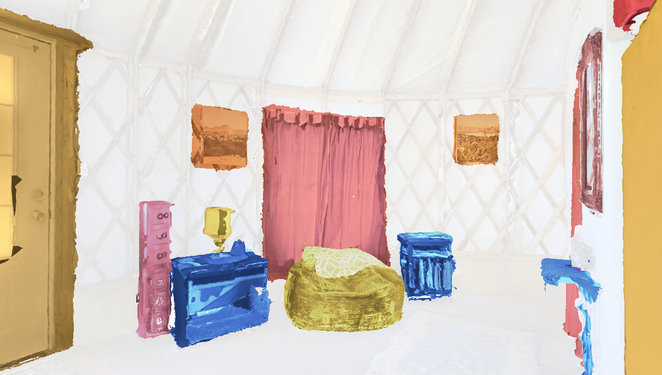}}\hspace*{0.025in}\fcolorbox[HTML]{B0B5BA}{FFFFFF}{\includegraphics[width=\gridpw,height=\gridph]{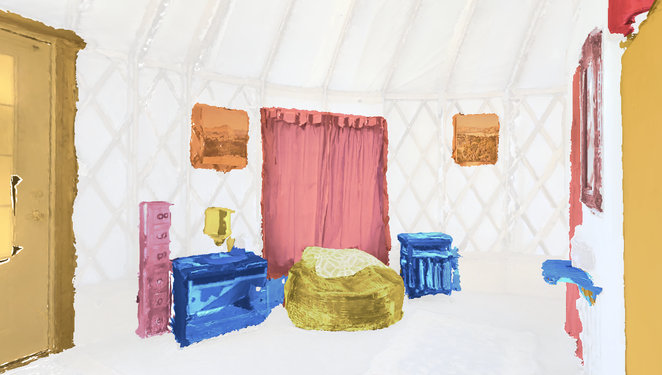}}\hspace*{0.025in}\fcolorbox[HTML]{B0B5BA}{FFFFFF}{\includegraphics[width=\gridpw,height=\gridph]{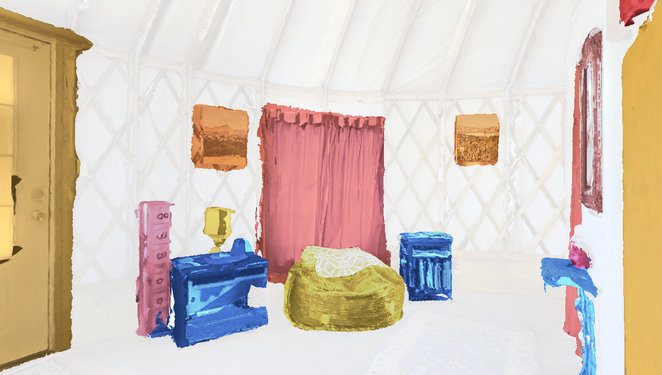}}\par
\vspace{0.12in}
\noindent\hspace*{0.16in}\makebox[\dimexpr\textwidth-0.16in\relax][l]{\rule[-0.35em]{0pt}{1.4em}\texttt{gZ6f7yhEvPG}, curtain (view 10)}\par
\setlength{\gridph}{\dimexpr\gridpw*680/1200\relax}%
\noindent\makebox[0.16in][c]{\rotatebox{90}{\makebox[\gridph][c]{\fontsize{4.5}{5.4}\selectfont RGB}}}\hspace*{0in}\fcolorbox[HTML]{B0B5BA}{FFFFFF}{\includegraphics[width=\gridpw,height=\gridph]{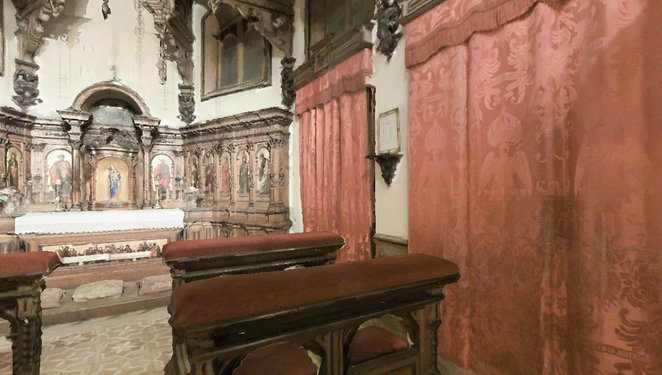}}\hspace*{0.025in}\fcolorbox[HTML]{B0B5BA}{FFFFFF}{\includegraphics[width=\gridpw,height=\gridph]{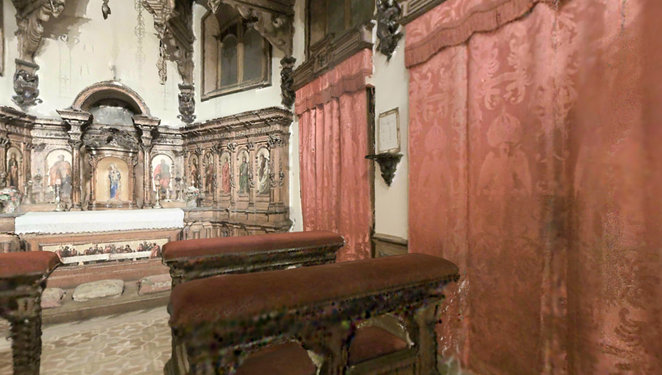}}\hspace*{0.025in}\fcolorbox[HTML]{B0B5BA}{FFFFFF}{\includegraphics[width=\gridpw,height=\gridph]{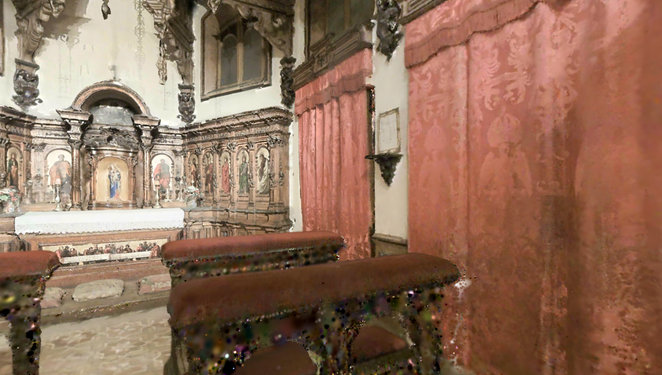}}\hspace*{0.025in}\fcolorbox[HTML]{B0B5BA}{FFFFFF}{\includegraphics[width=\gridpw,height=\gridph]{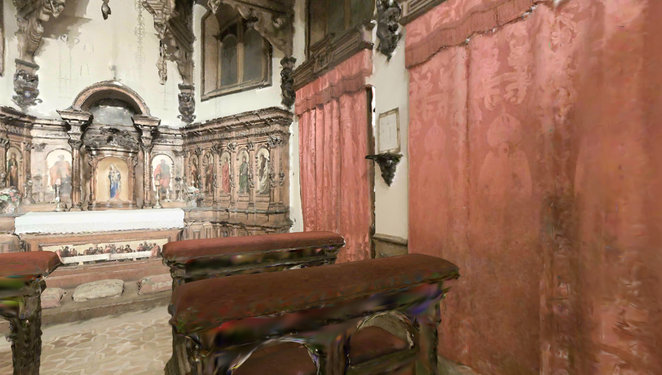}}\hspace*{0.025in}\fcolorbox[HTML]{B0B5BA}{FFFFFF}{\includegraphics[width=\gridpw,height=\gridph]{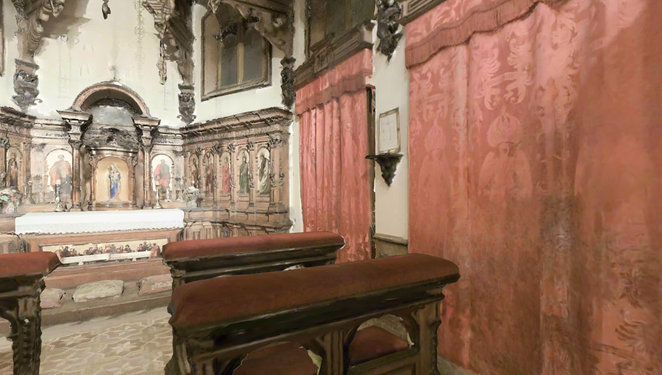}}\hspace*{0.025in}\fcolorbox[HTML]{B0B5BA}{FFFFFF}{\includegraphics[width=\gridpw,height=\gridph]{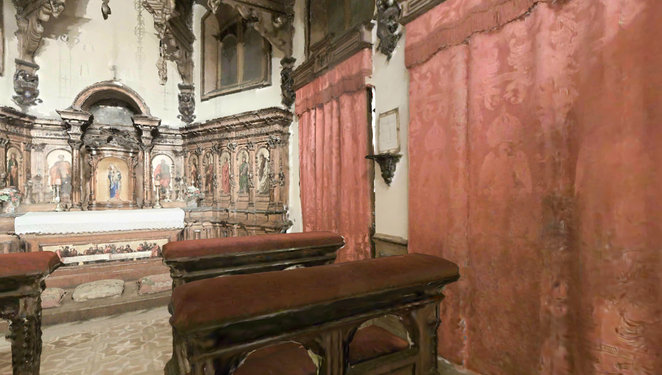}}\par
\vspace{0.025in}
\setlength{\gridph}{\dimexpr\gridpw*680/1200\relax}%
\noindent\makebox[0.16in][c]{\rotatebox{90}{\makebox[\gridph][c]{\fontsize{4.5}{5.4}\selectfont Normals}}}\hspace*{0in}\fcolorbox[HTML]{B0B5BA}{FFFFFF}{\includegraphics[width=\gridpw,height=\gridph]{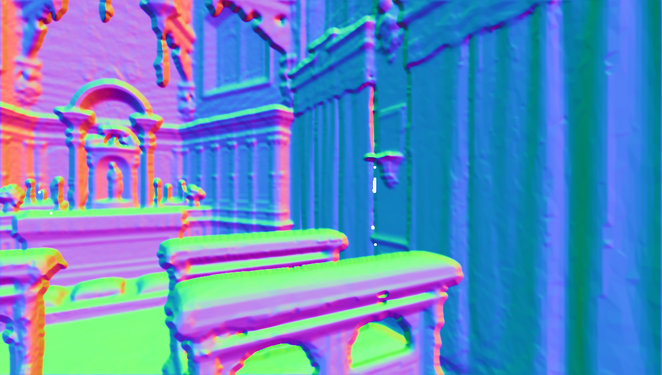}}\hspace*{0.025in}\fcolorbox[HTML]{B0B5BA}{FFFFFF}{\includegraphics[width=\gridpw,height=\gridph]{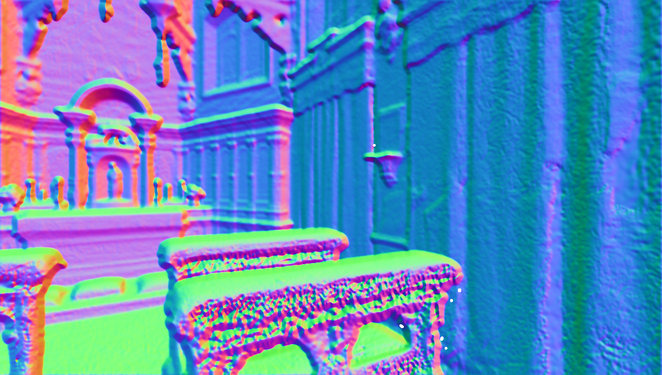}}\hspace*{0.025in}\fcolorbox[HTML]{B0B5BA}{FFFFFF}{\includegraphics[width=\gridpw,height=\gridph]{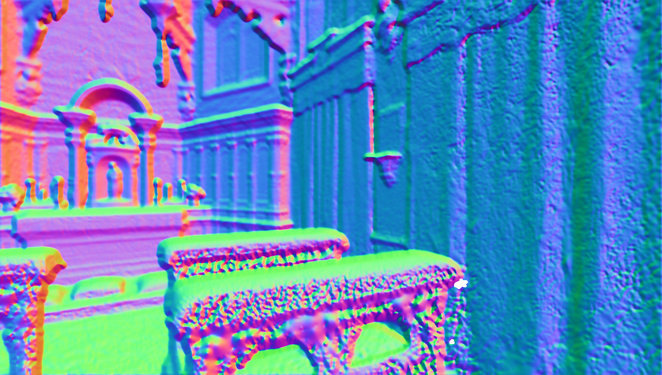}}\hspace*{0.025in}\fcolorbox[HTML]{B0B5BA}{FFFFFF}{\includegraphics[width=\gridpw,height=\gridph]{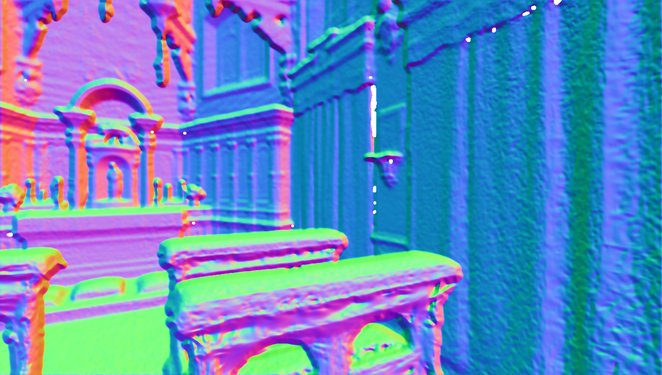}}\hspace*{0.025in}\fcolorbox[HTML]{B0B5BA}{FFFFFF}{\includegraphics[width=\gridpw,height=\gridph]{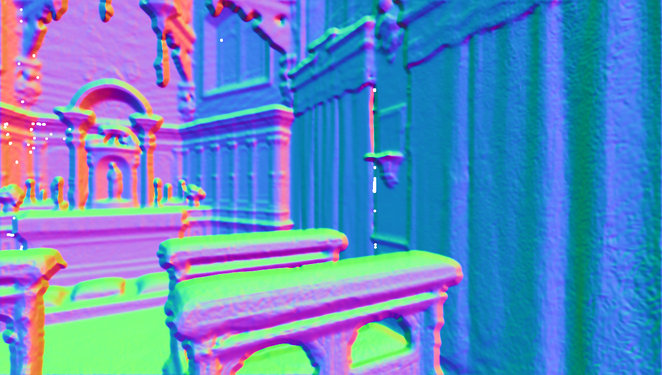}}\hspace*{0.025in}\fcolorbox[HTML]{B0B5BA}{FFFFFF}{\includegraphics[width=\gridpw,height=\gridph]{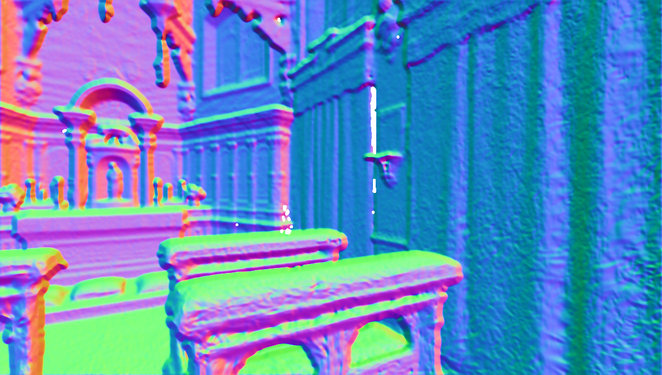}}\par
\vspace{0.025in}
\setlength{\gridph}{\dimexpr\gridpw*680/1200\relax}%
\noindent\makebox[0.16in][c]{\rotatebox{90}{\makebox[\gridph][c]{\fontsize{4.5}{5.4}\selectfont Semantics}}}\hspace*{0in}\fcolorbox[HTML]{B0B5BA}{FFFFFF}{\includegraphics[width=\gridpw,height=\gridph]{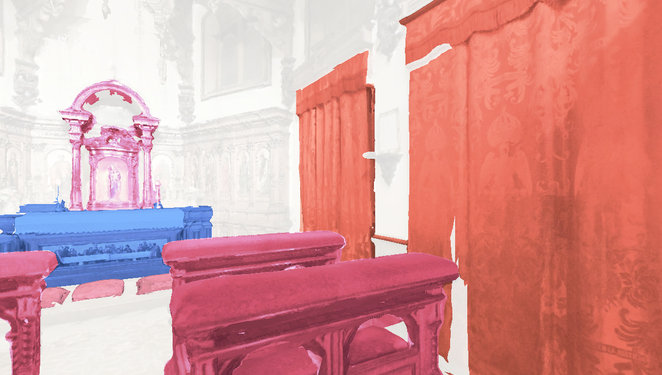}}\hspace*{0.025in}\fcolorbox[HTML]{B0B5BA}{FFFFFF}{\includegraphics[width=\gridpw,height=\gridph]{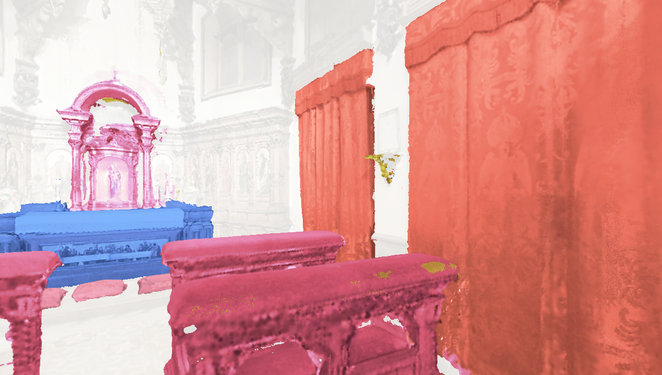}}\hspace*{0.025in}\fcolorbox[HTML]{B0B5BA}{FFFFFF}{\includegraphics[width=\gridpw,height=\gridph]{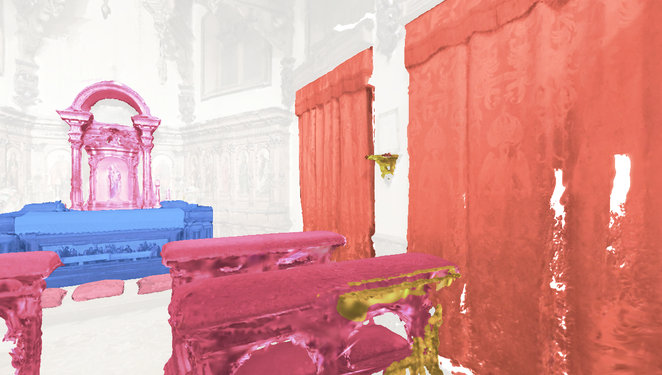}}\llap{\raisebox{\dimexpr\gridph-\height\relax}{{\setlength{\fboxsep}{0.8pt}\colorbox{white}{$\dagger$}}}}\hspace*{0.025in}\fcolorbox[HTML]{B0B5BA}{FFFFFF}{\includegraphics[width=\gridpw,height=\gridph]{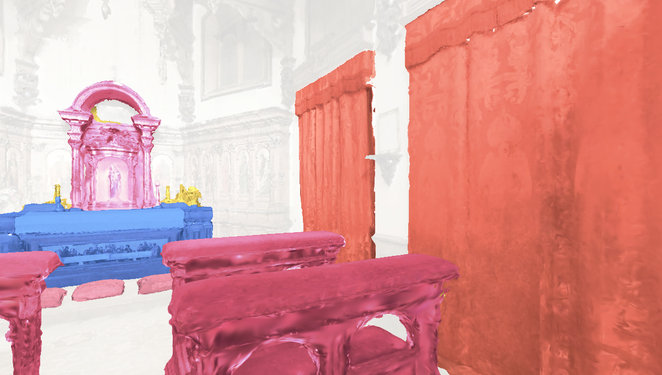}}\hspace*{0.025in}\fcolorbox[HTML]{B0B5BA}{FFFFFF}{\includegraphics[width=\gridpw,height=\gridph]{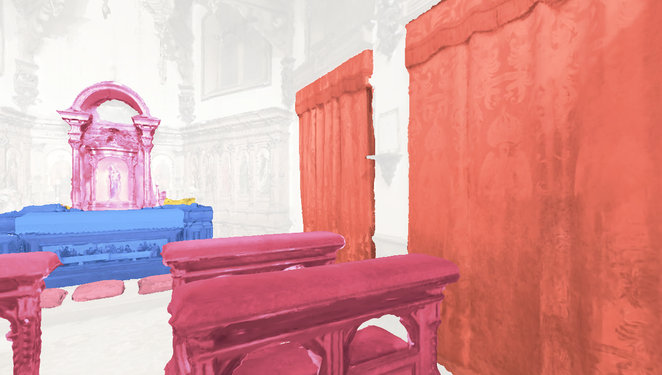}}\hspace*{0.025in}\fcolorbox[HTML]{B0B5BA}{FFFFFF}{\includegraphics[width=\gridpw,height=\gridph]{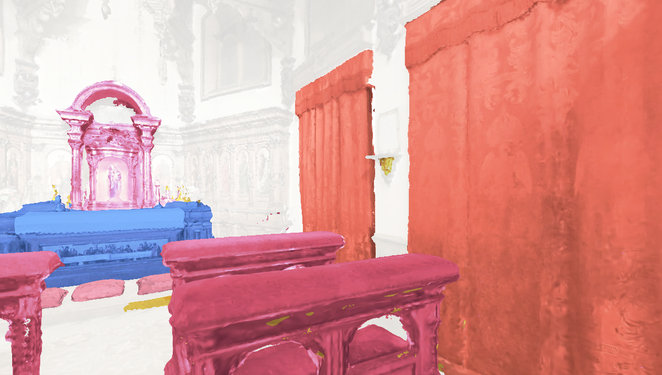}}\par
\endgroup

  \caption{\textbf{Object views on Matterport3D} (\texttt{GdvgFV5R1Z5} and \texttt{gZ6f7yhEvPG}), in RGB, normals, and semantics. White: no surface rendered. {$^\dagger$}: our map along the trajectory of the method, also for the semantics of ActiveGAMER, which has none.}
  \label{fig:suppl_qualitative_mp3d_0}
\end{figure*}

\begin{figure*}[p]
  \centering
  \ifdefined\gridpw\else\newlength{\gridpw}\newlength{\gridph}\fi
\begingroup\offinterlineskip\setlength{\fboxsep}{0pt}\setlength{\fboxrule}{0.3pt}%
\sffamily\fontsize{6}{7.2}\selectfont \color[HTML]{1E2328}%
\setlength{\gridpw}{\dimexpr(\textwidth-0.16in-0.125in)/6-0.6pt\relax}%
\noindent\hspace*{0.16in}\makebox[\dimexpr1\gridpw+0.6pt+0in\relax][c]{\rule[-0.35em]{0pt}{1.4em}\begin{tabular}[b]{@{}c@{}}\strut\\Ground truth\end{tabular}}\hspace*{0.025in}\makebox[\dimexpr1\gridpw+0.6pt+0in\relax][c]{\rule[-0.35em]{0pt}{1.4em}\begin{tabular}[b]{@{}c@{}}\cite{chen2025neurips}\\ActiveSGM\end{tabular}}\hspace*{0.025in}\makebox[\dimexpr1\gridpw+0.6pt+0in\relax][c]{\rule[-0.35em]{0pt}{1.4em}\begin{tabular}[b]{@{}c@{}}\cite{chen2025cvpr}\\ActiveGAMER\end{tabular}}\hspace*{0.025in}\makebox[\dimexpr1\gridpw+0.6pt+0in\relax][c]{\rule[-0.35em]{0pt}{1.4em}\begin{tabular}[b]{@{}c@{}}\cite{li2026cvpr}\\MAGICIAN\smash{$^\dagger$}\end{tabular}}\hspace*{0.025in}\makebox[\dimexpr1\gridpw+0.6pt+0in\relax][c]{\rule[-0.35em]{0pt}{1.4em}\begin{tabular}[b]{@{}c@{}}\cite{jin2026eccv}\\\rthree{}\smash{$^\dagger$}\end{tabular}}\hspace*{0.025in}\makebox[\dimexpr1\gridpw+0.6pt+0in\relax][c]{\rule[-0.35em]{0pt}{1.4em}\begin{tabular}[b]{@{}c@{}}\strut\\DUO\end{tabular}}\par
\vspace{0.025in}
\noindent\hspace*{0.16in}\makebox[\dimexpr\textwidth-0.16in\relax][l]{\rule[-0.35em]{0pt}{1.4em}\texttt{HxpKQynjfin}, chair (view 125)}\par
\setlength{\gridph}{\dimexpr\gridpw*680/1200\relax}%
\noindent\makebox[0.16in][c]{\rotatebox{90}{\makebox[\gridph][c]{\fontsize{4.5}{5.4}\selectfont RGB}}}\hspace*{0in}\fcolorbox[HTML]{B0B5BA}{FFFFFF}{\includegraphics[width=\gridpw,height=\gridph]{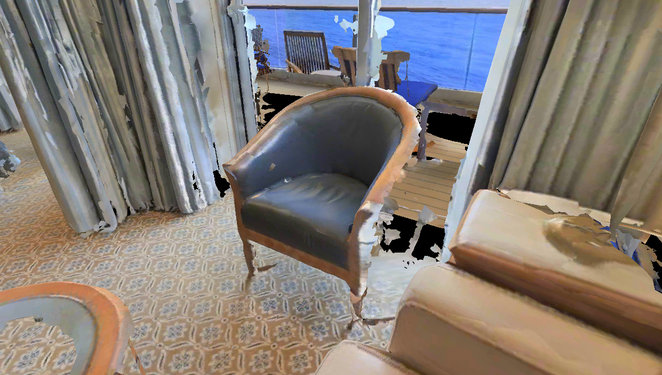}}\hspace*{0.025in}\fcolorbox[HTML]{B0B5BA}{FFFFFF}{\includegraphics[width=\gridpw,height=\gridph]{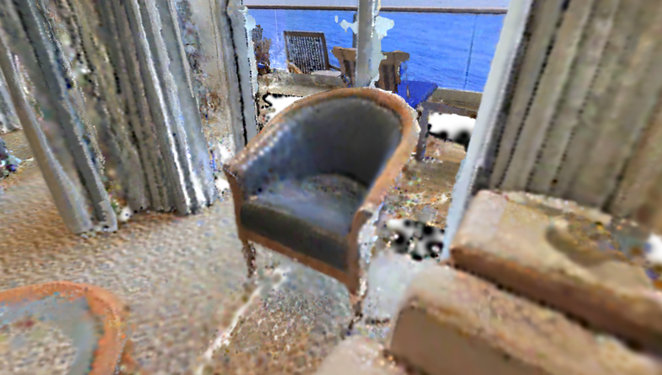}}\hspace*{0.025in}\fcolorbox[HTML]{B0B5BA}{FFFFFF}{\includegraphics[width=\gridpw,height=\gridph]{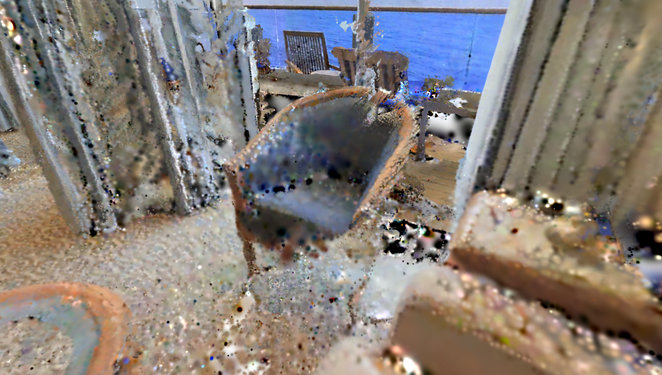}}\hspace*{0.025in}\fcolorbox[HTML]{B0B5BA}{FFFFFF}{\includegraphics[width=\gridpw,height=\gridph]{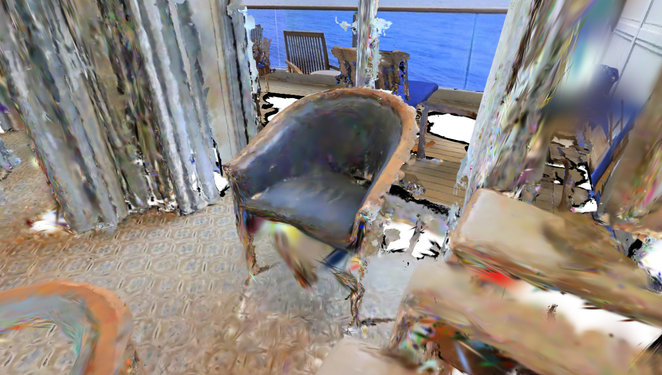}}\hspace*{0.025in}\fcolorbox[HTML]{B0B5BA}{FFFFFF}{\includegraphics[width=\gridpw,height=\gridph]{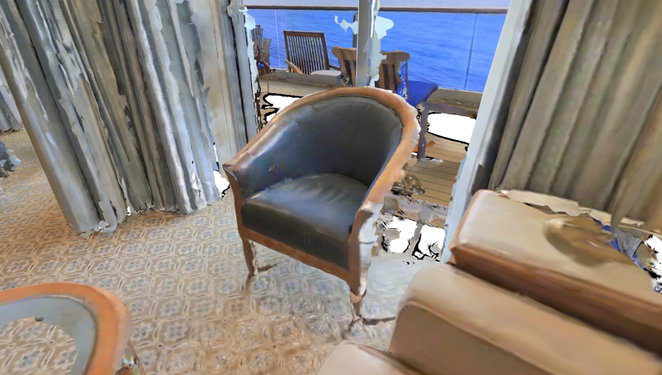}}\hspace*{0.025in}\fcolorbox[HTML]{B0B5BA}{FFFFFF}{\includegraphics[width=\gridpw,height=\gridph]{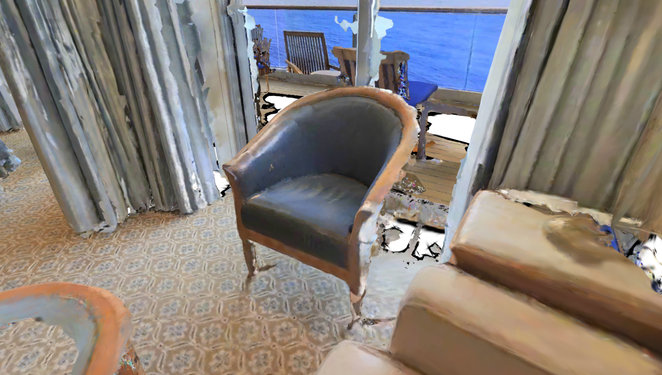}}\par
\vspace{0.025in}
\setlength{\gridph}{\dimexpr\gridpw*680/1200\relax}%
\noindent\makebox[0.16in][c]{\rotatebox{90}{\makebox[\gridph][c]{\fontsize{4.5}{5.4}\selectfont Normals}}}\hspace*{0in}\fcolorbox[HTML]{B0B5BA}{FFFFFF}{\includegraphics[width=\gridpw,height=\gridph]{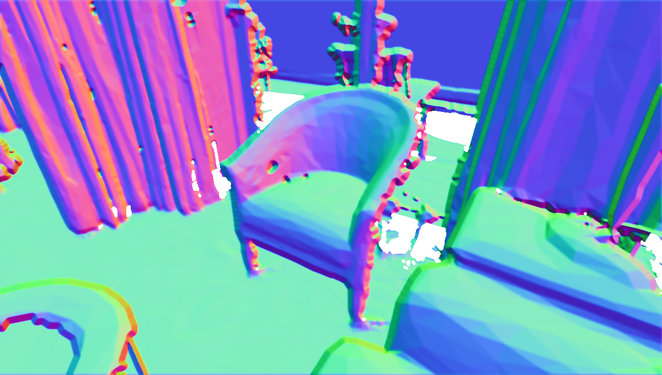}}\hspace*{0.025in}\fcolorbox[HTML]{B0B5BA}{FFFFFF}{\includegraphics[width=\gridpw,height=\gridph]{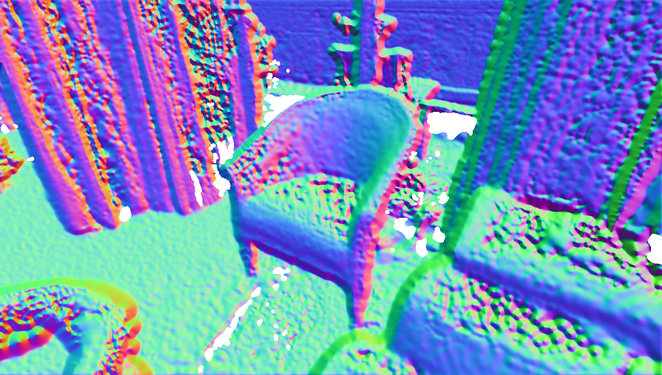}}\hspace*{0.025in}\fcolorbox[HTML]{B0B5BA}{FFFFFF}{\includegraphics[width=\gridpw,height=\gridph]{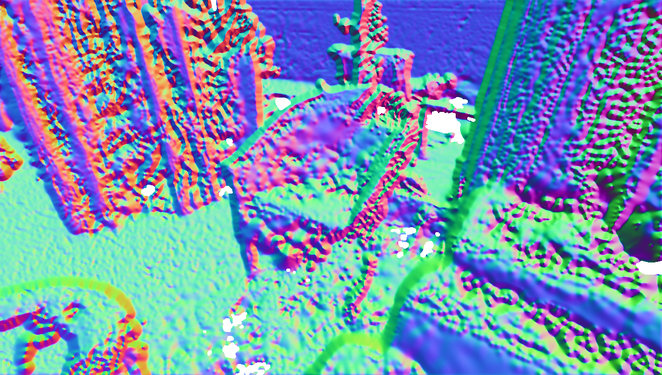}}\hspace*{0.025in}\fcolorbox[HTML]{B0B5BA}{FFFFFF}{\includegraphics[width=\gridpw,height=\gridph]{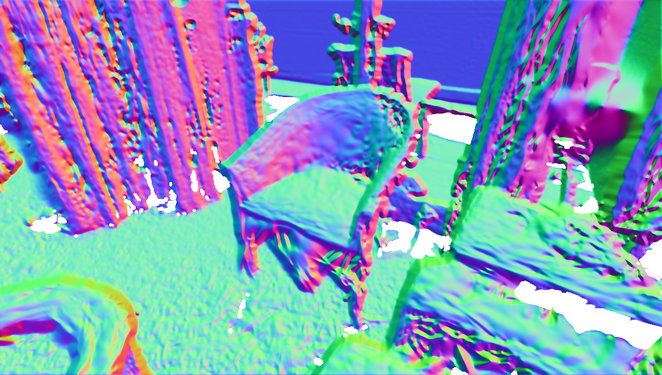}}\hspace*{0.025in}\fcolorbox[HTML]{B0B5BA}{FFFFFF}{\includegraphics[width=\gridpw,height=\gridph]{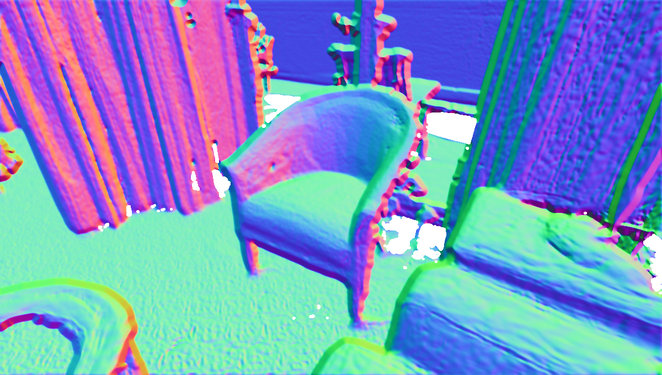}}\hspace*{0.025in}\fcolorbox[HTML]{B0B5BA}{FFFFFF}{\includegraphics[width=\gridpw,height=\gridph]{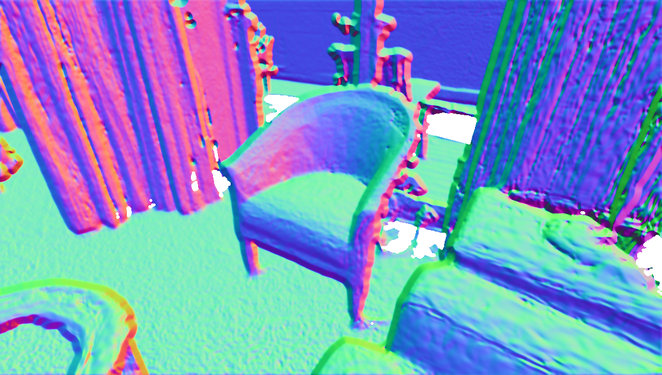}}\par
\vspace{0.025in}
\setlength{\gridph}{\dimexpr\gridpw*680/1200\relax}%
\noindent\makebox[0.16in][c]{\rotatebox{90}{\makebox[\gridph][c]{\fontsize{4.5}{5.4}\selectfont Semantics}}}\hspace*{0in}\fcolorbox[HTML]{B0B5BA}{FFFFFF}{\includegraphics[width=\gridpw,height=\gridph]{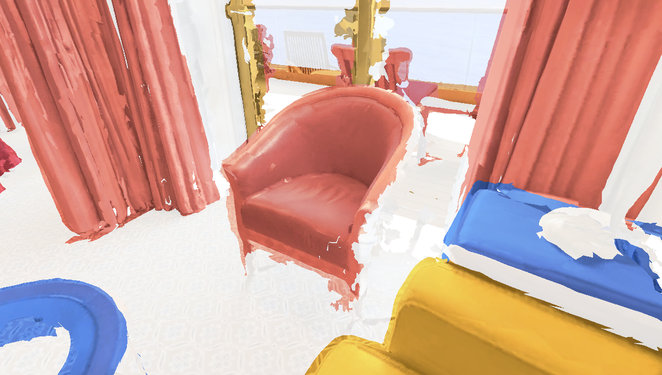}}\hspace*{0.025in}\fcolorbox[HTML]{B0B5BA}{FFFFFF}{\includegraphics[width=\gridpw,height=\gridph]{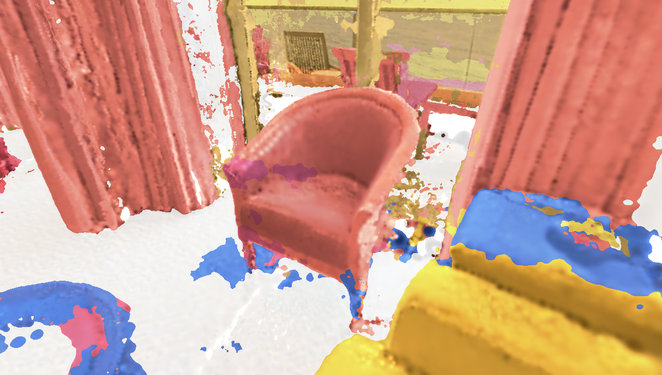}}\hspace*{0.025in}\fcolorbox[HTML]{B0B5BA}{FFFFFF}{\includegraphics[width=\gridpw,height=\gridph]{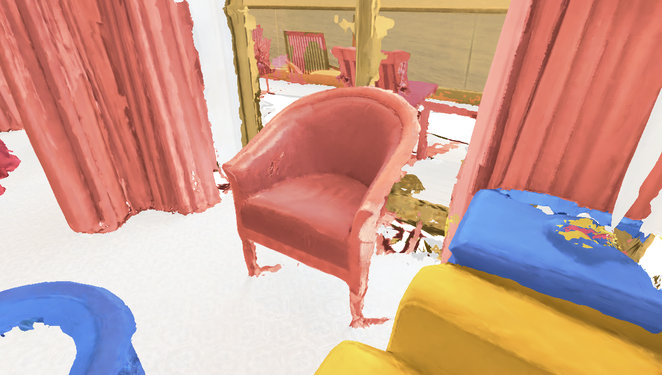}}\llap{\raisebox{\dimexpr\gridph-\height\relax}{{\setlength{\fboxsep}{0.8pt}\colorbox{white}{$\dagger$}}}}\hspace*{0.025in}\fcolorbox[HTML]{B0B5BA}{FFFFFF}{\includegraphics[width=\gridpw,height=\gridph]{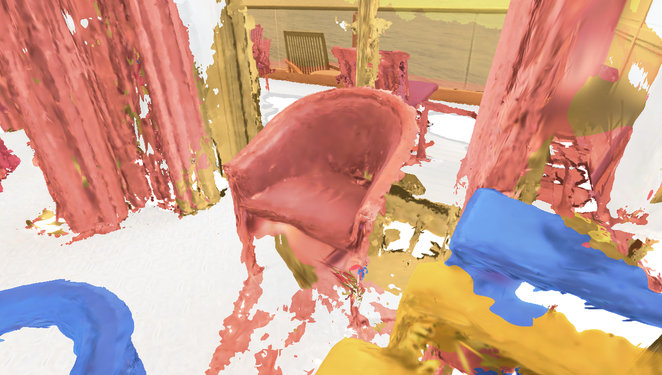}}\hspace*{0.025in}\fcolorbox[HTML]{B0B5BA}{FFFFFF}{\includegraphics[width=\gridpw,height=\gridph]{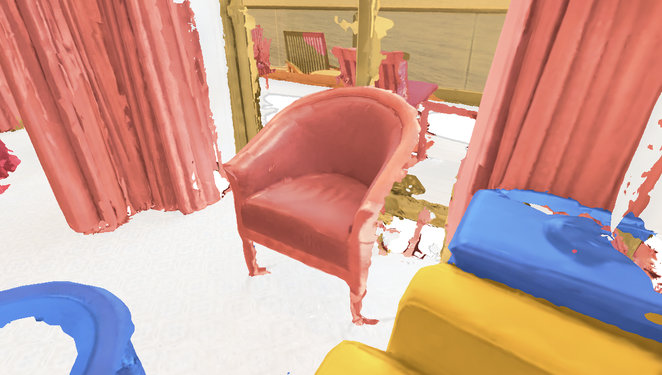}}\hspace*{0.025in}\fcolorbox[HTML]{B0B5BA}{FFFFFF}{\includegraphics[width=\gridpw,height=\gridph]{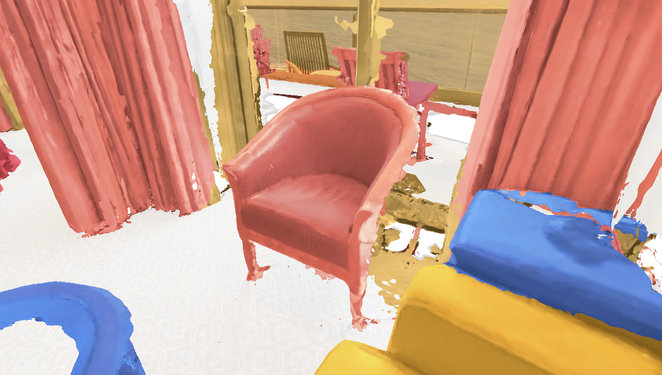}}\par
\vspace{0.12in}
\noindent\hspace*{0.16in}\makebox[\dimexpr\textwidth-0.16in\relax][l]{\rule[-0.35em]{0pt}{1.4em}\texttt{pLe4wQe7qrG}, column (view 12)}\par
\setlength{\gridph}{\dimexpr\gridpw*680/1200\relax}%
\noindent\makebox[0.16in][c]{\rotatebox{90}{\makebox[\gridph][c]{\fontsize{4.5}{5.4}\selectfont RGB}}}\hspace*{0in}\fcolorbox[HTML]{B0B5BA}{FFFFFF}{\includegraphics[width=\gridpw,height=\gridph]{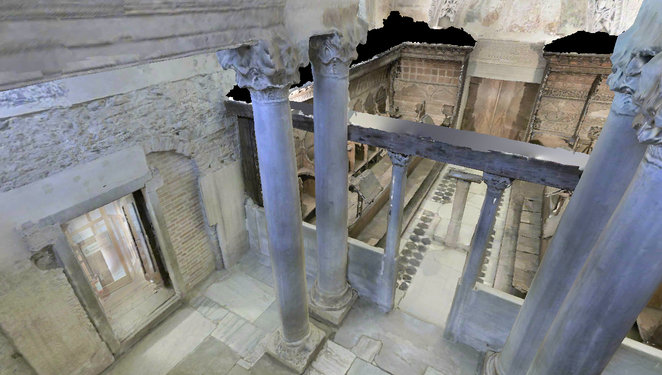}}\hspace*{0.025in}\fcolorbox[HTML]{B0B5BA}{FFFFFF}{\includegraphics[width=\gridpw,height=\gridph]{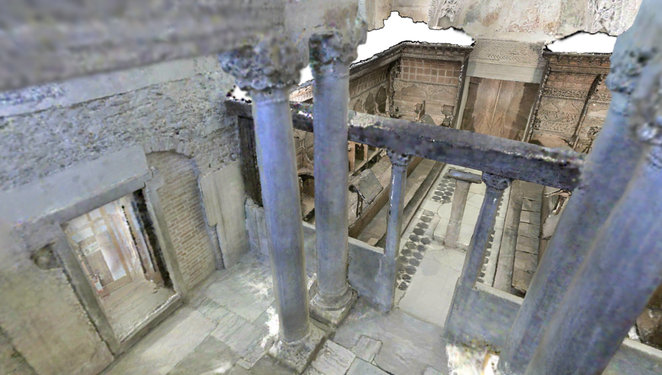}}\hspace*{0.025in}\fcolorbox[HTML]{B0B5BA}{FFFFFF}{\includegraphics[width=\gridpw,height=\gridph]{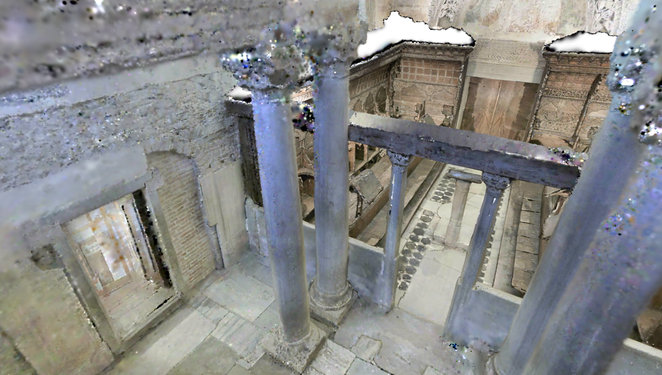}}\hspace*{0.025in}\fcolorbox[HTML]{B0B5BA}{FFFFFF}{\includegraphics[width=\gridpw,height=\gridph]{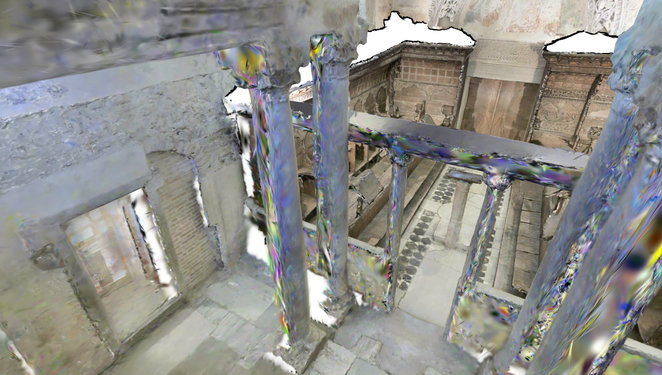}}\hspace*{0.025in}\fcolorbox[HTML]{B0B5BA}{FFFFFF}{\includegraphics[width=\gridpw,height=\gridph]{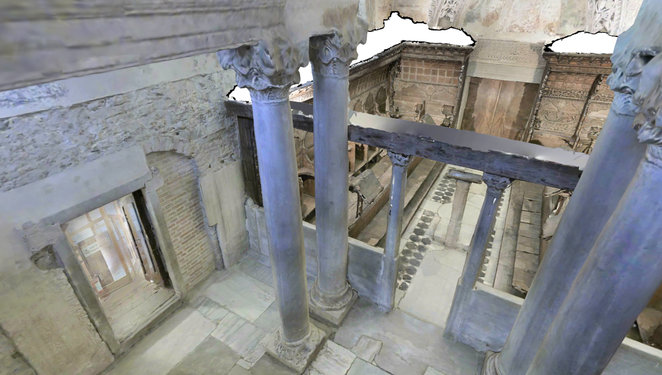}}\hspace*{0.025in}\fcolorbox[HTML]{B0B5BA}{FFFFFF}{\includegraphics[width=\gridpw,height=\gridph]{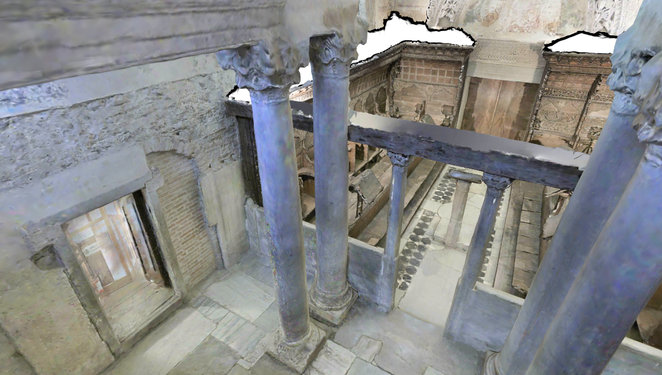}}\par
\vspace{0.025in}
\setlength{\gridph}{\dimexpr\gridpw*680/1200\relax}%
\noindent\makebox[0.16in][c]{\rotatebox{90}{\makebox[\gridph][c]{\fontsize{4.5}{5.4}\selectfont Normals}}}\hspace*{0in}\fcolorbox[HTML]{B0B5BA}{FFFFFF}{\includegraphics[width=\gridpw,height=\gridph]{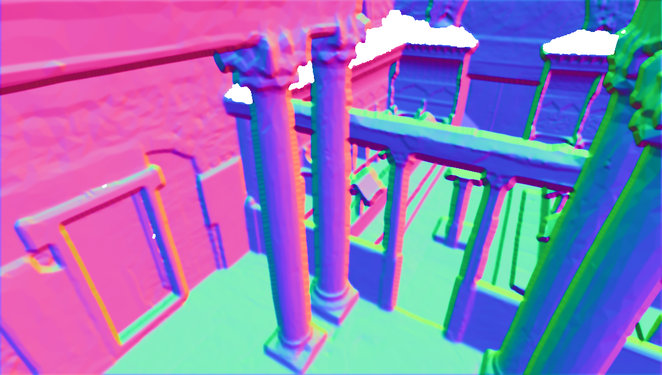}}\hspace*{0.025in}\fcolorbox[HTML]{B0B5BA}{FFFFFF}{\includegraphics[width=\gridpw,height=\gridph]{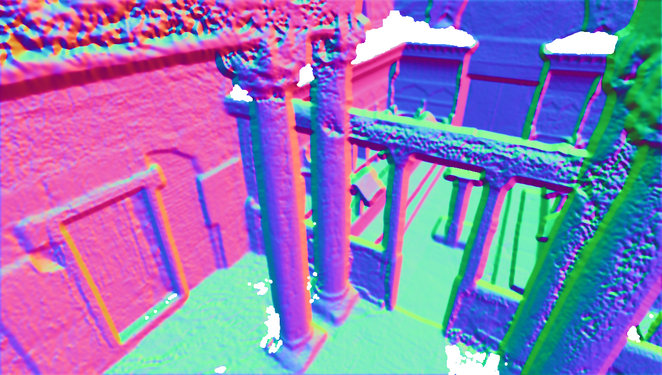}}\hspace*{0.025in}\fcolorbox[HTML]{B0B5BA}{FFFFFF}{\includegraphics[width=\gridpw,height=\gridph]{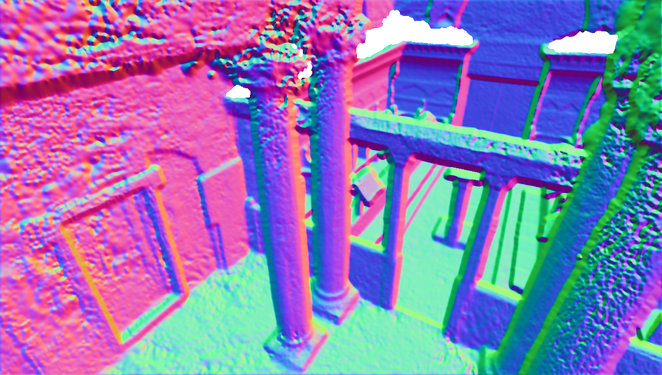}}\hspace*{0.025in}\fcolorbox[HTML]{B0B5BA}{FFFFFF}{\includegraphics[width=\gridpw,height=\gridph]{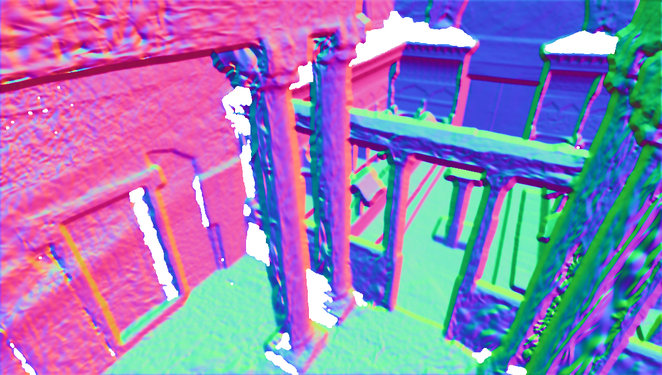}}\hspace*{0.025in}\fcolorbox[HTML]{B0B5BA}{FFFFFF}{\includegraphics[width=\gridpw,height=\gridph]{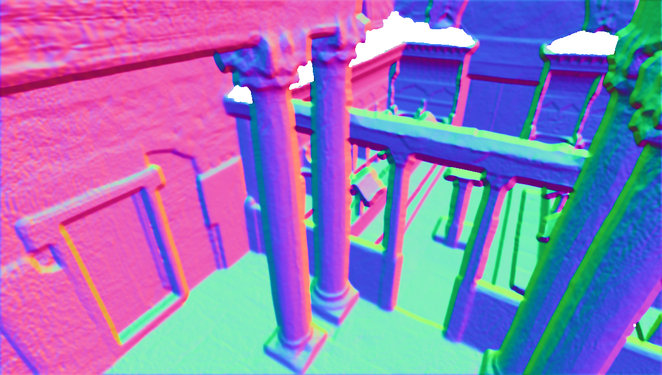}}\hspace*{0.025in}\fcolorbox[HTML]{B0B5BA}{FFFFFF}{\includegraphics[width=\gridpw,height=\gridph]{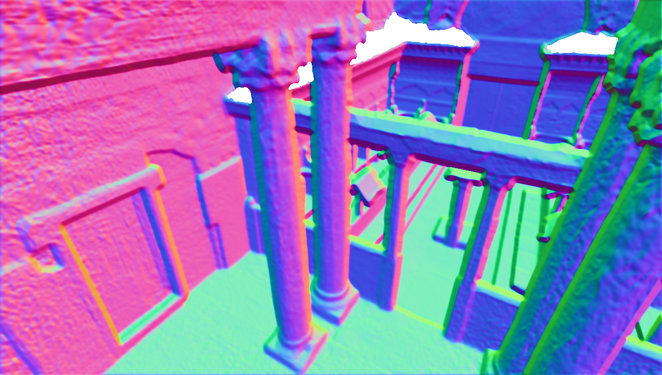}}\par
\vspace{0.025in}
\setlength{\gridph}{\dimexpr\gridpw*680/1200\relax}%
\noindent\makebox[0.16in][c]{\rotatebox{90}{\makebox[\gridph][c]{\fontsize{4.5}{5.4}\selectfont Semantics}}}\hspace*{0in}\fcolorbox[HTML]{B0B5BA}{FFFFFF}{\includegraphics[width=\gridpw,height=\gridph]{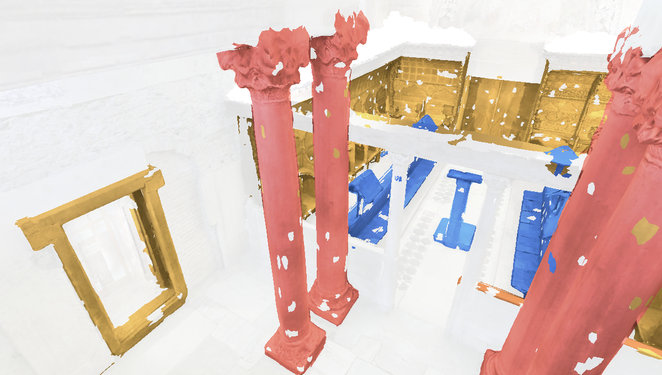}}\hspace*{0.025in}\fcolorbox[HTML]{B0B5BA}{FFFFFF}{\includegraphics[width=\gridpw,height=\gridph]{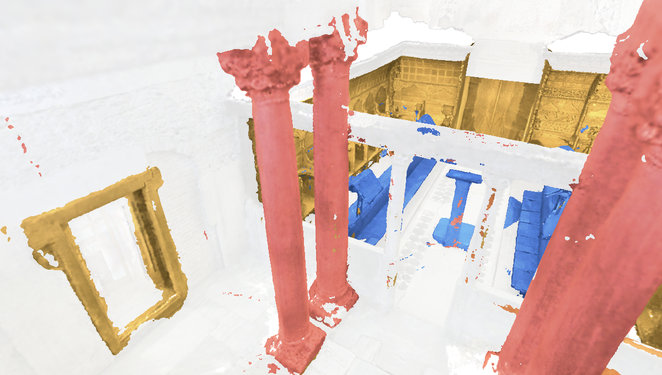}}\hspace*{0.025in}\fcolorbox[HTML]{B0B5BA}{FFFFFF}{\includegraphics[width=\gridpw,height=\gridph]{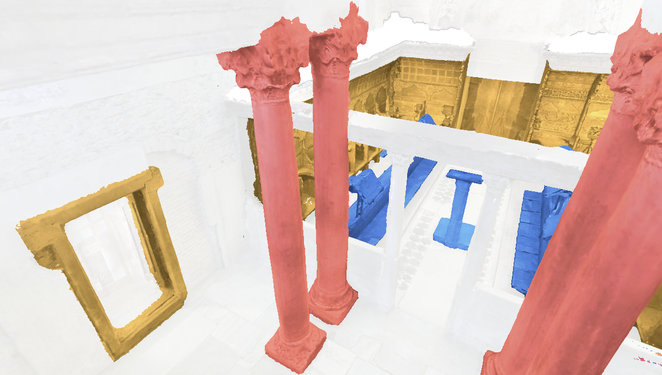}}\llap{\raisebox{\dimexpr\gridph-\height\relax}{{\setlength{\fboxsep}{0.8pt}\colorbox{white}{$\dagger$}}}}\hspace*{0.025in}\fcolorbox[HTML]{B0B5BA}{FFFFFF}{\includegraphics[width=\gridpw,height=\gridph]{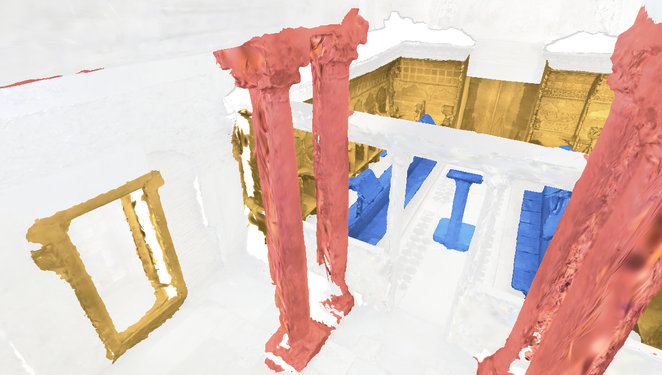}}\hspace*{0.025in}\fcolorbox[HTML]{B0B5BA}{FFFFFF}{\includegraphics[width=\gridpw,height=\gridph]{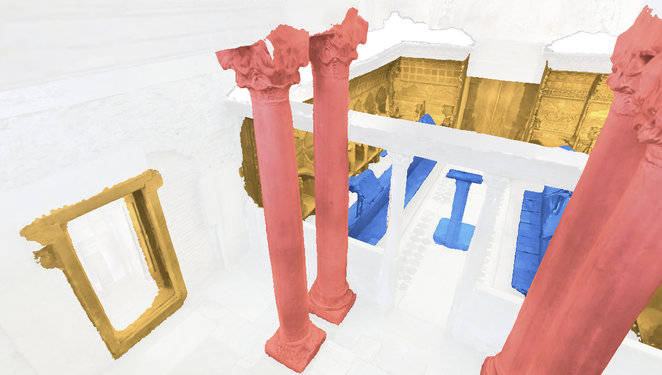}}\hspace*{0.025in}\fcolorbox[HTML]{B0B5BA}{FFFFFF}{\includegraphics[width=\gridpw,height=\gridph]{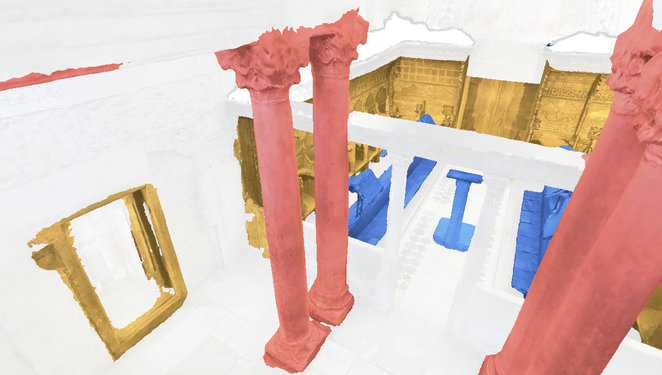}}\par
\endgroup

  \caption{\textbf{Object views on Matterport3D} (\texttt{HxpKQynjfin} and \texttt{pLe4wQe7qrG}), in RGB, normals, and semantics. White: no surface rendered. {$^\dagger$}: our map along the trajectory of the method, also for the semantics of ActiveGAMER, which has none.}
  \label{fig:suppl_qualitative_mp3d_1}
\end{figure*}

\begin{figure*}[p]
  \centering
  \ifdefined\gridpw\else\newlength{\gridpw}\newlength{\gridph}\fi
\begingroup\offinterlineskip\setlength{\fboxsep}{0pt}\setlength{\fboxrule}{0.3pt}%
\sffamily\fontsize{6}{7.2}\selectfont \color[HTML]{1E2328}%
\setlength{\gridpw}{\dimexpr(\textwidth-0.16in-0.125in)/6-0.6pt\relax}%
\noindent\hspace*{0.16in}\makebox[\dimexpr1\gridpw+0.6pt+0in\relax][c]{\rule[-0.35em]{0pt}{1.4em}\begin{tabular}[b]{@{}c@{}}\strut\\Ground truth\end{tabular}}\hspace*{0.025in}\makebox[\dimexpr1\gridpw+0.6pt+0in\relax][c]{\rule[-0.35em]{0pt}{1.4em}\begin{tabular}[b]{@{}c@{}}\cite{chen2025neurips}\\ActiveSGM\end{tabular}}\hspace*{0.025in}\makebox[\dimexpr1\gridpw+0.6pt+0in\relax][c]{\rule[-0.35em]{0pt}{1.4em}\begin{tabular}[b]{@{}c@{}}\cite{chen2025cvpr}\\ActiveGAMER\end{tabular}}\hspace*{0.025in}\makebox[\dimexpr1\gridpw+0.6pt+0in\relax][c]{\rule[-0.35em]{0pt}{1.4em}\begin{tabular}[b]{@{}c@{}}\cite{li2026cvpr}\\MAGICIAN\smash{$^\dagger$}\end{tabular}}\hspace*{0.025in}\makebox[\dimexpr1\gridpw+0.6pt+0in\relax][c]{\rule[-0.35em]{0pt}{1.4em}\begin{tabular}[b]{@{}c@{}}\cite{jin2026eccv}\\\rthree{}\smash{$^\dagger$}\end{tabular}}\hspace*{0.025in}\makebox[\dimexpr1\gridpw+0.6pt+0in\relax][c]{\rule[-0.35em]{0pt}{1.4em}\begin{tabular}[b]{@{}c@{}}\strut\\DUO\end{tabular}}\par
\vspace{0.025in}
\noindent\hspace*{0.16in}\makebox[\dimexpr\textwidth-0.16in\relax][l]{\rule[-0.35em]{0pt}{1.4em}\texttt{YmJkqBEsHnH}, column (view 60)}\par
\setlength{\gridph}{\dimexpr\gridpw*680/1200\relax}%
\noindent\makebox[0.16in][c]{\rotatebox{90}{\makebox[\gridph][c]{\fontsize{4.5}{5.4}\selectfont RGB}}}\hspace*{0in}\fcolorbox[HTML]{B0B5BA}{FFFFFF}{\includegraphics[width=\gridpw,height=\gridph]{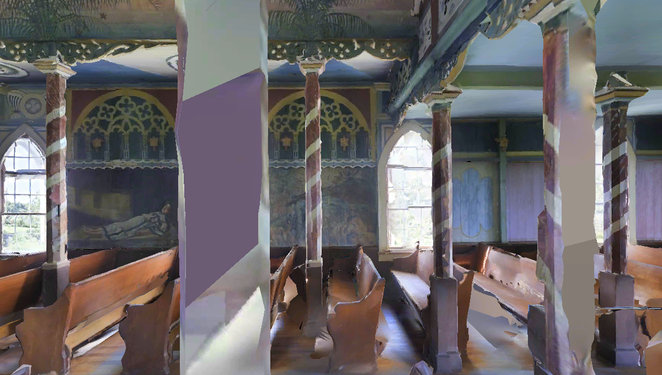}}\hspace*{0.025in}\fcolorbox[HTML]{B0B5BA}{FFFFFF}{\includegraphics[width=\gridpw,height=\gridph]{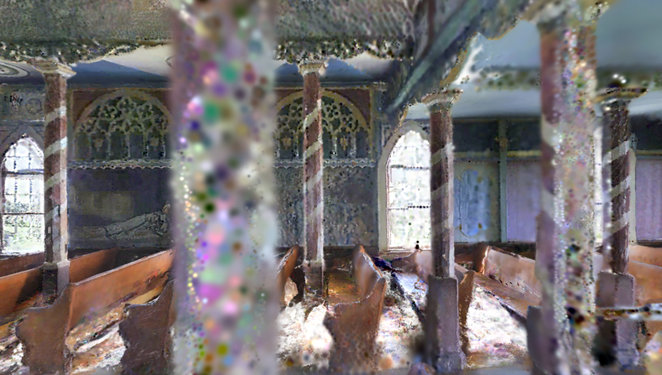}}\hspace*{0.025in}\fcolorbox[HTML]{B0B5BA}{FFFFFF}{\includegraphics[width=\gridpw,height=\gridph]{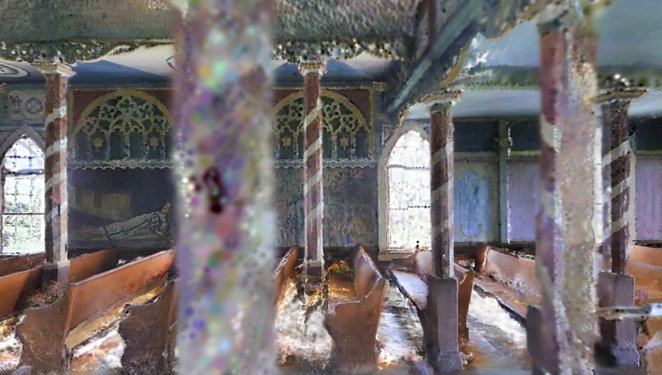}}\hspace*{0.025in}\fcolorbox[HTML]{B0B5BA}{FFFFFF}{\includegraphics[width=\gridpw,height=\gridph]{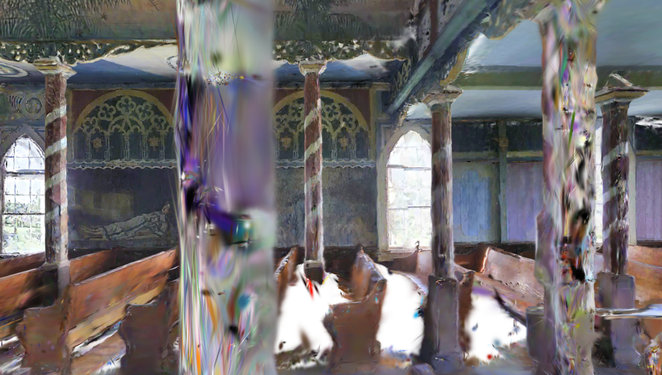}}\hspace*{0.025in}\fcolorbox[HTML]{B0B5BA}{FFFFFF}{\includegraphics[width=\gridpw,height=\gridph]{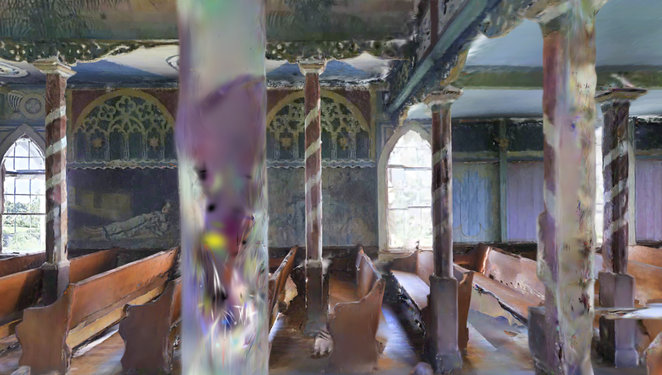}}\hspace*{0.025in}\fcolorbox[HTML]{B0B5BA}{FFFFFF}{\includegraphics[width=\gridpw,height=\gridph]{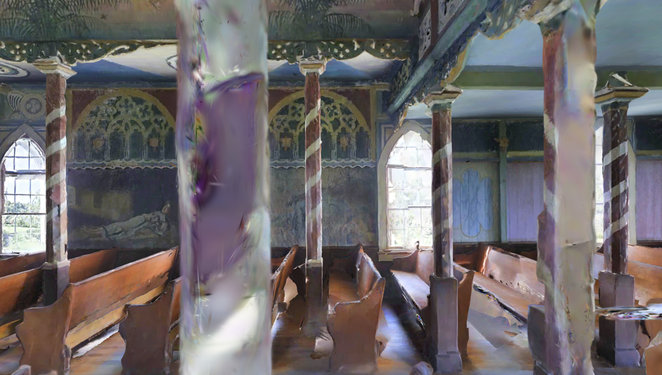}}\par
\vspace{0.025in}
\setlength{\gridph}{\dimexpr\gridpw*680/1200\relax}%
\noindent\makebox[0.16in][c]{\rotatebox{90}{\makebox[\gridph][c]{\fontsize{4.5}{5.4}\selectfont Normals}}}\hspace*{0in}\fcolorbox[HTML]{B0B5BA}{FFFFFF}{\includegraphics[width=\gridpw,height=\gridph]{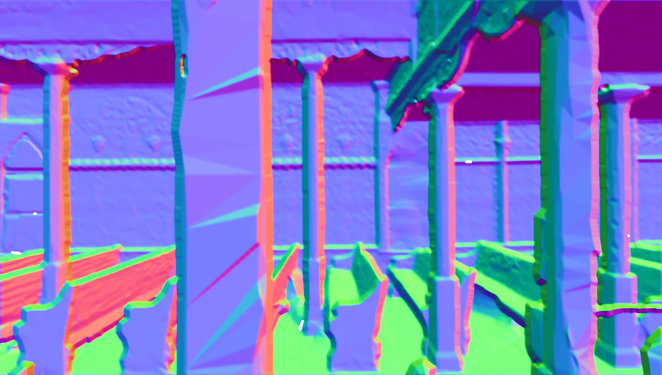}}\hspace*{0.025in}\fcolorbox[HTML]{B0B5BA}{FFFFFF}{\includegraphics[width=\gridpw,height=\gridph]{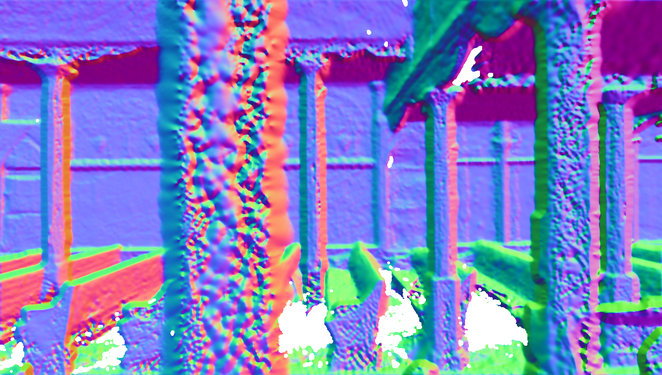}}\hspace*{0.025in}\fcolorbox[HTML]{B0B5BA}{FFFFFF}{\includegraphics[width=\gridpw,height=\gridph]{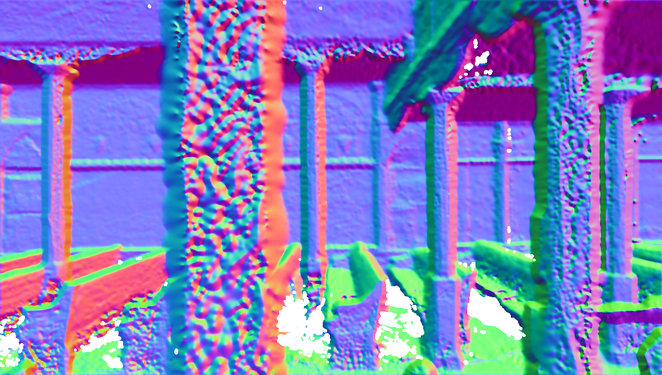}}\hspace*{0.025in}\fcolorbox[HTML]{B0B5BA}{FFFFFF}{\includegraphics[width=\gridpw,height=\gridph]{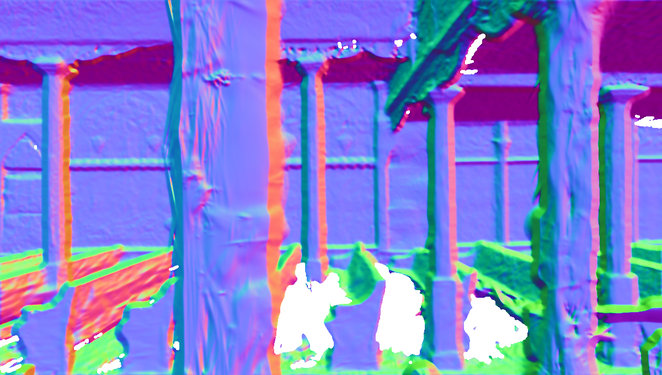}}\hspace*{0.025in}\fcolorbox[HTML]{B0B5BA}{FFFFFF}{\includegraphics[width=\gridpw,height=\gridph]{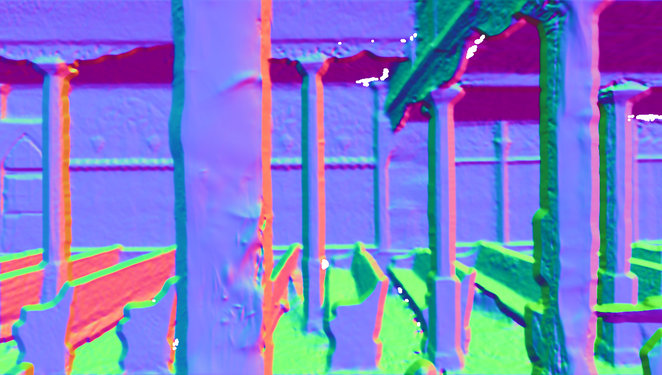}}\hspace*{0.025in}\fcolorbox[HTML]{B0B5BA}{FFFFFF}{\includegraphics[width=\gridpw,height=\gridph]{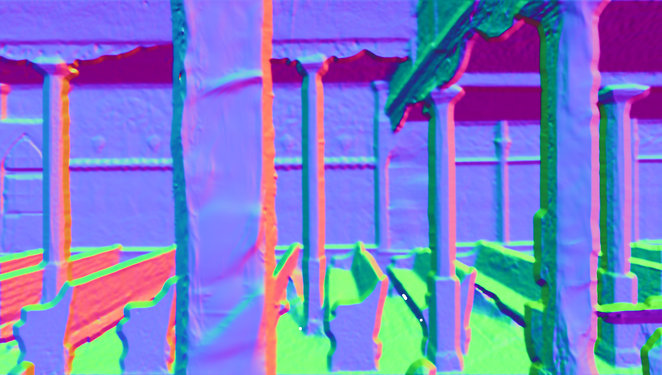}}\par
\vspace{0.025in}
\setlength{\gridph}{\dimexpr\gridpw*680/1200\relax}%
\noindent\makebox[0.16in][c]{\rotatebox{90}{\makebox[\gridph][c]{\fontsize{4.5}{5.4}\selectfont Semantics}}}\hspace*{0in}\fcolorbox[HTML]{B0B5BA}{FFFFFF}{\includegraphics[width=\gridpw,height=\gridph]{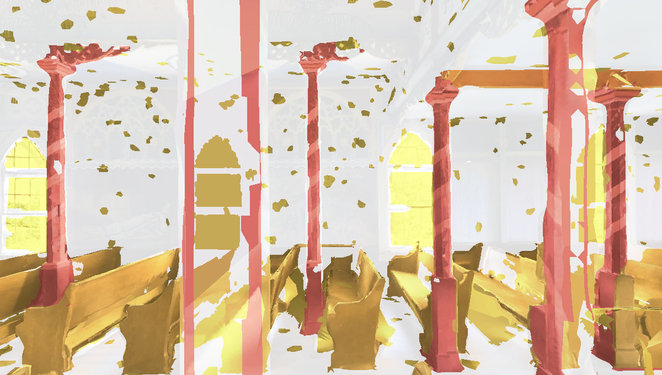}}\hspace*{0.025in}\fcolorbox[HTML]{B0B5BA}{FFFFFF}{\includegraphics[width=\gridpw,height=\gridph]{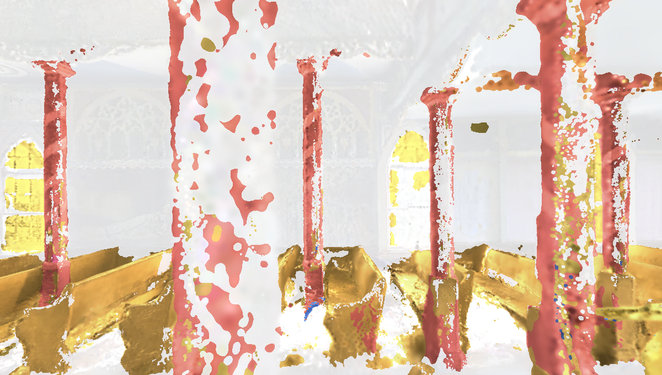}}\hspace*{0.025in}\fcolorbox[HTML]{B0B5BA}{FFFFFF}{\includegraphics[width=\gridpw,height=\gridph]{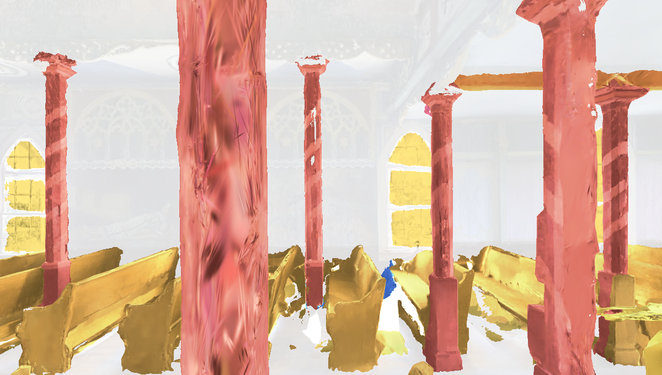}}\llap{\raisebox{\dimexpr\gridph-\height\relax}{{\setlength{\fboxsep}{0.8pt}\colorbox{white}{$\dagger$}}}}\hspace*{0.025in}\fcolorbox[HTML]{B0B5BA}{FFFFFF}{\includegraphics[width=\gridpw,height=\gridph]{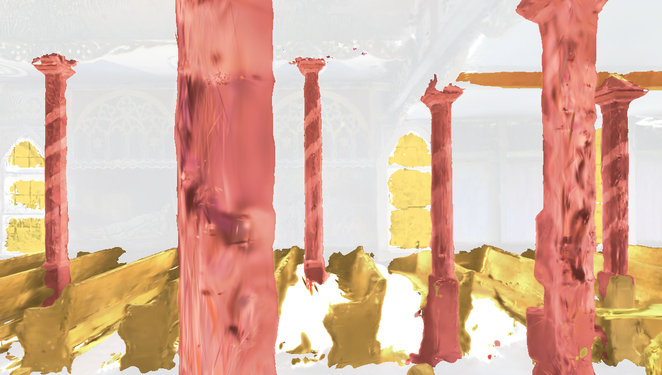}}\hspace*{0.025in}\fcolorbox[HTML]{B0B5BA}{FFFFFF}{\includegraphics[width=\gridpw,height=\gridph]{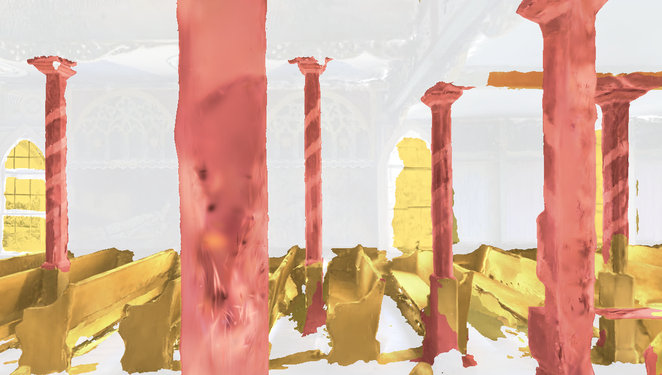}}\hspace*{0.025in}\fcolorbox[HTML]{B0B5BA}{FFFFFF}{\includegraphics[width=\gridpw,height=\gridph]{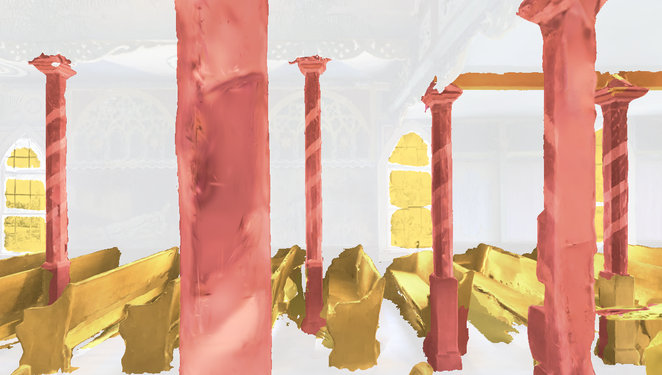}}\par
\endgroup

  \caption{\textbf{Object views on Matterport3D} (\texttt{YmJkqBEsHnH}), in RGB, normals, and semantics. White: no surface rendered. {$^\dagger$}: our map along the trajectory of the method, also for the semantics of ActiveGAMER, which has none.}
  \label{fig:suppl_qualitative_mp3d_2}
\end{figure*}

\begin{figure*}[p]
  \centering
  \ifdefined\gridpw\else\newlength{\gridpw}\newlength{\gridph}\fi
\begingroup\offinterlineskip\setlength{\fboxsep}{0pt}\setlength{\fboxrule}{0.3pt}%
\sffamily\fontsize{6}{7.2}\selectfont \color[HTML]{1E2328}%
\setlength{\gridpw}{\dimexpr(\textwidth-0.16in-0.18in)/7-0.6pt\relax}%
\noindent\hspace*{0.16in}\makebox[\dimexpr1\gridpw+0.6pt+0in\relax][c]{\fontsize{5.4}{6.48}\selectfont \rule[-0.35em]{0pt}{1.4em}\begin{tabular}[b]{@{}c@{}}\strut\\Ground truth\end{tabular}}\hspace*{0.03in}\makebox[\dimexpr1\gridpw+0.6pt+0in\relax][c]{\fontsize{5.4}{6.48}\selectfont \rule[-0.35em]{0pt}{1.4em}\begin{tabular}[b]{@{}c@{}}\cite{li2024eccv}\\SGS-SLAM\end{tabular}}\hspace*{0.03in}\makebox[\dimexpr1\gridpw+0.6pt+0in\relax][c]{\fontsize{5.4}{6.48}\selectfont \rule[-0.35em]{0pt}{1.4em}\begin{tabular}[b]{@{}c@{}}\cite{chen2025neurips}\\ActiveSGM\end{tabular}}\hspace*{0.03in}\makebox[\dimexpr1\gridpw+0.6pt+0in\relax][c]{\fontsize{5.4}{6.48}\selectfont \rule[-0.35em]{0pt}{1.4em}\begin{tabular}[b]{@{}c@{}}\cite{chen2025cvpr}\\ActiveGAMER\end{tabular}}\hspace*{0.03in}\makebox[\dimexpr1\gridpw+0.6pt+0in\relax][c]{\fontsize{5.4}{6.48}\selectfont \rule[-0.35em]{0pt}{1.4em}\begin{tabular}[b]{@{}c@{}}\cite{li2026cvpr}\\MAGICIAN\smash{$^\dagger$}\end{tabular}}\hspace*{0.03in}\makebox[\dimexpr1\gridpw+0.6pt+0in\relax][c]{\fontsize{5.4}{6.48}\selectfont \rule[-0.35em]{0pt}{1.4em}\begin{tabular}[b]{@{}c@{}}\cite{jin2026eccv}\\\rthree{}\smash{$^\dagger$}\end{tabular}}\hspace*{0.03in}\makebox[\dimexpr1\gridpw+0.6pt+0in\relax][c]{\fontsize{5.4}{6.48}\selectfont \rule[-0.35em]{0pt}{1.4em}\begin{tabular}[b]{@{}c@{}}\strut\\DUO\end{tabular}}\par
\vspace{0.03in}
\noindent\hspace*{0.16in}\makebox[\dimexpr\textwidth-0.16in\relax][l]{\fontsize{6}{7.2}\selectfont \rule[-0.35em]{0pt}{1.4em}\texttt{room\_0}}\par
\vspace{0.03in}
\setlength{\gridph}{\dimexpr\gridpw*1411/2300\relax}%
\noindent\makebox[0.16in][c]{\rotatebox{90}{\makebox[\gridph][c]{\fontsize{5.5}{6.6}\selectfont RGB}}}\hspace*{0in}\includegraphics[width=\dimexpr\gridpw+0.6pt\relax]{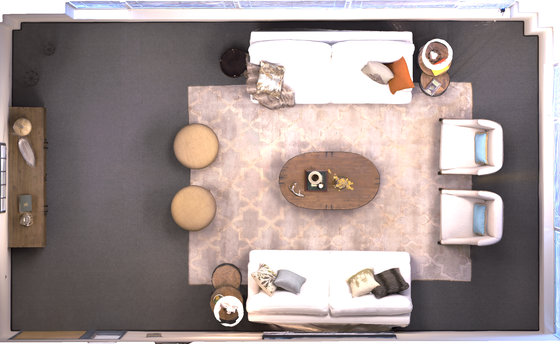}\hspace*{0.03in}\includegraphics[width=\dimexpr\gridpw+0.6pt\relax]{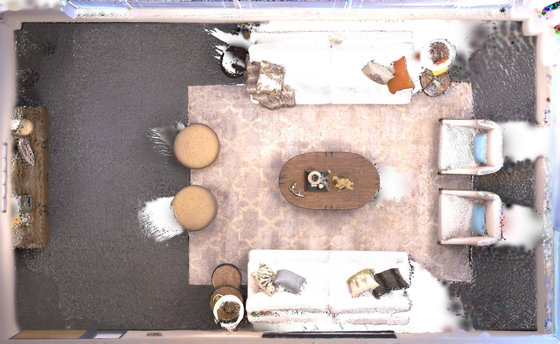}\hspace*{0.03in}\includegraphics[width=\dimexpr\gridpw+0.6pt\relax]{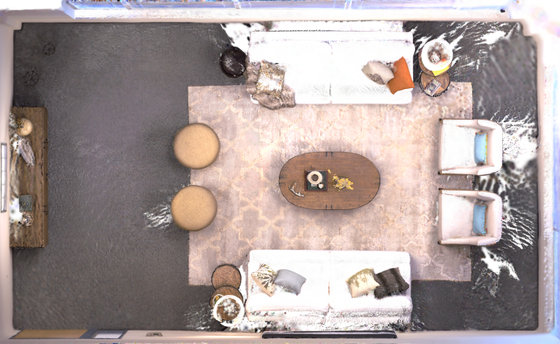}\hspace*{0.03in}\includegraphics[width=\dimexpr\gridpw+0.6pt\relax]{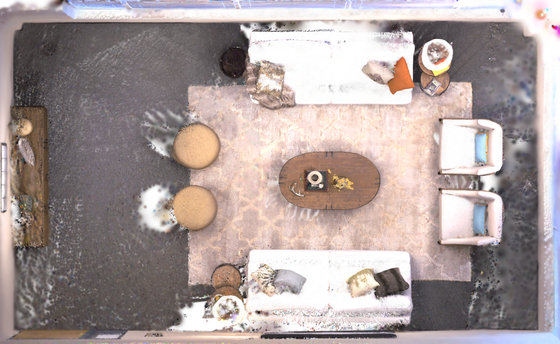}\hspace*{0.03in}\includegraphics[width=\dimexpr\gridpw+0.6pt\relax]{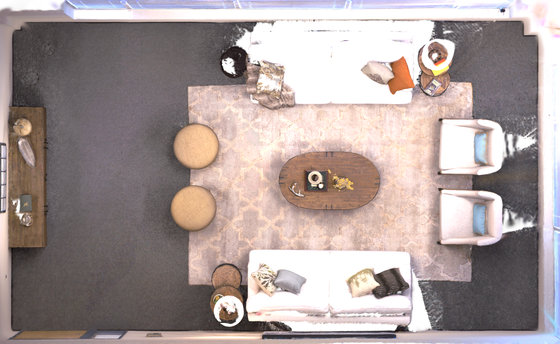}\hspace*{0.03in}\includegraphics[width=\dimexpr\gridpw+0.6pt\relax]{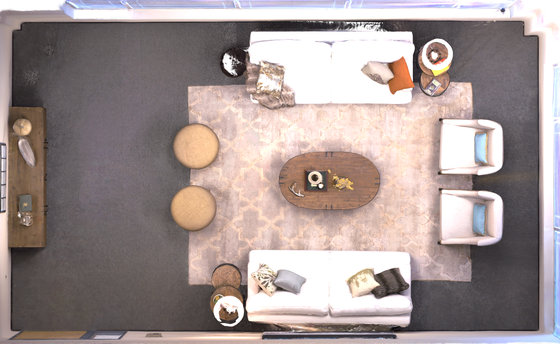}\hspace*{0.03in}\includegraphics[width=\dimexpr\gridpw+0.6pt\relax]{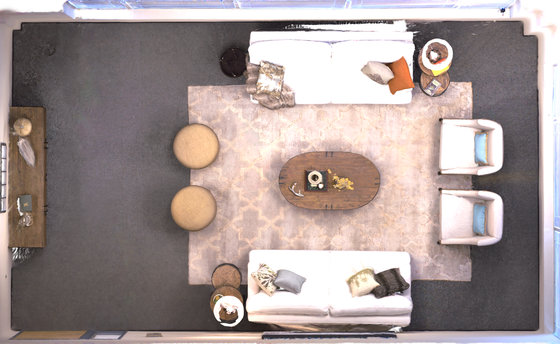}\par
\vspace{0.03in}
\setlength{\gridph}{\dimexpr\gridpw*1411/2300\relax}%
\noindent\makebox[0.16in][c]{\rotatebox{90}{\makebox[\gridph][c]{\fontsize{5.5}{6.6}\selectfont Semantics}}}\hspace*{0in}\includegraphics[width=\dimexpr\gridpw+0.6pt\relax]{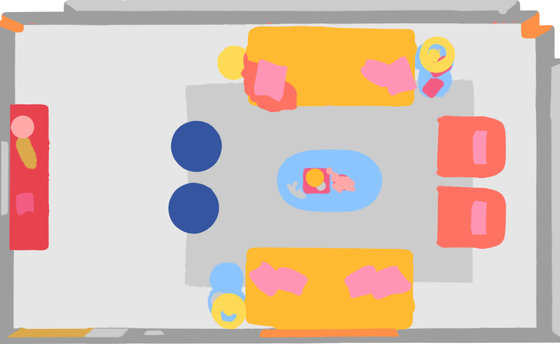}\hspace*{0.03in}\includegraphics[width=\dimexpr\gridpw+0.6pt\relax]{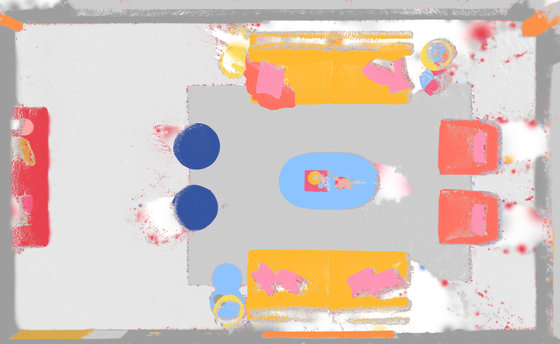}\hspace*{0.03in}\includegraphics[width=\dimexpr\gridpw+0.6pt\relax]{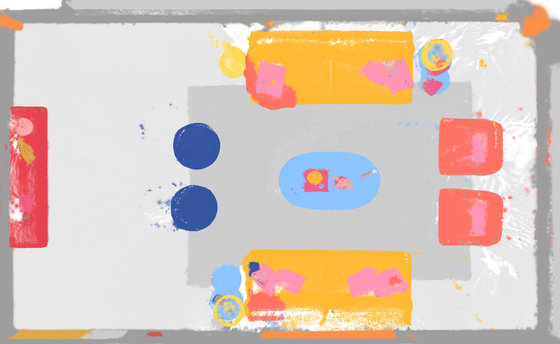}\hspace*{0.03in}\includegraphics[width=\dimexpr\gridpw+0.6pt\relax]{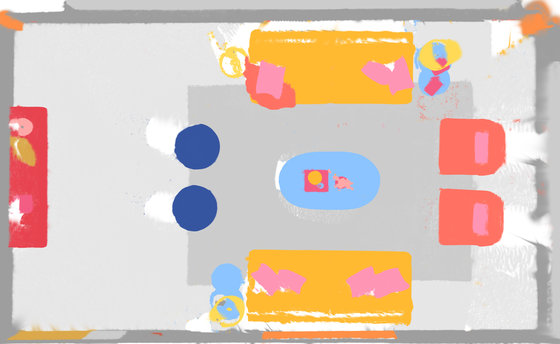}\llap{\raisebox{\dimexpr\gridph-\height\relax}{{\setlength{\fboxsep}{0.8pt}\colorbox{white}{$\dagger$}}}}\hspace*{0.03in}\includegraphics[width=\dimexpr\gridpw+0.6pt\relax]{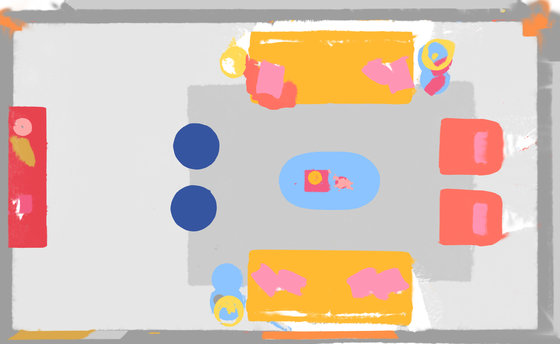}\hspace*{0.03in}\includegraphics[width=\dimexpr\gridpw+0.6pt\relax]{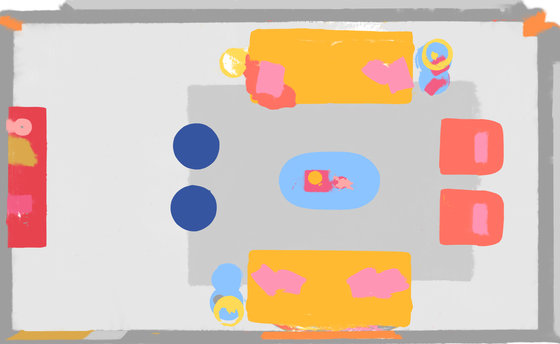}\hspace*{0.03in}\includegraphics[width=\dimexpr\gridpw+0.6pt\relax]{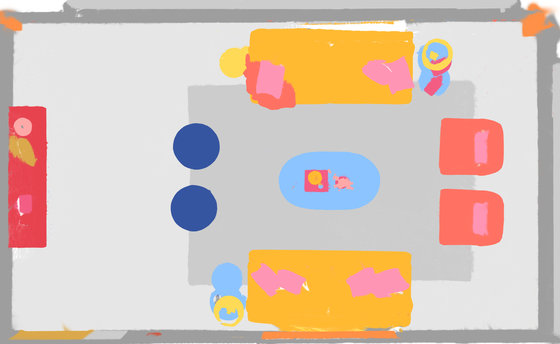}\par
\vspace{0.1in}
\noindent\hspace*{0.16in}\makebox[\dimexpr\textwidth-0.16in\relax][l]{\fontsize{6}{7.2}\selectfont \rule[-0.35em]{0pt}{1.4em}\texttt{room\_1}}\par
\vspace{0.03in}
\setlength{\gridph}{\dimexpr\gridpw*1338/2300\relax}%
\noindent\makebox[0.16in][c]{\rotatebox{90}{\makebox[\gridph][c]{\fontsize{5.5}{6.6}\selectfont RGB}}}\hspace*{0in}\includegraphics[width=\dimexpr\gridpw+0.6pt\relax]{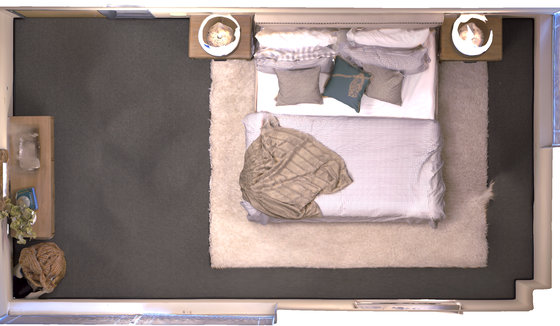}\hspace*{0.03in}\includegraphics[width=\dimexpr\gridpw+0.6pt\relax]{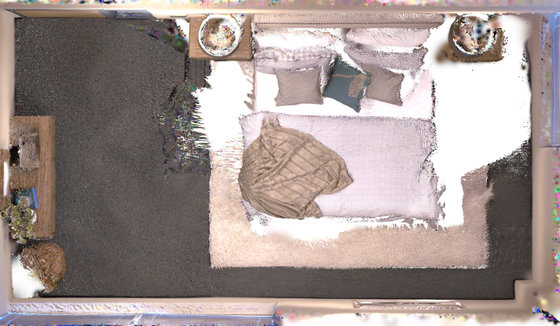}\hspace*{0.03in}\includegraphics[width=\dimexpr\gridpw+0.6pt\relax]{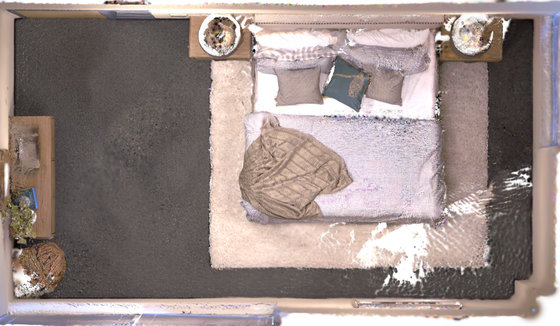}\hspace*{0.03in}\includegraphics[width=\dimexpr\gridpw+0.6pt\relax]{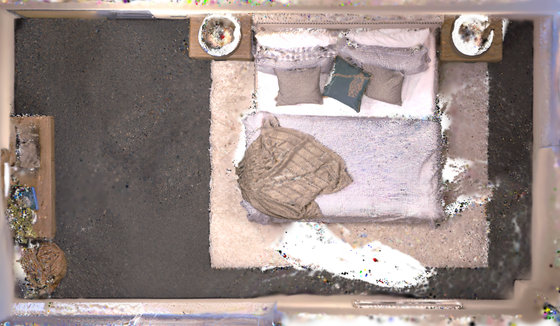}\hspace*{0.03in}\includegraphics[width=\dimexpr\gridpw+0.6pt\relax]{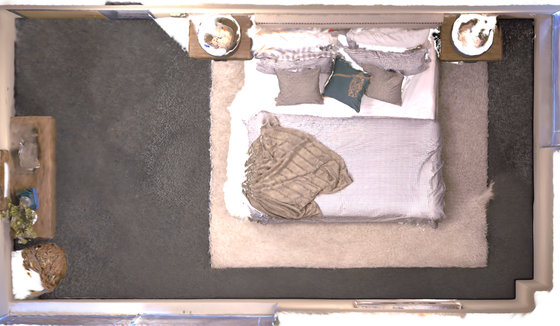}\hspace*{0.03in}\includegraphics[width=\dimexpr\gridpw+0.6pt\relax]{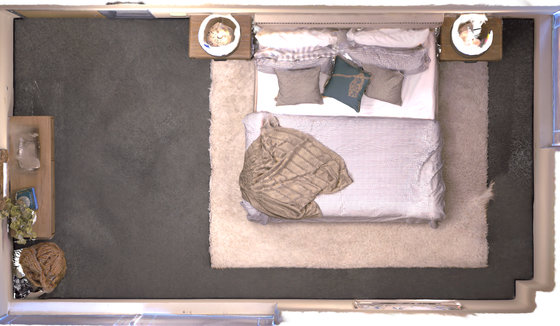}\hspace*{0.03in}\includegraphics[width=\dimexpr\gridpw+0.6pt\relax]{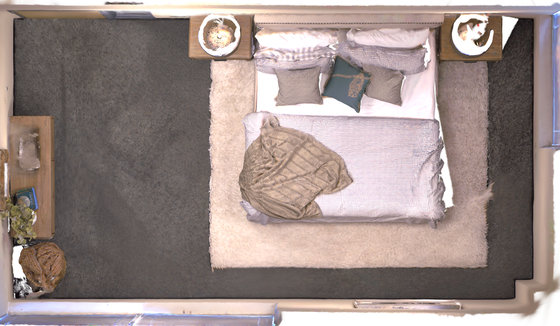}\par
\vspace{0.03in}
\setlength{\gridph}{\dimexpr\gridpw*1338/2300\relax}%
\noindent\makebox[0.16in][c]{\rotatebox{90}{\makebox[\gridph][c]{\fontsize{5.5}{6.6}\selectfont Semantics}}}\hspace*{0in}\includegraphics[width=\dimexpr\gridpw+0.6pt\relax]{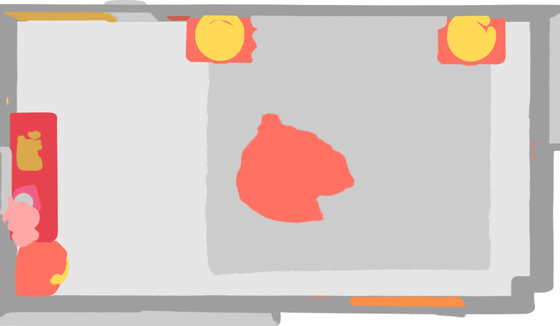}\hspace*{0.03in}\includegraphics[width=\dimexpr\gridpw+0.6pt\relax]{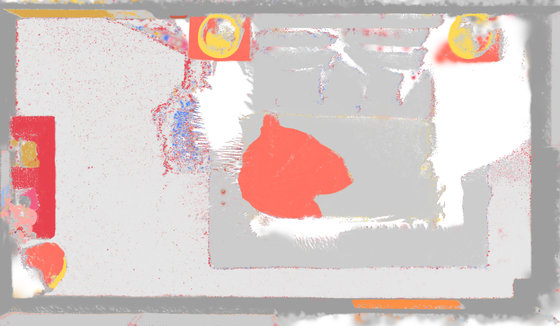}\hspace*{0.03in}\includegraphics[width=\dimexpr\gridpw+0.6pt\relax]{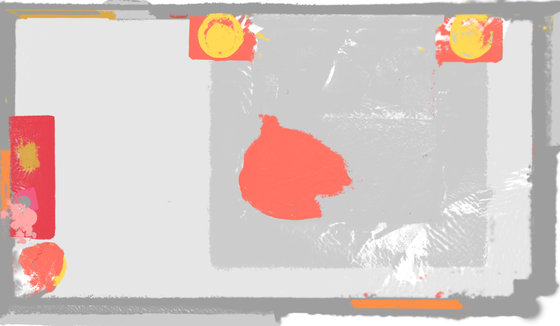}\hspace*{0.03in}\includegraphics[width=\dimexpr\gridpw+0.6pt\relax]{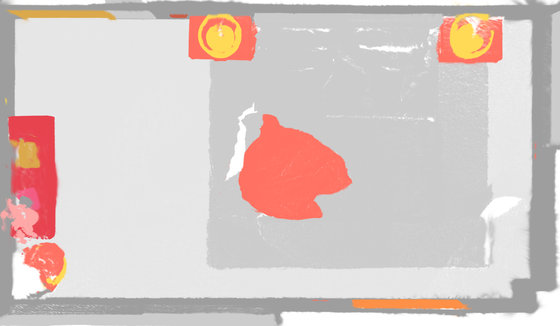}\llap{\raisebox{\dimexpr\gridph-\height\relax}{{\setlength{\fboxsep}{0.8pt}\colorbox{white}{$\dagger$}}}}\hspace*{0.03in}\includegraphics[width=\dimexpr\gridpw+0.6pt\relax]{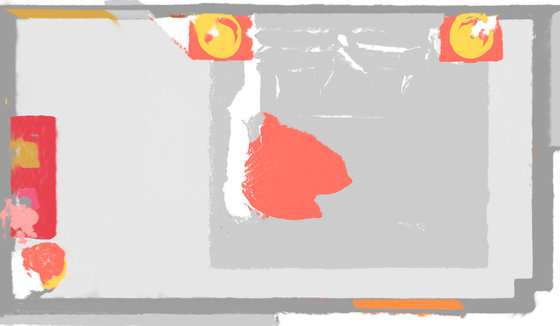}\hspace*{0.03in}\includegraphics[width=\dimexpr\gridpw+0.6pt\relax]{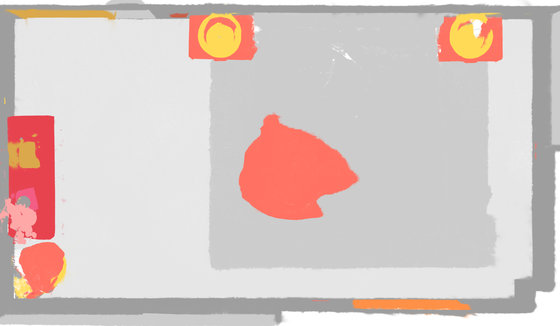}\hspace*{0.03in}\includegraphics[width=\dimexpr\gridpw+0.6pt\relax]{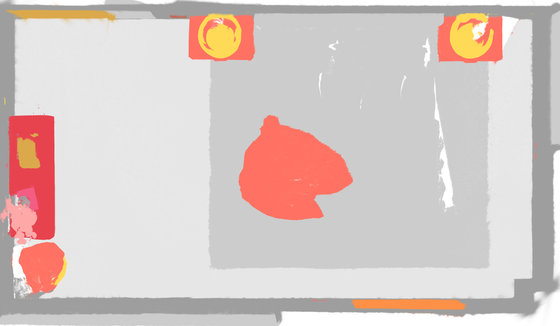}\par
\vspace{0.1in}
\noindent\hspace*{0.16in}\makebox[\dimexpr\textwidth-0.16in\relax][l]{\fontsize{6}{7.2}\selectfont \rule[-0.35em]{0pt}{1.4em}\texttt{room\_2}}\par
\vspace{0.03in}
\setlength{\gridph}{\dimexpr\gridpw*1510/2300\relax}%
\noindent\makebox[0.16in][c]{\rotatebox{90}{\makebox[\gridph][c]{\fontsize{5.5}{6.6}\selectfont RGB}}}\hspace*{0in}\includegraphics[width=\dimexpr\gridpw+0.6pt\relax]{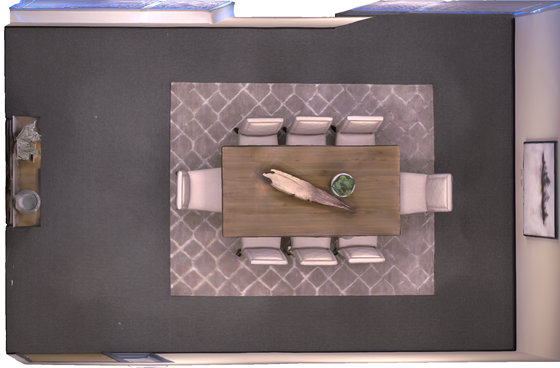}\hspace*{0.03in}\includegraphics[width=\dimexpr\gridpw+0.6pt\relax]{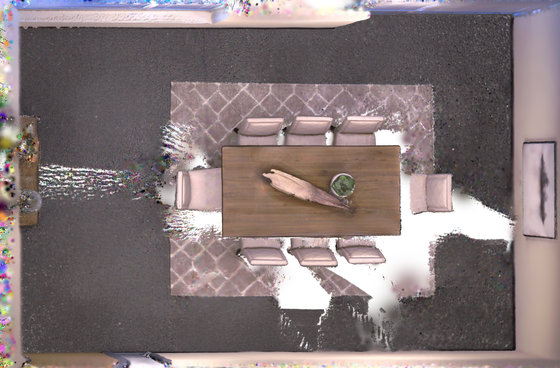}\hspace*{0.03in}\includegraphics[width=\dimexpr\gridpw+0.6pt\relax]{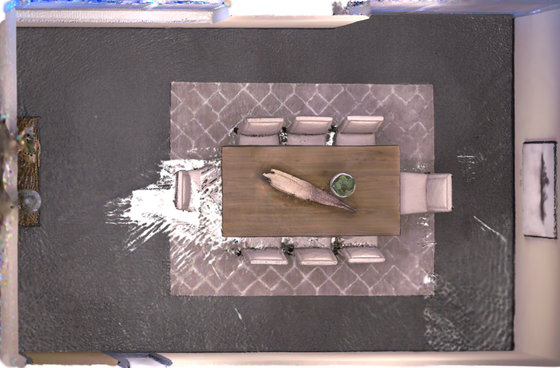}\hspace*{0.03in}\includegraphics[width=\dimexpr\gridpw+0.6pt\relax]{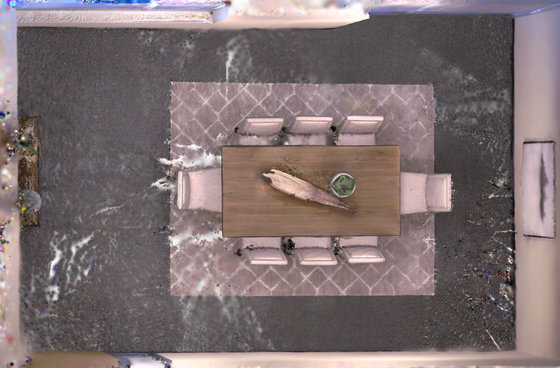}\hspace*{0.03in}\includegraphics[width=\dimexpr\gridpw+0.6pt\relax]{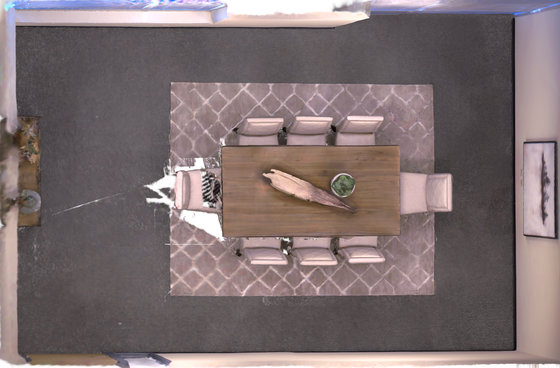}\hspace*{0.03in}\includegraphics[width=\dimexpr\gridpw+0.6pt\relax]{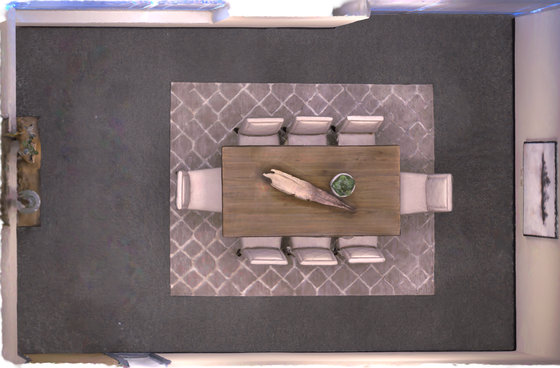}\hspace*{0.03in}\includegraphics[width=\dimexpr\gridpw+0.6pt\relax]{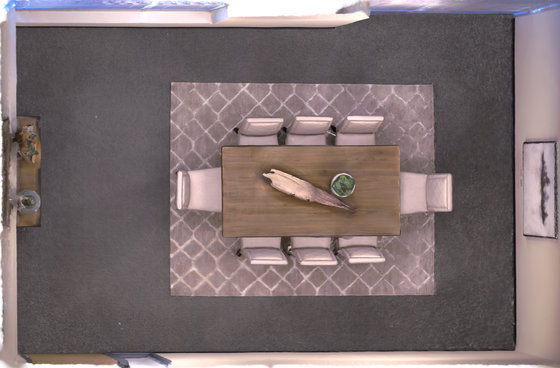}\par
\vspace{0.03in}
\setlength{\gridph}{\dimexpr\gridpw*1510/2300\relax}%
\noindent\makebox[0.16in][c]{\rotatebox{90}{\makebox[\gridph][c]{\fontsize{5.5}{6.6}\selectfont Semantics}}}\hspace*{0in}\includegraphics[width=\dimexpr\gridpw+0.6pt\relax]{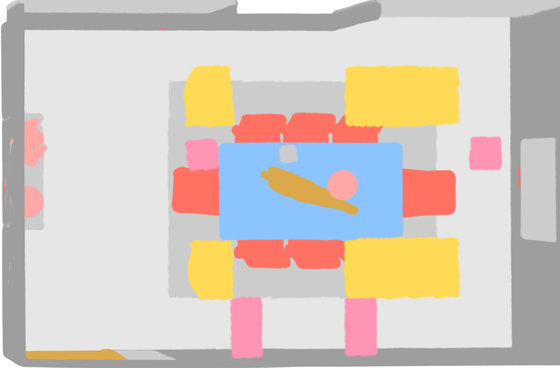}\hspace*{0.03in}\includegraphics[width=\dimexpr\gridpw+0.6pt\relax]{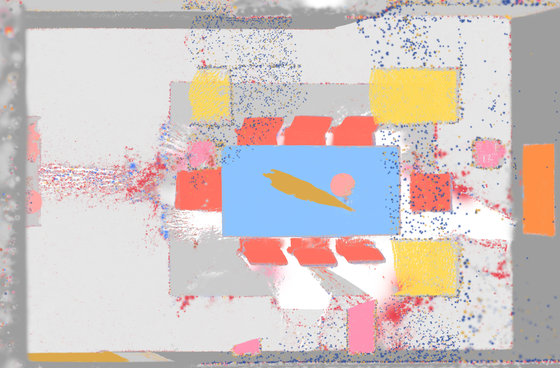}\hspace*{0.03in}\includegraphics[width=\dimexpr\gridpw+0.6pt\relax]{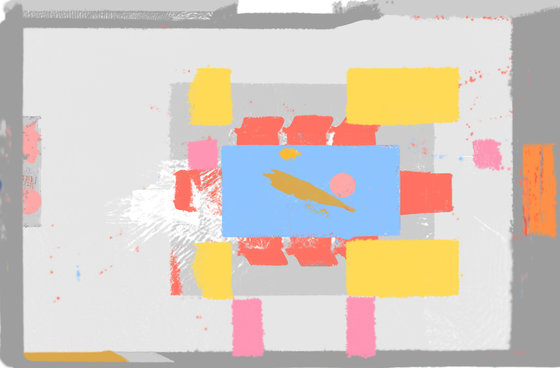}\hspace*{0.03in}\includegraphics[width=\dimexpr\gridpw+0.6pt\relax]{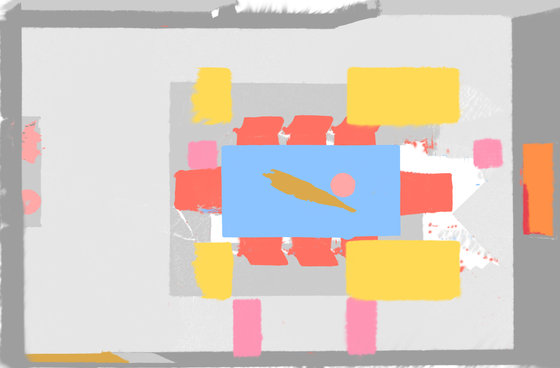}\llap{\raisebox{\dimexpr\gridph-\height\relax}{{\setlength{\fboxsep}{0.8pt}\colorbox{white}{$\dagger$}}}}\hspace*{0.03in}\includegraphics[width=\dimexpr\gridpw+0.6pt\relax]{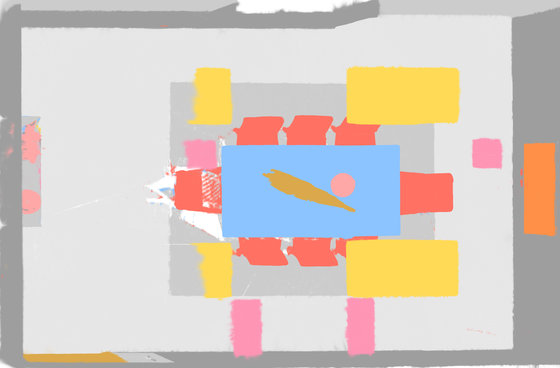}\hspace*{0.03in}\includegraphics[width=\dimexpr\gridpw+0.6pt\relax]{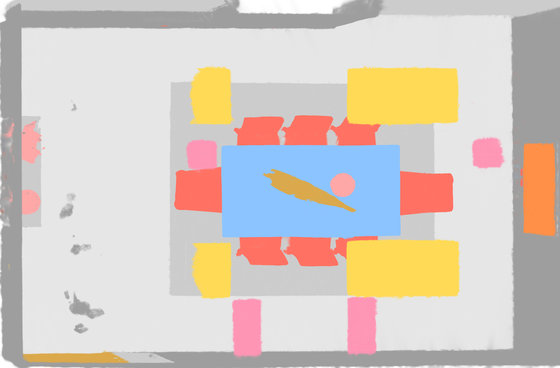}\hspace*{0.03in}\includegraphics[width=\dimexpr\gridpw+0.6pt\relax]{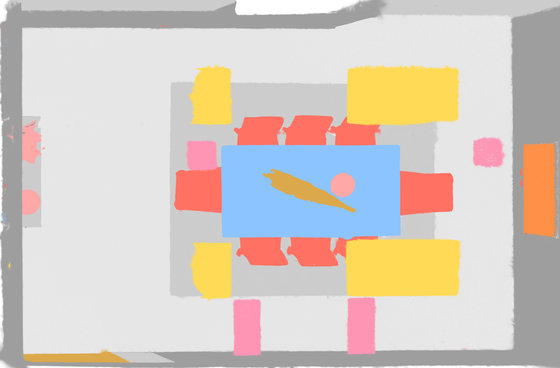}\par
\vspace{0.1in}
\noindent\hspace*{0.16in}\makebox[\dimexpr\textwidth-0.16in\relax][l]{\fontsize{6}{7.2}\selectfont \rule[-0.35em]{0pt}{1.4em}\texttt{office\_0}}\par
\vspace{0.03in}
\setlength{\gridph}{\dimexpr\gridpw*1976/2300\relax}%
\noindent\makebox[0.16in][c]{\rotatebox{90}{\makebox[\gridph][c]{\fontsize{5.5}{6.6}\selectfont RGB}}}\hspace*{0in}\includegraphics[width=\dimexpr\gridpw+0.6pt\relax]{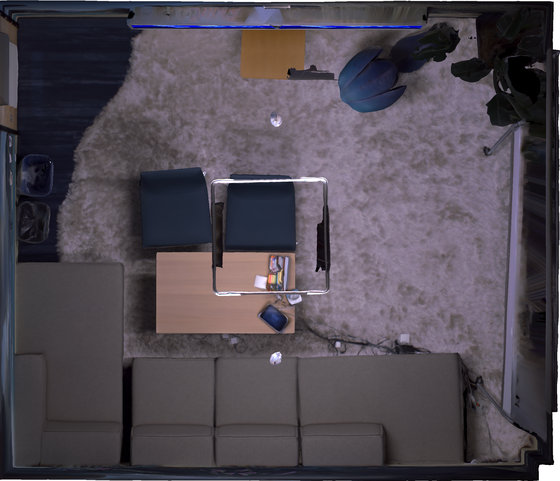}\hspace*{0.03in}\includegraphics[width=\dimexpr\gridpw+0.6pt\relax]{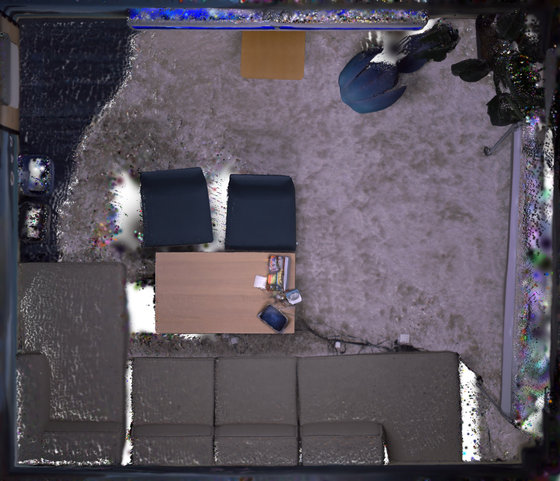}\hspace*{0.03in}\includegraphics[width=\dimexpr\gridpw+0.6pt\relax]{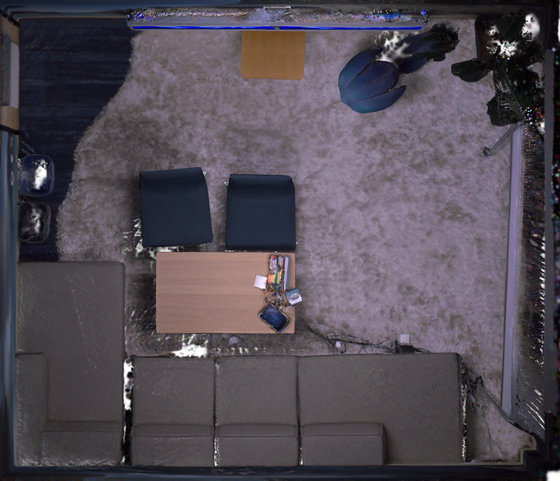}\hspace*{0.03in}\includegraphics[width=\dimexpr\gridpw+0.6pt\relax]{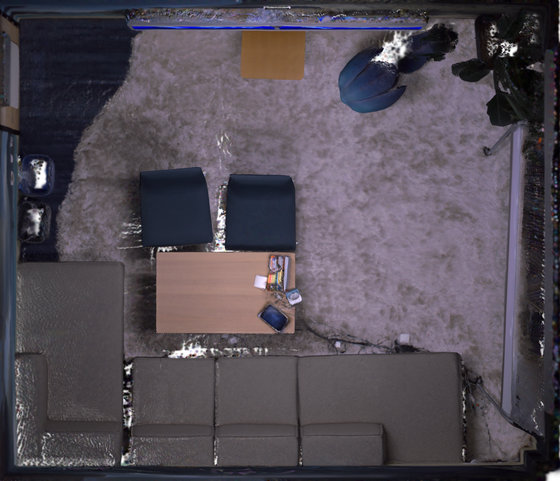}\hspace*{0.03in}\includegraphics[width=\dimexpr\gridpw+0.6pt\relax]{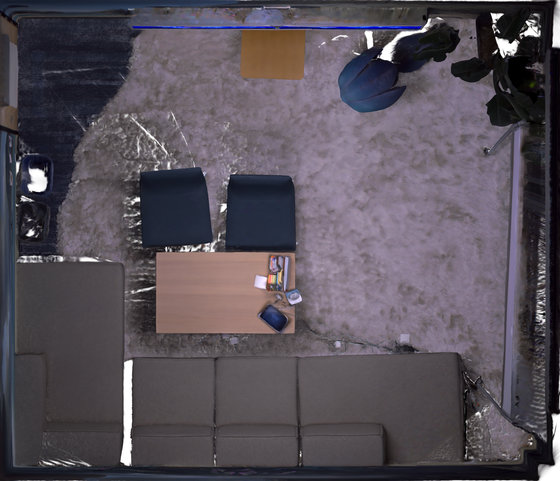}\hspace*{0.03in}\includegraphics[width=\dimexpr\gridpw+0.6pt\relax]{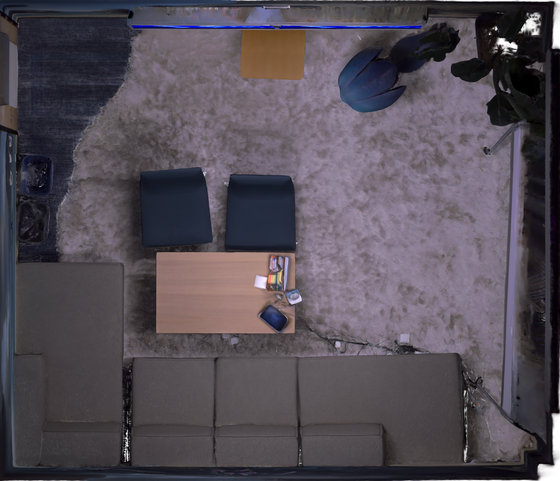}\hspace*{0.03in}\includegraphics[width=\dimexpr\gridpw+0.6pt\relax]{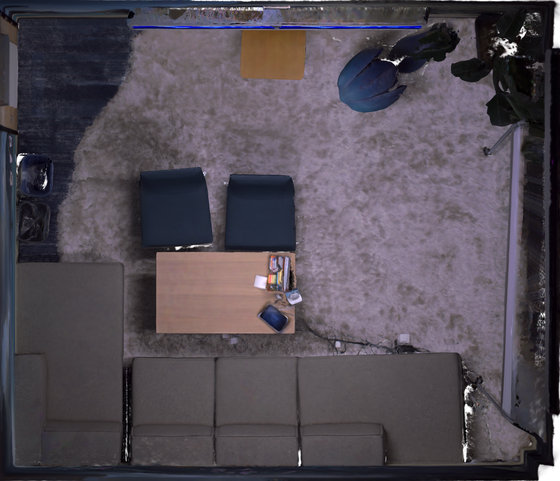}\par
\vspace{0.03in}
\setlength{\gridph}{\dimexpr\gridpw*1976/2300\relax}%
\noindent\makebox[0.16in][c]{\rotatebox{90}{\makebox[\gridph][c]{\fontsize{5.5}{6.6}\selectfont Semantics}}}\hspace*{0in}\includegraphics[width=\dimexpr\gridpw+0.6pt\relax]{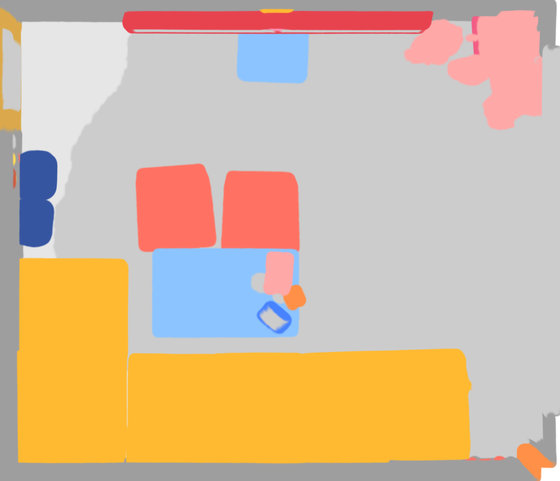}\hspace*{0.03in}\includegraphics[width=\dimexpr\gridpw+0.6pt\relax]{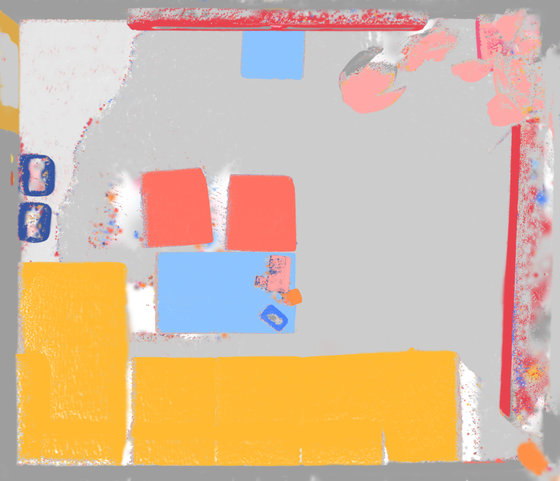}\hspace*{0.03in}\includegraphics[width=\dimexpr\gridpw+0.6pt\relax]{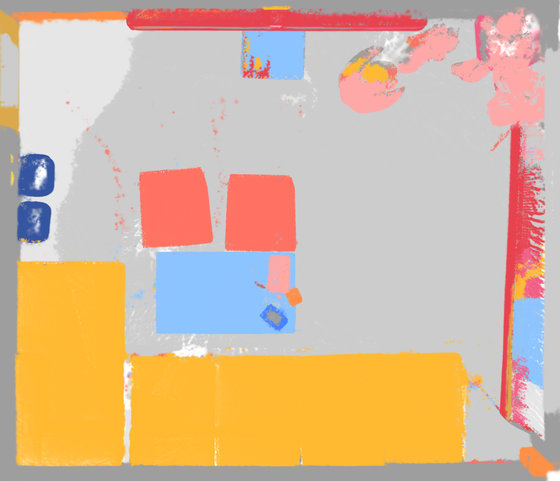}\hspace*{0.03in}\includegraphics[width=\dimexpr\gridpw+0.6pt\relax]{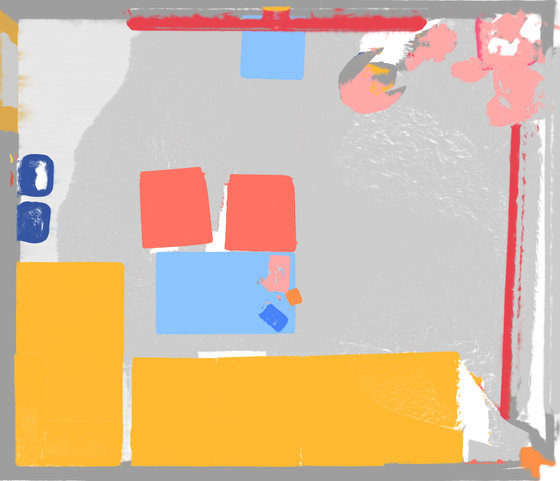}\llap{\raisebox{\dimexpr\gridph-\height\relax}{{\setlength{\fboxsep}{0.8pt}\colorbox{white}{$\dagger$}}}}\hspace*{0.03in}\includegraphics[width=\dimexpr\gridpw+0.6pt\relax]{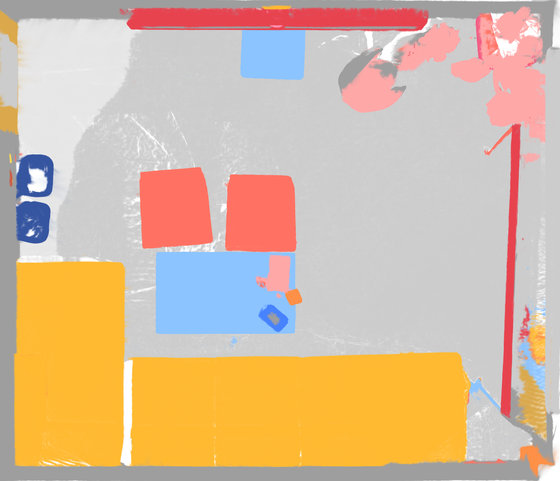}\hspace*{0.03in}\includegraphics[width=\dimexpr\gridpw+0.6pt\relax]{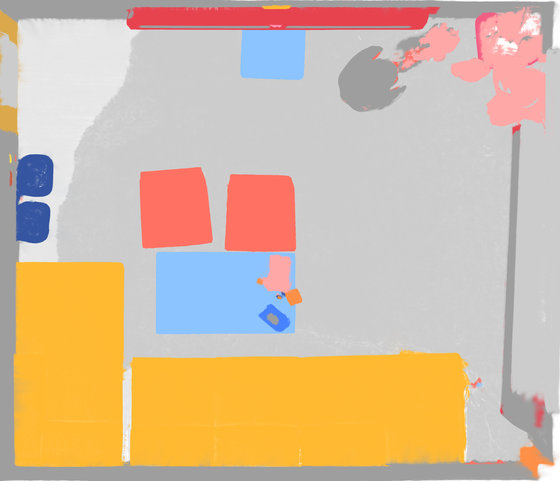}\hspace*{0.03in}\includegraphics[width=\dimexpr\gridpw+0.6pt\relax]{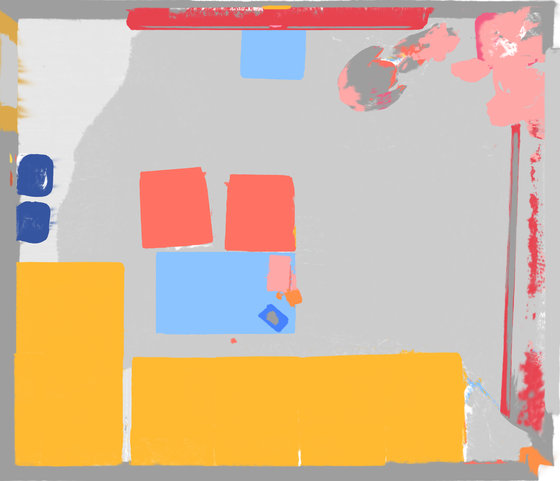}\par
\endgroup

  \caption{\textbf{Replica scenes from above} (\texttt{room\_0}, \texttt{room\_1}, \texttt{room\_2}, and \texttt{office\_0}), without the ceiling: the RGB and the classes of the final map of each method, from start 0. Gray: floor, walls, and the classes without a color. {$^\dagger$}: our map along the trajectory of the method, also for the semantics of ActiveGAMER, which has none.}
  \label{fig:suppl_semantic_top_replica_0}
\end{figure*}

\begin{figure*}[p]
  \centering
  \ifdefined\gridpw\else\newlength{\gridpw}\newlength{\gridph}\fi
\begingroup\offinterlineskip\setlength{\fboxsep}{0pt}\setlength{\fboxrule}{0.3pt}%
\sffamily\fontsize{6}{7.2}\selectfont \color[HTML]{1E2328}%
\setlength{\gridpw}{\dimexpr(\textwidth-0.16in-0.18in)/7-0.6pt\relax}%
\noindent\hspace*{0.16in}\makebox[\dimexpr1\gridpw+0.6pt+0in\relax][c]{\fontsize{5.4}{6.48}\selectfont \rule[-0.35em]{0pt}{1.4em}\begin{tabular}[b]{@{}c@{}}\strut\\Ground truth\end{tabular}}\hspace*{0.03in}\makebox[\dimexpr1\gridpw+0.6pt+0in\relax][c]{\fontsize{5.4}{6.48}\selectfont \rule[-0.35em]{0pt}{1.4em}\begin{tabular}[b]{@{}c@{}}\cite{li2024eccv}\\SGS-SLAM\end{tabular}}\hspace*{0.03in}\makebox[\dimexpr1\gridpw+0.6pt+0in\relax][c]{\fontsize{5.4}{6.48}\selectfont \rule[-0.35em]{0pt}{1.4em}\begin{tabular}[b]{@{}c@{}}\cite{chen2025neurips}\\ActiveSGM\end{tabular}}\hspace*{0.03in}\makebox[\dimexpr1\gridpw+0.6pt+0in\relax][c]{\fontsize{5.4}{6.48}\selectfont \rule[-0.35em]{0pt}{1.4em}\begin{tabular}[b]{@{}c@{}}\cite{chen2025cvpr}\\ActiveGAMER\end{tabular}}\hspace*{0.03in}\makebox[\dimexpr1\gridpw+0.6pt+0in\relax][c]{\fontsize{5.4}{6.48}\selectfont \rule[-0.35em]{0pt}{1.4em}\begin{tabular}[b]{@{}c@{}}\cite{li2026cvpr}\\MAGICIAN\smash{$^\dagger$}\end{tabular}}\hspace*{0.03in}\makebox[\dimexpr1\gridpw+0.6pt+0in\relax][c]{\fontsize{5.4}{6.48}\selectfont \rule[-0.35em]{0pt}{1.4em}\begin{tabular}[b]{@{}c@{}}\cite{jin2026eccv}\\\rthree{}\smash{$^\dagger$}\end{tabular}}\hspace*{0.03in}\makebox[\dimexpr1\gridpw+0.6pt+0in\relax][c]{\fontsize{5.4}{6.48}\selectfont \rule[-0.35em]{0pt}{1.4em}\begin{tabular}[b]{@{}c@{}}\strut\\DUO\end{tabular}}\par
\vspace{0.03in}
\noindent\hspace*{0.16in}\makebox[\dimexpr\textwidth-0.16in\relax][l]{\fontsize{6}{7.2}\selectfont \rule[-0.35em]{0pt}{1.4em}\texttt{office\_1}}\par
\vspace{0.03in}
\setlength{\gridph}{\dimexpr\gridpw*1598/2300\relax}%
\noindent\makebox[0.16in][c]{\rotatebox{90}{\makebox[\gridph][c]{\fontsize{5.5}{6.6}\selectfont RGB}}}\hspace*{0in}\includegraphics[width=\dimexpr\gridpw+0.6pt\relax]{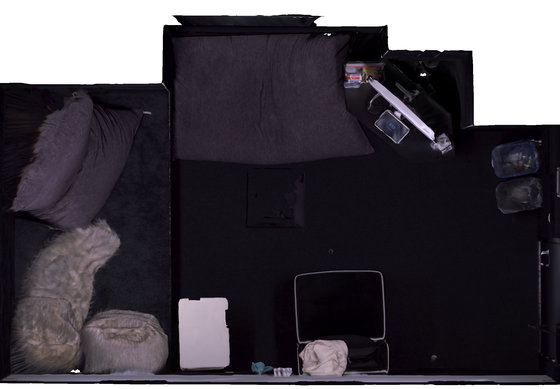}\hspace*{0.03in}\includegraphics[width=\dimexpr\gridpw+0.6pt\relax]{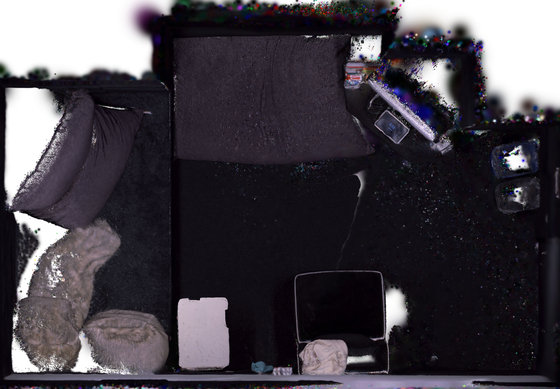}\hspace*{0.03in}\includegraphics[width=\dimexpr\gridpw+0.6pt\relax]{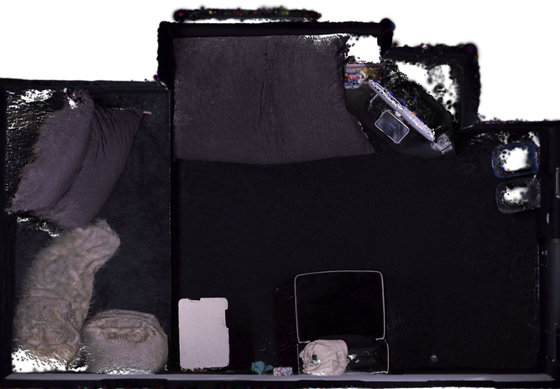}\hspace*{0.03in}\includegraphics[width=\dimexpr\gridpw+0.6pt\relax]{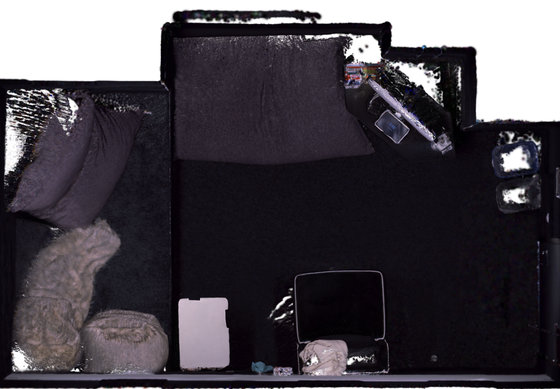}\hspace*{0.03in}\includegraphics[width=\dimexpr\gridpw+0.6pt\relax]{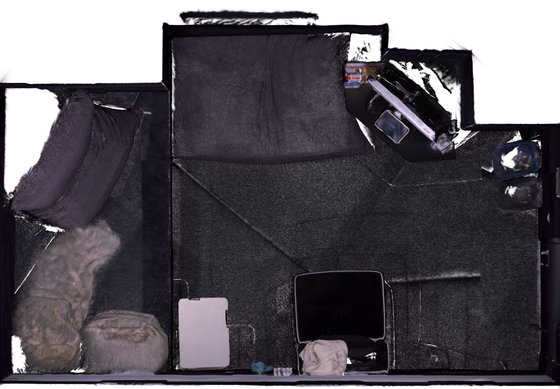}\hspace*{0.03in}\includegraphics[width=\dimexpr\gridpw+0.6pt\relax]{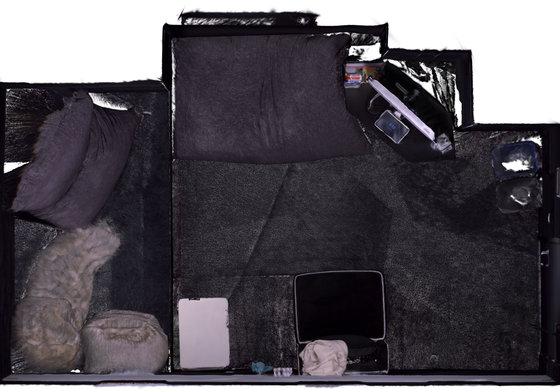}\hspace*{0.03in}\includegraphics[width=\dimexpr\gridpw+0.6pt\relax]{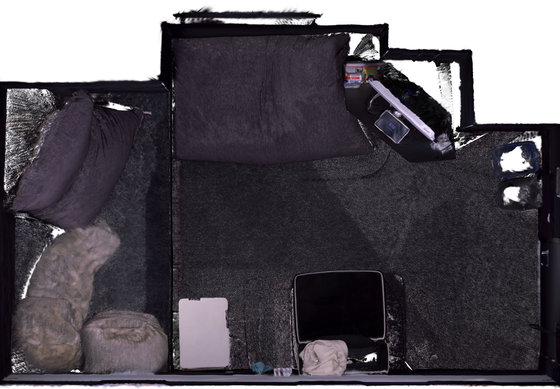}\par
\vspace{0.03in}
\setlength{\gridph}{\dimexpr\gridpw*1598/2300\relax}%
\noindent\makebox[0.16in][c]{\rotatebox{90}{\makebox[\gridph][c]{\fontsize{5.5}{6.6}\selectfont Semantics}}}\hspace*{0in}\includegraphics[width=\dimexpr\gridpw+0.6pt\relax]{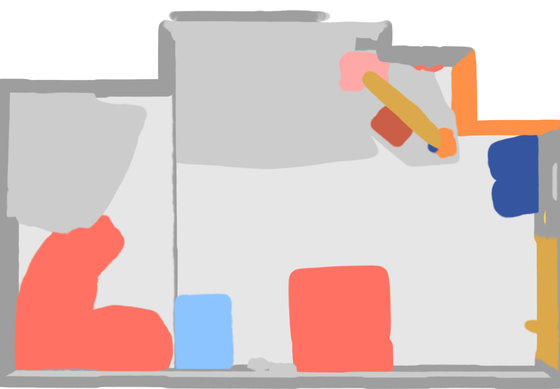}\hspace*{0.03in}\includegraphics[width=\dimexpr\gridpw+0.6pt\relax]{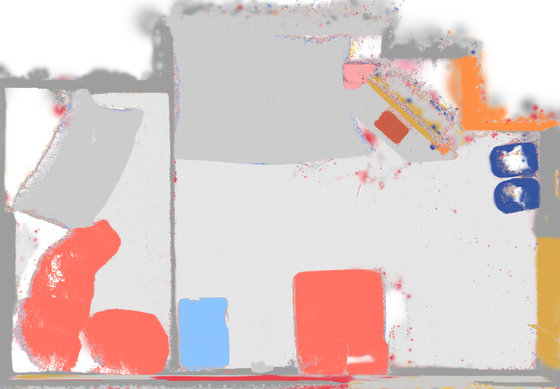}\hspace*{0.03in}\includegraphics[width=\dimexpr\gridpw+0.6pt\relax]{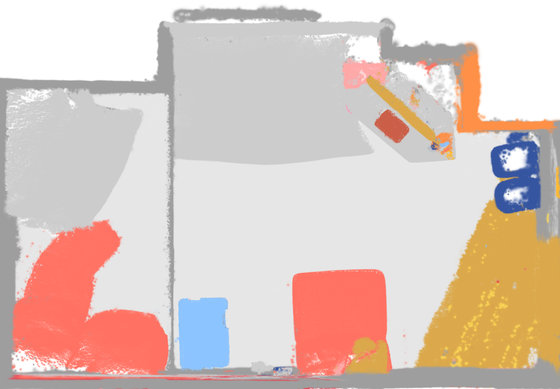}\hspace*{0.03in}\includegraphics[width=\dimexpr\gridpw+0.6pt\relax]{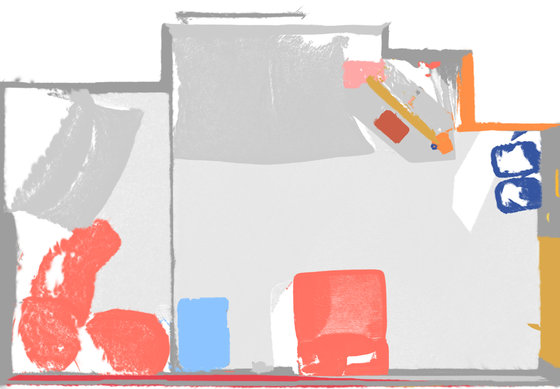}\llap{\raisebox{\dimexpr\gridph-\height\relax}{{\setlength{\fboxsep}{0.8pt}\colorbox{white}{$\dagger$}}}}\hspace*{0.03in}\includegraphics[width=\dimexpr\gridpw+0.6pt\relax]{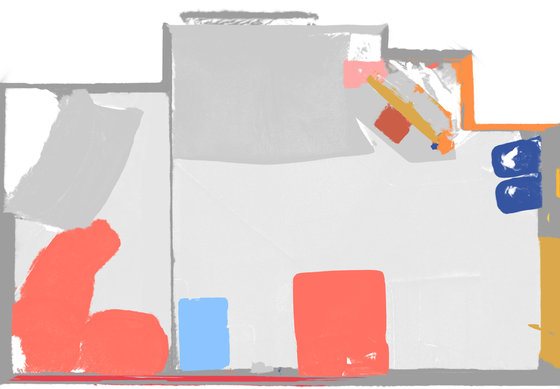}\hspace*{0.03in}\includegraphics[width=\dimexpr\gridpw+0.6pt\relax]{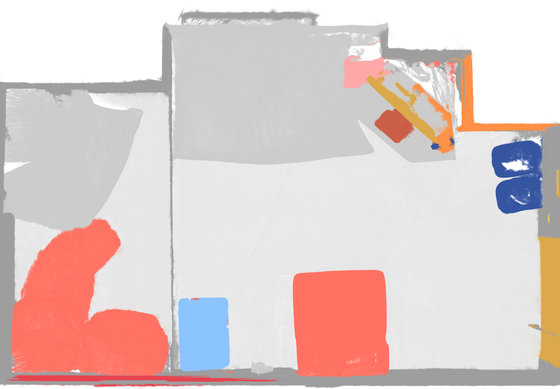}\hspace*{0.03in}\includegraphics[width=\dimexpr\gridpw+0.6pt\relax]{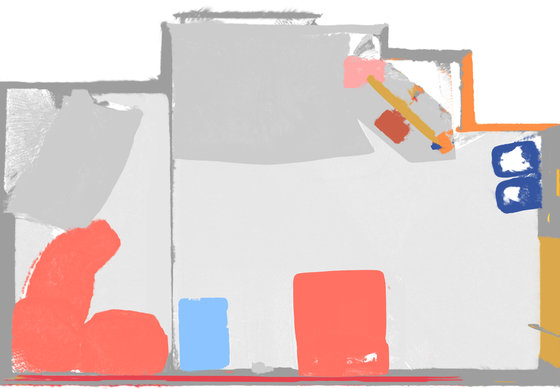}\par
\vspace{0.1in}
\noindent\hspace*{0.16in}\makebox[\dimexpr\textwidth-0.16in\relax][l]{\fontsize{6}{7.2}\selectfont \rule[-0.35em]{0pt}{1.4em}\texttt{office\_2}}\par
\vspace{0.03in}
\setlength{\gridph}{\dimexpr\gridpw*1289/2300\relax}%
\noindent\makebox[0.16in][c]{\rotatebox{90}{\makebox[\gridph][c]{\fontsize{5.5}{6.6}\selectfont RGB}}}\hspace*{0in}\includegraphics[width=\dimexpr\gridpw+0.6pt\relax]{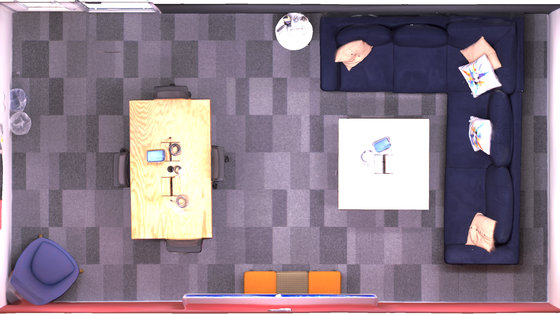}\hspace*{0.03in}\includegraphics[width=\dimexpr\gridpw+0.6pt\relax]{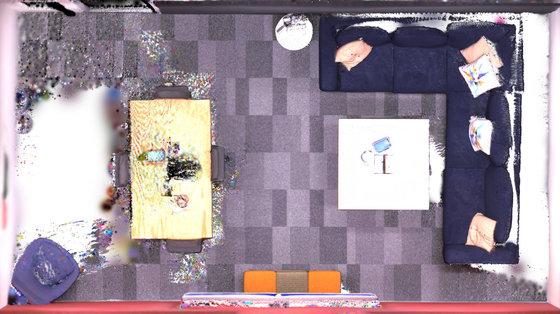}\hspace*{0.03in}\includegraphics[width=\dimexpr\gridpw+0.6pt\relax]{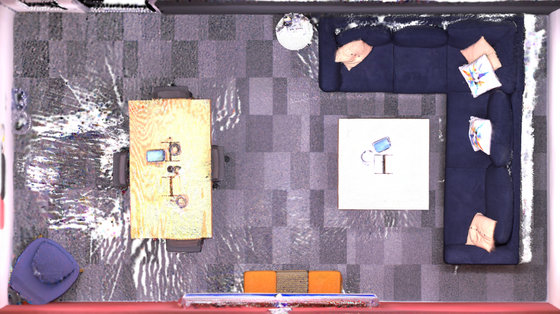}\hspace*{0.03in}\includegraphics[width=\dimexpr\gridpw+0.6pt\relax]{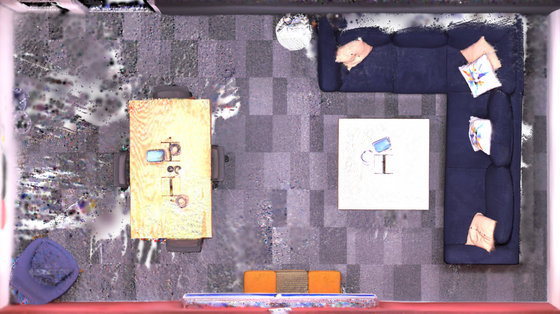}\hspace*{0.03in}\includegraphics[width=\dimexpr\gridpw+0.6pt\relax]{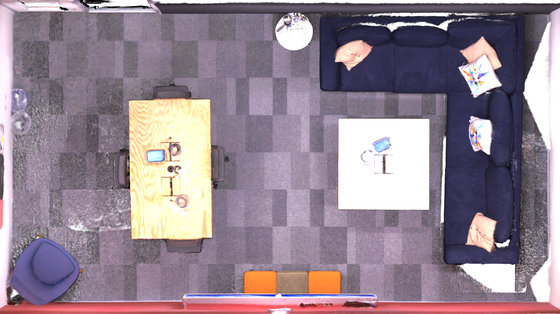}\hspace*{0.03in}\includegraphics[width=\dimexpr\gridpw+0.6pt\relax]{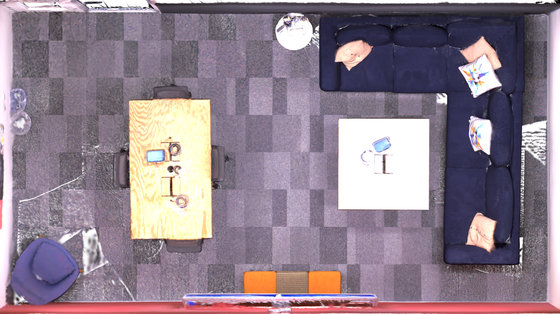}\hspace*{0.03in}\includegraphics[width=\dimexpr\gridpw+0.6pt\relax]{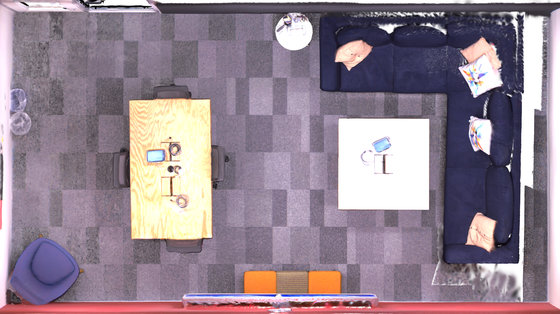}\par
\vspace{0.03in}
\setlength{\gridph}{\dimexpr\gridpw*1289/2300\relax}%
\noindent\makebox[0.16in][c]{\rotatebox{90}{\makebox[\gridph][c]{\fontsize{5.5}{6.6}\selectfont Semantics}}}\hspace*{0in}\includegraphics[width=\dimexpr\gridpw+0.6pt\relax]{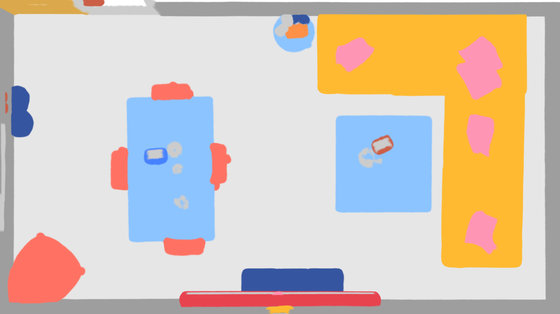}\hspace*{0.03in}\includegraphics[width=\dimexpr\gridpw+0.6pt\relax]{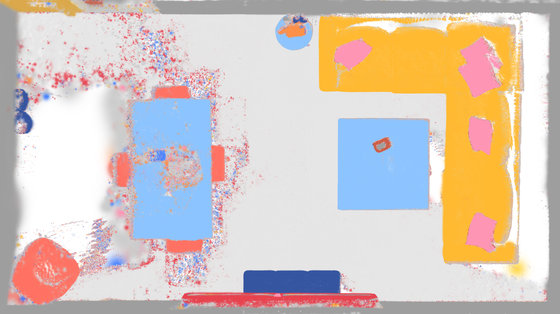}\hspace*{0.03in}\includegraphics[width=\dimexpr\gridpw+0.6pt\relax]{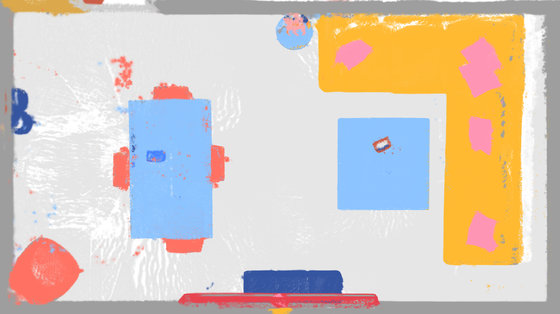}\hspace*{0.03in}\includegraphics[width=\dimexpr\gridpw+0.6pt\relax]{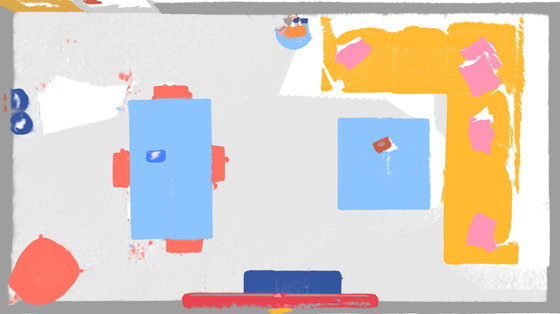}\llap{\raisebox{\dimexpr\gridph-\height\relax}{{\setlength{\fboxsep}{0.8pt}\colorbox{white}{$\dagger$}}}}\hspace*{0.03in}\includegraphics[width=\dimexpr\gridpw+0.6pt\relax]{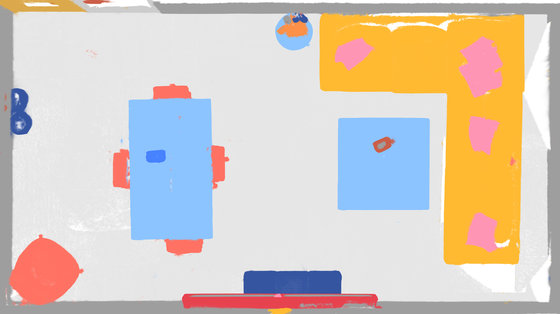}\hspace*{0.03in}\includegraphics[width=\dimexpr\gridpw+0.6pt\relax]{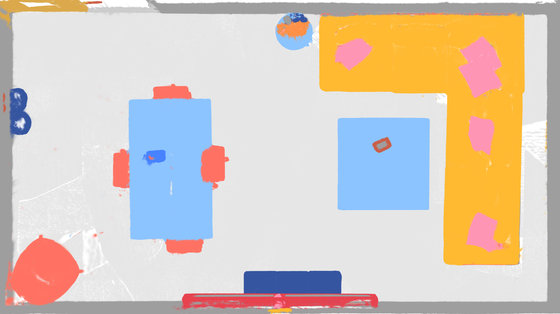}\hspace*{0.03in}\includegraphics[width=\dimexpr\gridpw+0.6pt\relax]{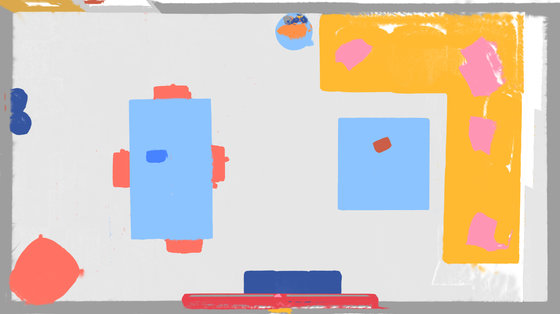}\par
\vspace{0.1in}
\noindent\hspace*{0.16in}\makebox[\dimexpr\textwidth-0.16in\relax][l]{\fontsize{6}{7.2}\selectfont \rule[-0.35em]{0pt}{1.4em}\texttt{office\_3}}\par
\vspace{0.03in}
\setlength{\gridph}{\dimexpr\gridpw*1431/2300\relax}%
\noindent\makebox[0.16in][c]{\rotatebox{90}{\makebox[\gridph][c]{\fontsize{5.5}{6.6}\selectfont RGB}}}\hspace*{0in}\includegraphics[width=\dimexpr\gridpw+0.6pt\relax]{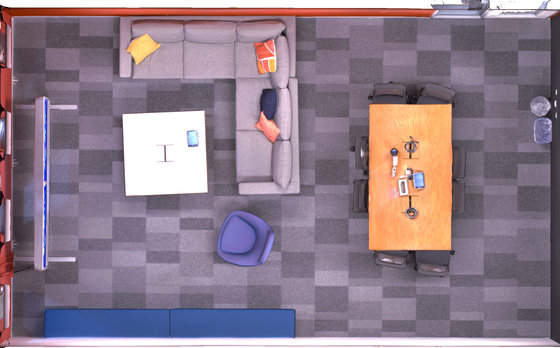}\hspace*{0.03in}\includegraphics[width=\dimexpr\gridpw+0.6pt\relax]{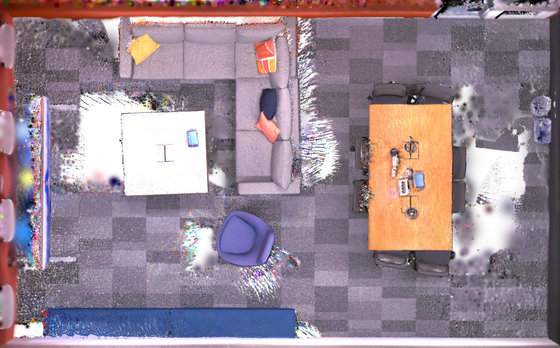}\hspace*{0.03in}\includegraphics[width=\dimexpr\gridpw+0.6pt\relax]{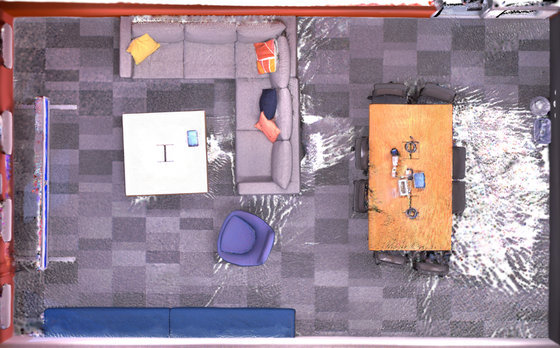}\hspace*{0.03in}\includegraphics[width=\dimexpr\gridpw+0.6pt\relax]{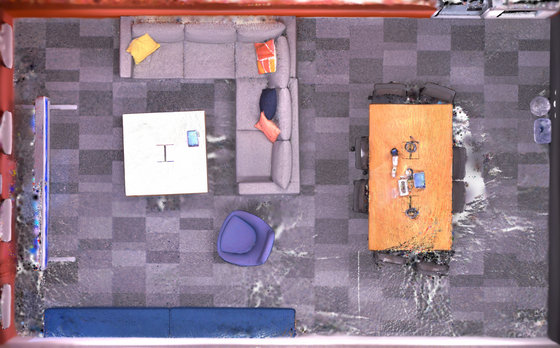}\hspace*{0.03in}\includegraphics[width=\dimexpr\gridpw+0.6pt\relax]{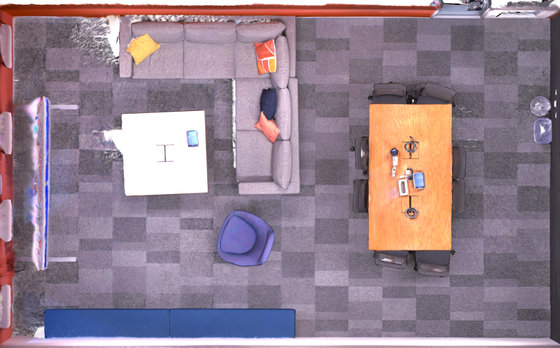}\hspace*{0.03in}\includegraphics[width=\dimexpr\gridpw+0.6pt\relax]{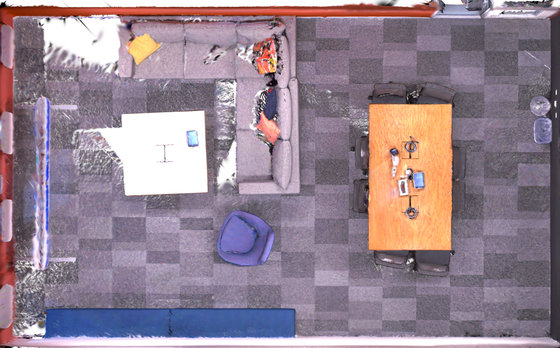}\hspace*{0.03in}\includegraphics[width=\dimexpr\gridpw+0.6pt\relax]{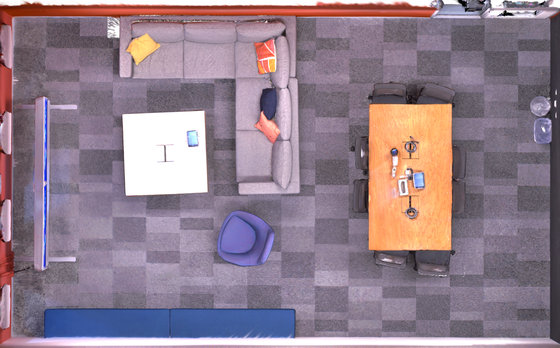}\par
\vspace{0.03in}
\setlength{\gridph}{\dimexpr\gridpw*1431/2300\relax}%
\noindent\makebox[0.16in][c]{\rotatebox{90}{\makebox[\gridph][c]{\fontsize{5.5}{6.6}\selectfont Semantics}}}\hspace*{0in}\includegraphics[width=\dimexpr\gridpw+0.6pt\relax]{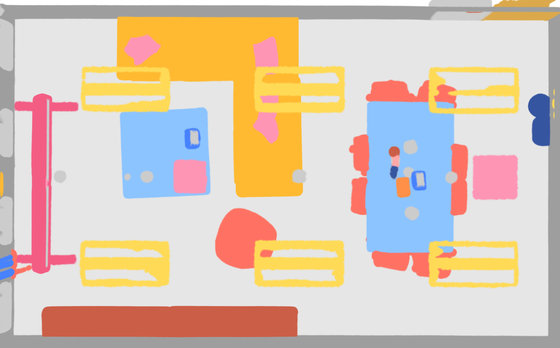}\hspace*{0.03in}\includegraphics[width=\dimexpr\gridpw+0.6pt\relax]{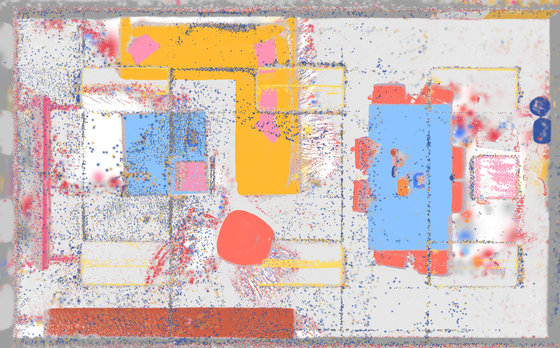}\hspace*{0.03in}\includegraphics[width=\dimexpr\gridpw+0.6pt\relax]{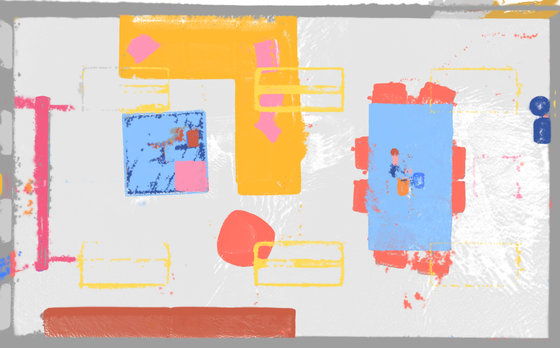}\hspace*{0.03in}\includegraphics[width=\dimexpr\gridpw+0.6pt\relax]{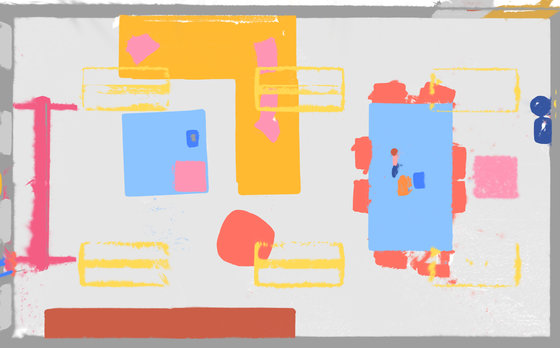}\llap{\raisebox{\dimexpr\gridph-\height\relax}{{\setlength{\fboxsep}{0.8pt}\colorbox{white}{$\dagger$}}}}\hspace*{0.03in}\includegraphics[width=\dimexpr\gridpw+0.6pt\relax]{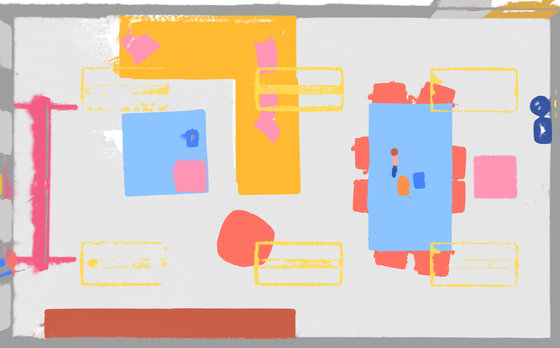}\hspace*{0.03in}\includegraphics[width=\dimexpr\gridpw+0.6pt\relax]{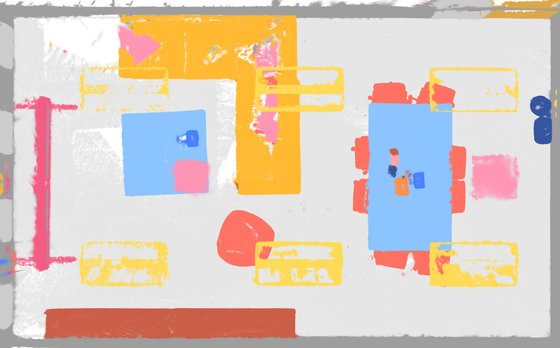}\hspace*{0.03in}\includegraphics[width=\dimexpr\gridpw+0.6pt\relax]{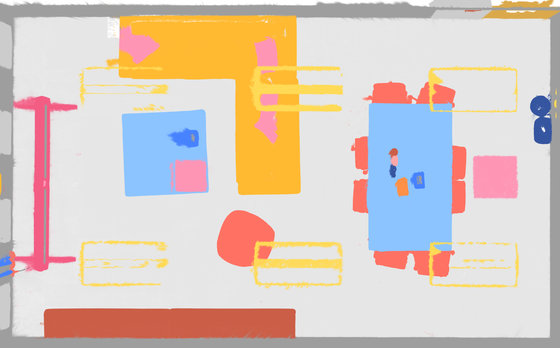}\par
\vspace{0.1in}
\noindent\hspace*{0.16in}\makebox[\dimexpr\textwidth-0.16in\relax][l]{\fontsize{6}{7.2}\selectfont \rule[-0.35em]{0pt}{1.4em}\texttt{office\_4}}\par
\vspace{0.03in}
\setlength{\gridph}{\dimexpr\gridpw*2300/2306\relax}%
\noindent\makebox[0.16in][c]{\rotatebox{90}{\makebox[\gridph][c]{\fontsize{5.5}{6.6}\selectfont RGB}}}\hspace*{0in}\includegraphics[width=\dimexpr\gridpw+0.6pt\relax]{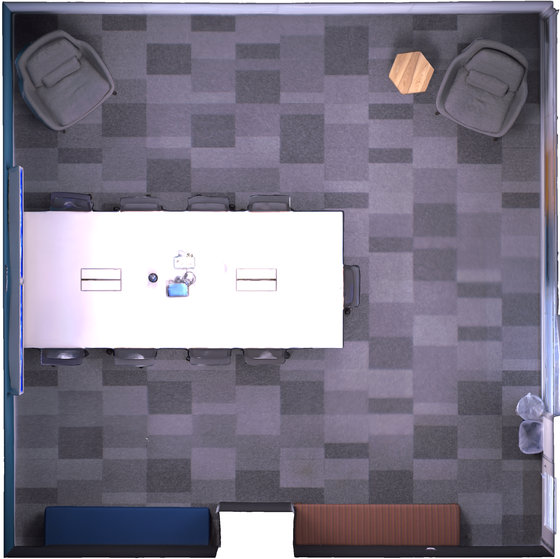}\hspace*{0.03in}\includegraphics[width=\dimexpr\gridpw+0.6pt\relax]{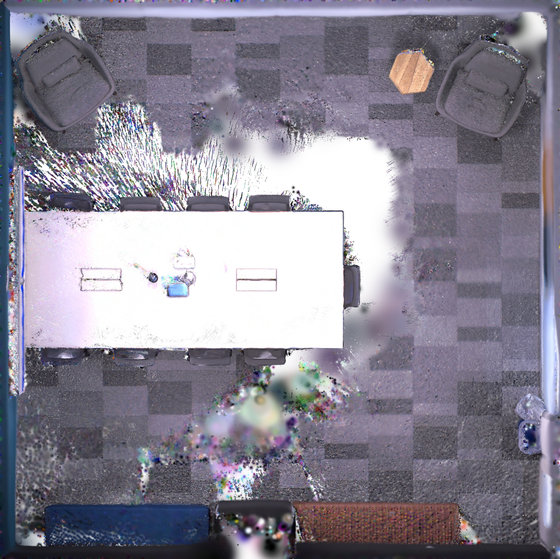}\hspace*{0.03in}\includegraphics[width=\dimexpr\gridpw+0.6pt\relax]{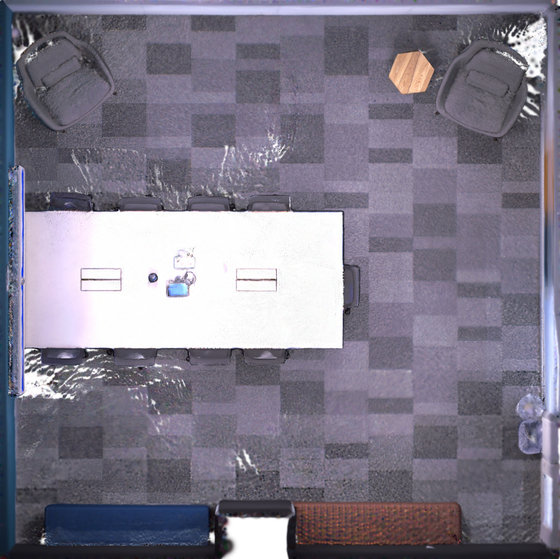}\hspace*{0.03in}\includegraphics[width=\dimexpr\gridpw+0.6pt\relax]{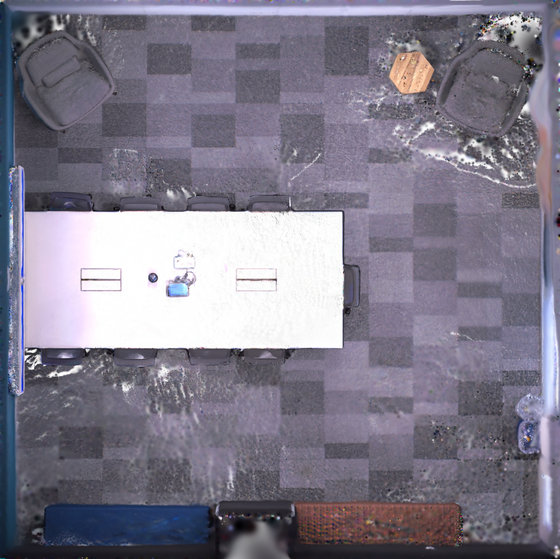}\hspace*{0.03in}\includegraphics[width=\dimexpr\gridpw+0.6pt\relax]{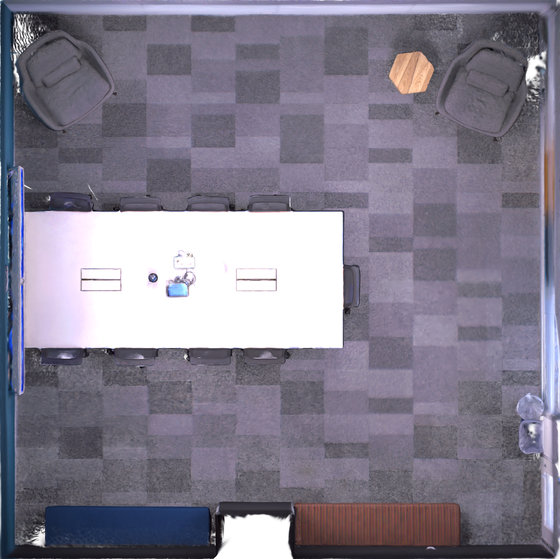}\hspace*{0.03in}\includegraphics[width=\dimexpr\gridpw+0.6pt\relax]{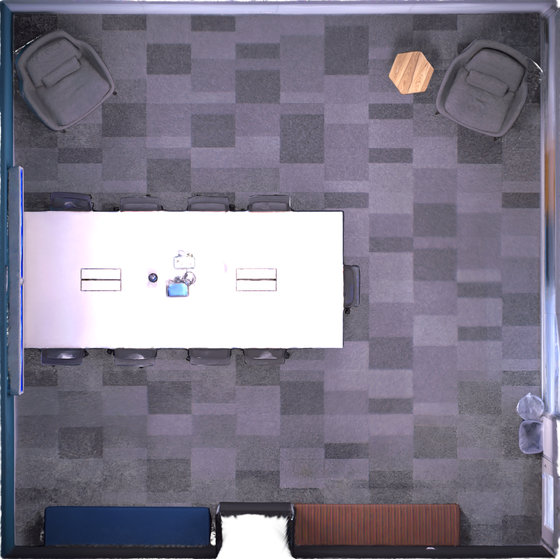}\hspace*{0.03in}\includegraphics[width=\dimexpr\gridpw+0.6pt\relax]{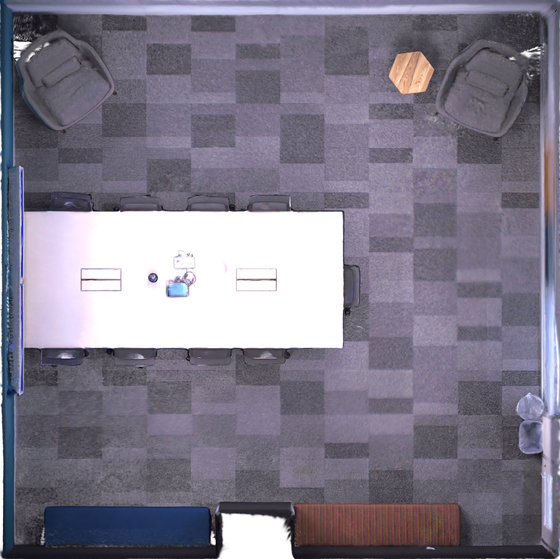}\par
\vspace{0.03in}
\setlength{\gridph}{\dimexpr\gridpw*2300/2306\relax}%
\noindent\makebox[0.16in][c]{\rotatebox{90}{\makebox[\gridph][c]{\fontsize{5.5}{6.6}\selectfont Semantics}}}\hspace*{0in}\includegraphics[width=\dimexpr\gridpw+0.6pt\relax]{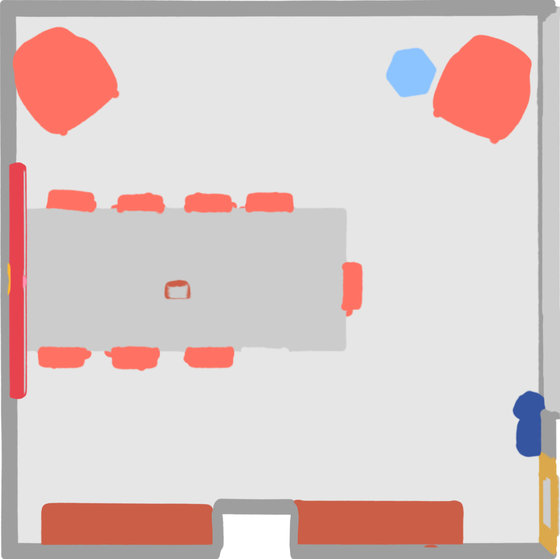}\hspace*{0.03in}\includegraphics[width=\dimexpr\gridpw+0.6pt\relax]{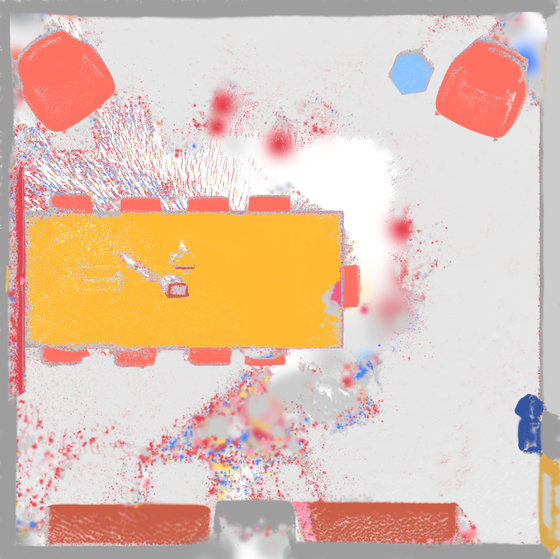}\hspace*{0.03in}\includegraphics[width=\dimexpr\gridpw+0.6pt\relax]{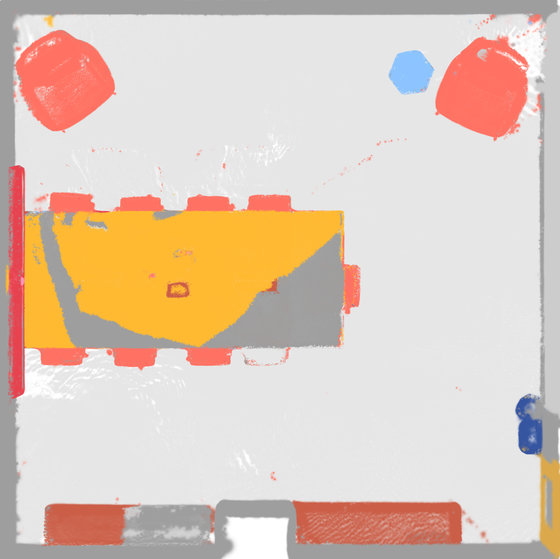}\hspace*{0.03in}\includegraphics[width=\dimexpr\gridpw+0.6pt\relax]{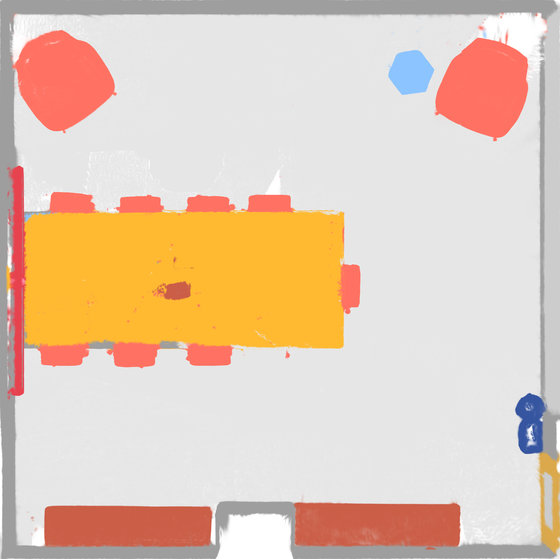}\llap{\raisebox{\dimexpr\gridph-\height\relax}{{\setlength{\fboxsep}{0.8pt}\colorbox{white}{$\dagger$}}}}\hspace*{0.03in}\includegraphics[width=\dimexpr\gridpw+0.6pt\relax]{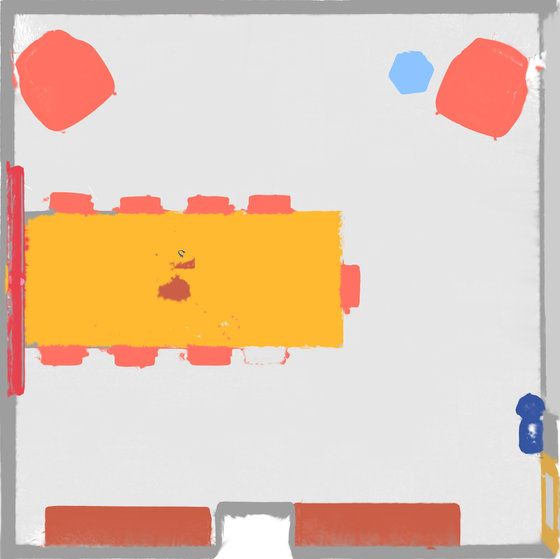}\hspace*{0.03in}\includegraphics[width=\dimexpr\gridpw+0.6pt\relax]{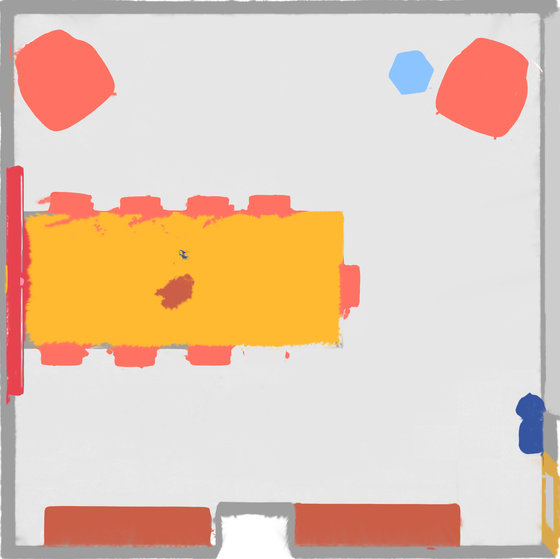}\hspace*{0.03in}\includegraphics[width=\dimexpr\gridpw+0.6pt\relax]{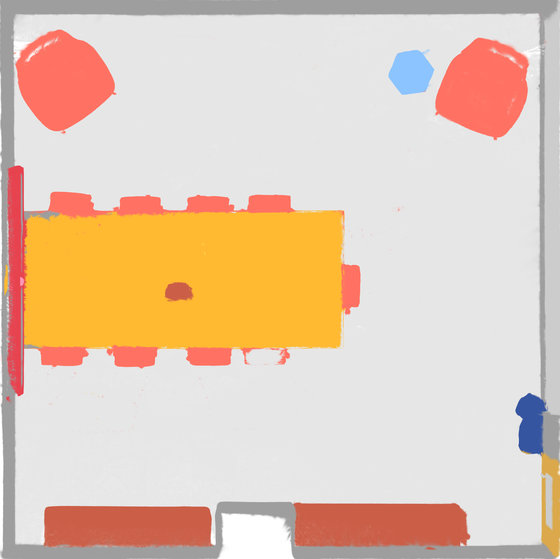}\par
\endgroup

  \caption{\textbf{Replica scenes from above} (\texttt{office\_1}, \texttt{office\_2}, \texttt{office\_3}, and \texttt{office\_4}), without the ceiling: the RGB and the classes of the final map of each method, from start 0. Gray: floor, walls, and the classes without a color. {$^\dagger$}: our map along the trajectory of the method, also for the semantics of ActiveGAMER, which has none.}
  \label{fig:suppl_semantic_top_replica_1}
\end{figure*}

\begin{figure*}[p]
  \centering
  \ifdefined\gridpw\else\newlength{\gridpw}\newlength{\gridph}\fi
\begingroup\offinterlineskip\setlength{\fboxsep}{0pt}\setlength{\fboxrule}{0.3pt}%
\sffamily\fontsize{6}{7.2}\selectfont \color[HTML]{1E2328}%
\setlength{\gridpw}{\dimexpr(\textwidth-0.16in-0.15in)/6-0.6pt\relax}%
\noindent\hspace*{0.16in}\makebox[\dimexpr1\gridpw+0.6pt+0in\relax][c]{\fontsize{5.4}{6.48}\selectfont \rule[-0.35em]{0pt}{1.4em}\begin{tabular}[b]{@{}c@{}}\strut\\Ground truth\end{tabular}}\hspace*{0.03in}\makebox[\dimexpr1\gridpw+0.6pt+0in\relax][c]{\fontsize{5.4}{6.48}\selectfont \rule[-0.35em]{0pt}{1.4em}\begin{tabular}[b]{@{}c@{}}\cite{chen2025neurips}\\ActiveSGM\end{tabular}}\hspace*{0.03in}\makebox[\dimexpr1\gridpw+0.6pt+0in\relax][c]{\fontsize{5.4}{6.48}\selectfont \rule[-0.35em]{0pt}{1.4em}\begin{tabular}[b]{@{}c@{}}\cite{chen2025cvpr}\\ActiveGAMER\end{tabular}}\hspace*{0.03in}\makebox[\dimexpr1\gridpw+0.6pt+0in\relax][c]{\fontsize{5.4}{6.48}\selectfont \rule[-0.35em]{0pt}{1.4em}\begin{tabular}[b]{@{}c@{}}\cite{li2026cvpr}\\MAGICIAN\smash{$^\dagger$}\end{tabular}}\hspace*{0.03in}\makebox[\dimexpr1\gridpw+0.6pt+0in\relax][c]{\fontsize{5.4}{6.48}\selectfont \rule[-0.35em]{0pt}{1.4em}\begin{tabular}[b]{@{}c@{}}\cite{jin2026eccv}\\\rthree{}\smash{$^\dagger$}\end{tabular}}\hspace*{0.03in}\makebox[\dimexpr1\gridpw+0.6pt+0in\relax][c]{\fontsize{5.4}{6.48}\selectfont \rule[-0.35em]{0pt}{1.4em}\begin{tabular}[b]{@{}c@{}}\strut\\DUO\end{tabular}}\par
\vspace{0.03in}
\noindent\hspace*{0.16in}\makebox[\dimexpr\textwidth-0.16in\relax][l]{\fontsize{6}{7.2}\selectfont \rule[-0.35em]{0pt}{1.4em}\texttt{GdvgFV5R1Z5}}\par
\vspace{0.03in}
\setlength{\gridph}{\dimexpr\gridpw*2300/2300\relax}%
\noindent\makebox[0.16in][c]{\rotatebox{90}{\makebox[\gridph][c]{\fontsize{5.5}{6.6}\selectfont RGB}}}\hspace*{0in}\includegraphics[width=\dimexpr\gridpw+0.6pt\relax]{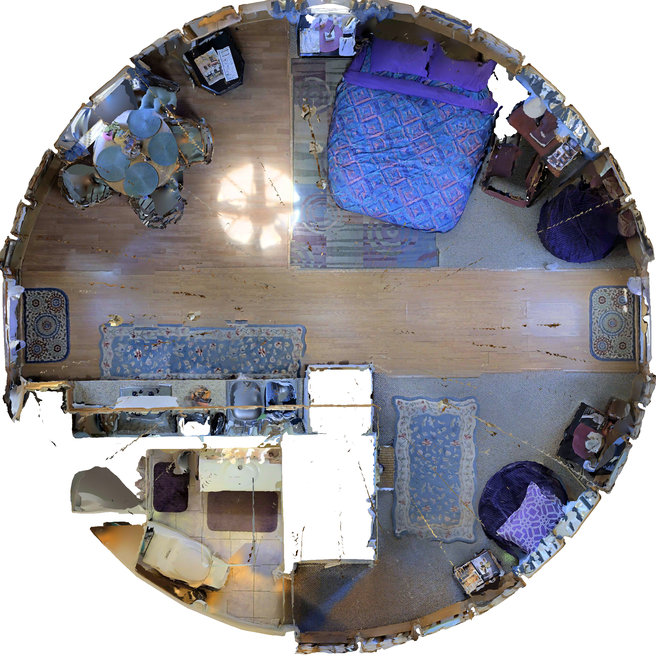}\hspace*{0.03in}\includegraphics[width=\dimexpr\gridpw+0.6pt\relax]{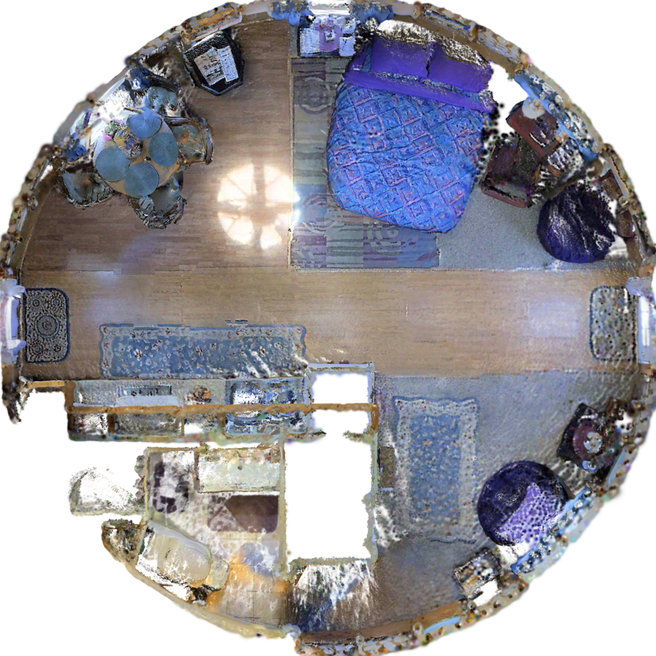}\hspace*{0.03in}\includegraphics[width=\dimexpr\gridpw+0.6pt\relax]{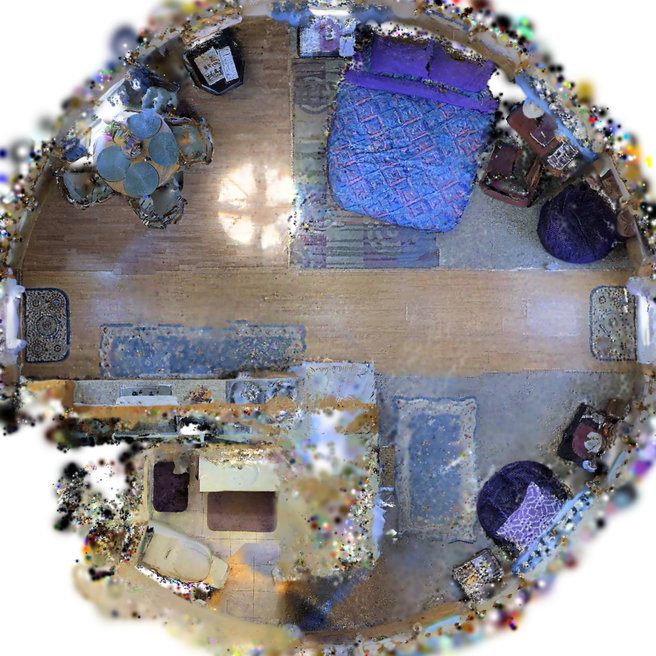}\hspace*{0.03in}\includegraphics[width=\dimexpr\gridpw+0.6pt\relax]{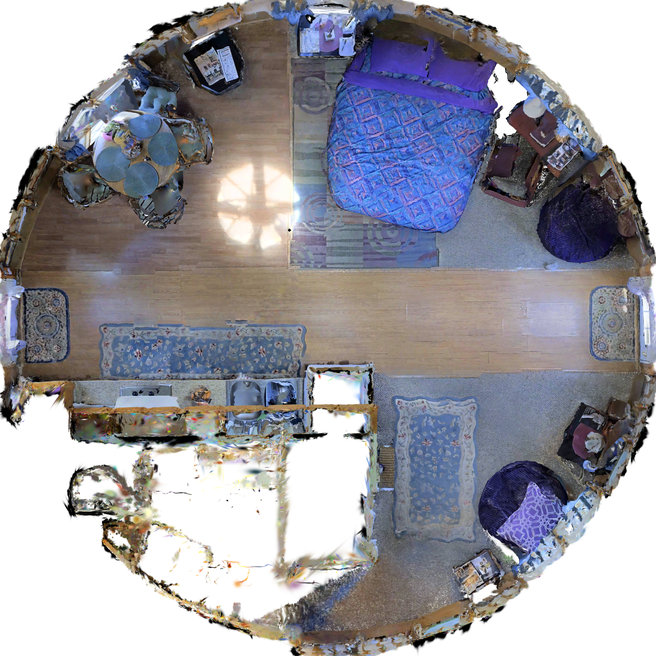}\hspace*{0.03in}\includegraphics[width=\dimexpr\gridpw+0.6pt\relax]{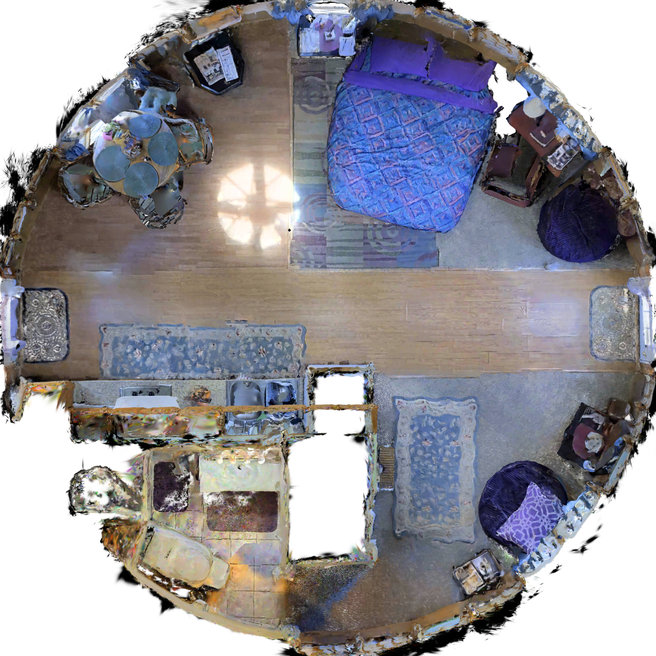}\hspace*{0.03in}\includegraphics[width=\dimexpr\gridpw+0.6pt\relax]{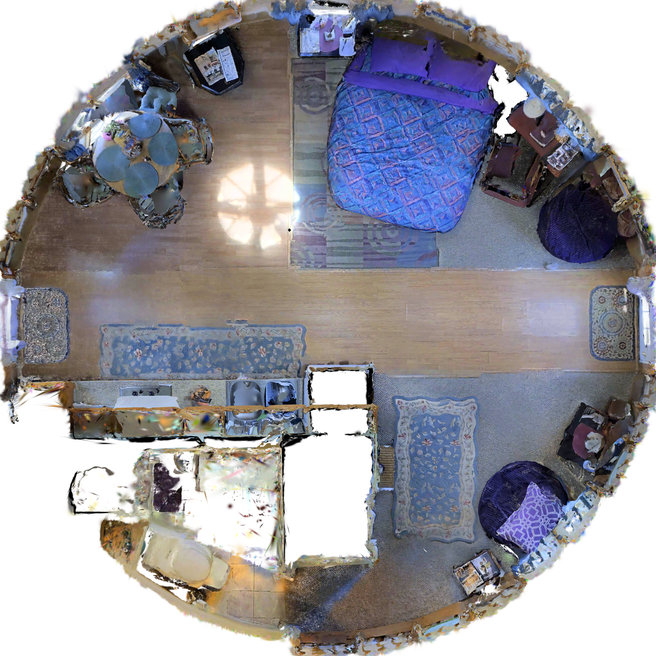}\par
\vspace{0.03in}
\setlength{\gridph}{\dimexpr\gridpw*2300/2300\relax}%
\noindent\makebox[0.16in][c]{\rotatebox{90}{\makebox[\gridph][c]{\fontsize{5.5}{6.6}\selectfont Semantics}}}\hspace*{0in}\includegraphics[width=\dimexpr\gridpw+0.6pt\relax]{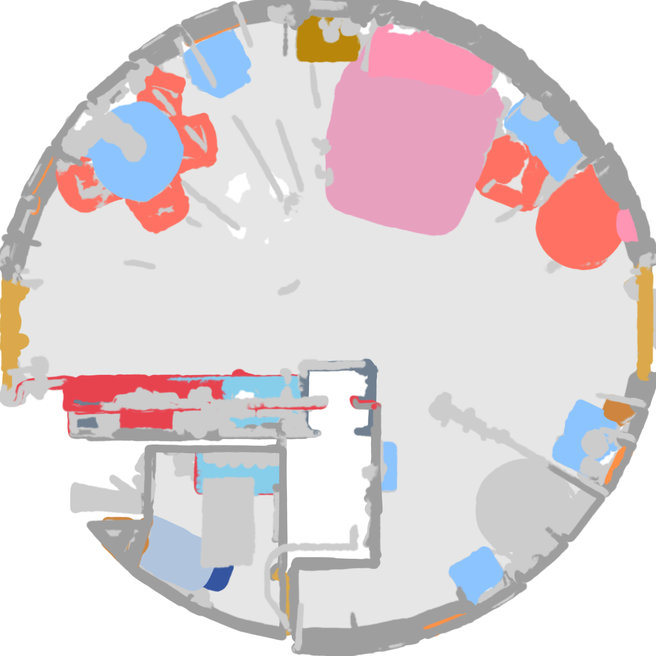}\hspace*{0.03in}\includegraphics[width=\dimexpr\gridpw+0.6pt\relax]{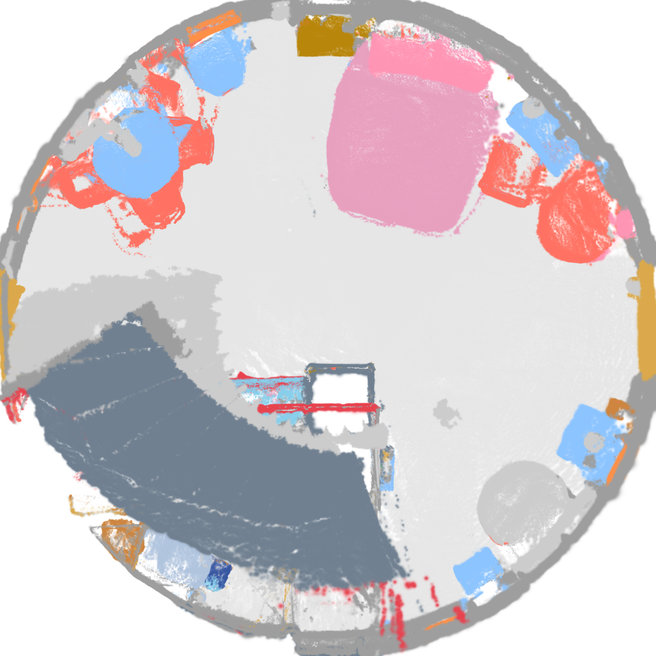}\hspace*{0.03in}\includegraphics[width=\dimexpr\gridpw+0.6pt\relax]{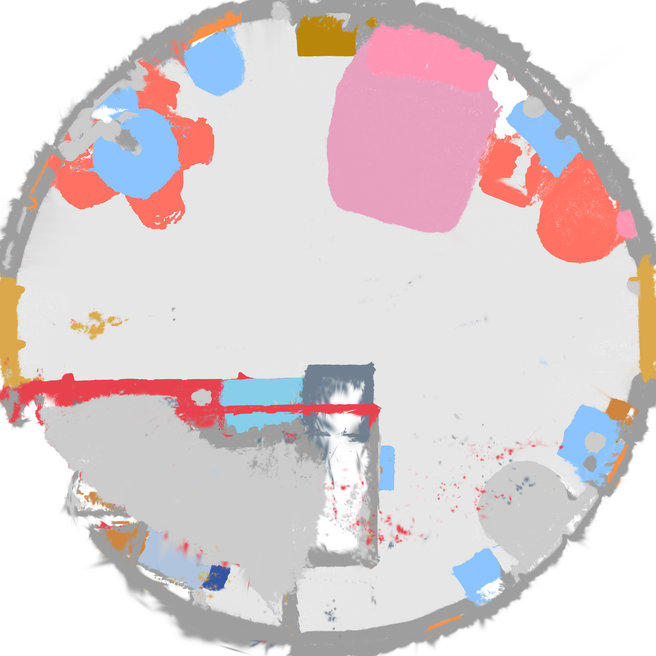}\llap{\raisebox{\dimexpr\gridph-\height\relax}{{\setlength{\fboxsep}{0.8pt}\colorbox{white}{$\dagger$}}}}\hspace*{0.03in}\includegraphics[width=\dimexpr\gridpw+0.6pt\relax]{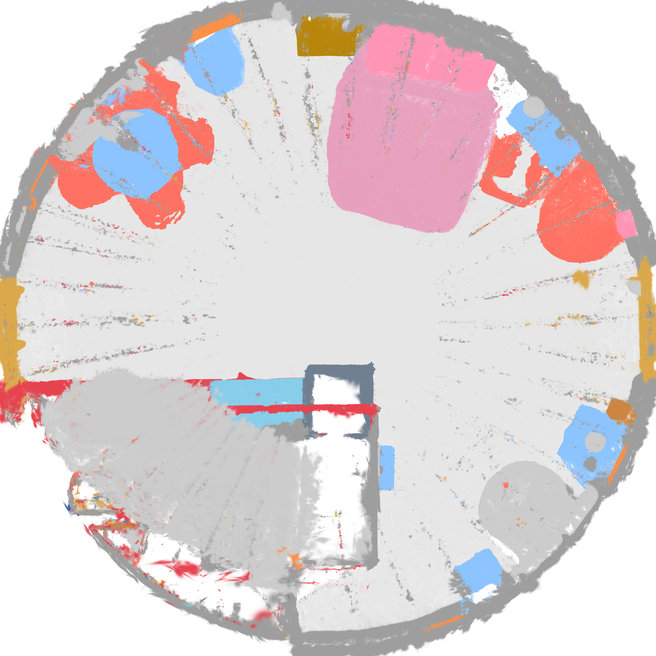}\hspace*{0.03in}\includegraphics[width=\dimexpr\gridpw+0.6pt\relax]{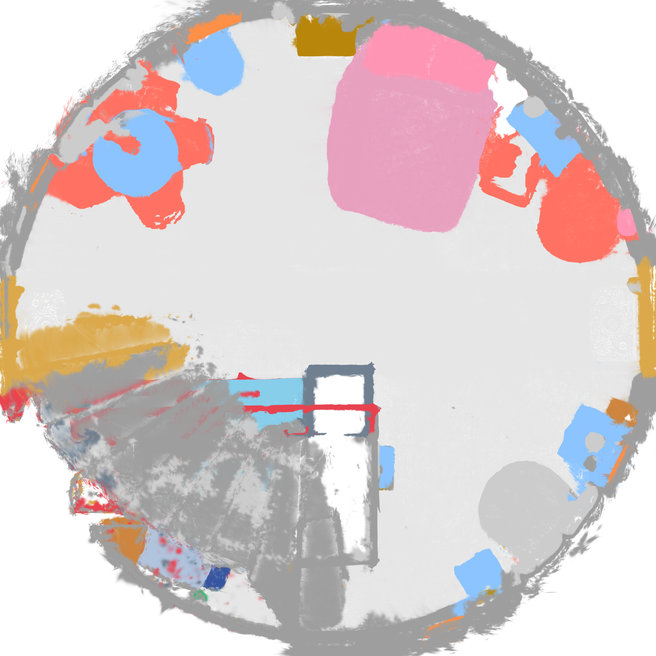}\hspace*{0.03in}\includegraphics[width=\dimexpr\gridpw+0.6pt\relax]{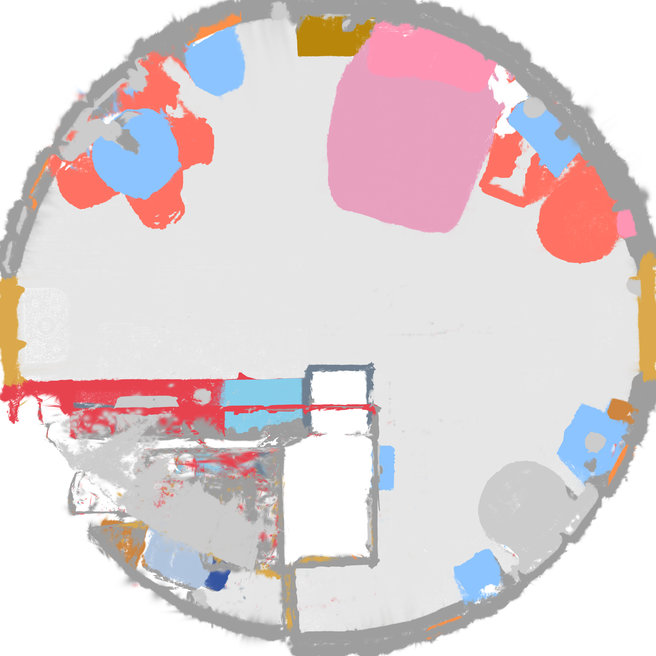}\par
\vspace{0.1in}
\noindent\hspace*{0.16in}\makebox[\dimexpr\textwidth-0.16in\relax][l]{\fontsize{6}{7.2}\selectfont \rule[-0.35em]{0pt}{1.4em}\texttt{gZ6f7yhEvPG}}\par
\vspace{0.03in}
\setlength{\gridph}{\dimexpr\gridpw*1534/2300\relax}%
\noindent\makebox[0.16in][c]{\rotatebox{90}{\makebox[\gridph][c]{\fontsize{5.5}{6.6}\selectfont RGB}}}\hspace*{0in}\includegraphics[width=\dimexpr\gridpw+0.6pt\relax]{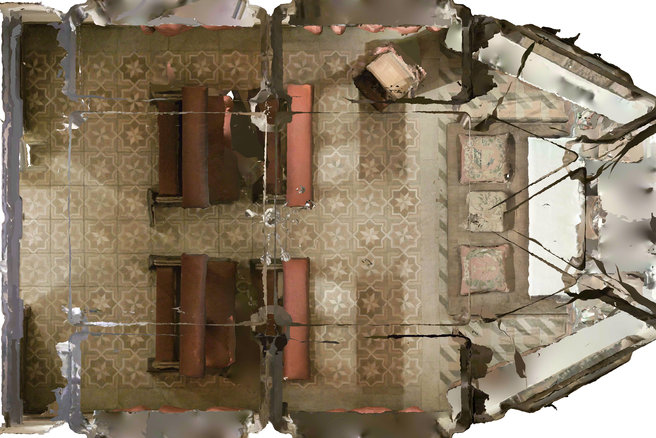}\hspace*{0.03in}\includegraphics[width=\dimexpr\gridpw+0.6pt\relax]{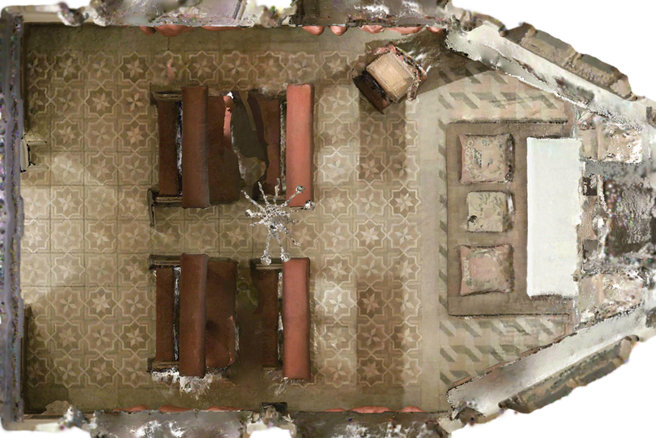}\hspace*{0.03in}\includegraphics[width=\dimexpr\gridpw+0.6pt\relax]{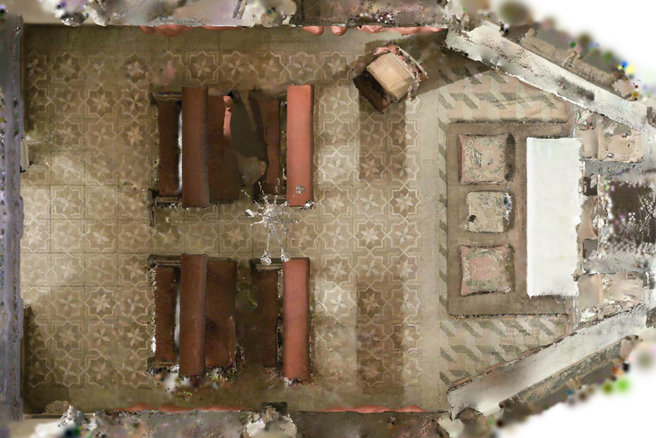}\hspace*{0.03in}\includegraphics[width=\dimexpr\gridpw+0.6pt\relax]{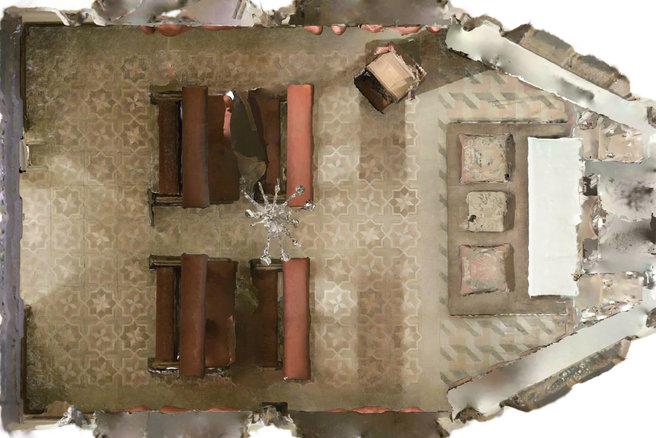}\hspace*{0.03in}\includegraphics[width=\dimexpr\gridpw+0.6pt\relax]{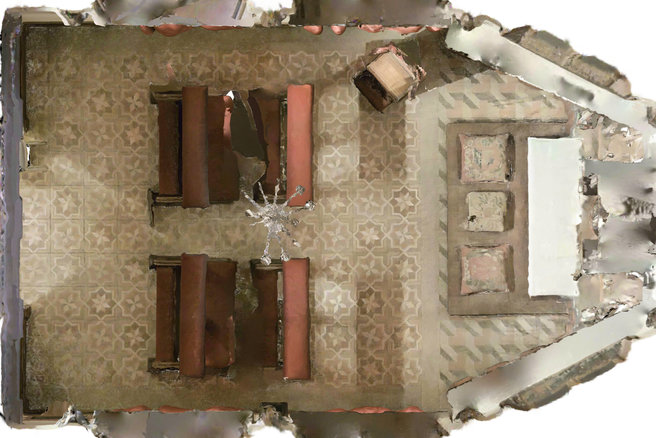}\hspace*{0.03in}\includegraphics[width=\dimexpr\gridpw+0.6pt\relax]{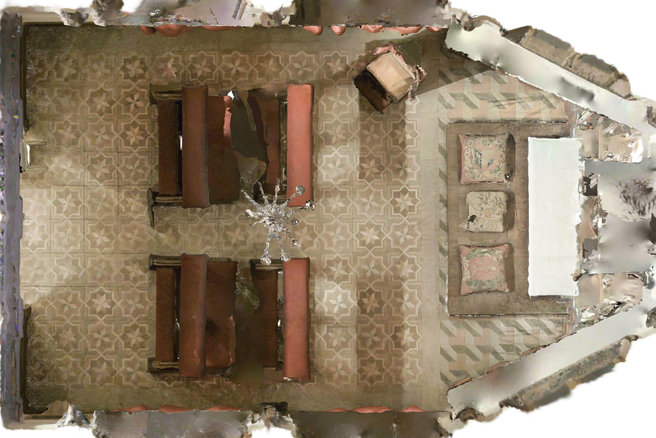}\par
\vspace{0.03in}
\setlength{\gridph}{\dimexpr\gridpw*1534/2300\relax}%
\noindent\makebox[0.16in][c]{\rotatebox{90}{\makebox[\gridph][c]{\fontsize{5.5}{6.6}\selectfont Semantics}}}\hspace*{0in}\includegraphics[width=\dimexpr\gridpw+0.6pt\relax]{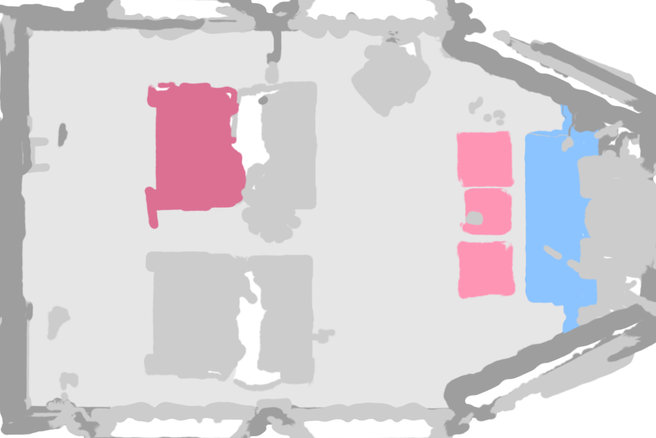}\hspace*{0.03in}\includegraphics[width=\dimexpr\gridpw+0.6pt\relax]{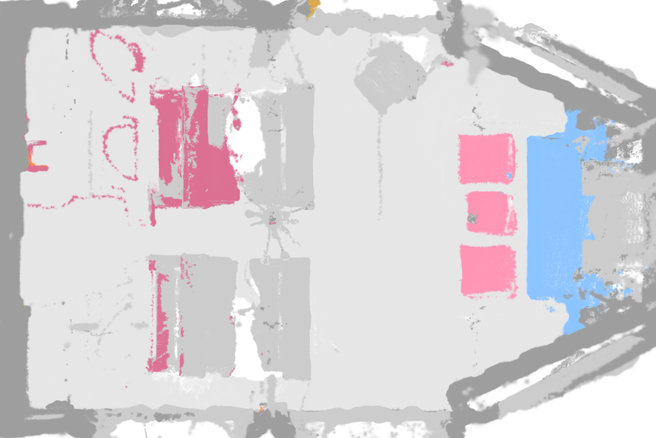}\hspace*{0.03in}\includegraphics[width=\dimexpr\gridpw+0.6pt\relax]{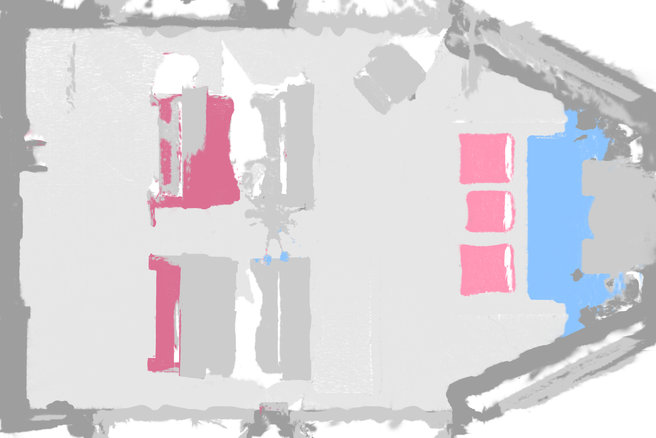}\llap{\raisebox{\dimexpr\gridph-\height\relax}{{\setlength{\fboxsep}{0.8pt}\colorbox{white}{$\dagger$}}}}\hspace*{0.03in}\includegraphics[width=\dimexpr\gridpw+0.6pt\relax]{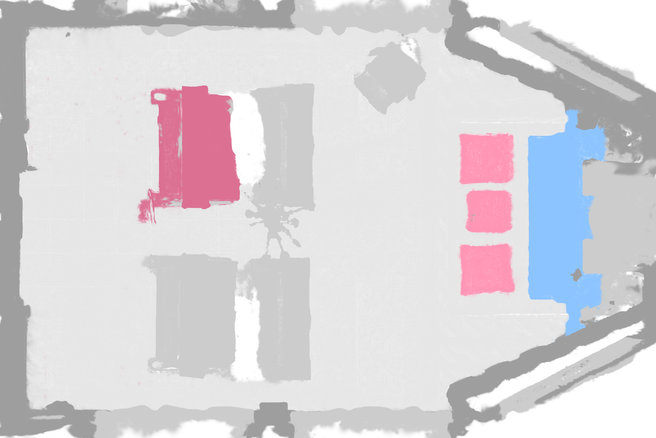}\hspace*{0.03in}\includegraphics[width=\dimexpr\gridpw+0.6pt\relax]{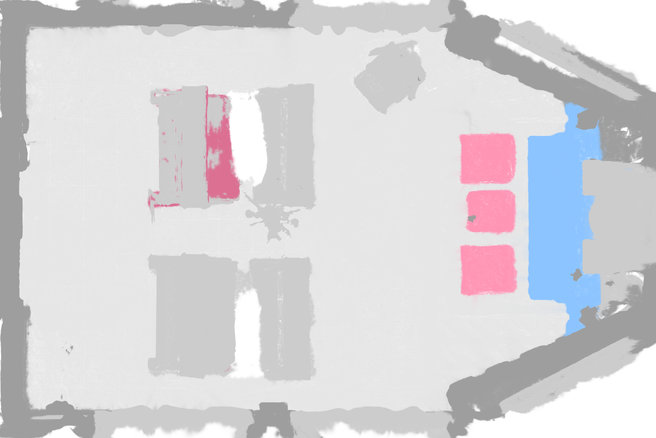}\hspace*{0.03in}\includegraphics[width=\dimexpr\gridpw+0.6pt\relax]{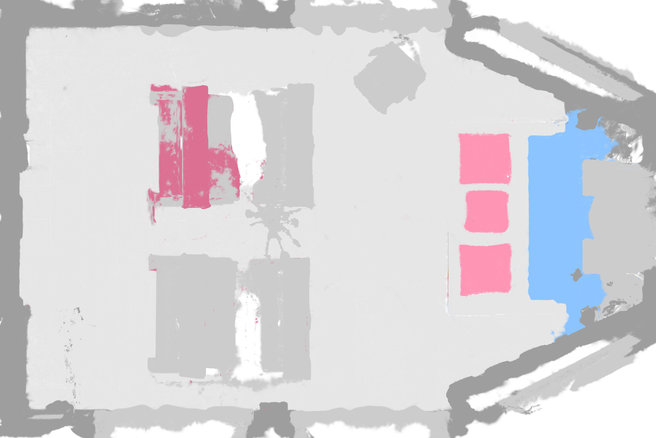}\par
\vspace{0.1in}
\noindent\hspace*{0.16in}\makebox[\dimexpr\textwidth-0.16in\relax][l]{\fontsize{6}{7.2}\selectfont \rule[-0.35em]{0pt}{1.4em}\texttt{HxpKQynjfin}}\par
\vspace{0.03in}
\setlength{\gridph}{\dimexpr\gridpw*1404/2300\relax}%
\noindent\makebox[0.16in][c]{\rotatebox{90}{\makebox[\gridph][c]{\fontsize{5.5}{6.6}\selectfont RGB}}}\hspace*{0in}\includegraphics[width=\dimexpr\gridpw+0.6pt\relax]{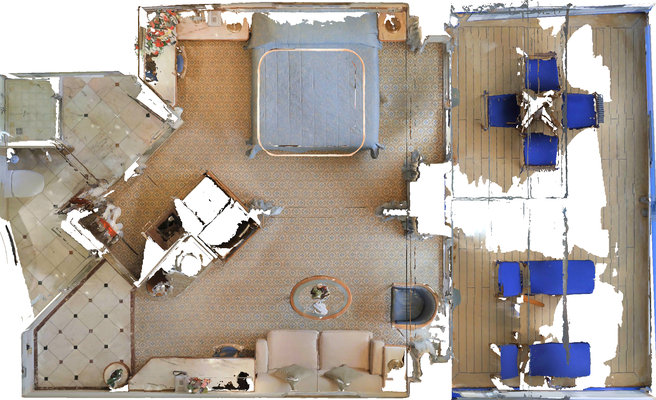}\hspace*{0.03in}\includegraphics[width=\dimexpr\gridpw+0.6pt\relax]{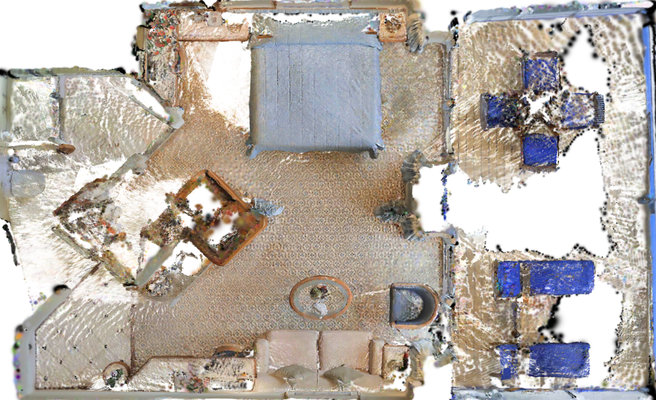}\hspace*{0.03in}\includegraphics[width=\dimexpr\gridpw+0.6pt\relax]{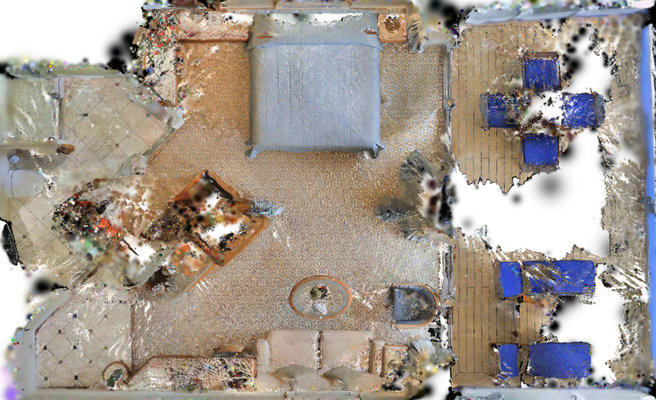}\hspace*{0.03in}\includegraphics[width=\dimexpr\gridpw+0.6pt\relax]{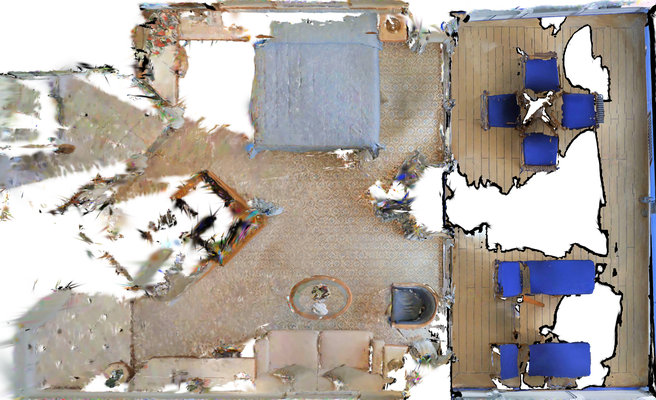}\hspace*{0.03in}\includegraphics[width=\dimexpr\gridpw+0.6pt\relax]{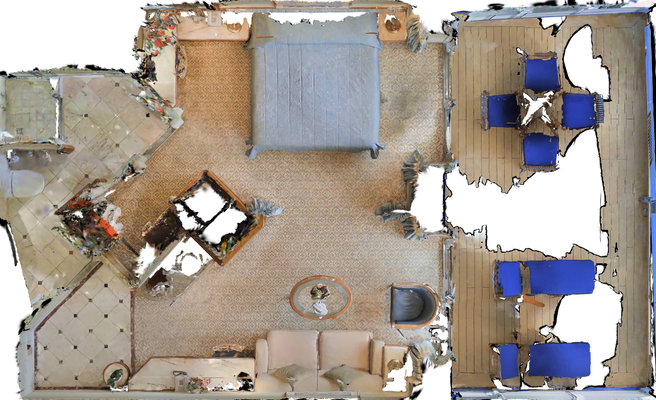}\hspace*{0.03in}\includegraphics[width=\dimexpr\gridpw+0.6pt\relax]{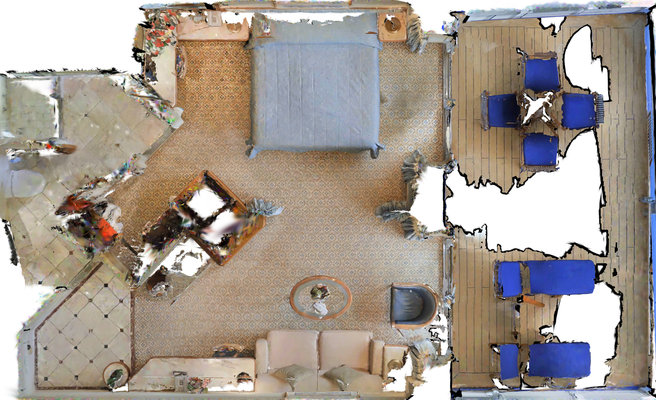}\par
\vspace{0.03in}
\setlength{\gridph}{\dimexpr\gridpw*1404/2300\relax}%
\noindent\makebox[0.16in][c]{\rotatebox{90}{\makebox[\gridph][c]{\fontsize{5.5}{6.6}\selectfont Semantics}}}\hspace*{0in}\includegraphics[width=\dimexpr\gridpw+0.6pt\relax]{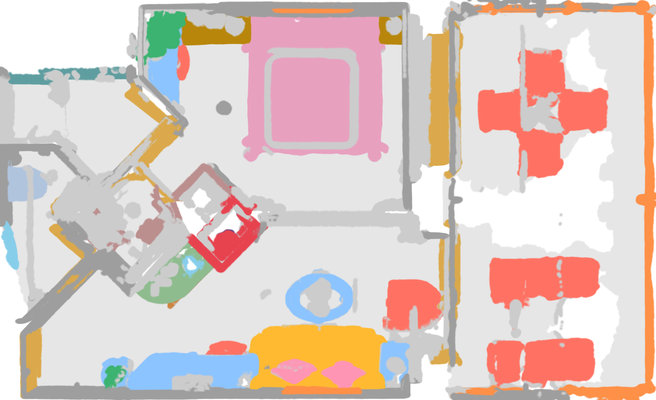}\hspace*{0.03in}\includegraphics[width=\dimexpr\gridpw+0.6pt\relax]{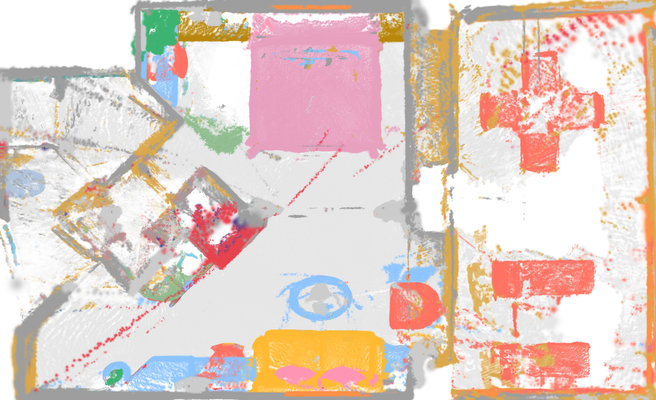}\hspace*{0.03in}\includegraphics[width=\dimexpr\gridpw+0.6pt\relax]{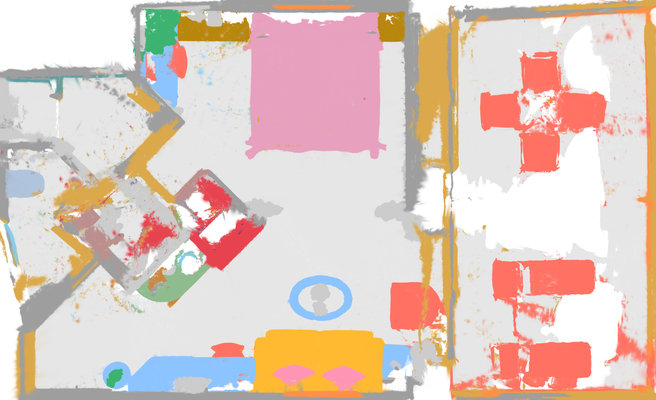}\llap{\raisebox{\dimexpr\gridph-\height\relax}{{\setlength{\fboxsep}{0.8pt}\colorbox{white}{$\dagger$}}}}\hspace*{0.03in}\includegraphics[width=\dimexpr\gridpw+0.6pt\relax]{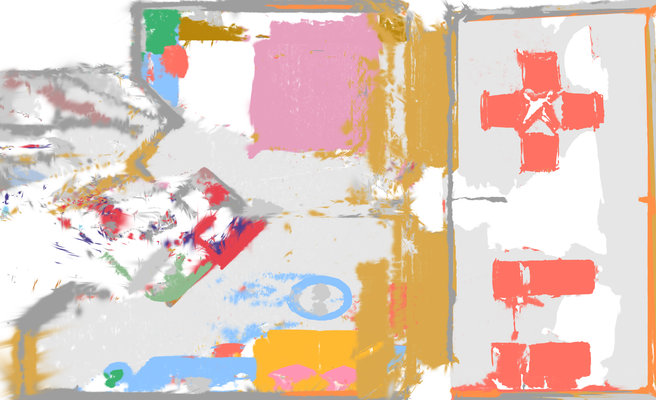}\hspace*{0.03in}\includegraphics[width=\dimexpr\gridpw+0.6pt\relax]{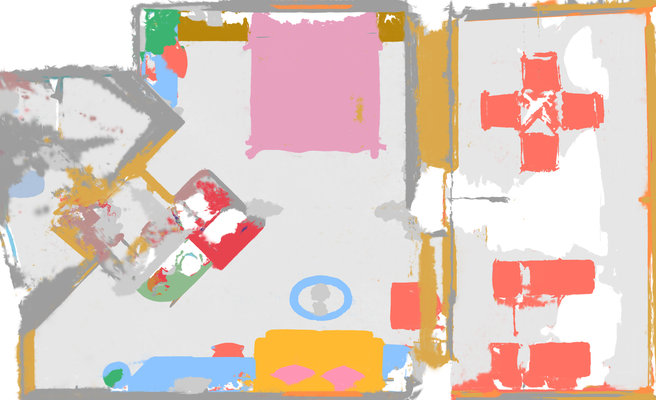}\hspace*{0.03in}\includegraphics[width=\dimexpr\gridpw+0.6pt\relax]{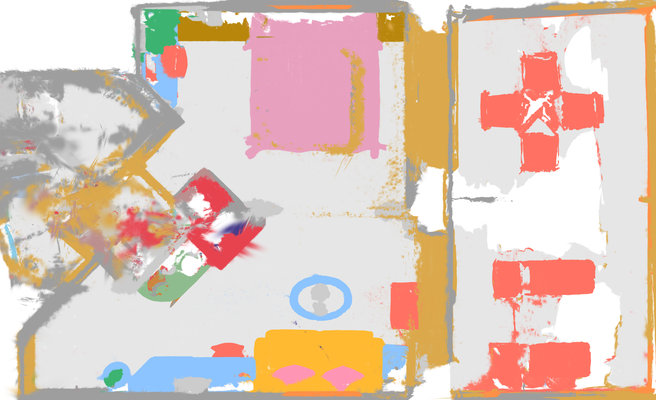}\par
\endgroup

  \caption{\textbf{Matterport3D scenes from above} (\texttt{GdvgFV5R1Z5}, \texttt{gZ6f7yhEvPG}, and \texttt{HxpKQynjfin}), without the ceiling: the RGB and the classes of the final map of each method, from start 0. Gray: floor, walls, and the classes without a color. {$^\dagger$}: our map along the trajectory of the method, also for the semantics of ActiveGAMER, which has none.}
  \label{fig:suppl_semantic_top_mp3d_0}
\end{figure*}

\begin{figure*}[p]
  \centering
  \ifdefined\gridpw\else\newlength{\gridpw}\newlength{\gridph}\fi
\begingroup\offinterlineskip\setlength{\fboxsep}{0pt}\setlength{\fboxrule}{0.3pt}%
\sffamily\fontsize{6}{7.2}\selectfont \color[HTML]{1E2328}%
\setlength{\gridpw}{\dimexpr(\textwidth-0.16in-0.15in)/6-0.6pt\relax}%
\noindent\hspace*{0.16in}\makebox[\dimexpr1\gridpw+0.6pt+0in\relax][c]{\fontsize{5.4}{6.48}\selectfont \rule[-0.35em]{0pt}{1.4em}\begin{tabular}[b]{@{}c@{}}\strut\\Ground truth\end{tabular}}\hspace*{0.03in}\makebox[\dimexpr1\gridpw+0.6pt+0in\relax][c]{\fontsize{5.4}{6.48}\selectfont \rule[-0.35em]{0pt}{1.4em}\begin{tabular}[b]{@{}c@{}}\cite{chen2025neurips}\\ActiveSGM\end{tabular}}\hspace*{0.03in}\makebox[\dimexpr1\gridpw+0.6pt+0in\relax][c]{\fontsize{5.4}{6.48}\selectfont \rule[-0.35em]{0pt}{1.4em}\begin{tabular}[b]{@{}c@{}}\cite{chen2025cvpr}\\ActiveGAMER\end{tabular}}\hspace*{0.03in}\makebox[\dimexpr1\gridpw+0.6pt+0in\relax][c]{\fontsize{5.4}{6.48}\selectfont \rule[-0.35em]{0pt}{1.4em}\begin{tabular}[b]{@{}c@{}}\cite{li2026cvpr}\\MAGICIAN\smash{$^\dagger$}\end{tabular}}\hspace*{0.03in}\makebox[\dimexpr1\gridpw+0.6pt+0in\relax][c]{\fontsize{5.4}{6.48}\selectfont \rule[-0.35em]{0pt}{1.4em}\begin{tabular}[b]{@{}c@{}}\cite{jin2026eccv}\\\rthree{}\smash{$^\dagger$}\end{tabular}}\hspace*{0.03in}\makebox[\dimexpr1\gridpw+0.6pt+0in\relax][c]{\fontsize{5.4}{6.48}\selectfont \rule[-0.35em]{0pt}{1.4em}\begin{tabular}[b]{@{}c@{}}\strut\\DUO\end{tabular}}\par
\vspace{0.03in}
\noindent\hspace*{0.16in}\makebox[\dimexpr\textwidth-0.16in\relax][l]{\fontsize{6}{7.2}\selectfont \rule[-0.35em]{0pt}{1.4em}\texttt{pLe4wQe7qrG}}\par
\vspace{0.03in}
\setlength{\gridph}{\dimexpr\gridpw*1343/2300\relax}%
\noindent\makebox[0.16in][c]{\rotatebox{90}{\makebox[\gridph][c]{\fontsize{5.5}{6.6}\selectfont RGB}}}\hspace*{0in}\includegraphics[width=\dimexpr\gridpw+0.6pt\relax]{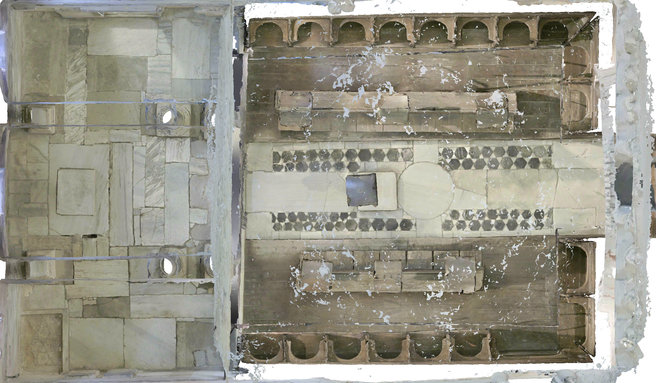}\hspace*{0.03in}\includegraphics[width=\dimexpr\gridpw+0.6pt\relax]{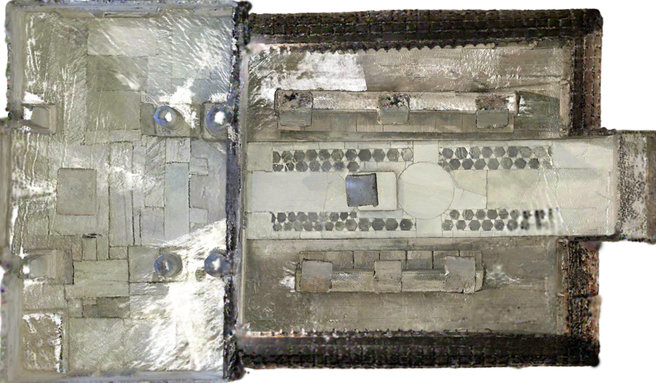}\hspace*{0.03in}\includegraphics[width=\dimexpr\gridpw+0.6pt\relax]{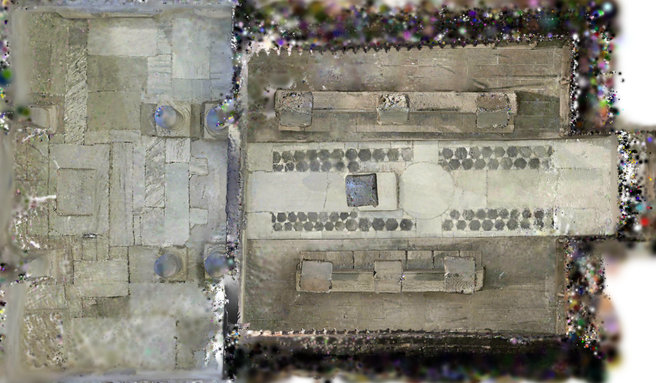}\hspace*{0.03in}\includegraphics[width=\dimexpr\gridpw+0.6pt\relax]{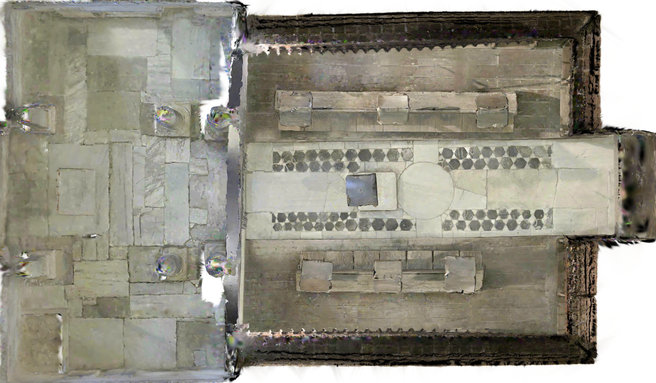}\hspace*{0.03in}\includegraphics[width=\dimexpr\gridpw+0.6pt\relax]{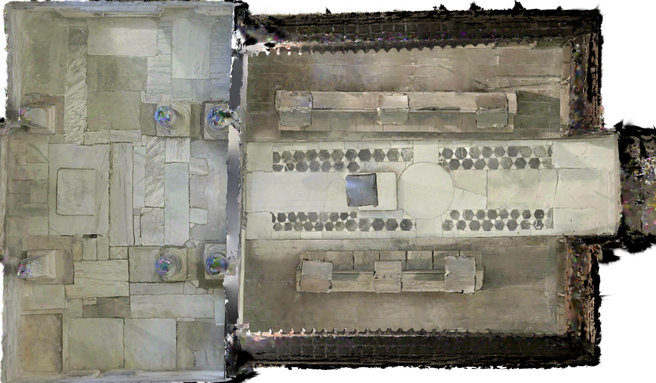}\hspace*{0.03in}\includegraphics[width=\dimexpr\gridpw+0.6pt\relax]{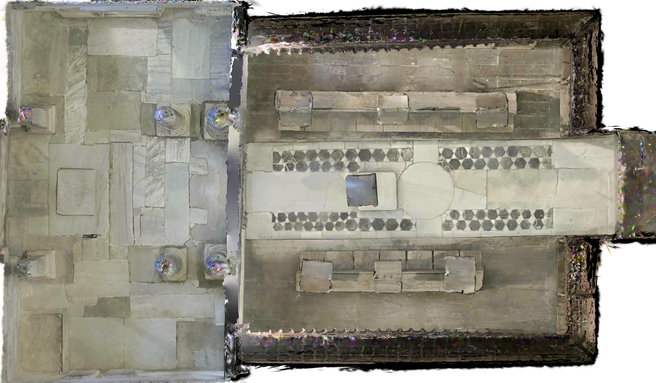}\par
\vspace{0.03in}
\setlength{\gridph}{\dimexpr\gridpw*1343/2300\relax}%
\noindent\makebox[0.16in][c]{\rotatebox{90}{\makebox[\gridph][c]{\fontsize{5.5}{6.6}\selectfont Semantics}}}\hspace*{0in}\includegraphics[width=\dimexpr\gridpw+0.6pt\relax]{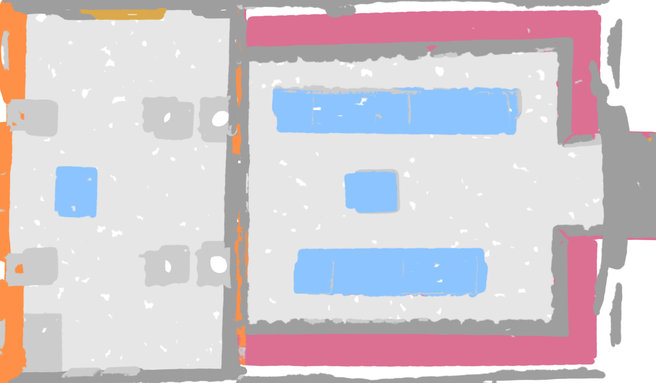}\hspace*{0.03in}\includegraphics[width=\dimexpr\gridpw+0.6pt\relax]{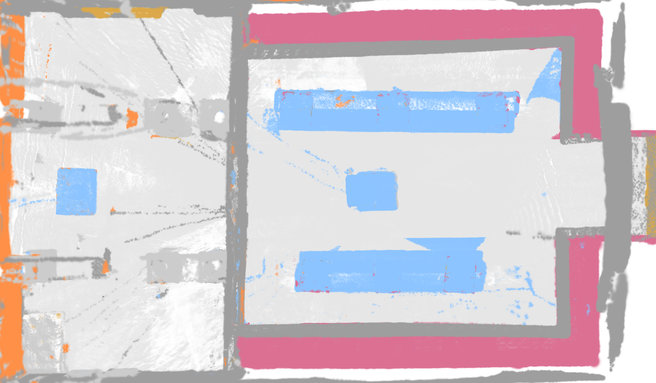}\hspace*{0.03in}\includegraphics[width=\dimexpr\gridpw+0.6pt\relax]{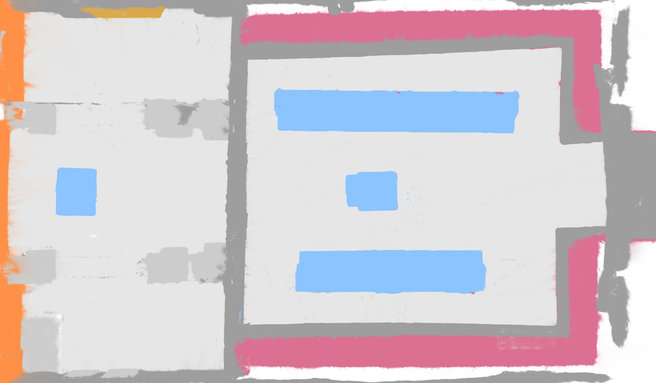}\llap{\raisebox{\dimexpr\gridph-\height\relax}{{\setlength{\fboxsep}{0.8pt}\colorbox{white}{$\dagger$}}}}\hspace*{0.03in}\includegraphics[width=\dimexpr\gridpw+0.6pt\relax]{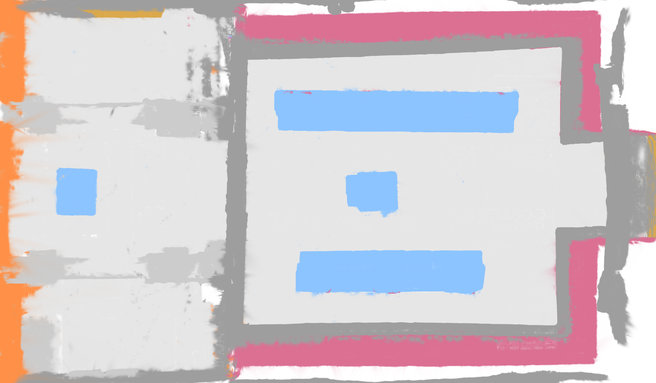}\hspace*{0.03in}\includegraphics[width=\dimexpr\gridpw+0.6pt\relax]{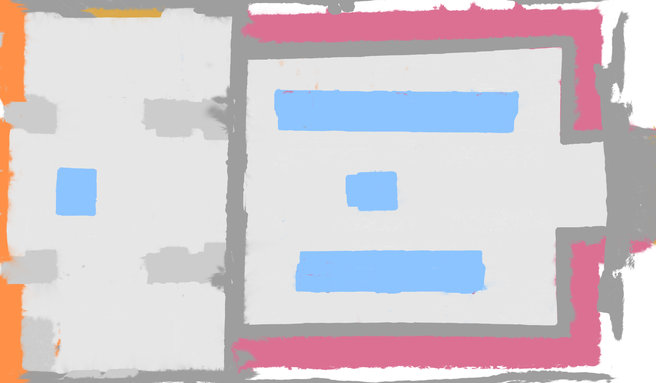}\hspace*{0.03in}\includegraphics[width=\dimexpr\gridpw+0.6pt\relax]{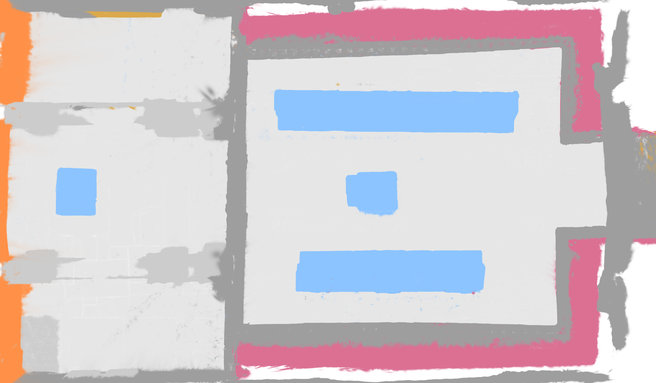}\par
\vspace{0.1in}
\noindent\hspace*{0.16in}\makebox[\dimexpr\textwidth-0.16in\relax][l]{\fontsize{6}{7.2}\selectfont \rule[-0.35em]{0pt}{1.4em}\texttt{YmJkqBEsHnH}}\par
\vspace{0.03in}
\setlength{\gridph}{\dimexpr\gridpw*777/2300\relax}%
\noindent\makebox[0.16in][c]{\rotatebox{90}{\makebox[\gridph][c]{\fontsize{5.5}{6.6}\selectfont RGB}}}\hspace*{0in}\includegraphics[width=\dimexpr\gridpw+0.6pt\relax]{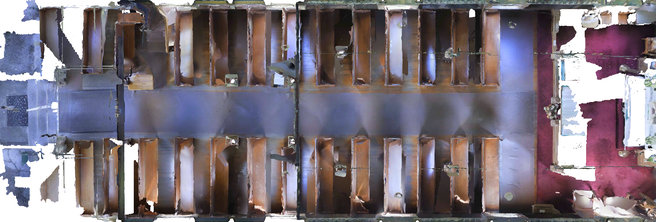}\hspace*{0.03in}\includegraphics[width=\dimexpr\gridpw+0.6pt\relax]{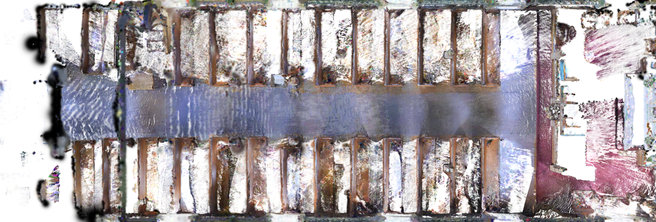}\hspace*{0.03in}\includegraphics[width=\dimexpr\gridpw+0.6pt\relax]{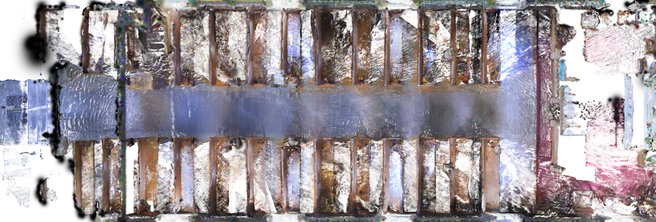}\hspace*{0.03in}\includegraphics[width=\dimexpr\gridpw+0.6pt\relax]{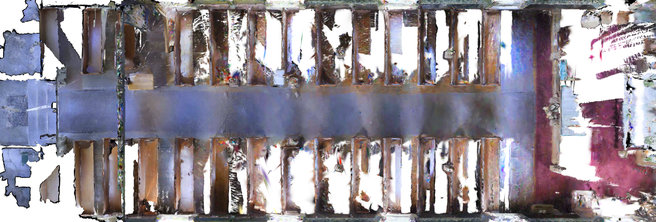}\hspace*{0.03in}\includegraphics[width=\dimexpr\gridpw+0.6pt\relax]{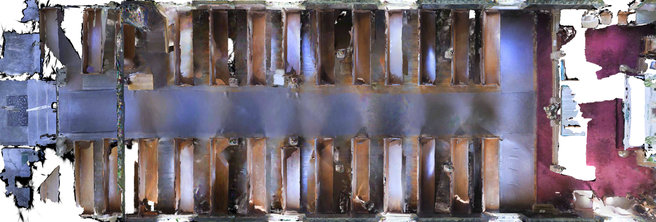}\hspace*{0.03in}\includegraphics[width=\dimexpr\gridpw+0.6pt\relax]{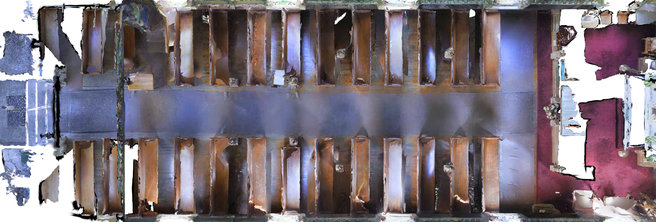}\par
\vspace{0.03in}
\setlength{\gridph}{\dimexpr\gridpw*777/2300\relax}%
\noindent\makebox[0.16in][c]{\rotatebox{90}{\makebox[\gridph][c]{\fontsize{5.5}{6.6}\selectfont Semantics}}}\hspace*{0in}\includegraphics[width=\dimexpr\gridpw+0.6pt\relax]{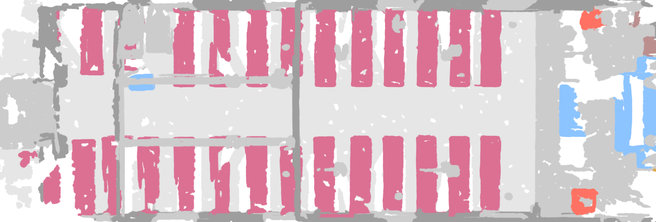}\hspace*{0.03in}\includegraphics[width=\dimexpr\gridpw+0.6pt\relax]{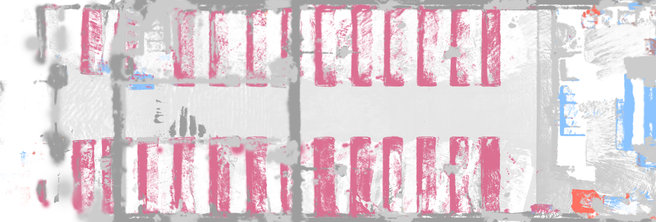}\hspace*{0.03in}\includegraphics[width=\dimexpr\gridpw+0.6pt\relax]{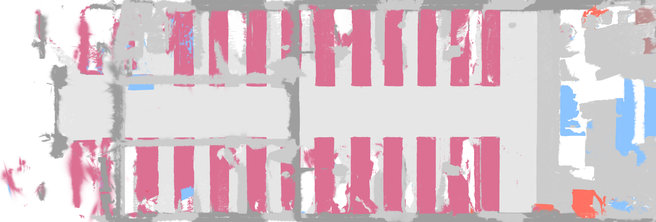}\llap{\raisebox{\dimexpr\gridph-\height\relax}{{\setlength{\fboxsep}{0.8pt}\colorbox{white}{$\dagger$}}}}\hspace*{0.03in}\includegraphics[width=\dimexpr\gridpw+0.6pt\relax]{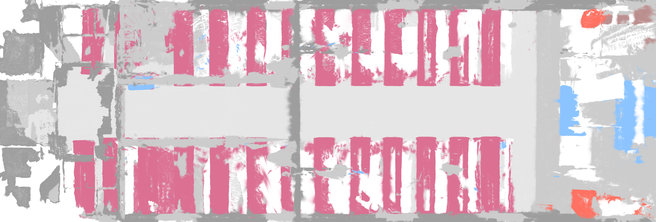}\hspace*{0.03in}\includegraphics[width=\dimexpr\gridpw+0.6pt\relax]{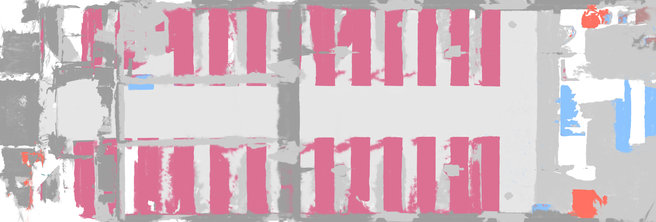}\hspace*{0.03in}\includegraphics[width=\dimexpr\gridpw+0.6pt\relax]{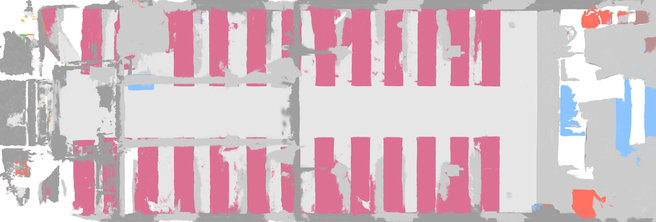}\par
\endgroup

  \caption{\textbf{Matterport3D scenes from above} (\texttt{pLe4wQe7qrG} and \texttt{YmJkqBEsHnH}), without the ceiling: the RGB and the classes of the final map of each method, from start 0. Gray: floor, walls, and the classes without a color. {$^\dagger$}: our map along the trajectory of the method, also for the semantics of ActiveGAMER, which has none.}
  \label{fig:suppl_semantic_top_mp3d_1}
\end{figure*}

\begin{figure*}[p]
  \centering
  \ifdefined\gridpw\else\newlength{\gridpw}\newlength{\gridph}\fi
\begingroup\offinterlineskip\setlength{\fboxsep}{0pt}\setlength{\fboxrule}{0.3pt}%
\sffamily\fontsize{6}{7.2}\selectfont \color[HTML]{1E2328}%
\setlength{\gridpw}{\dimexpr(\textwidth-0.16in-0.15in)/7-0.6pt\relax}%
\noindent\hspace*{0.16in}\makebox[\dimexpr1\gridpw+0.6pt+0in\relax][c]{\rule[-0.35em]{0pt}{1.4em}\begin{tabular}[b]{@{}c@{}}\strut\\Ground truth\end{tabular}}\hspace*{0.025in}\makebox[\dimexpr1\gridpw+0.6pt+0in\relax][c]{\rule[-0.35em]{0pt}{1.4em}\begin{tabular}[b]{@{}c@{}}\cite{li2024eccv}\\SGS-SLAM\end{tabular}}\hspace*{0.025in}\makebox[\dimexpr1\gridpw+0.6pt+0in\relax][c]{\rule[-0.35em]{0pt}{1.4em}\begin{tabular}[b]{@{}c@{}}\cite{chen2025neurips}\\ActiveSGM\end{tabular}}\hspace*{0.025in}\makebox[\dimexpr1\gridpw+0.6pt+0in\relax][c]{\rule[-0.35em]{0pt}{1.4em}\begin{tabular}[b]{@{}c@{}}\cite{chen2025cvpr}\\ActiveGAMER\end{tabular}}\hspace*{0.025in}\makebox[\dimexpr1\gridpw+0.6pt+0in\relax][c]{\rule[-0.35em]{0pt}{1.4em}\begin{tabular}[b]{@{}c@{}}\cite{li2026cvpr}\\MAGICIAN\smash{$^\dagger$}\end{tabular}}\hspace*{0.025in}\makebox[\dimexpr1\gridpw+0.6pt+0in\relax][c]{\rule[-0.35em]{0pt}{1.4em}\begin{tabular}[b]{@{}c@{}}\cite{jin2026eccv}\\\rthree{}\smash{$^\dagger$}\end{tabular}}\hspace*{0.025in}\makebox[\dimexpr1\gridpw+0.6pt+0in\relax][c]{\rule[-0.35em]{0pt}{1.4em}\begin{tabular}[b]{@{}c@{}}\strut\\DUO\end{tabular}}\par
\vspace{0.025in}
\noindent\hspace*{0.16in}\makebox[\dimexpr\textwidth-0.16in\relax][l]{\rule[-0.35em]{0pt}{1.4em}\texttt{room\_1}, pillow}\par
\setlength{\gridph}{\dimexpr\gridpw*680/1200\relax}%
\noindent\makebox[0.16in][c]{\rotatebox{90}{\makebox[\gridph][c]{\fontsize{4.5}{5.4}\selectfont RGB}}}\hspace*{0in}\fcolorbox[HTML]{B0B5BA}{FFFFFF}{\includegraphics[width=\gridpw,height=\gridph]{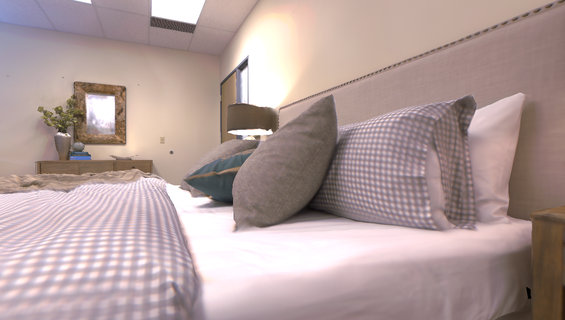}}\hspace*{0.025in}\fcolorbox[HTML]{B0B5BA}{FFFFFF}{\includegraphics[width=\gridpw,height=\gridph]{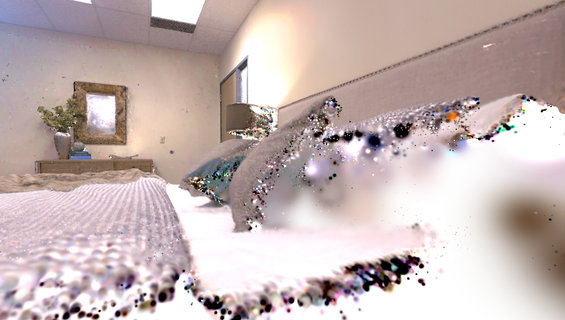}}\hspace*{0.025in}\fcolorbox[HTML]{B0B5BA}{FFFFFF}{\includegraphics[width=\gridpw,height=\gridph]{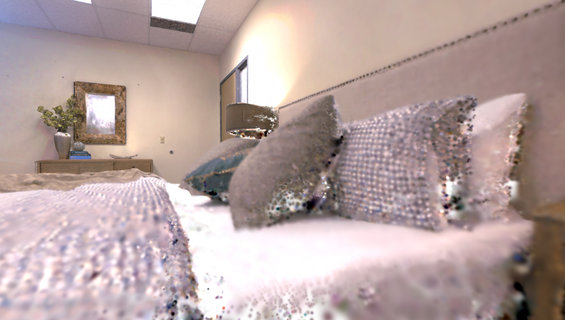}}\hspace*{0.025in}\fcolorbox[HTML]{B0B5BA}{FFFFFF}{\includegraphics[width=\gridpw,height=\gridph]{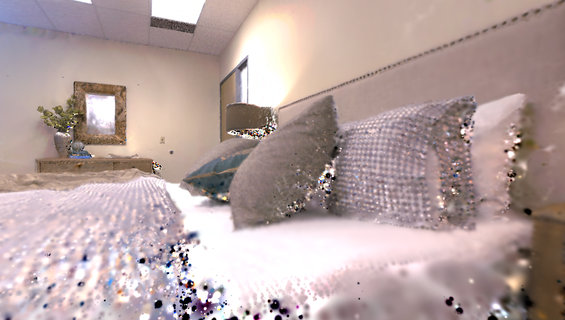}}\hspace*{0.025in}\fcolorbox[HTML]{B0B5BA}{FFFFFF}{\includegraphics[width=\gridpw,height=\gridph]{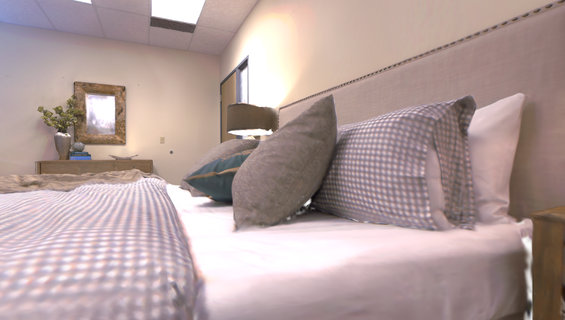}}\hspace*{0.025in}\fcolorbox[HTML]{B0B5BA}{FFFFFF}{\includegraphics[width=\gridpw,height=\gridph]{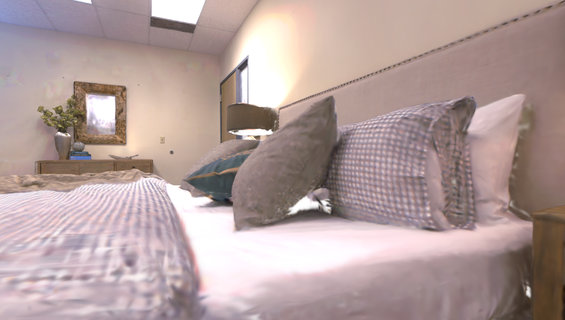}}\hspace*{0.025in}\fcolorbox[HTML]{B0B5BA}{FFFFFF}{\includegraphics[width=\gridpw,height=\gridph]{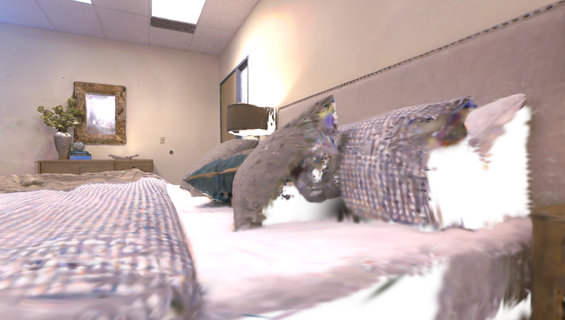}}\par
\vspace{0.025in}
\setlength{\gridph}{\dimexpr\gridpw*680/1200\relax}%
\noindent\makebox[0.16in][c]{\rotatebox{90}{\makebox[\gridph][c]{\fontsize{4.5}{5.4}\selectfont Normals}}}\hspace*{0in}\fcolorbox[HTML]{B0B5BA}{FFFFFF}{\includegraphics[width=\gridpw,height=\gridph]{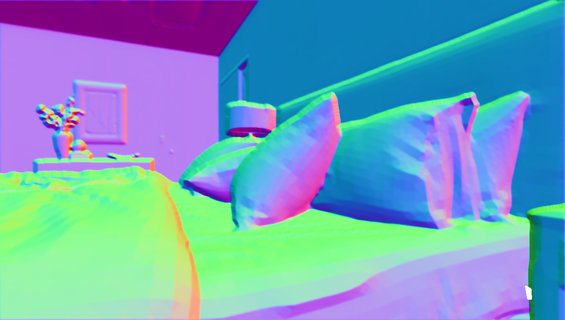}}\hspace*{0.025in}\fcolorbox[HTML]{B0B5BA}{FFFFFF}{\includegraphics[width=\gridpw,height=\gridph]{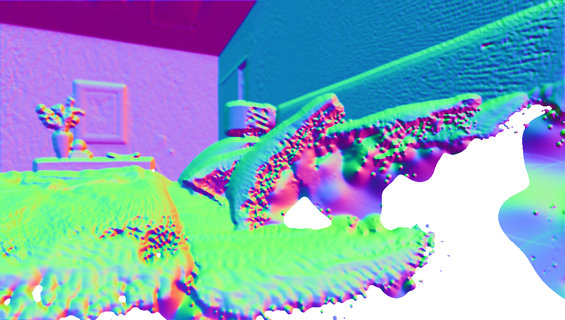}}\hspace*{0.025in}\fcolorbox[HTML]{B0B5BA}{FFFFFF}{\includegraphics[width=\gridpw,height=\gridph]{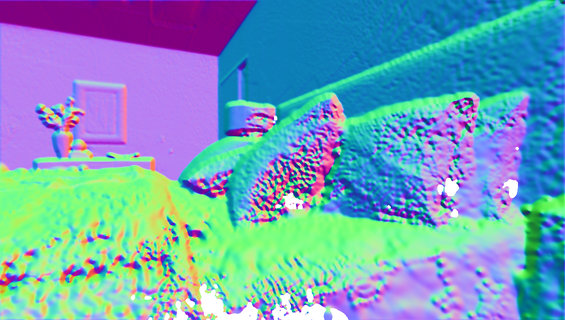}}\hspace*{0.025in}\fcolorbox[HTML]{B0B5BA}{FFFFFF}{\includegraphics[width=\gridpw,height=\gridph]{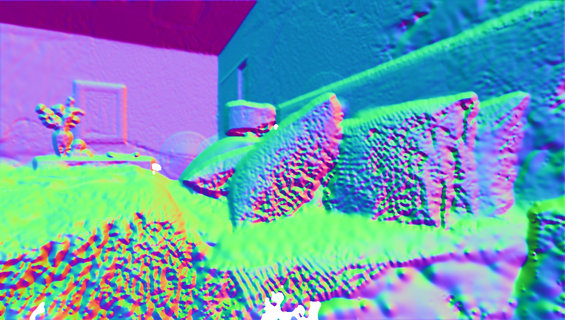}}\hspace*{0.025in}\fcolorbox[HTML]{B0B5BA}{FFFFFF}{\includegraphics[width=\gridpw,height=\gridph]{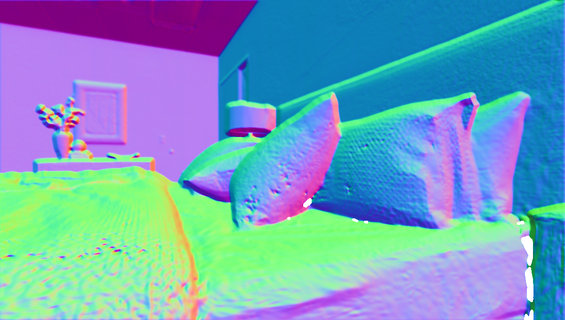}}\hspace*{0.025in}\fcolorbox[HTML]{B0B5BA}{FFFFFF}{\includegraphics[width=\gridpw,height=\gridph]{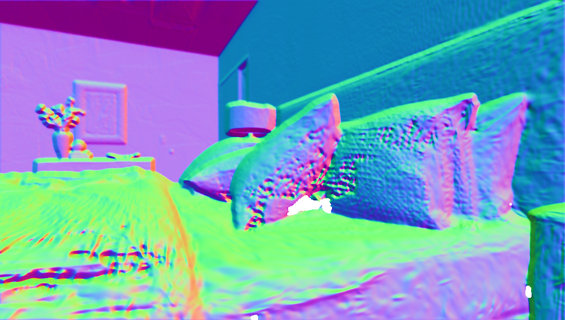}}\hspace*{0.025in}\fcolorbox[HTML]{B0B5BA}{FFFFFF}{\includegraphics[width=\gridpw,height=\gridph]{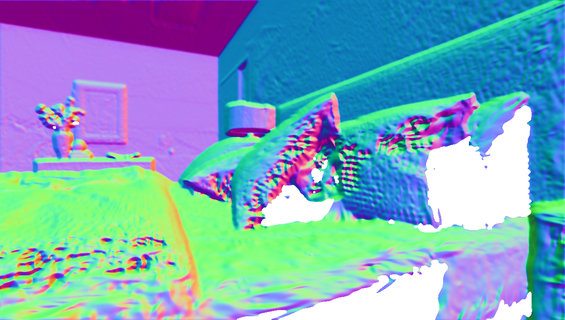}}\par
\vspace{0.025in}
\setlength{\gridph}{\dimexpr\gridpw*680/1200\relax}%
\noindent\makebox[0.16in][c]{\rotatebox{90}{\makebox[\gridph][c]{\fontsize{4.5}{5.4}\selectfont Semantics}}}\hspace*{0in}\fcolorbox[HTML]{B0B5BA}{FFFFFF}{\includegraphics[width=\gridpw,height=\gridph]{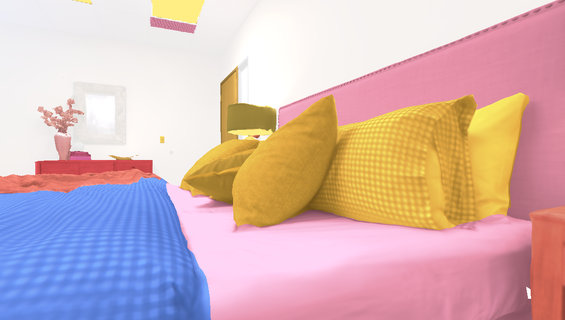}}\hspace*{0.025in}\fcolorbox[HTML]{B0B5BA}{FFFFFF}{\includegraphics[width=\gridpw,height=\gridph]{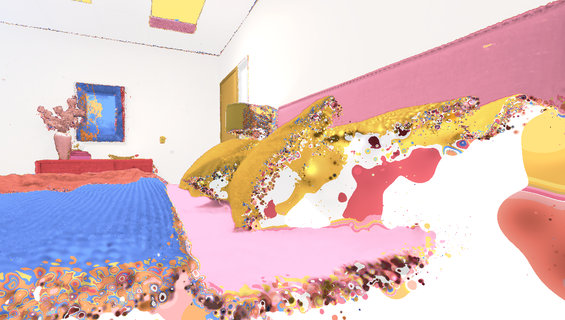}}\hspace*{0.025in}\fcolorbox[HTML]{B0B5BA}{FFFFFF}{\includegraphics[width=\gridpw,height=\gridph]{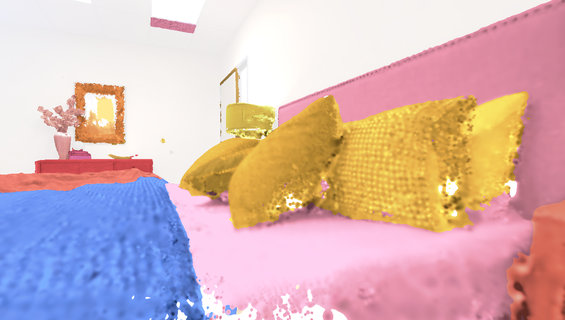}}\hspace*{0.025in}\fcolorbox[HTML]{B0B5BA}{FFFFFF}{\includegraphics[width=\gridpw,height=\gridph]{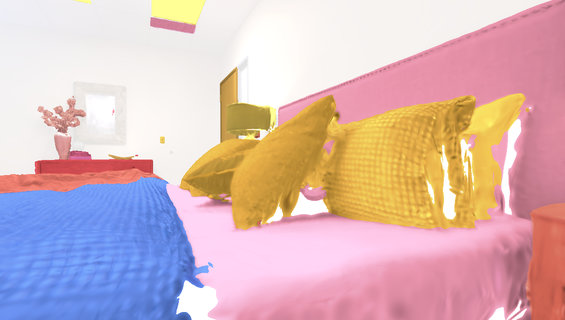}}\llap{\raisebox{\dimexpr\gridph-\height\relax}{{\setlength{\fboxsep}{0.8pt}\colorbox{white}{$\dagger$}}}}\hspace*{0.025in}\fcolorbox[HTML]{B0B5BA}{FFFFFF}{\includegraphics[width=\gridpw,height=\gridph]{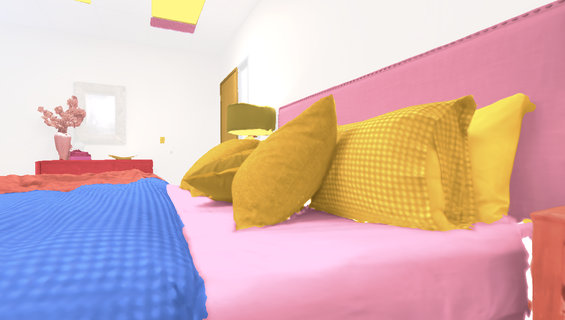}}\hspace*{0.025in}\fcolorbox[HTML]{B0B5BA}{FFFFFF}{\includegraphics[width=\gridpw,height=\gridph]{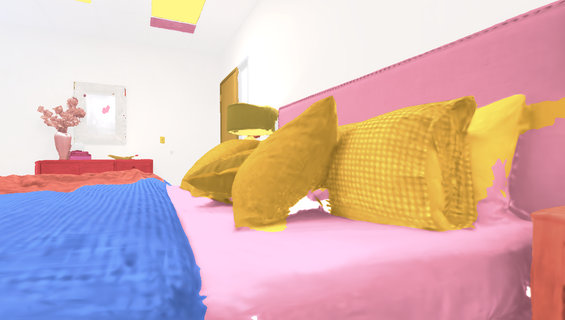}}\hspace*{0.025in}\fcolorbox[HTML]{B0B5BA}{FFFFFF}{\includegraphics[width=\gridpw,height=\gridph]{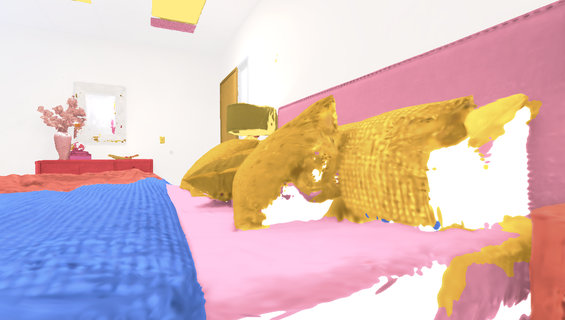}}\par
\vspace{0.12in}
\noindent\hspace*{0.16in}\makebox[\dimexpr\textwidth-0.16in\relax][l]{\rule[-0.35em]{0pt}{1.4em}\texttt{office\_3}, lamp}\par
\setlength{\gridph}{\dimexpr\gridpw*680/1200\relax}%
\noindent\makebox[0.16in][c]{\rotatebox{90}{\makebox[\gridph][c]{\fontsize{4.5}{5.4}\selectfont RGB}}}\hspace*{0in}\fcolorbox[HTML]{B0B5BA}{FFFFFF}{\includegraphics[width=\gridpw,height=\gridph]{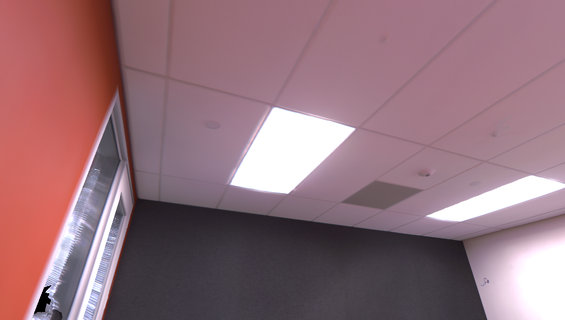}}\hspace*{0.025in}\fcolorbox[HTML]{B0B5BA}{FFFFFF}{\includegraphics[width=\gridpw,height=\gridph]{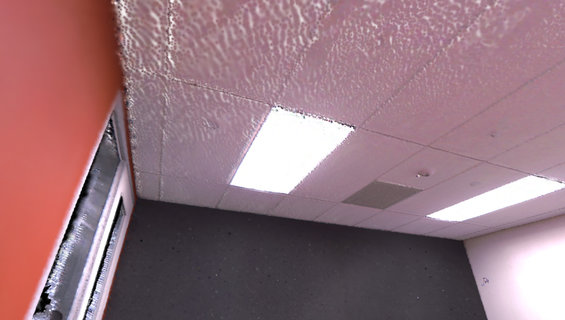}}\hspace*{0.025in}\fcolorbox[HTML]{B0B5BA}{FFFFFF}{\includegraphics[width=\gridpw,height=\gridph]{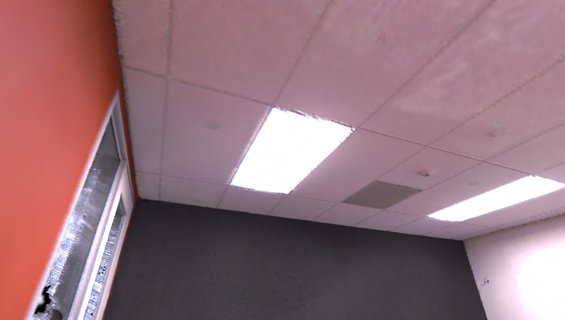}}\hspace*{0.025in}\fcolorbox[HTML]{B0B5BA}{FFFFFF}{\includegraphics[width=\gridpw,height=\gridph]{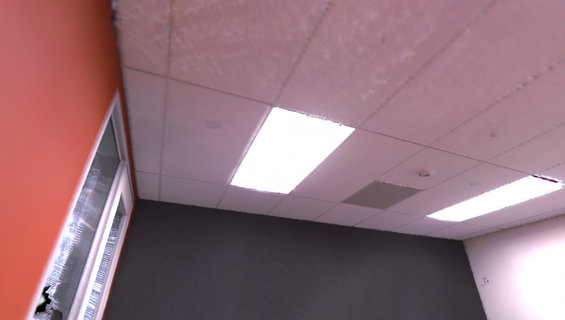}}\hspace*{0.025in}\fcolorbox[HTML]{B0B5BA}{FFFFFF}{\includegraphics[width=\gridpw,height=\gridph]{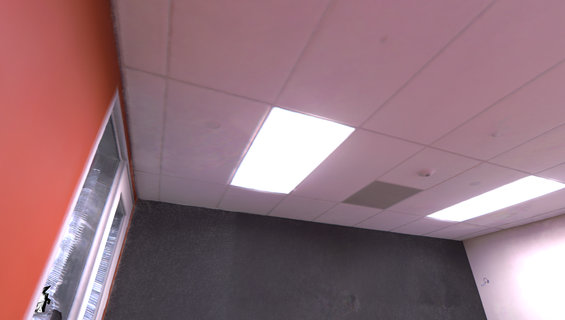}}\hspace*{0.025in}\fcolorbox[HTML]{B0B5BA}{FFFFFF}{\includegraphics[width=\gridpw,height=\gridph]{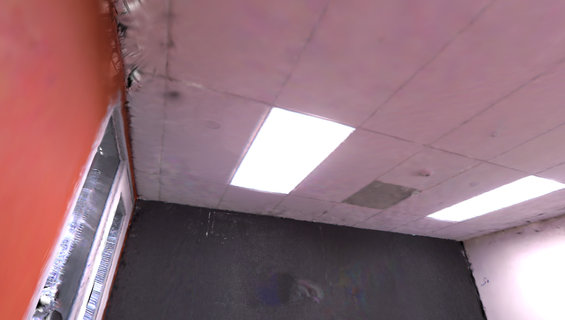}}\hspace*{0.025in}\fcolorbox[HTML]{B0B5BA}{FFFFFF}{\includegraphics[width=\gridpw,height=\gridph]{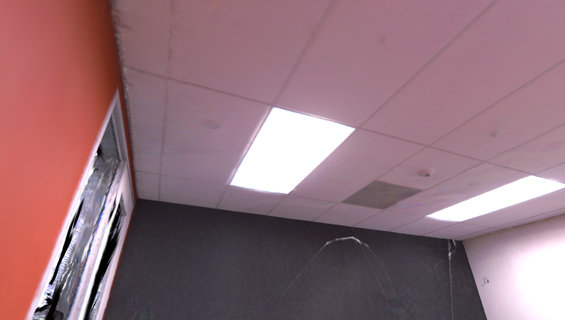}}\par
\vspace{0.025in}
\setlength{\gridph}{\dimexpr\gridpw*680/1200\relax}%
\noindent\makebox[0.16in][c]{\rotatebox{90}{\makebox[\gridph][c]{\fontsize{4.5}{5.4}\selectfont Normals}}}\hspace*{0in}\fcolorbox[HTML]{B0B5BA}{FFFFFF}{\includegraphics[width=\gridpw,height=\gridph]{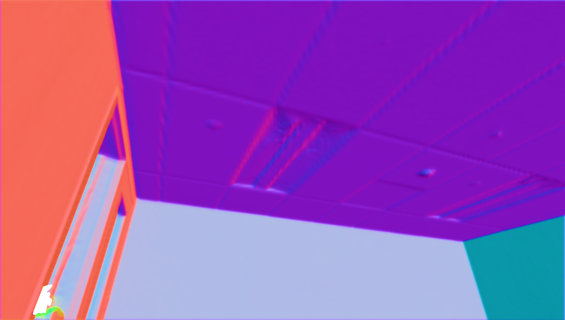}}\hspace*{0.025in}\fcolorbox[HTML]{B0B5BA}{FFFFFF}{\includegraphics[width=\gridpw,height=\gridph]{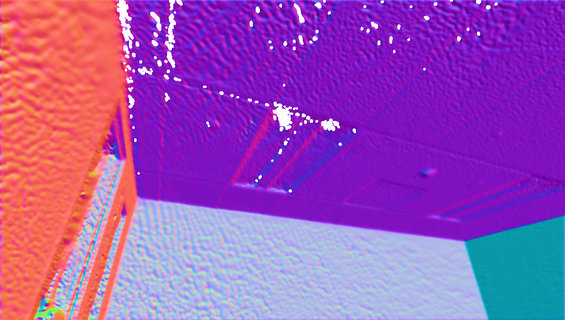}}\hspace*{0.025in}\fcolorbox[HTML]{B0B5BA}{FFFFFF}{\includegraphics[width=\gridpw,height=\gridph]{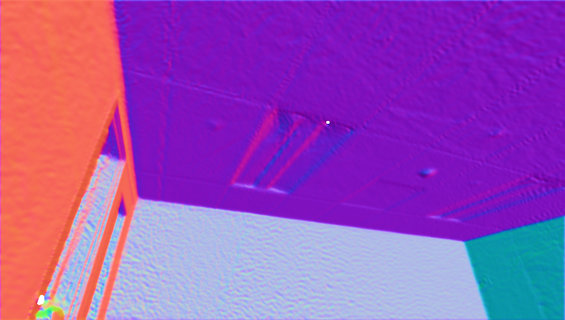}}\hspace*{0.025in}\fcolorbox[HTML]{B0B5BA}{FFFFFF}{\includegraphics[width=\gridpw,height=\gridph]{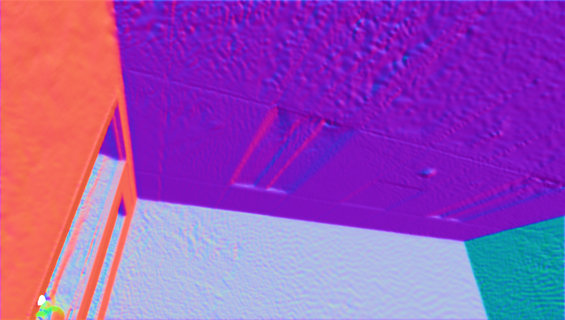}}\hspace*{0.025in}\fcolorbox[HTML]{B0B5BA}{FFFFFF}{\includegraphics[width=\gridpw,height=\gridph]{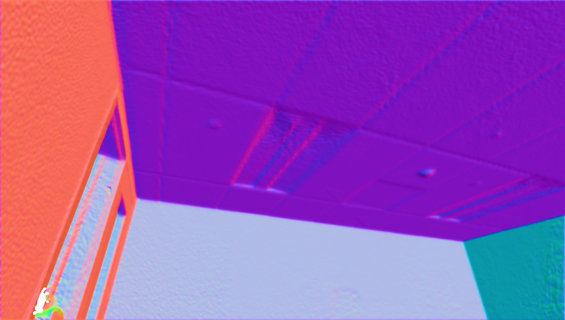}}\hspace*{0.025in}\fcolorbox[HTML]{B0B5BA}{FFFFFF}{\includegraphics[width=\gridpw,height=\gridph]{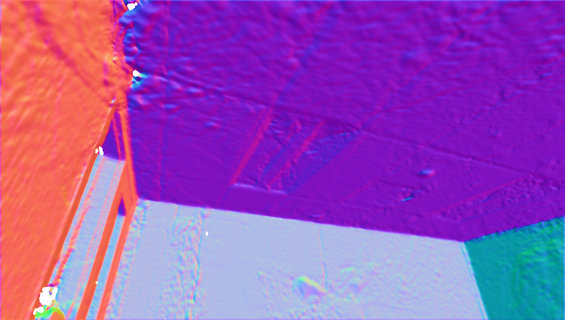}}\hspace*{0.025in}\fcolorbox[HTML]{B0B5BA}{FFFFFF}{\includegraphics[width=\gridpw,height=\gridph]{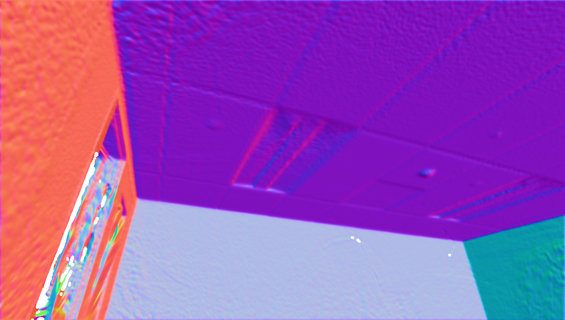}}\par
\vspace{0.025in}
\setlength{\gridph}{\dimexpr\gridpw*680/1200\relax}%
\noindent\makebox[0.16in][c]{\rotatebox{90}{\makebox[\gridph][c]{\fontsize{4.5}{5.4}\selectfont Semantics}}}\hspace*{0in}\fcolorbox[HTML]{B0B5BA}{FFFFFF}{\includegraphics[width=\gridpw,height=\gridph]{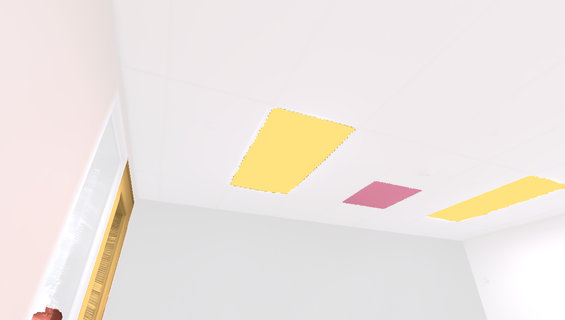}}\hspace*{0.025in}\fcolorbox[HTML]{B0B5BA}{FFFFFF}{\includegraphics[width=\gridpw,height=\gridph]{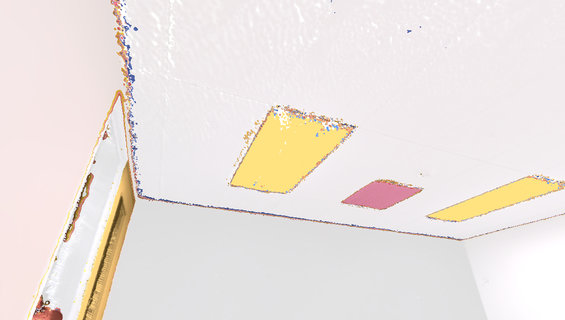}}\hspace*{0.025in}\fcolorbox[HTML]{B0B5BA}{FFFFFF}{\includegraphics[width=\gridpw,height=\gridph]{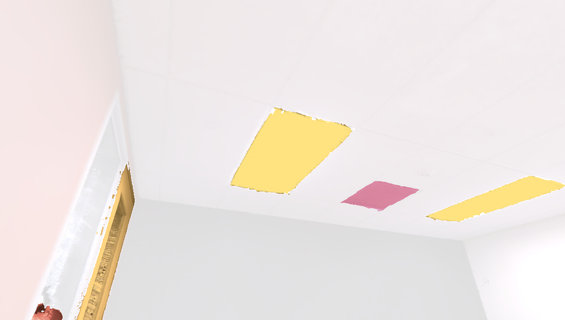}}\hspace*{0.025in}\fcolorbox[HTML]{B0B5BA}{FFFFFF}{\includegraphics[width=\gridpw,height=\gridph]{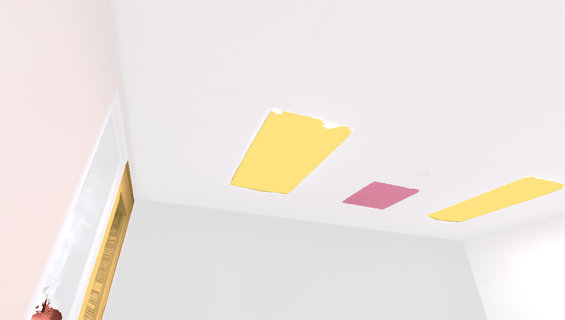}}\llap{\raisebox{\dimexpr\gridph-\height\relax}{{\setlength{\fboxsep}{0.8pt}\colorbox{white}{$\dagger$}}}}\hspace*{0.025in}\fcolorbox[HTML]{B0B5BA}{FFFFFF}{\includegraphics[width=\gridpw,height=\gridph]{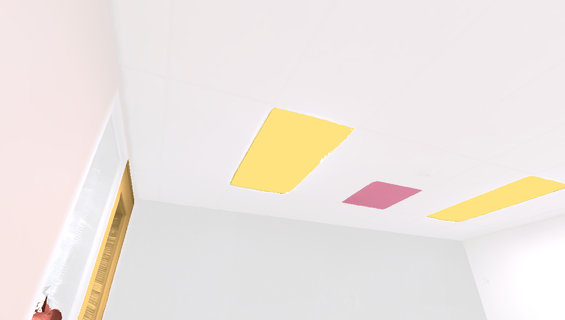}}\hspace*{0.025in}\fcolorbox[HTML]{B0B5BA}{FFFFFF}{\includegraphics[width=\gridpw,height=\gridph]{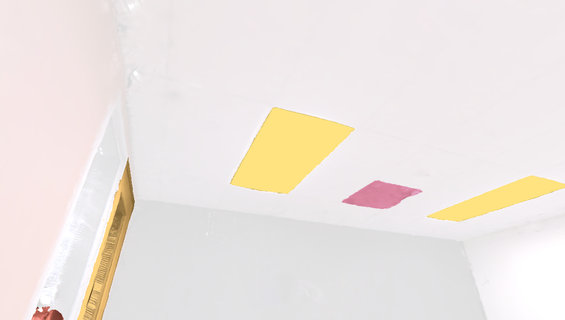}}\hspace*{0.025in}\fcolorbox[HTML]{B0B5BA}{FFFFFF}{\includegraphics[width=\gridpw,height=\gridph]{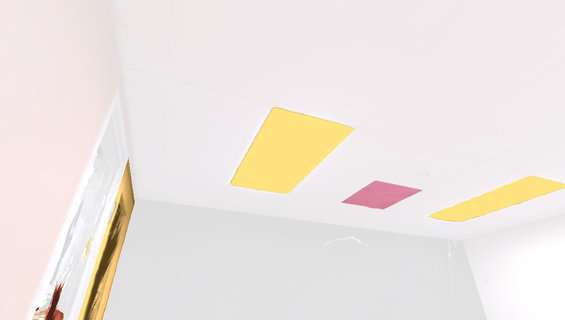}}\par
\vspace{0.12in}
\noindent\hspace*{0.16in}\makebox[\dimexpr\textwidth-0.16in\relax][l]{\rule[-0.35em]{0pt}{1.4em}\texttt{office\_0}, lamp}\par
\setlength{\gridph}{\dimexpr\gridpw*680/1200\relax}%
\noindent\makebox[0.16in][c]{\rotatebox{90}{\makebox[\gridph][c]{\fontsize{4.5}{5.4}\selectfont RGB}}}\hspace*{0in}\fcolorbox[HTML]{B0B5BA}{FFFFFF}{\includegraphics[width=\gridpw,height=\gridph]{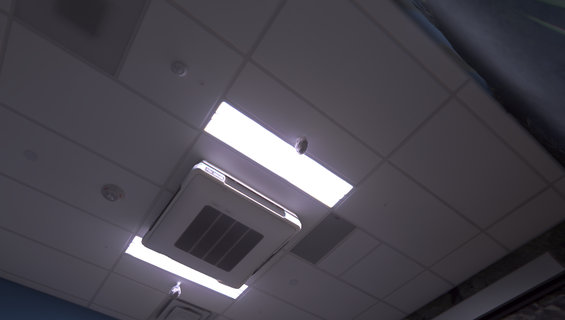}}\hspace*{0.025in}\fcolorbox[HTML]{B0B5BA}{FFFFFF}{\includegraphics[width=\gridpw,height=\gridph]{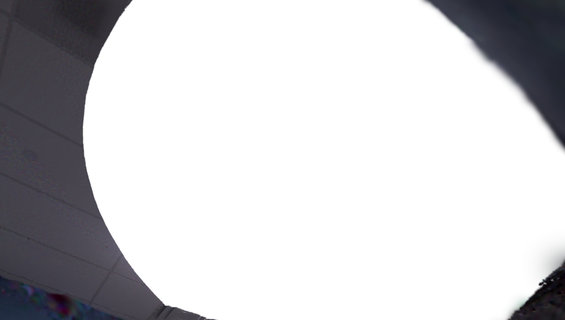}}\hspace*{0.025in}\fcolorbox[HTML]{B0B5BA}{FFFFFF}{\includegraphics[width=\gridpw,height=\gridph]{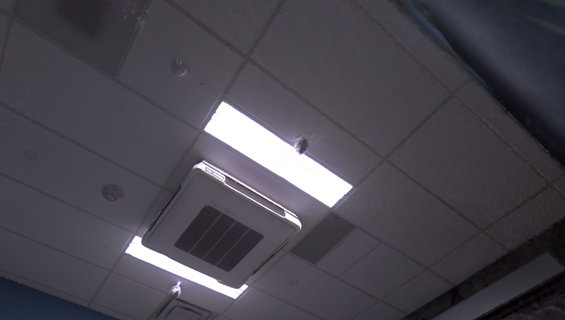}}\hspace*{0.025in}\fcolorbox[HTML]{B0B5BA}{FFFFFF}{\includegraphics[width=\gridpw,height=\gridph]{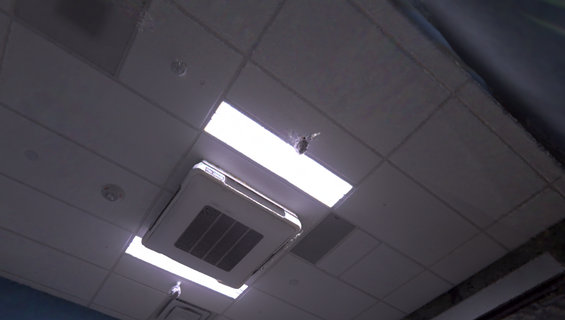}}\hspace*{0.025in}\fcolorbox[HTML]{B0B5BA}{FFFFFF}{\includegraphics[width=\gridpw,height=\gridph]{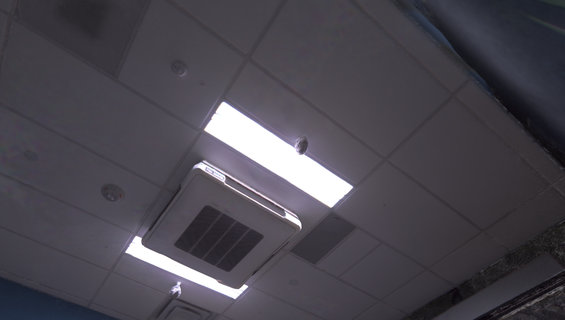}}\hspace*{0.025in}\fcolorbox[HTML]{B0B5BA}{FFFFFF}{\includegraphics[width=\gridpw,height=\gridph]{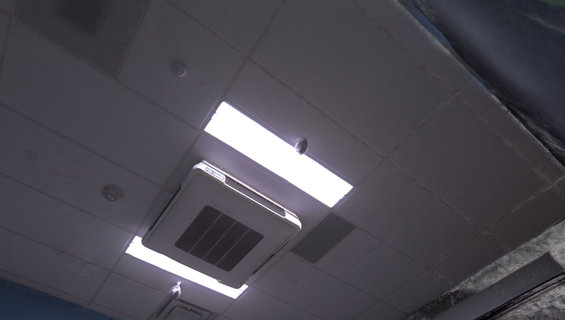}}\hspace*{0.025in}\fcolorbox[HTML]{B0B5BA}{FFFFFF}{\includegraphics[width=\gridpw,height=\gridph]{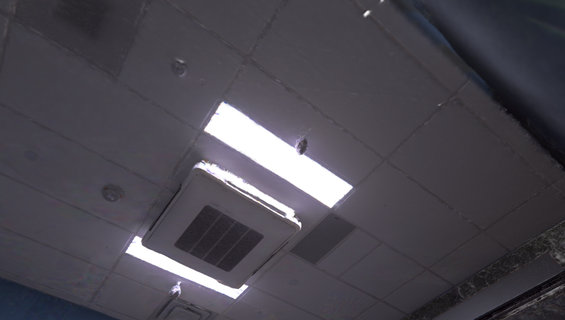}}\par
\vspace{0.025in}
\setlength{\gridph}{\dimexpr\gridpw*680/1200\relax}%
\noindent\makebox[0.16in][c]{\rotatebox{90}{\makebox[\gridph][c]{\fontsize{4.5}{5.4}\selectfont Normals}}}\hspace*{0in}\fcolorbox[HTML]{B0B5BA}{FFFFFF}{\includegraphics[width=\gridpw,height=\gridph]{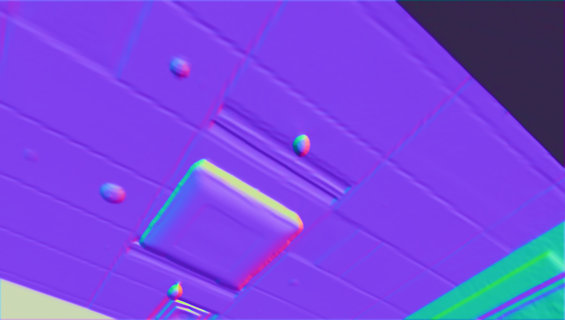}}\hspace*{0.025in}\fcolorbox[HTML]{B0B5BA}{FFFFFF}{\includegraphics[width=\gridpw,height=\gridph]{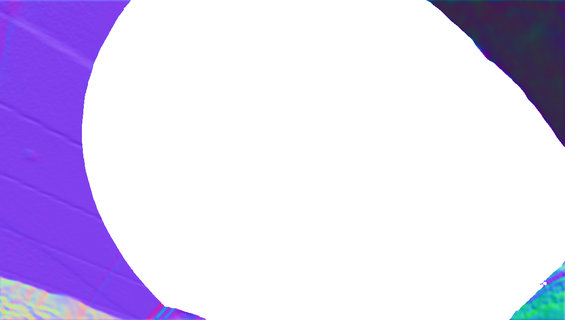}}\hspace*{0.025in}\fcolorbox[HTML]{B0B5BA}{FFFFFF}{\includegraphics[width=\gridpw,height=\gridph]{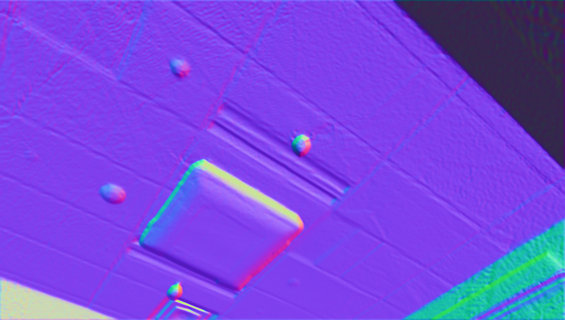}}\hspace*{0.025in}\fcolorbox[HTML]{B0B5BA}{FFFFFF}{\includegraphics[width=\gridpw,height=\gridph]{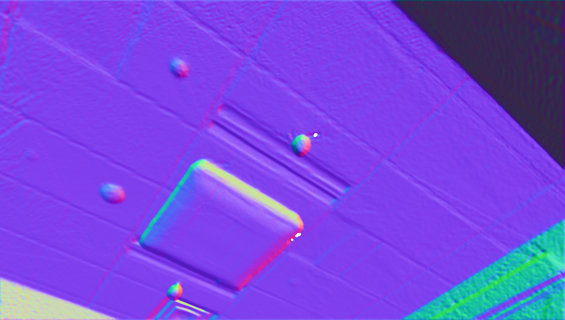}}\hspace*{0.025in}\fcolorbox[HTML]{B0B5BA}{FFFFFF}{\includegraphics[width=\gridpw,height=\gridph]{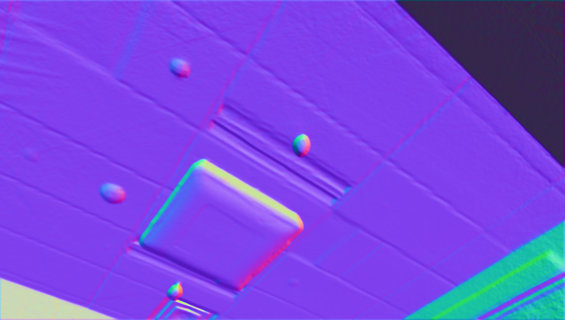}}\hspace*{0.025in}\fcolorbox[HTML]{B0B5BA}{FFFFFF}{\includegraphics[width=\gridpw,height=\gridph]{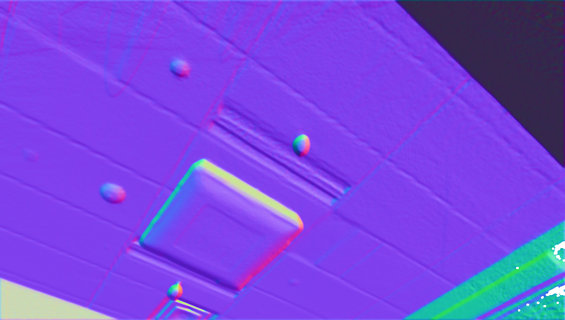}}\hspace*{0.025in}\fcolorbox[HTML]{B0B5BA}{FFFFFF}{\includegraphics[width=\gridpw,height=\gridph]{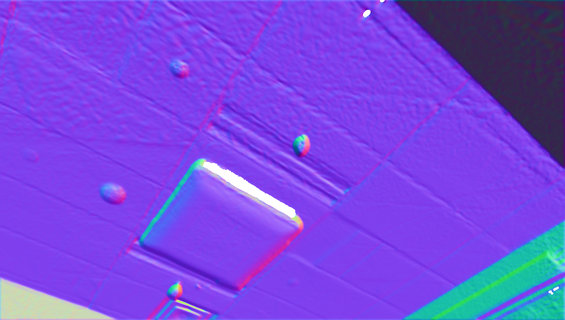}}\par
\vspace{0.025in}
\setlength{\gridph}{\dimexpr\gridpw*680/1200\relax}%
\noindent\makebox[0.16in][c]{\rotatebox{90}{\makebox[\gridph][c]{\fontsize{4.5}{5.4}\selectfont Semantics}}}\hspace*{0in}\fcolorbox[HTML]{B0B5BA}{FFFFFF}{\includegraphics[width=\gridpw,height=\gridph]{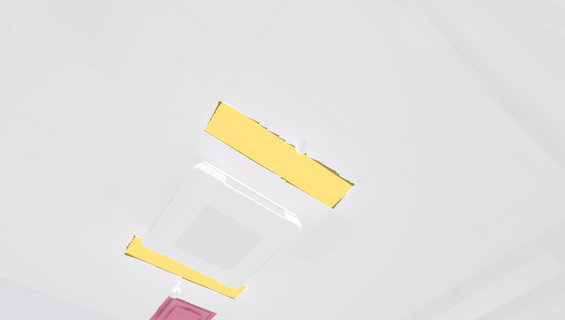}}\hspace*{0.025in}\fcolorbox[HTML]{B0B5BA}{FFFFFF}{\includegraphics[width=\gridpw,height=\gridph]{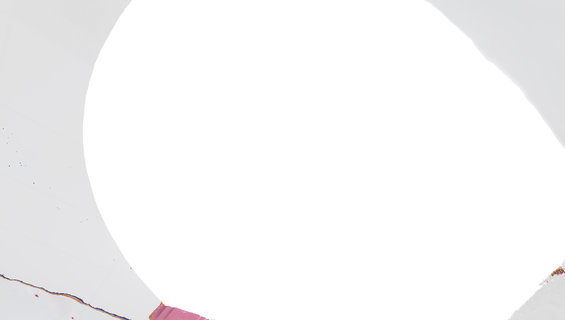}}\hspace*{0.025in}\fcolorbox[HTML]{B0B5BA}{FFFFFF}{\includegraphics[width=\gridpw,height=\gridph]{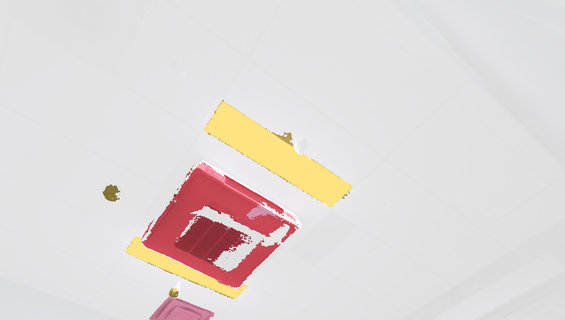}}\hspace*{0.025in}\fcolorbox[HTML]{B0B5BA}{FFFFFF}{\includegraphics[width=\gridpw,height=\gridph]{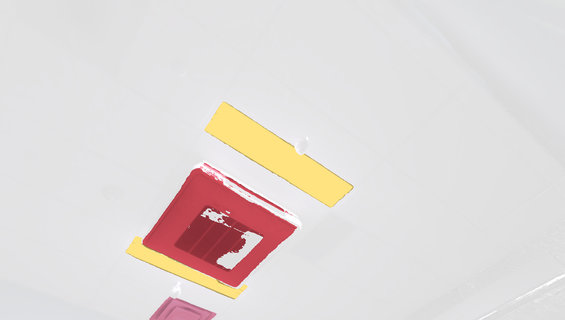}}\llap{\raisebox{\dimexpr\gridph-\height\relax}{{\setlength{\fboxsep}{0.8pt}\colorbox{white}{$\dagger$}}}}\hspace*{0.025in}\fcolorbox[HTML]{B0B5BA}{FFFFFF}{\includegraphics[width=\gridpw,height=\gridph]{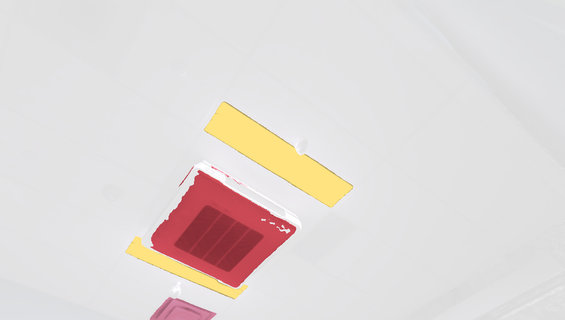}}\hspace*{0.025in}\fcolorbox[HTML]{B0B5BA}{FFFFFF}{\includegraphics[width=\gridpw,height=\gridph]{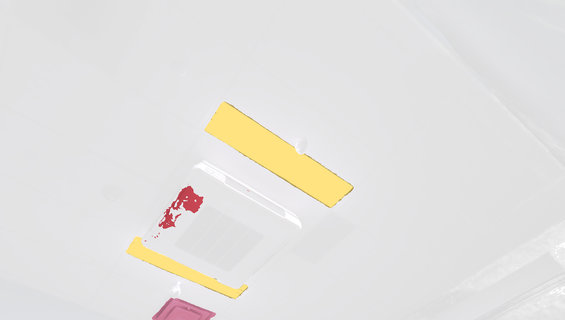}}\hspace*{0.025in}\fcolorbox[HTML]{B0B5BA}{FFFFFF}{\includegraphics[width=\gridpw,height=\gridph]{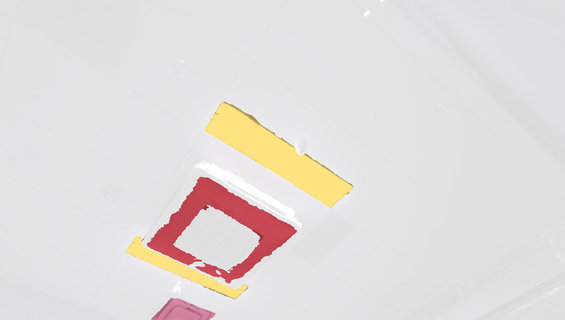}}\par
\endgroup

  \caption{\textbf{Hard cases on Replica} (\texttt{room\_1}, \texttt{office\_0}, and \texttt{office\_3}), in RGB, normals, and semantics. White: no surface rendered. {$^\dagger$}: our map along the trajectory of the method, also for the semantics of ActiveGAMER, which has none.}
  \label{fig:suppl_hard_replica}
\end{figure*}

\begin{figure*}[p]
  \centering
  \ifdefined\gridpw\else\newlength{\gridpw}\newlength{\gridph}\fi
\begingroup\offinterlineskip\setlength{\fboxsep}{0pt}\setlength{\fboxrule}{0.3pt}%
\sffamily\fontsize{6}{7.2}\selectfont \color[HTML]{1E2328}%
\setlength{\gridpw}{\dimexpr(\textwidth-0.16in-0.125in)/6-0.6pt\relax}%
\noindent\hspace*{0.16in}\makebox[\dimexpr1\gridpw+0.6pt+0in\relax][c]{\rule[-0.35em]{0pt}{1.4em}\begin{tabular}[b]{@{}c@{}}\strut\\Ground truth\end{tabular}}\hspace*{0.025in}\makebox[\dimexpr1\gridpw+0.6pt+0in\relax][c]{\rule[-0.35em]{0pt}{1.4em}\begin{tabular}[b]{@{}c@{}}\cite{chen2025neurips}\\ActiveSGM\end{tabular}}\hspace*{0.025in}\makebox[\dimexpr1\gridpw+0.6pt+0in\relax][c]{\rule[-0.35em]{0pt}{1.4em}\begin{tabular}[b]{@{}c@{}}\cite{chen2025cvpr}\\ActiveGAMER\end{tabular}}\hspace*{0.025in}\makebox[\dimexpr1\gridpw+0.6pt+0in\relax][c]{\rule[-0.35em]{0pt}{1.4em}\begin{tabular}[b]{@{}c@{}}\cite{li2026cvpr}\\MAGICIAN\smash{$^\dagger$}\end{tabular}}\hspace*{0.025in}\makebox[\dimexpr1\gridpw+0.6pt+0in\relax][c]{\rule[-0.35em]{0pt}{1.4em}\begin{tabular}[b]{@{}c@{}}\cite{jin2026eccv}\\\rthree{}\smash{$^\dagger$}\end{tabular}}\hspace*{0.025in}\makebox[\dimexpr1\gridpw+0.6pt+0in\relax][c]{\rule[-0.35em]{0pt}{1.4em}\begin{tabular}[b]{@{}c@{}}\strut\\DUO\end{tabular}}\par
\vspace{0.025in}
\noindent\hspace*{0.16in}\makebox[\dimexpr\textwidth-0.16in\relax][l]{\rule[-0.35em]{0pt}{1.4em}\texttt{GdvgFV5R1Z5}, misc}\par
\setlength{\gridph}{\dimexpr\gridpw*680/1200\relax}%
\noindent\makebox[0.16in][c]{\rotatebox{90}{\makebox[\gridph][c]{\fontsize{4.5}{5.4}\selectfont RGB}}}\hspace*{0in}\fcolorbox[HTML]{B0B5BA}{FFFFFF}{\includegraphics[width=\gridpw,height=\gridph]{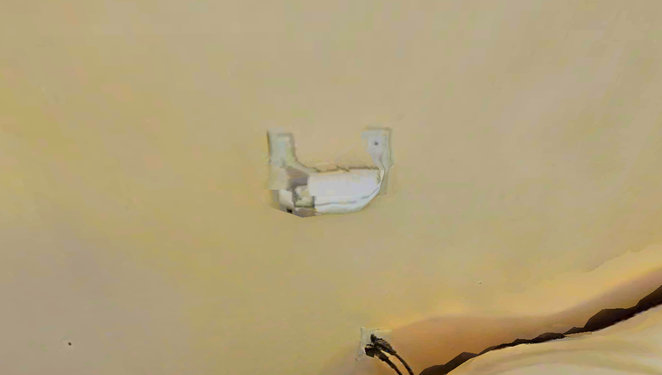}}\hspace*{0.025in}\fcolorbox[HTML]{B0B5BA}{FFFFFF}{\includegraphics[width=\gridpw,height=\gridph]{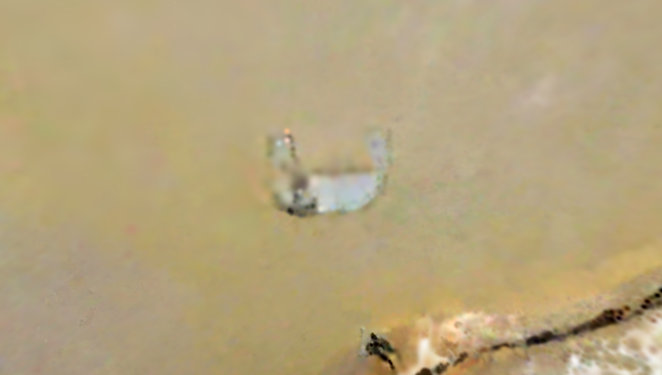}}\hspace*{0.025in}\fcolorbox[HTML]{B0B5BA}{FFFFFF}{\includegraphics[width=\gridpw,height=\gridph]{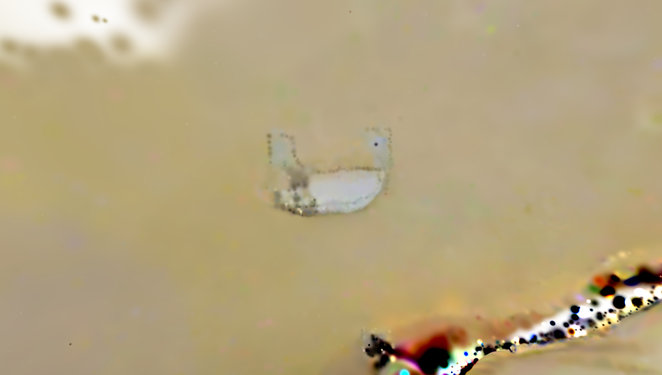}}\hspace*{0.025in}\fcolorbox[HTML]{B0B5BA}{FFFFFF}{\includegraphics[width=\gridpw,height=\gridph]{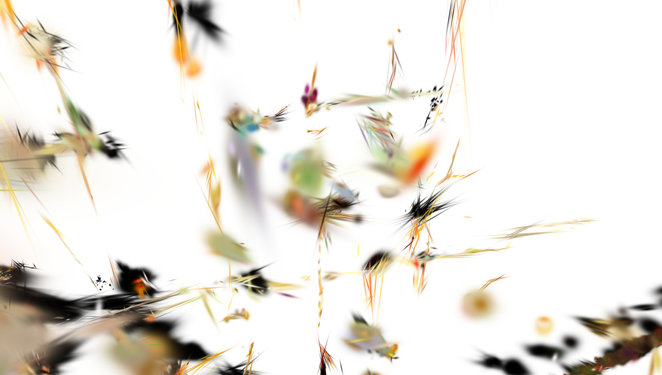}}\hspace*{0.025in}\fcolorbox[HTML]{B0B5BA}{FFFFFF}{\includegraphics[width=\gridpw,height=\gridph]{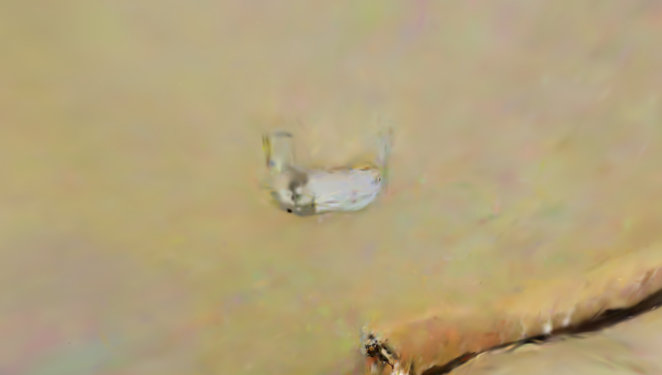}}\hspace*{0.025in}\fcolorbox[HTML]{B0B5BA}{FFFFFF}{\includegraphics[width=\gridpw,height=\gridph]{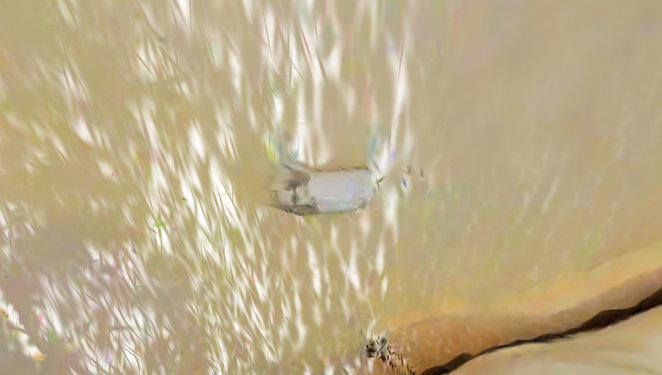}}\par
\vspace{0.025in}
\setlength{\gridph}{\dimexpr\gridpw*680/1200\relax}%
\noindent\makebox[0.16in][c]{\rotatebox{90}{\makebox[\gridph][c]{\fontsize{4.5}{5.4}\selectfont Normals}}}\hspace*{0in}\fcolorbox[HTML]{B0B5BA}{FFFFFF}{\includegraphics[width=\gridpw,height=\gridph]{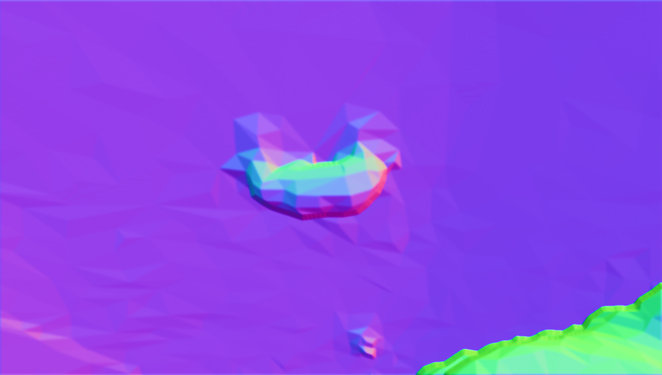}}\hspace*{0.025in}\fcolorbox[HTML]{B0B5BA}{FFFFFF}{\includegraphics[width=\gridpw,height=\gridph]{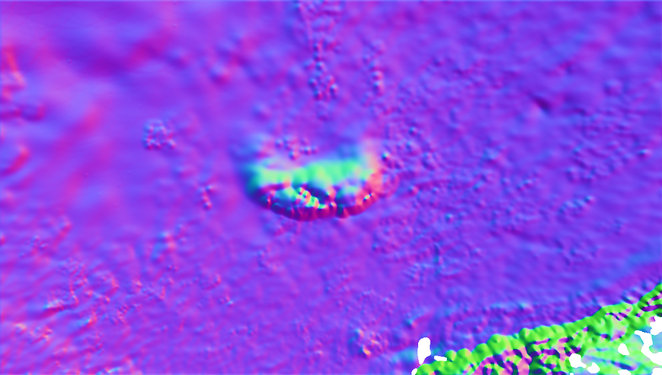}}\hspace*{0.025in}\fcolorbox[HTML]{B0B5BA}{FFFFFF}{\includegraphics[width=\gridpw,height=\gridph]{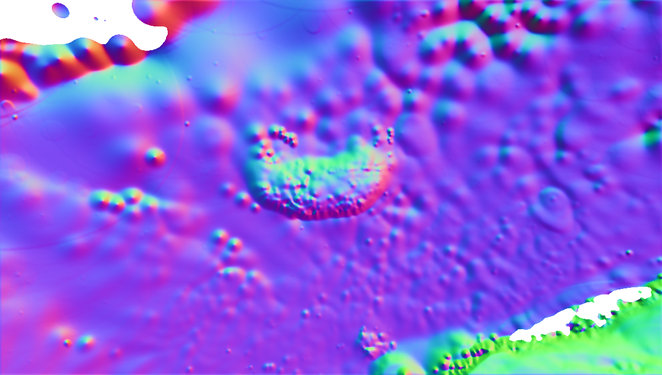}}\hspace*{0.025in}\fcolorbox[HTML]{B0B5BA}{FFFFFF}{\includegraphics[width=\gridpw,height=\gridph]{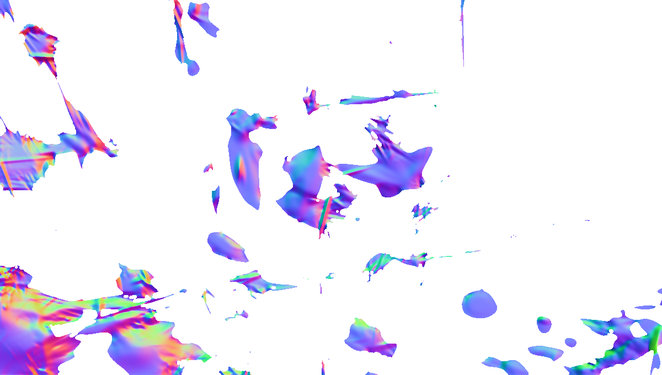}}\hspace*{0.025in}\fcolorbox[HTML]{B0B5BA}{FFFFFF}{\includegraphics[width=\gridpw,height=\gridph]{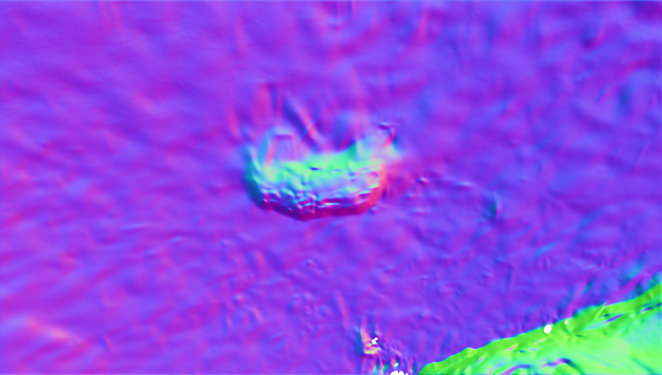}}\hspace*{0.025in}\fcolorbox[HTML]{B0B5BA}{FFFFFF}{\includegraphics[width=\gridpw,height=\gridph]{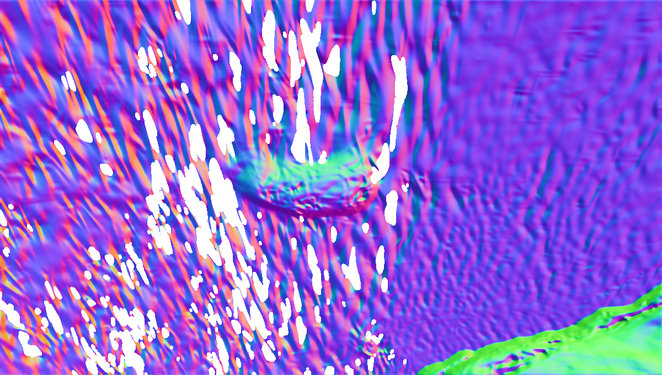}}\par
\vspace{0.025in}
\setlength{\gridph}{\dimexpr\gridpw*680/1200\relax}%
\noindent\makebox[0.16in][c]{\rotatebox{90}{\makebox[\gridph][c]{\fontsize{4.5}{5.4}\selectfont Semantics}}}\hspace*{0in}\fcolorbox[HTML]{B0B5BA}{FFFFFF}{\includegraphics[width=\gridpw,height=\gridph]{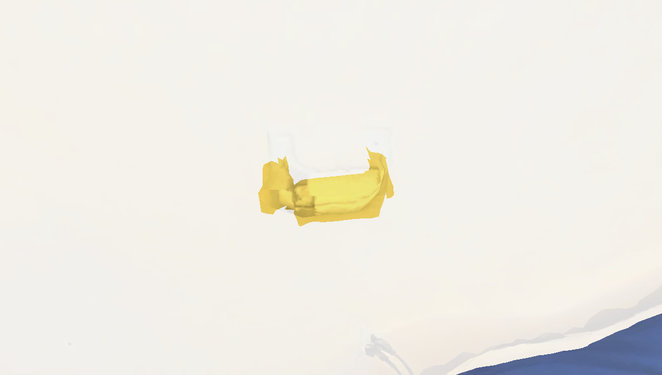}}\hspace*{0.025in}\fcolorbox[HTML]{B0B5BA}{FFFFFF}{\includegraphics[width=\gridpw,height=\gridph]{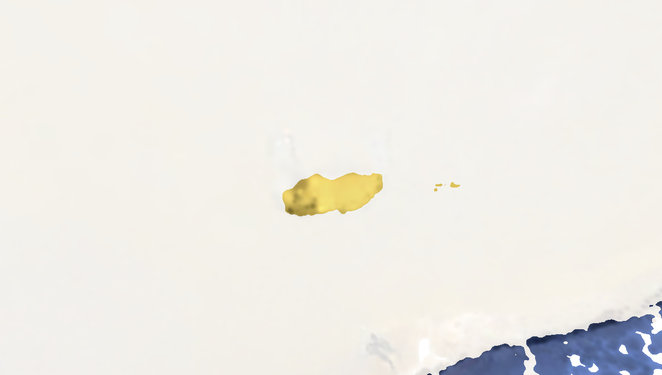}}\hspace*{0.025in}\fcolorbox[HTML]{B0B5BA}{FFFFFF}{\includegraphics[width=\gridpw,height=\gridph]{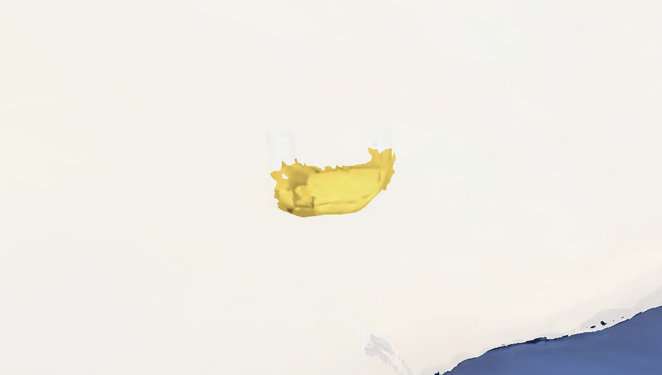}}\llap{\raisebox{\dimexpr\gridph-\height\relax}{{\setlength{\fboxsep}{0.8pt}\colorbox{white}{$\dagger$}}}}\hspace*{0.025in}\fcolorbox[HTML]{B0B5BA}{FFFFFF}{\includegraphics[width=\gridpw,height=\gridph]{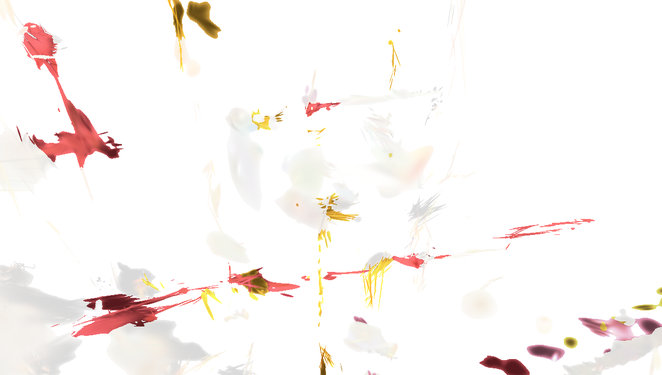}}\hspace*{0.025in}\fcolorbox[HTML]{B0B5BA}{FFFFFF}{\includegraphics[width=\gridpw,height=\gridph]{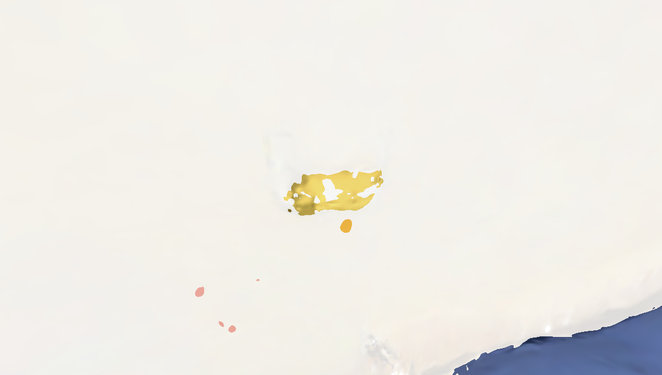}}\hspace*{0.025in}\fcolorbox[HTML]{B0B5BA}{FFFFFF}{\includegraphics[width=\gridpw,height=\gridph]{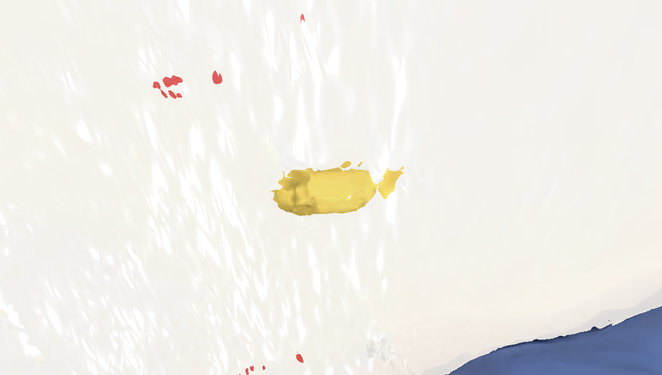}}\par
\vspace{0.12in}
\noindent\hspace*{0.16in}\makebox[\dimexpr\textwidth-0.16in\relax][l]{\rule[-0.35em]{0pt}{1.4em}\texttt{HxpKQynjfin}, furniture}\par
\setlength{\gridph}{\dimexpr\gridpw*680/1200\relax}%
\noindent\makebox[0.16in][c]{\rotatebox{90}{\makebox[\gridph][c]{\fontsize{4.5}{5.4}\selectfont RGB}}}\hspace*{0in}\fcolorbox[HTML]{B0B5BA}{FFFFFF}{\includegraphics[width=\gridpw,height=\gridph]{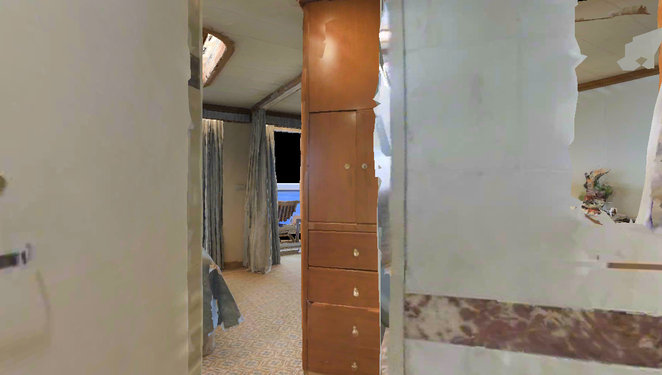}}\hspace*{0.025in}\fcolorbox[HTML]{B0B5BA}{FFFFFF}{\includegraphics[width=\gridpw,height=\gridph]{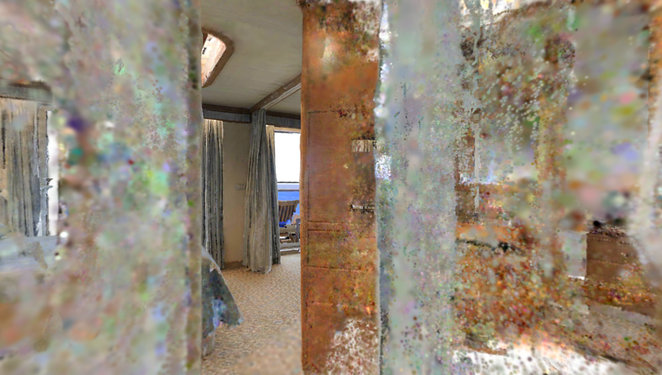}}\hspace*{0.025in}\fcolorbox[HTML]{B0B5BA}{FFFFFF}{\includegraphics[width=\gridpw,height=\gridph]{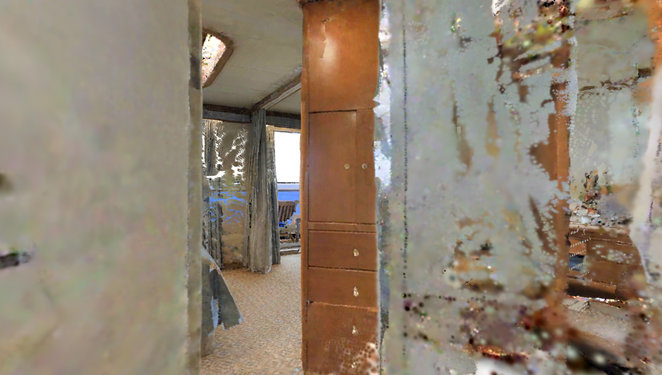}}\hspace*{0.025in}\fcolorbox[HTML]{B0B5BA}{FFFFFF}{\includegraphics[width=\gridpw,height=\gridph]{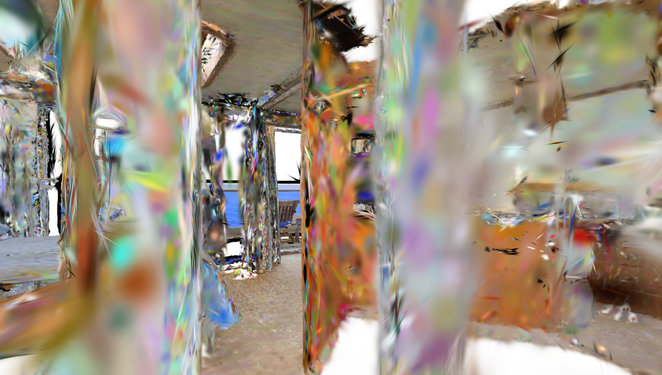}}\hspace*{0.025in}\fcolorbox[HTML]{B0B5BA}{FFFFFF}{\includegraphics[width=\gridpw,height=\gridph]{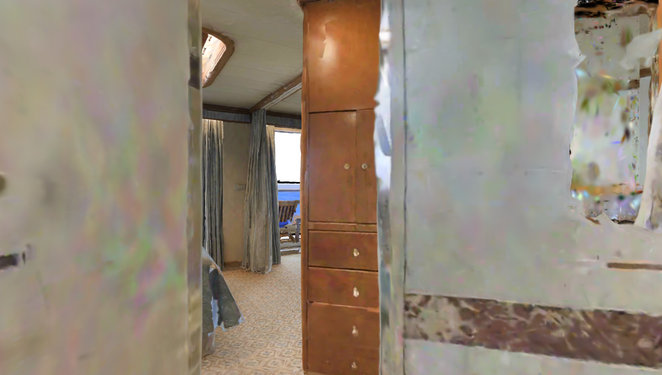}}\hspace*{0.025in}\fcolorbox[HTML]{B0B5BA}{FFFFFF}{\includegraphics[width=\gridpw,height=\gridph]{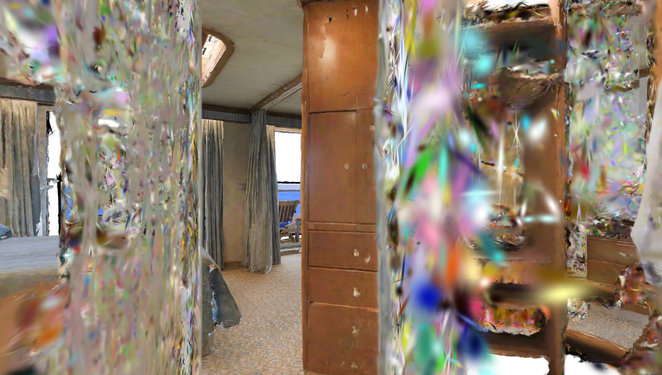}}\par
\vspace{0.025in}
\setlength{\gridph}{\dimexpr\gridpw*680/1200\relax}%
\noindent\makebox[0.16in][c]{\rotatebox{90}{\makebox[\gridph][c]{\fontsize{4.5}{5.4}\selectfont Normals}}}\hspace*{0in}\fcolorbox[HTML]{B0B5BA}{FFFFFF}{\includegraphics[width=\gridpw,height=\gridph]{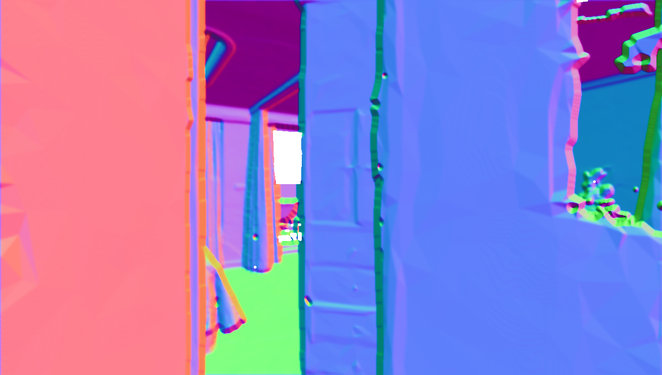}}\hspace*{0.025in}\fcolorbox[HTML]{B0B5BA}{FFFFFF}{\includegraphics[width=\gridpw,height=\gridph]{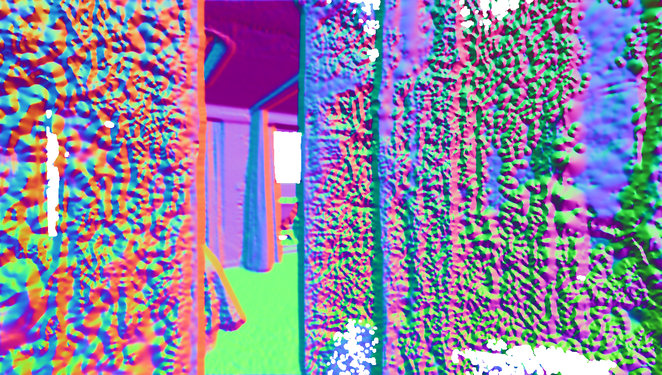}}\hspace*{0.025in}\fcolorbox[HTML]{B0B5BA}{FFFFFF}{\includegraphics[width=\gridpw,height=\gridph]{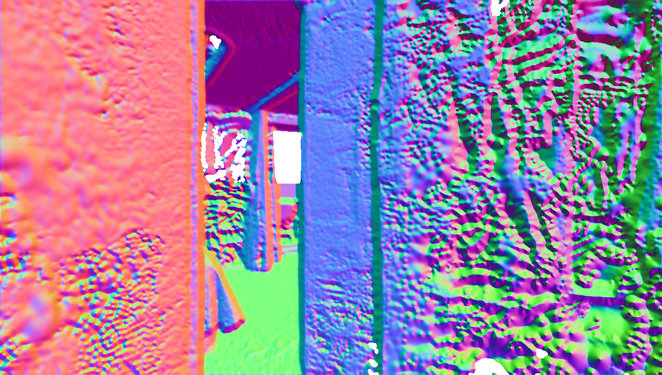}}\hspace*{0.025in}\fcolorbox[HTML]{B0B5BA}{FFFFFF}{\includegraphics[width=\gridpw,height=\gridph]{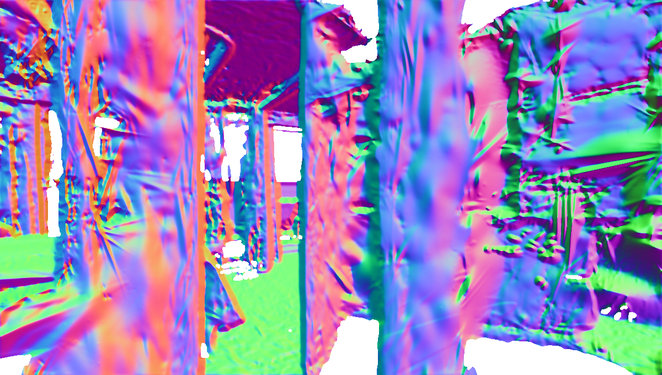}}\hspace*{0.025in}\fcolorbox[HTML]{B0B5BA}{FFFFFF}{\includegraphics[width=\gridpw,height=\gridph]{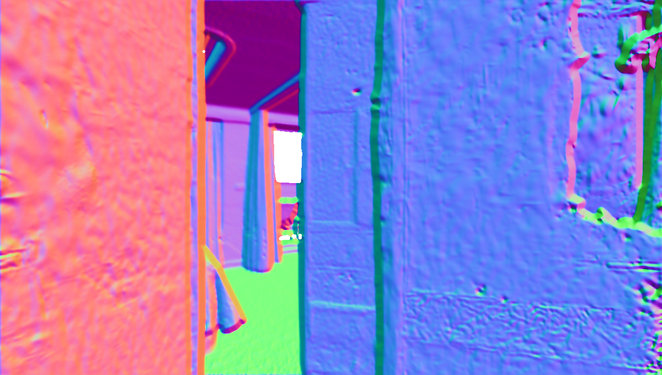}}\hspace*{0.025in}\fcolorbox[HTML]{B0B5BA}{FFFFFF}{\includegraphics[width=\gridpw,height=\gridph]{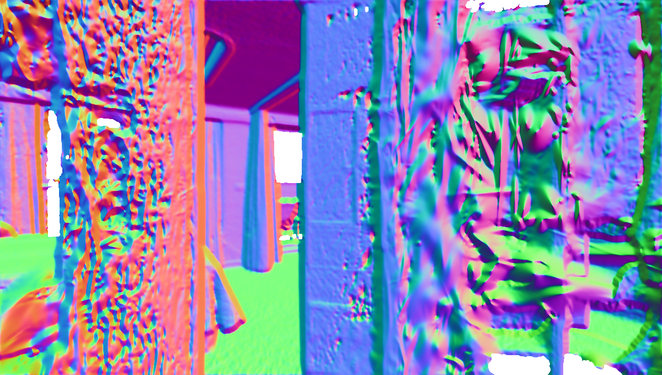}}\par
\vspace{0.025in}
\setlength{\gridph}{\dimexpr\gridpw*680/1200\relax}%
\noindent\makebox[0.16in][c]{\rotatebox{90}{\makebox[\gridph][c]{\fontsize{4.5}{5.4}\selectfont Semantics}}}\hspace*{0in}\fcolorbox[HTML]{B0B5BA}{FFFFFF}{\includegraphics[width=\gridpw,height=\gridph]{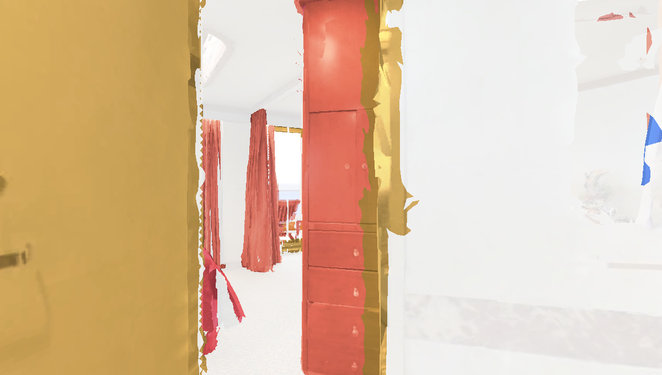}}\hspace*{0.025in}\fcolorbox[HTML]{B0B5BA}{FFFFFF}{\includegraphics[width=\gridpw,height=\gridph]{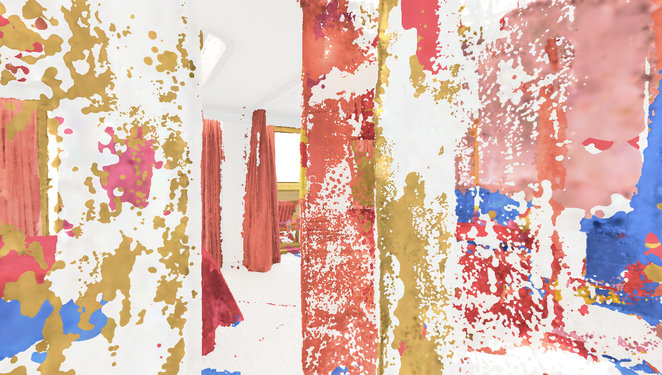}}\hspace*{0.025in}\fcolorbox[HTML]{B0B5BA}{FFFFFF}{\includegraphics[width=\gridpw,height=\gridph]{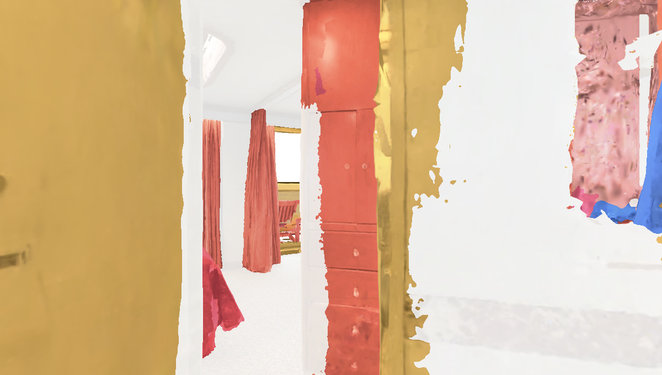}}\llap{\raisebox{\dimexpr\gridph-\height\relax}{{\setlength{\fboxsep}{0.8pt}\colorbox{white}{$\dagger$}}}}\hspace*{0.025in}\fcolorbox[HTML]{B0B5BA}{FFFFFF}{\includegraphics[width=\gridpw,height=\gridph]{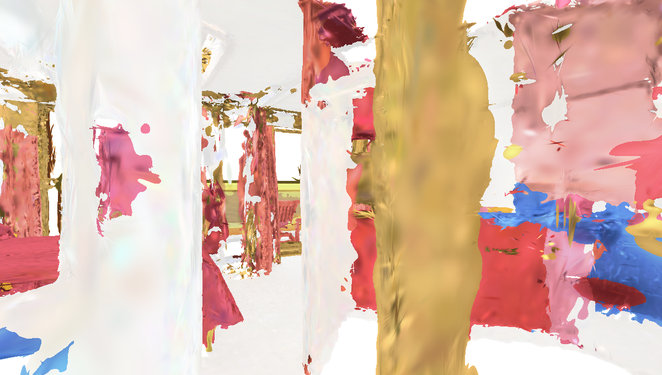}}\hspace*{0.025in}\fcolorbox[HTML]{B0B5BA}{FFFFFF}{\includegraphics[width=\gridpw,height=\gridph]{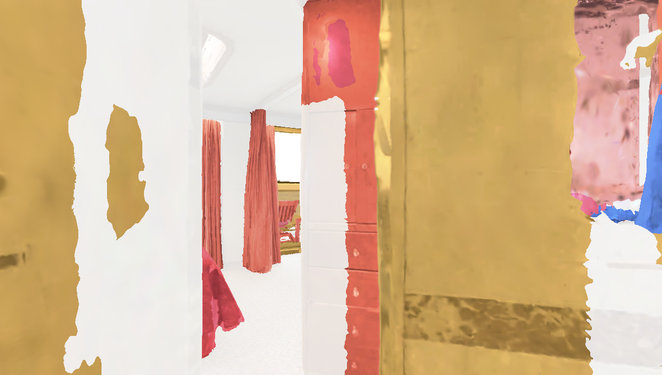}}\hspace*{0.025in}\fcolorbox[HTML]{B0B5BA}{FFFFFF}{\includegraphics[width=\gridpw,height=\gridph]{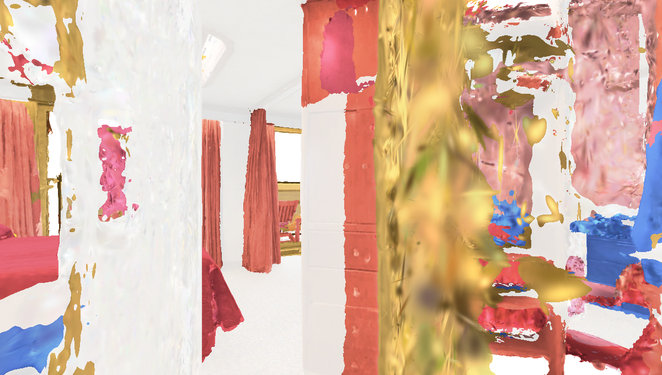}}\par
\endgroup

  \caption{\textbf{Hard cases on Matterport3D} (\texttt{GdvgFV5R1Z5} and \texttt{HxpKQynjfin}), in RGB, normals, and semantics. White: no surface rendered. {$^\dagger$}: our map along the trajectory of the method, also for the semantics of ActiveGAMER, which has none.}
  \label{fig:suppl_hard_mp3d}
\end{figure*}

\cref{fig:suppl_qualitative_replica_0,fig:suppl_qualitative_replica_1,fig:suppl_qualitative_replica_2,fig:suppl_qualitative_mp3d_0,fig:suppl_qualitative_mp3d_1,fig:suppl_qualitative_mp3d_2} show one object view per scene, rendered from the final map of each method in RGB, normals, and semantics. \cref{fig:suppl_semantic_top_replica_0,fig:suppl_semantic_top_replica_1,fig:suppl_semantic_top_mp3d_0,fig:suppl_semantic_top_mp3d_1} show the colors and the classes of every room from above. \cref{fig:suppl_hard_replica,fig:suppl_hard_mp3d} show the hard cases, the object views in which our map compares worst with those of the other methods.

\clearpage
\begin{table*}[p]
  \centering
  \caption{\textbf{Object metrics by object size} on our test views: small (below 0.3\,m), medium, and large (above 1\,m). Top: the full systems, each with its own map and views. Bottom: our map along the trajectory of each method ({$^\dagger$}), read at our stop. Mean and standard deviation over three starts. \bestblock}
  \label{tab:suppl_sizes}
  \sametablesize{
\begin{tabular}{clccccccccc}
  \toprule
  & & \multicolumn{9}{c}{Objects} \\
  \cmidrule(lr){3-11}
  & Method & Mapped\up & Acc.\down & Comp.\up & PSNR\up & MS-SSIM\up & LPIPS\down & D-L1\down & IoU\up & Top-1\up \\
  & & [\%] & [cm] & [\%] & [dB] & [$\times$100] & [$\times$100] & [cm] & [\%] & [\%] \\
  \midrule
  & \multicolumn{10}{>{\columncolor{blockShade}}l}{\emph{Full systems: the trajectory and the map of each method, its own number of views}} \\
  \multirow{4}{*}{\rotatebox[origin=c]{90}{\scriptsize \makecell{\textbf{Replica}\\small}}} & SGS-SLAM~\cite{li2024eccv} & 84.53 & \nd{0.68} & 86.56 & 22.22 & 82.61 & 16.37 & 13.67 & 52.72 & 59.91 \\
   & ActiveSGM~\cite{chen2025neurips} & \nd{95.53{\scriptsize$\pm$0.81}} & 0.75{\scriptsize$\pm$0.02} & \fs{98.25{\scriptsize$\pm$0.51}} & \nd{25.17{\scriptsize$\pm$0.37}} & \nd{89.41{\scriptsize$\pm$1.17}} & \nd{11.26{\scriptsize$\pm$0.63}} & 7.92{\scriptsize$\pm$0.67} & \nd{59.77{\scriptsize$\pm$1.03}} & \nd{70.16{\scriptsize$\pm$1.09}} \\
   & ActiveGAMER~\cite{chen2025cvpr} & 93.39{\scriptsize$\pm$3.30} & 0.78{\scriptsize$\pm$0.02} & 97.23{\scriptsize$\pm$1.58} & 23.92{\scriptsize$\pm$0.30} & 88.44{\scriptsize$\pm$0.79} & 11.75{\scriptsize$\pm$0.36} & \nd{6.69{\scriptsize$\pm$1.76}} & -- & -- \\
   & \ours & \fs{97.00{\scriptsize$\pm$1.84}} & \fs{0.55{\scriptsize$\pm$0.03}} & \nd{98.12{\scriptsize$\pm$1.08}} & \fs{29.57{\scriptsize$\pm$0.40}} & \fs{95.25{\scriptsize$\pm$0.45}} & \fs{5.58{\scriptsize$\pm$0.47}} & \fs{3.88{\scriptsize$\pm$0.85}} & \fs{73.17{\scriptsize$\pm$0.28}} & \fs{86.42{\scriptsize$\pm$0.61}} \\
\bottomrule
\end{tabular}
}
\end{table*}

\begin{table*}[p]
  \centering
  \caption{\textbf{Scene metrics of the full systems on each Replica scene.} Each method uses its own map and views. Circle: the test views of ActiveSGM. Scene: our random views. Path: the distance flown. \mbox{$\rho<0.3$\,m}: the share of the views closer than 0.3\,m to the ground-truth mesh. Mean and standard deviation over three starts. The first group is the mean over the scenes. \bestshort}
  \label{tab:suppl_replica_scene}
  \sametablesize{\begin{tabular}{clccccccc!{\hspace{4pt}}cccccc}
  \toprule
  & & & & & \multicolumn{4}{c}{Circle} & \multicolumn{6}{c}{Scene} \\
  \cmidrule(lr){6-9} \cmidrule(lr){10-15}
  & Method & Views & Path & $\rho<0.3$\,m & PSNR\up & mIoU\up & mIoU$_\mathrm{all}$\up & D-L1\down & PSNR\up & D-L1\down & mIoU\up & mIoU$_\mathrm{all}$\up & Acc.\down & Comp.\up \\
  & &  & [m] &  & [dB] & [\%] & [\%] & [cm] & [dB] & [cm] & [\%] & [\%] & [cm] & [\%] \\
  \midrule
  & \multicolumn{14}{>{\columncolor{blockShade}}l}{\emph{Full systems: the trajectory and the map of each method, its own number of views}} \\
  \multirow{4}{*}{\rotatebox[origin=c]{90}{\tiny \texttt{Mean}}} & SGS-SLAM~\cite{li2024eccv} & 2000 & 21.4 & 0.8 & 27.00 & 79.63 & 12.31 & 5.95 & 22.39 & 11.10 & 74.65 & 9.62 & 1.38 & 86.39 \\
   & ActiveSGM~\cite{chen2025neurips} & 785 & 67.9 & 10.8 & \nd{32.16{\scriptsize$\pm$0.32}} & \nd{85.21{\scriptsize$\pm$0.43}} & \nd{69.95{\scriptsize$\pm$2.39}} & \nd{0.99{\scriptsize$\pm$0.11}} & \nd{30.65{\scriptsize$\pm$0.19}} & \nd{1.69{\scriptsize$\pm$0.10}} & \nd{84.96{\scriptsize$\pm$0.21}} & \nd{70.76{\scriptsize$\pm$2.31}} & \nd{1.23{\scriptsize$\pm$0.01}} & \nd{97.17{\scriptsize$\pm$0.12}} \\
   & ActiveGAMER~\cite{chen2025cvpr} & 749 & 64.7 & 10.3 & 30.44{\scriptsize$\pm$0.38} & -- & -- & 1.20{\scriptsize$\pm$0.10} & 28.50{\scriptsize$\pm$0.30} & 1.97{\scriptsize$\pm$0.11} & -- & -- & 1.32{\scriptsize$\pm$0.01} & 96.03{\scriptsize$\pm$0.06} \\
   & \ours & 248 & 69.3 & 0.8 & \fs{33.93{\scriptsize$\pm$0.42}} & \fs{91.20{\scriptsize$\pm$0.27}} & \fs{87.70{\scriptsize$\pm$0.69}} & \fs{0.58{\scriptsize$\pm$0.02}} & \fs{34.51{\scriptsize$\pm$0.26}} & \fs{0.67{\scriptsize$\pm$0.06}} & \fs{91.68{\scriptsize$\pm$0.07}} & \fs{87.48{\scriptsize$\pm$0.22}} & \fs{0.89{\scriptsize$\pm$0.01}} & \fs{98.21{\scriptsize$\pm$0.22}} \\
\bottomrule
\end{tabular}
}
\end{table*}

\begin{table*}[p]
  \centering
  \caption{\textbf{Scene metrics of our map along each trajectory on each Replica scene.} {$^\dagger$}: our map along the trajectory of each method, read at our stop. Circle: the test views of ActiveSGM. Scene: our random views. Path: the distance flown. \mbox{$\rho<0.3$\,m}: the share of the views closer than 0.3\,m to the ground-truth mesh. Mean and standard deviation over three starts. The first group is the mean over the scenes. \bestshort}
  \label{tab:suppl_replica_scene_2}
  \sametablesize{\begin{tabular}{clccccccc!{\hspace{4pt}}cccccc}
  \toprule
  & & & & & \multicolumn{4}{c}{Circle} & \multicolumn{6}{c}{Scene} \\
  \cmidrule(lr){6-9} \cmidrule(lr){10-15}
  & Method & Views & Path & $\rho<0.3$\,m & PSNR\up & mIoU\up & mIoU$_\mathrm{all}$\up & D-L1\down & PSNR\up & D-L1\down & mIoU\up & mIoU$_\mathrm{all}$\up & Acc.\down & Comp.\up \\
  & &  & [m] &  & [dB] & [\%] & [\%] & [cm] & [dB] & [cm] & [\%] & [\%] & [cm] & [\%] \\
  \midrule
  & \multicolumn{14}{>{\columncolor{blockShade}}l}{\emph{Same map and number of views: the trajectory of each method, our map, read at our stop}} \\
  \multirow{7}{*}{\rotatebox[origin=c]{90}{\tiny \texttt{Mean}}} & Random$^\dagger$ & 248 & 59.3 & 0.7 & 27.65{\scriptsize$\pm$2.75} & 85.68{\scriptsize$\pm$3.59} & 79.57{\scriptsize$\pm$4.18} & 9.78{\scriptsize$\pm$6.76} & 27.22{\scriptsize$\pm$2.00} & 11.03{\scriptsize$\pm$5.11} & 83.97{\scriptsize$\pm$3.20} & 78.04{\scriptsize$\pm$3.49} & \nd{0.95{\scriptsize$\pm$0.03}} & 89.86{\scriptsize$\pm$2.26} \\
   & ReplicaSLAM$^\dagger$~\cite{sucar2021iccv} & 257 & 21.4 & 0.8 & 29.97 & 88.95 & 86.65 & 5.85 & 25.93 & 10.61 & 84.10 & 81.46 & 1.03 & 85.80 \\
   & ActiveSGM$^\dagger$~\cite{chen2025neurips} & 248 & 20.5 & 3.0 & 31.77{\scriptsize$\pm$0.12} & 90.64{\scriptsize$\pm$0.36} & 87.60{\scriptsize$\pm$0.27} & 1.97{\scriptsize$\pm$0.22} & 30.27{\scriptsize$\pm$0.42} & 3.40{\scriptsize$\pm$0.31} & 89.51{\scriptsize$\pm$0.27} & 86.41{\scriptsize$\pm$0.42} & 0.96{\scriptsize$\pm$0.02} & 92.78{\scriptsize$\pm$0.25} \\
   & ActiveGAMER$^\dagger$~\cite{chen2025cvpr} & 248 & 20.6 & 2.9 & 32.12{\scriptsize$\pm$0.06} & 90.84{\scriptsize$\pm$0.32} & \nd{87.86{\scriptsize$\pm$0.32}} & 1.84{\scriptsize$\pm$0.10} & 30.40{\scriptsize$\pm$0.33} & 3.36{\scriptsize$\pm$0.23} & 89.57{\scriptsize$\pm$0.32} & 86.35{\scriptsize$\pm$0.42} & 0.96{\scriptsize$\pm$0.01} & 93.06{\scriptsize$\pm$0.16} \\
\bottomrule
\end{tabular}
}
\end{table*}

\begin{table*}[p]
  \centering
  \caption{\textbf{Object metrics of the full systems on each Replica scene,} on our test views. Each method uses its own map and views. Mean and standard deviation over three starts. The first group is the mean over the scenes. \bestshort}
  \label{tab:suppl_replica_objects}
  \sametablesize{\begin{tabular}{clcccc!{\hspace{4pt}}cccc}
  \toprule
  & & \multicolumn{4}{c}{All objects} & \multicolumn{4}{c}{Small objects} \\
  \cmidrule(lr){3-6} \cmidrule(lr){7-10}
  & Method & Mapped\up & PSNR\up & D-L1\down & Top-1\up & Mapped\up & PSNR\up & D-L1\down & Top-1\up \\
  & & [\%] & [dB] & [cm] & [\%] & [\%] & [dB] & [cm] & [\%] \\
  \midrule
  & \multicolumn{9}{>{\columncolor{blockShade}}l}{\emph{Full systems: the trajectory and the map of each method, its own number of views}} \\
  \multirow{4}{*}{\rotatebox[origin=c]{90}{\tiny \texttt{Mean}}} & SGS-SLAM~\cite{li2024eccv} & 69.15 & 21.95 & 19.83 & 71.07 & 84.53 & 22.22 & 13.67 & 59.91 \\
   & ActiveSGM~\cite{chen2025neurips} & \nd{87.46{\scriptsize$\pm$0.45}} & \nd{27.05{\scriptsize$\pm$0.17}} & 5.24{\scriptsize$\pm$0.05} & \nd{83.86{\scriptsize$\pm$0.58}} & \nd{95.53{\scriptsize$\pm$0.81}} & \nd{25.17{\scriptsize$\pm$0.37}} & 7.92{\scriptsize$\pm$0.67} & \nd{70.16{\scriptsize$\pm$1.09}} \\
   & ActiveGAMER~\cite{chen2025cvpr} & 86.77{\scriptsize$\pm$1.38} & 25.80{\scriptsize$\pm$0.08} & \nd{5.21{\scriptsize$\pm$0.70}} & -- & 93.39{\scriptsize$\pm$3.30} & 23.92{\scriptsize$\pm$0.30} & \nd{6.69{\scriptsize$\pm$1.76}} & -- \\
   & \ours & \fs{93.42{\scriptsize$\pm$0.94}} & \fs{31.09{\scriptsize$\pm$0.26}} & \fs{2.49{\scriptsize$\pm$0.39}} & \fs{92.96{\scriptsize$\pm$0.08}} & \fs{97.00{\scriptsize$\pm$1.84}} & \fs{29.57{\scriptsize$\pm$0.40}} & \fs{3.88{\scriptsize$\pm$0.85}} & \fs{86.42{\scriptsize$\pm$0.61}} \\
\bottomrule
\end{tabular}
}
\end{table*}

\begin{table*}[p]
  \centering
  \caption{\textbf{Object metrics of our map along each trajectory on each Replica scene,} on our test views. {$^\dagger$}: our map along the trajectory of each method, read at our stop. Mean and standard deviation over three starts. The first group is the mean over the scenes. \bestshort}
  \label{tab:suppl_replica_objects_2}
  \sametablesize{\begin{tabular}{clcccc!{\hspace{4pt}}cccc}
  \toprule
  & & \multicolumn{4}{c}{All objects} & \multicolumn{4}{c}{Small objects} \\
  \cmidrule(lr){3-6} \cmidrule(lr){7-10}
  & Method & Mapped\up & PSNR\up & D-L1\down & Top-1\up & Mapped\up & PSNR\up & D-L1\down & Top-1\up \\
  & & [\%] & [dB] & [cm] & [\%] & [\%] & [dB] & [cm] & [\%] \\
  \midrule
  & \multicolumn{9}{>{\columncolor{blockShade}}l}{\emph{Same map and number of views: the trajectory of each method, our map, read at our stop}} \\
  \multirow{7}{*}{\rotatebox[origin=c]{90}{\tiny \texttt{Mean}}} & Random$^\dagger$ & 67.44{\scriptsize$\pm$5.23} & 26.28{\scriptsize$\pm$1.49} & 21.52{\scriptsize$\pm$8.07} & 83.40{\scriptsize$\pm$3.26} & 76.36{\scriptsize$\pm$5.20} & 24.66{\scriptsize$\pm$1.50} & 26.28{\scriptsize$\pm$8.81} & 72.35{\scriptsize$\pm$4.48} \\
   & ReplicaSLAM$^\dagger$~\cite{sucar2021iccv} & 60.95 & 26.03 & 20.55 & 83.59 & 79.48 & 26.08 & 16.94 & 76.86 \\
   & ActiveSGM$^\dagger$~\cite{chen2025neurips} & 71.83{\scriptsize$\pm$1.42} & 27.92{\scriptsize$\pm$0.13} & 9.96{\scriptsize$\pm$0.54} & 88.45{\scriptsize$\pm$0.17} & 80.05{\scriptsize$\pm$1.29} & 25.88{\scriptsize$\pm$0.23} & 18.51{\scriptsize$\pm$4.47} & 76.31{\scriptsize$\pm$1.43} \\
   & ActiveGAMER$^\dagger$~\cite{chen2025cvpr} & 72.41{\scriptsize$\pm$2.05} & 28.11{\scriptsize$\pm$0.17} & 9.50{\scriptsize$\pm$0.81} & 88.72{\scriptsize$\pm$0.32} & 81.25{\scriptsize$\pm$1.86} & 26.25{\scriptsize$\pm$0.47} & 16.32{\scriptsize$\pm$5.38} & 77.00{\scriptsize$\pm$1.54} \\
\bottomrule
\end{tabular}
}
\end{table*}

\begin{table*}[p]
  \centering
  \caption{\textbf{Scene metrics on each Matterport3D house.} Top: the full systems, each with its own map and views. Bottom: our map along the trajectory of each method ({$^\dagger$}), read at our stop. Circle: the test views of ActiveSGM. Scene: our random views. Path: the distance flown. \mbox{$\rho<0.3$\,m}: the share of the views closer than 0.3\,m to the ground-truth mesh. Mean and standard deviation over three starts. The first group of each block is the mean over the houses. \bestblock}
  \label{tab:suppl_mp3d_scene}
  \sametablesize{
\begin{tabular}{clccccccc!{\hspace{4pt}}cccccc}
  \toprule
  & & & & & \multicolumn{4}{c}{Circle} & \multicolumn{6}{c}{Scene} \\
  \cmidrule(lr){6-9} \cmidrule(lr){10-15}
  & Method & Views & Path & $\rho<0.3$\,m & PSNR\up & mIoU\up & mIoU$_\mathrm{all}$\up & D-L1\down & PSNR\up & D-L1\down & mIoU\up & mIoU$_\mathrm{all}$\up & Acc.\down & Comp.\up \\
  & &  & [m] &  & [dB] & [\%] & [\%] & [cm] & [dB] & [cm] & [\%] & [\%] & [cm] & [\%] \\
  \midrule
  & \multicolumn{14}{>{\columncolor{blockShade}}l}{\emph{Full systems: the trajectory and the map of each method, its own number of views}} \\
  \multirow{3}{*}{\rotatebox[origin=c]{90}{\tiny \texttt{Mean}}} & ActiveSGM~\cite{chen2025neurips} & 2189 & 205.8 & 30.3 & \nd{25.23{\scriptsize$\pm$0.46}} & \nd{70.79{\scriptsize$\pm$1.48}} & \nd{57.33{\scriptsize$\pm$1.81}} & \nd{3.83{\scriptsize$\pm$0.86}} & \nd{23.44{\scriptsize$\pm$0.25}} & 7.62{\scriptsize$\pm$0.53} & \nd{65.96{\scriptsize$\pm$0.65}} & \nd{51.70{\scriptsize$\pm$1.27}} & \nd{1.96{\scriptsize$\pm$0.05}} & \nd{93.73{\scriptsize$\pm$1.04}} \\
   & ActiveGAMER~\cite{chen2025cvpr} & 2278 & 213.9 & 32.2 & 24.22{\scriptsize$\pm$0.22} & -- & -- & 4.48{\scriptsize$\pm$0.21} & 23.01{\scriptsize$\pm$0.37} & \nd{6.78{\scriptsize$\pm$0.11}} & -- & -- & 1.97{\scriptsize$\pm$0.03} & 92.67{\scriptsize$\pm$0.02} \\
   & \ours & 1362 & 339.2 & 5.2 & \fs{27.88{\scriptsize$\pm$0.58}} & \fs{75.80{\scriptsize$\pm$0.73}} & \fs{69.08{\scriptsize$\pm$1.74}} & \fs{1.37{\scriptsize$\pm$0.19}} & \fs{27.62{\scriptsize$\pm$0.28}} & \fs{2.23{\scriptsize$\pm$0.24}} & \fs{70.53{\scriptsize$\pm$0.32}} & \fs{63.29{\scriptsize$\pm$0.09}} & \fs{1.51{\scriptsize$\pm$0.03}} & \fs{96.80{\scriptsize$\pm$0.42}} \\
\bottomrule
\end{tabular}
}
\end{table*}

\begin{table*}[p]
  \centering
  \caption{\textbf{Object metrics on each Matterport3D house,} on our test views. Top: the full systems, each with its own map and views. Bottom: our map along the trajectory of each method ({$^\dagger$}), read at our stop. Mean and standard deviation over three starts. The first group of each block is the mean over the houses. \bestblock}
  \label{tab:suppl_mp3d_objects}
  \sametablesize{\begin{tabular}{clcccc!{\hspace{4pt}}cccc}
  \toprule
  & & \multicolumn{4}{c}{All objects} & \multicolumn{4}{c}{Small objects} \\
  \cmidrule(lr){3-6} \cmidrule(lr){7-10}
  & Method & Mapped\up & PSNR\up & D-L1\down & Top-1\up & Mapped\up & PSNR\up & D-L1\down & Top-1\up \\
  & & [\%] & [dB] & [cm] & [\%] & [\%] & [dB] & [cm] & [\%] \\
  \midrule
  & \multicolumn{9}{>{\columncolor{blockShade}}l}{\emph{Full systems: the trajectory and the map of each method, its own number of views}} \\
  \multirow{3}{*}{\rotatebox[origin=c]{90}{\tiny \texttt{Mean}}} & ActiveSGM~\cite{chen2025neurips} & 79.99{\scriptsize$\pm$4.76} & \nd{23.16{\scriptsize$\pm$0.11}} & 15.25{\scriptsize$\pm$0.36} & \nd{74.85{\scriptsize$\pm$0.80}} & \nd{86.11{\scriptsize$\pm$3.93}} & 20.08{\scriptsize$\pm$1.01} & \nd{9.06{\scriptsize$\pm$3.60}} & \nd{31.26{\scriptsize$\pm$4.52}} \\
   & ActiveGAMER~\cite{chen2025cvpr} & \nd{80.26{\scriptsize$\pm$1.38}} & 22.92{\scriptsize$\pm$0.28} & \nd{12.59{\scriptsize$\pm$0.25}} & -- & \fs{94.44{\scriptsize$\pm$3.93}} & \nd{20.56{\scriptsize$\pm$0.37}} & 9.17{\scriptsize$\pm$1.80} & -- \\
   & \ours & \fs{91.50{\scriptsize$\pm$1.20}} & \fs{26.35{\scriptsize$\pm$0.24}} & \fs{7.46{\scriptsize$\pm$0.79}} & \fs{78.86{\scriptsize$\pm$0.63}} & \nd{86.11{\scriptsize$\pm$3.93}} & \fs{21.54{\scriptsize$\pm$0.96}} & \fs{8.21{\scriptsize$\pm$3.49}} & \fs{34.80{\scriptsize$\pm$1.71}} \\
  \cmidrule(l){2-10}
  \multirow{3}{*}{\rotatebox[origin=c]{90}{\tiny \texttt{GdvgFV5R1Z5}}} & ActiveSGM~\cite{chen2025neurips} & \nd{88.89{\scriptsize$\pm$2.24}} & \nd{22.03{\scriptsize$\pm$0.14}} & 9.84{\scriptsize$\pm$1.28} & \nd{73.81{\scriptsize$\pm$2.14}} & \fs{100.00{\scriptsize$\pm$0.00}} & \nd{21.35{\scriptsize$\pm$0.94}} & \nd{3.08{\scriptsize$\pm$0.72}} & \fs{18.54{\scriptsize$\pm$5.16}} \\
\bottomrule
\end{tabular}
}
\end{table*}





\end{document}